%% file: main.tex
\PassOptionsToPackage{table}{xcolor}
\documentclass{article} 
\usepackage{iclr2027_conference,times}
\iclrfinalcopy

\input{math_commands.tex}

\usepackage{hyperref}
\usepackage{url}

\usepackage{xcolor,enumitem,subcaption,adjustbox}
\definecolor{inventoryfill}{HTML}{F5F8FB}
\definecolor{inventoryaccent}{HTML}{14616C}
\newlength{\inventorywidth}
\newlength{\inventoryheight}
\newsavebox{\inventorybox}
\newlist{inventorylist}{enumerate}{1}
\setlist[inventorylist]{label=\arabic*.,leftmargin=1.35em,labelsep=.25em,itemsep=1pt,topsep=0pt,parsep=0pt}
\newcommand{\inventorybody}[1]{%
  \begin{minipage}{\inventorywidth}
    \fontsize{6.5}{7.5}\selectfont\raggedright
    \begin{inventorylist}#1\end{inventorylist}
  \end{minipage}%
}
\newcommand{\inventorymeasure}[3]{%
  \sbox{\inventorybox}{\inventorybody{#3}}%
  \ifdim\dimexpr\ht\inventorybox+\dp\inventorybox\relax>\inventoryheight
    \setlength{\inventoryheight}{\dimexpr\ht\inventorybox+\dp\inventorybox\relax}%
  \fi
}

\title{Learning from Model Failures Via Distilled Programs for Text-to-Image Generation}
\title{Learning from Model Failures Distilled as Executable Visual Programs}
\author{
Pulkit Bansal \qquad Vivek Srivastava \qquad Shirish Karande \\
TCS Research, India \\
\texttt{pulkitbansal996@gmail.com} \\
\texttt{\{srivastava.vivek2,shirish.karande\}@tcs.com}
}

\usepackage{booktabs}
\ifdefined\pdfcompresslevel
\usepackage[accsupp]{axessibility}
\fi
\usepackage{pifont}
\usepackage{orcidlink}
\usepackage{array}
\usepackage{placeins}
\usepackage{pgffor}
\usepackage{multirow}
\usepackage{listings}
\usepackage{tikz}
\usepackage{cuted}
\usepackage[table]{xcolor}
\usepackage{amsmath, amssymb}
\usepackage{algorithm}
\usepackage{algorithmic}
\usepackage{needspace}
\usepackage{adjustbox}
\usepackage{makecell}
\usepackage{algorithm}
\usepackage{algorithmic}
\usepackage{wrapfig}
\usepackage{colortbl}
\usepackage{placeins}
\usepackage{longtable}
\usepackage{tabularx}
\usepackage{lscape}
\usepackage{subcaption}
\usepackage{enumitem}
\usepackage{titletoc}
\usepackage[most]{tcolorbox}
\usepackage{epigraph}
\usepackage{fontawesome5}
\usepackage{tcolorbox}
\tcbuselibrary{breakable, skins}

\usepackage{enumitem}
\usepackage{wrapfig}
\usepackage[hypcap=false]{caption}
\usepackage{etoc}
\usepackage{float}

\newlength{\savedintextsep}
\definecolor{algblue}{RGB}{67,105,165}
\definecolor{alggreen}{RGB}{62,132,100}
\definecolor{algviolet}{RGB}{125,90,160}
\definecolor{algback}{RGB}{250,250,248}

\usepackage[utf8]{inputenc}
\etocsetlevel{author}{6}
\etocsetlevel{title}{6}

\providecommand{\authcount}[1]{}
\providecommand{\emailauthor}[2]{}
\providecommand{\urlauthor}[2]{}

\DeclareRobustCommand{\winteaserbadge}{%
\tikz[baseline=(badge.base)]{
\node[
    fill=green!60!black,
    text=white,
    font=\bfseries\tiny,
    rounded corners=2pt,
    inner xsep=4pt,
    inner ysep=2pt
] (badge) {WIN};
}%
}

\DeclareRobustCommand{\losebadge}{%
\tikz[baseline=(badge.base)]{
\node[
    fill=red!75!black,
    text=white,
    font=\bfseries\tiny,
    rounded corners=2pt,
    inner xsep=4pt,
    inner ysep=2pt
] (badge) {LOSE};
}%
}

\newcommand{\stickerimage}[4]{%
\begin{tikzpicture}
\node[
    inner sep=0pt,
    draw=#4!80!black,
    line width=2pt,
    solid
] (img) {\includegraphics[width=#1]{#2}};
\node[
    anchor=north west,
    xshift=-1pt,
    yshift=2.5pt,
    fill=#4,
    text=white,
    font=\bfseries\tiny,
    rounded corners=2pt,
    inner xsep=4pt,
    inner ysep=2pt
] at (img.north west) {#3};
\end{tikzpicture}%
}

\definecolor{teasercream}{RGB}{252,249,242}
\definecolor{teaserblue}{RGB}{72,112,170}
\definecolor{teaserviolet}{RGB}{132,91,158}

\newcommand{\prefbox}[6]{%
\begin{tikzpicture}

\node[
    draw=black!45,
    dash pattern=on 1.5pt off 2pt,
    fill=teasercream,
    line width=0.7pt,
    inner sep=7pt
] (box) {%
\begin{minipage}[c][#1][c]{0.43\textwidth}
\centering
\vfill

\textit{\textbf{{
\fontsize{6.8}{1}\selectfont
\color{black!90}
#2
}}}

\vspace{3pt}

\begin{tabular}{@{}cc@{}}
\stickerimage{0.43\linewidth}{#3}{WIN}{green!60!black} &
\stickerimage{0.43\linewidth}{#4}{LOSE}{red!75!black}
\end{tabular}

\vfill
\end{minipage}
};

\draw[
    #6,
    line width=2.5pt
]
(box.south west) -- (box.north west);

\draw[
    #6,
    line width=2.5pt
]
(box.south east) -- (box.north east);

\end{tikzpicture}%
}

\begin{document}

\maketitle
\lhead{arXiv preprint}

\input{sec/01_abstract}
\input{sec/02_intro}
\input{sec/03_related_work}
\input{sec/04_method}
\input{sec/05_Experiments}
\input{sec/06_Result2}

\bibliography{main}
\bibliographystyle{iclr2027_conference}

\clearpage
\appendix
\input{sec/07_Appendix}

\end{document}

%% file: math_commands.tex
\usepackage{amsmath,amsfonts,bm}

\def\eqref#1{equation~\ref{#1}}

\def\1{\bm{1}}

\DeclareMathAlphabet{\mathsfit}{\encodingdefault}{\sfdefault}{m}{sl}
\SetMathAlphabet{\mathsfit}{bold}{\encodingdefault}{\sfdefault}{bx}{n}



%% file: sec/01_abstract.tex
\begin{abstract} Text-to-image (T2I) models can often satisfy a generation requirement on some inputs while failing on closely related ones, suggesting that useful capabilities may already be present but are expressed inconsistently. Preference-based alignment provides a natural mechanism for reinforcing desired generations and discouraging undesirable ones. However, its effectiveness depends not only on how preferences are optimized, but also on the informativeness of the preferred--rejected contrast. We introduce \textbf{Failure-Guided Preference Supervision (F-GPS)}, a framework that constructs preference supervision from failures observed in the target T2I model. Rather than treating failures only as diagnostic signals, F-GPS \textit{distills recurring failure patterns into reusable programs}: it atomizes coarse failure instances into fine-grained visual factors, aggregates and filters them into reusable atomic visual cues, and operationalizes these cues as parameterized failure programs. Randomly sampled compositions of these programs are then applied to editable preferred examples to construct rejected examples with targeted deviations, yielding informative preference contrasts. We study F-GPS on \textit{image composition} and \textit{visual text rendering}, two settings exhibiting distinct forms and granularities of generation failure. Across multiple T2I backbones and preference-optimization objectives, F-GPS improves downstream alignment, with gains of up to 6.6 pp for image composition and 10.4 pp for visual text rendering over SFT. These results suggest that failure patterns observed in the target model can provide targeted supervision for preference-based T2I alignment. \end{abstract}

%% file: sec/02_intro.tex
\section{Introduction}
\input{Figures/teaser}
Pretrained T2I models~\citep{podell2023sdxl,rombach2022high,esser2024scaling} have improved substantially across successive generations.
Nevertheless, their behavior remains inconsistent: the same model may satisfy a generation requirement in one instance yet fail on a closely related one~\citep{hayes2025finegrain,vemishetty2025towards}. Such instance-level inconsistency suggests that improving reliability may not always require learning an entirely new behavior from scratch. This motivates post-training approaches that reinforce desired generations, which have been shown to improve alignment and generation quality. Preference optimization provides a natural mechanism for this purpose by reinforcing preferred generations over undesirable alternatives~\citep{wallace2024diffusion,zhu2025dspo}. 
Its effectiveness, however, depends not only on how the preference signal is optimized, but also on the contrast from which that signal is derived~\citep{croitoru2025curriculum,hu2025d}.

Most preference learning methods~\citep{wallace2024diffusion,zhu2025dspo,zhang2024seppo} primarily focus on the optimization formulation, while rejected examples are often obtained from existing preference data or model-generated outputs. When model-generated samples are used directly as rejected
examples~\citep{zhang2024seppo,hu2025d}, the specific undesirable behavior
that should distinguish the rejected image from the preferred one is not
explicitly controlled, and multiple visual differences may be entangled within
the same comparison. Recent work has therefore begun to treat preference-pair construction more explicitly, using visually consistent fusion, real-image anchors, or object-centric prompt perturbations~\citep{hu2025d,chen2026preference,oh2025ospo}. These approaches reinforce that the source and structure of the preference pair can materially affect the supervision provided to the model.
\input{Figures/architecture}

This raises a central question: \textit{what should guide the construction of the rejected example in an informative preference pair?} We consider failures exhibited by the target model itself as a natural source of this information. Among the broad range of T2I failures, we focus on \textit{structured failures}: deviations from the prompt that can be localized to explicit visual requirements, rather than being characterized only by overall perceptual quality. Prior work documents such systematic failure dimensions across T2I models and evaluation settings. TIFA~\citep{hu2023tifa} and T2I-CompBench~\citep{huang2023t2i} reveal persistent limitations in counting, attribute binding, spatial relations, and multi-object composition, while TextDiffuser~\citep{chen2023textdiffuser} highlights systematic difficulties in rendering textual content accurately. These limitations also persist in newer variants, which continue to exhibit various fine-grained failures~\citep{hayes2025finegrain,vemishetty2025towards}. Taken together, these observations suggest that many generation failures have recurring patterns, making the target model's observed failures a useful basis for determining
which targeted deviations to introduce when constructing rejected examples.

Building on this observation, we introduce \textbf{F-GPS}, a framework that
distills recurring patterns from structured failures observed in the target T2I
model into reusable programs for constructing preference contrasts. Given outputs from the target model, a failure analyst identifies
sample-specific \textit{coarse failure instances}, atomizes them into
\textit{fine-grained visual factors}, and aggregates the resulting factors
across samples to form a candidate inventory. The analyst then filters this
inventory by removing redundant, vague, or non-programmable factors, yielding
reusable \textit{atomic visual cues}. Each retained cue is operationalized as a parameterized \textit{failure program}. Randomly sampled compositions of these failure
programs are then applied to editable preferred examples to construct rejected
examples with targeted deviations for preference optimization
(Figures~\ref{fig:fgps_gen_preference} and ~\ref{fig:method_architecture}).

Structured T2I failures can manifest in qualitatively different forms, such as
object-level compositional errors and fine-grained text-rendering errors. We therefore evaluate F-GPS on \textit{image composition} and \textit{visual text rendering} as two complementary settings for testing whether the same failure-guided supervision framework remains effective across distinct types and granularities of failure. Across our experiments, we evaluate F-GPS on multiple T2I backbones, including SD v1.5, SDXL-Base-1.0, and SD3.5-Medium, and under multiple preference objectives, including Diffusion-DPO~\citep{wallace2024diffusion}, Linear-DPO~\citep{li2026linear}, and DSPO~\citep{zhu2025dspo}.

\textbf{Our key contributions are as follows:}
\begin{itemize}[leftmargin=*]

\item \textbf{Failure-guided preference supervision.}
We introduce F-GPS, a framework that uses structured failures observed in a target T2I model to guide the construction of preference supervision.

\item \textbf{Failure distillation into reusable programs.}
We distill recurring failure patterns into parameterized failure programs and
use them to
construct rejected examples with targeted deviations.

\item \textbf{Evidence across distinct structured-failure settings.}
We evaluate F-GPS on image composition and visual text rendering across multiple T2I backbones and preference objectives, showing consistent improvements across these settings.
\end{itemize}

%% file: Figures/teaser.tex
\setlength{\savedintextsep}{\intextsep}
\setlength{\intextsep}{0pt}

\begin{wrapfigure}[19]{r}{0.42\textwidth}
    \centering
    \scriptsize

    \resizebox{0.98\linewidth}{!}{%
    \begin{tabular}{@{}c@{}}

    \prefbox{0.13\textheight}
    {Two brown ducks with pink bills and legs stand on a weathered wooden fence, one slightly behind the other, natural green background.}
    {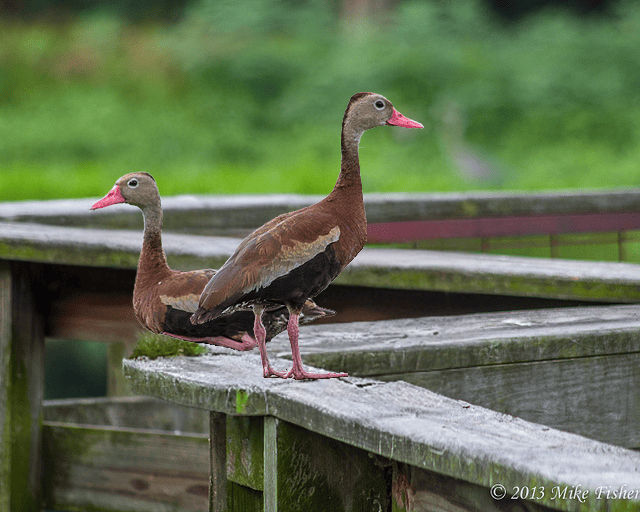}
    {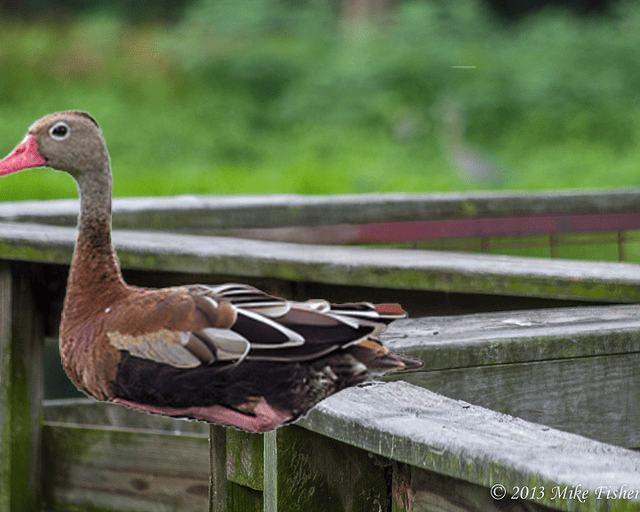}
    {1}
    {teaserblue}

    \\[0.6pt]

    \prefbox{0.11\textheight}
    {Generate an image with background is festive red and text `Happy New Year' then `the year of the dog' written on it.}
    {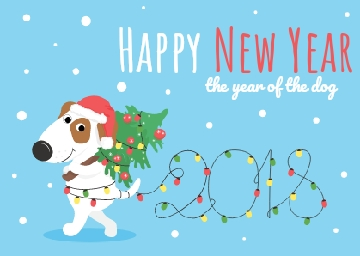}
    {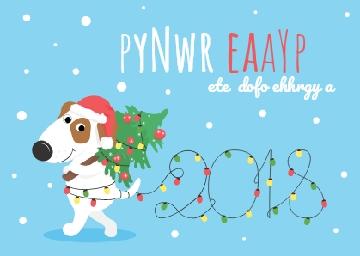}
    {2}
    {teaserviolet}

    \end{tabular}%
    }

    \caption{
    F-GPS-constructed preference pairs for
    \textbf{image composition} (top) and
    \textbf{visual text rendering} (bottom).
    }
    \label{fig:fgps_gen_preference}
\end{wrapfigure}

%% file: Figures/architecture.tex
\begin{figure}[t]
    \centering
     
    \includegraphics[width=\textwidth]{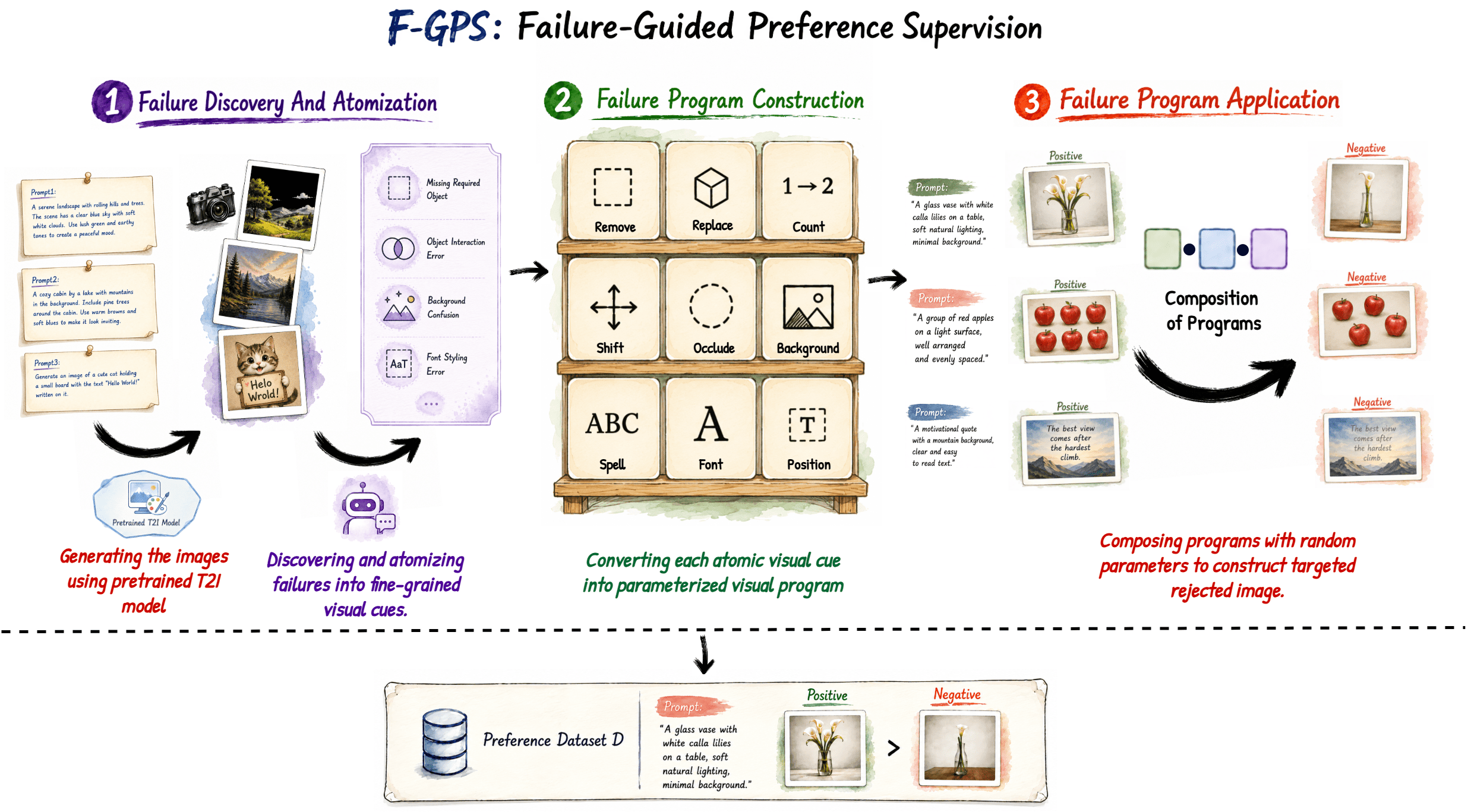}  

    \caption{\textbf{Architecture of the F-GPS framework.}
F-GPS distills structured failures from the target T2I model into failure programs and applies randomly sampled program compositions to editable
preferred examples to construct targeted rejected images for preference
optimization.}

    \label{fig:method_architecture}
\end{figure}

%% file: sec/03_related_work.tex
\section{Related Work}
\label{sec:related_work}

\subsection{Failure Analysis in Text-to-Image Models}

Despite rapid improvements in overall image quality, T2I models continue to exhibit diverse and structured generation failures. FineGRAIN~\citep{hayes2025finegrain} organizes T2I behavior into a fine-grained taxonomy of failure modes spanning object attributes, counting, spatial relations, anatomy, physical relations, and text rendering. Compositional benchmarks such as T2I-CompBench~\citep{huang2023t2i}, TIFA~\citep{hu2023tifa}, and GenEval~\citep{ghosh2023geneval} expose persistent errors in attribute binding, object counting, spatial and non-spatial relations, object co-occurrence, and multi-object composition. Visual text generation presents a different set of challenges: TextDiffuser~\citep{chen2023textdiffuser} highlights difficulties in rendering accurate and coherent text, while LenCom-Eval~\citep{lakhanpal2025refining} further examines failures involving lengthy and complex text sequences. Recent evaluations further show that such prompt-adherence failures persist in newer T2I models, including for simple geometric and spatial requirements~\citep{vemishetty2025towards}. Complementary work moves beyond predefined benchmarks to actively discover failures: SAGE~\citep{liu2024discovering} searches prompt and latent spaces for systematic undesirable behaviors, while LLM-assisted red teaming~\citep{sagar2024llm} uses reinforcement-learning-based exploration together with LLM-generated rewards and states to characterize failure landscapes in diffusion models. Collectively, these studies show that T2I failures span diverse yet identifiable forms that can be systematically characterized. F-GPS builds on this observation by using failures observed in the target model not only for evaluation or diagnosis, but to guide the construction of preference supervision.

\subsection{Programmatic Supervision and Controlled Data Construction}

Programmatic supervision provides a way to encode reusable knowledge in executable programs rather than relying solely on instance-wise annotation. Data programming~\citep{ratner2016data} formalizes domain heuristics as labeling functions that automatically generate weak supervision, while~\cite{kaushik2019learning} and~\cite{gardner2020evaluating} use controlled edits to isolate task-relevant distinctions in training and evaluation, respectively. In vision, systems such as VisProg~\citep{gupta2023visual} and ViperGPT~\citep{suris2023vipergpt} use LLM-generated programs to compose visual tools, while Visual Program Distillation~\citep{hu2024visual} uses verified executable programs as an intermediate mechanism for synthesizing reasoning supervision for vision-language models (VLMs). Programmatic rendering has likewise been used to construct visual training data, from synthetic scene-text generation~\citep{gupta2016synthetic} to recent large-scale text-rich data construction such as TextSculptor~\citep{lin2026textsculptor}. F-GPS builds on this idea by \textit{distilling recurring failure patterns
observed in the target model into executable failure programs}. These programs
operationalize the distilled failure knowledge as transformations that
introduce targeted deviations into editable preferred examples, yielding
rejected examples for preference alignment. The contribution therefore lies not
in rendering or compositing itself, but in distilling observed model failures
into reusable programs for constructing preference supervision.

\subsection{Preference Optimization for Diffusion Models}

Preference-based alignment for diffusion models builds on the broader RLHF paradigm, where human or model-derived preferences are used to steer generation toward preferred outputs~\citep{black2023training,fan2023reinforcement}. More recent work has developed diffusion-specific preference optimization objectives that avoid or simplify the conventional reward-model-and-RL pipeline. Diffusion-DPO~\citep{wallace2024diffusion} adapts direct preference optimization to the diffusion denoising process, while subsequent methods modify different components of the preference-learning formulation, including timestep-wise optimization, reference-policy treatment, and inversion-based training. Representative approaches include D3PO~\citep{yang2024using}, Diffusion-KTO~\citep{li2024aligning}, DSPO~\citep{zhu2025dspo}, InPO~\citep{lu2025inpo}, SmPO~\citep{lusmoothed}, CaPO~\citep{lee2025calibrated}, DDSPO~\citep{kim2025ddspo}, and Linear-DPO~\citep{li2026linear}. Despite their differences, these methods primarily focus on how preference signals are translated into optimization objectives and model updates. F-GPS is complementary to this objective-design line: rather than introducing a new optimization rule, it focuses on how rejected examples used for preference alignment are constructed.

\subsection{Preference Pair Construction for T2I Alignment}

Early preference-based T2I alignment largely relied on human-annotated comparisons, with datasets such as Pick-a-Pic~\citep{kirstain2023pick} and HPD v2~\citep{wu2023human} collecting pairwise judgments over model-generated images. While such datasets provide direct human preference signals, collecting new comparisons at scale is costly, motivating increasing interest in constructing preference supervision automatically. SPIN-Diffusion~\citep{yuan2024self} iteratively derives supervision through competition between a model and its earlier versions, while SePPO~\citep{zhang2024seppo} leverages previous model checkpoints as reference policies to generate and selectively exploit reference samples. IterComp~\citep{zhang2025itercomp} constructs composition-aware rankings over galleries generated by multiple diffusion models and uses them for iterative feedback learning. Other approaches construct more structured contrasts: D-Fusion~\citep{hu2025d} forms visually consistent preference samples through mask-guided fusion, while OSPO~\citep{oh2025ospo} constructs object-centric preference pairs for MLLM-based T2I generation through prompt perturbation, densification, and VQA-based scoring. Most closely related to our data-construction setting, RealAlign~\citep{chen2026preference} treats curated real images as preferred references and constructs rejected counterparts through saliency-guided inpainting and filtering. F-GPS differs in deriving its rejected-example construction mechanism from
failures observed in the target T2I model itself, operationalizing this failure
knowledge as reusable parameterized transformations for constructing rejected
examples with targeted deviations.

%% file: sec/04_method.tex
\lstset{
    language=Python,
    basicstyle=\ttfamily\scriptsize,
    breaklines=true,
    breakatwhitespace=true,
    columns=flexible,
    keepspaces=true,
    showstringspaces=false,
    frame=single,
    backgroundcolor=\color{gray!5},
    commentstyle=\color{green!60!black},
    keywordstyle=\color{blue!80!black},
    stringstyle=\color{red!60!black},
    numbers=left,
    numberstyle=\tiny\color{gray},
    stepnumber=1,
    numbersep=5pt,
    tabsize=4,
    captionpos=b,
    float=htbp,
    floatplacement=tbp
}

\section{Methodology}
\label{sec:method}
We present \textbf{F-GPS}, a failure-guided preference supervision framework for aligning T2I models. F-GPS distills recurring failure patterns observed in the target model into reusable parameterized failure programs, which are subsequently applied to editable preferred examples to construct targeted preference supervision. The framework consists of three stages:
\textbf{(1) Failure Discovery and Atomization};
\textbf{(2) Failure Program Construction}; and
\textbf{(3) Failure Program Application}.

Let $\mathcal{C}$ denote the prompt space, $\mathcal{X}$ the image space, and
$\mathcal{Z}$ an editable structured representation space whose elements
explicitly expose visual elements and their attributes so that they can be
independently modified before rendering. For example, an image may be
represented by a collection of editable elements together with attributes such
as position, scale, orientation, color, appearance, or textual content. Let
$R:\mathcal{Z}\rightarrow\mathcal{X}$ denote the corresponding renderer, and
let $G_{\theta}:\mathcal{C}\rightarrow\mathcal{X}$ denote the target T2I model
whose outputs are analyzed for structured failures. We denote the set of
editable preferred examples by
$\mathcal{D}^{+}=\{(c,z^{+})\}$,
where $c\in\mathcal{C}$ is the associated prompt and
$z^{+}\in\mathcal{Z}$ denotes the editable structured representation of the
preferred example. Rendering $z^{+}$ through $R$ produces the corresponding preferred image $x^{+}=R(z^{+})$. We further denote by
$\mathcal{E}$ a failure analyst capable of interpreting visual content,
reasoning over visual evidence, and understanding relationships among image
elements. In our experiments, $\mathcal{E}$ is instantiated with GPT-4o.
The analyst examines outputs of $G_{\theta}$ and assists in discovering and
atomizing failures, filtering the resulting visual factors, and constructing
their executable representations. All instructions given to the failure analyst, together with the seed prompts
used for failure discovery, are provided in the
Appendix~\ref{sec:prompt_failure_analysis} and~\ref{sec:seed_prompts}.
\subsection{Failure Discovery and Atomization}
We begin with a seed prompt set
$\mathcal{C}_{\mathrm{seed}}=\{c_1,\ldots,c_N\}\subseteq\mathcal{C}$ and
generate corresponding outputs $\tilde{x}_i=G_{\theta}(c_i)$. For each
generated image $\tilde{x}_i$, the failure analyst $\mathcal{E}$ examines the
image together with its prompt $c_i$ and identifies visible deviations from the
intended generation. We refer to these sample-specific observations as
\textit{coarse failure instances}. A coarse failure instance captures the error as observed in a particular
generated sample and may subsume multiple visual deviations. For example,
\textit{text misalignment} may jointly reflect horizontal or vertical
displacement, rotation, or irregular spacing.

For a generated image $\tilde{x}_i$, let
\[
\mathcal{F}_{i}
=
\{f_{i,1},\ldots,f_{i,M_i}\}
\]
denote the set of coarse failure instances identified in that sample. The failure analyst $\mathcal{E}$ then \textit{atomizes} each instance into fine-grained
visual factors,
\[
\mathcal{A}(f_{i,j})
=
\{a_{i,j,1},\ldots,a_{i,j,L_{i,j}}\},
\]
where each $a_{i,j,k}$ denotes a visual factor that can be independently
described and manipulated. Atomization therefore moves from a sample-specific
description of \textit{what went wrong} to the constituent visual factors
through which the failure is manifested. For example, a coarse
\textit{text-misalignment} failure may be atomized into horizontal offset,
vertical offset, angular rotation, and irregular spacing.

Aggregating the resulting factors across analyzed samples gives the candidate
inventory
\[
\mathcal{A}_{\mathrm{cand}}
=
\bigcup_{i=1}^{N}
\bigcup_{f\in\mathcal{F}_{i}}
\mathcal{A}(f).
\]

Because similar factors may arise across different samples or under different
descriptions, the failure analyst $\mathcal{E}$ filters this inventory by removing
redundant, vague, or non-programmable factors. This yields the retained
set of reusable \textit{atomic visual cues}
\[
\mathcal{A}
=
\{a_{1},\ldots,a_{L}\},
\qquad
a_{\ell}\in\mathcal{A}_{\mathrm{cand}}
\;\; \forall \ell\in\{1,\ldots,L\}.
\]
Representative coarse failure instances and their corresponding fine-grained
visual factors are provided in the Appendix~\ref{sec:step1}.


\subsection{Failure Program Construction}
\input{Figures/failure_rpogram_eg_main}%
\leavevmode
Following failure atomization and filtering, the failure analyst $\mathcal{E}$
converts each retained atomic visual cue $a_{\ell}\in\mathcal{A}$ into an
executable \textit{failure program}. Each program is represented by a
parameterized transformation
\[
T_{\ell}:\mathcal{Z}\times\Lambda_{\ell}\rightarrow\mathcal{Z},
\]
where $\Lambda_{\ell}$ specifies the program's controllable parameters and
their admissible ranges, which govern the severity and variation of the
transformation.

To construct a program, the failure analyst $\mathcal{E}$ is provided with the
definition of the atomic cue together with metadata describing the editable
representation, available attributes, and rendering interface. Based on this
information, the analyst formulates an executable transformation that
operationalizes the corresponding atomic visual cue within $\mathcal{Z}$ and
defines suitable controllable parameters and their admissible ranges. The
failure analyst $\mathcal{E}$ subsequently critiques and refines the candidate
programs to improve their consistency with the intended atomic cue and
compatibility with the underlying rendering interface. The resulting
collection of parameterized programs forms the failure-program library
\[
\mathcal{T}
=
\{(T_{\ell},\Lambda_{\ell})\}_{\ell=1}^{L}.
\]
The resulting library provides a reusable executable representation of the
recurring failure patterns distilled from the analyzed model outputs. A representative failure program is illustrated in
Figure~\ref{fig:horizontal}. Additional examples of the induced failure programs are provided in
Appendix~\ref{sec:failure_programs}.                                   
\subsection{Failure Program Application}
Given an editable preferred example $(c,z^{+})\in\mathcal{D}^{+}$, we first
render the corresponding preferred image $x^{+}=R(z^{+})$. We then randomly
sample $r$ failure programs from $\mathcal{T}$. For each selected program $T_{\ell_k}$, we sample a concrete parameter
configuration $\lambda_k\in\Lambda_{\ell_k}$, yielding the instantiated
transformation
\[
T_{\ell_k,\lambda_k}(z)
:=
T_{\ell_k}(z,\lambda_k),
\qquad
T_{\ell_k,\lambda_k}:\mathcal{Z}\rightarrow\mathcal{Z}.
\]
Let
$\pi=
((\ell_{1},\lambda_{1}),\ldots,(\ell_{r},\lambda_{r}))$
denote the resulting program composition. The corresponding composed
transformation is
\[
T_{\pi}
=
T_{\ell_{r},\lambda_{r}}
\circ\cdots\circ
T_{\ell_{1},\lambda_{1}}.
\]
Program composition allows multiple failure programs to jointly transform the
same preferred example. Applying the composition to the preferred representation
gives
\[
z^{-}=T_{\pi}(z^{+}),
\]
which is rendered as $x^{-}=R(z^{-})$. The resulting preference example is
$(c,x^{+},x^{-})$, where $x^{+}$ and $x^{-}$ serve as the preferred and
rejected images, respectively. Since $z^{-}$ is obtained from the same editable
source $z^{+}$, the preferred and rejected images differ through the deviations
introduced by the composition of randomly sampled and instantiated failure
programs. F-GPS therefore changes how the rejected image is constructed while
remaining compatible with existing pairwise diffusion preference objectives. Additional details and representative examples are
provided in Appendix~\ref{sec:failure_program_application}.

%% file: Figures/failure_rpogram_eg_main.tex
\begin{wrapfigure}[18]{r}{0.52\columnwidth}
    \centering

    \begin{adjustbox}{max width=\linewidth,center}
    \begin{minipage}{0.95\linewidth}
\begin{lstlisting}[]
def horizontal_misalignment(example,
    parameters=None):
    """Deviate characters along the x-axis."""
    
    if parameters is None:
        parameters = {"max_x_offset": 10}

    new = copy.deepcopy(example)
    max_x_offset = parameters["max_x_offset"]

    for i, text in enumerate(new["text"]):
        if text:
            text_length = len(text)
            x_offsets = [random.uniform(
                -max_x_offset, max_x_offset)
                for _ in range(text_length)]
            new["x_offset"][i] = x_offsets

    return new
\end{lstlisting}
    \end{minipage}
    \end{adjustbox}

    \caption{Horizontal misalignment transformation.}
    \label{fig:horizontal}
\end{wrapfigure}

%% file: sec/05_Experiments.tex
\section{Experiments}

\newcommand{\codescale}{0.98}

We evaluate F-GPS on two complementary tasks:
\textit{image composition}, covering object presence,
attributes, and spatial relationships, and
\textit{visual text rendering}, covering character-level
content, placement, and layout. Together, they allow us to evaluate whether the same
failure-guided supervision framework remains effective across qualitatively
different forms of structured generation failure.

\subsection{Task Setup}

\textit{\textbf{(a) Image Composition.}}
We use 15,335 samples from the \texttt{MuLAn}
dataset~\citep{tudosiu2024mulan}, where each scene is decomposed into
composited RGBA layers, enabling controlled manipulation of object presence,
spatial configuration, and visual properties. We augment this representation
with object-level attributes, including position (\texttt{x/y} coordinates),
scale, rotation, spatial layout, and color, together with object masks derived
from non-zero alpha regions. These attributes expose editable visual factors
that can be independently modified by failure programs; construction details
are provided in the Appendix~\ref{sec:dataset_properties}. To support a broader range of programmatic
transformations, we additionally incorporate foreground objects from the
\texttt{MAGICK} dataset~\citep{burgert2024magick}, which provides generated
objects with high-quality alpha mattes suitable for controlled insertion, and
landscape backgrounds from Kaggle~\citep{ROUGETET_2020}
for modifying environmental context. Image
composition experiments are conducted on SD v1.5, SDXL-Base-1.0, and
SD3.5-Medium.

\textit{\textbf{(b) Visual Text Rendering.}}
We use 6,218 samples from the
\texttt{Crello} dataset~\citep{yamaguchi2021canvasvae}, which provides
structured graphic-design templates with background and text elements.
Text-overlay images are rendered using
\texttt{CyberAgentAILab/cr-renderer}~\citep{inoue2024opencole}, which we extend
from word-level annotations to character-level synthesis by deriving
character-specific spatial and style attributes. This enables finer-grained
control over character placement, rotation, spacing, and appearance; details
of the character-level representation are provided in the Appendix~\ref{sec:dataset_properties}. Visual
text rendering experiments are conducted on SDXL-Base-1.0.

We instantiate the failure analyst $\mathcal{E}$ with
\texttt{GPT-4o}~\citep{hurst2024gpt}. 
Based on manual inspection and image-similarity analysis
using CLIP~\citep{hessel2021clipscore} and
DINOv2~\citep{oquab2023dinov2}, we choose
$r\in\{3,\ldots,11\}$ to balance perceptible
perturbations against excessive image degradation,
sampling $r$ distinct failure programs without replacement. Further details on the selection of $r$ and
the failure-program libraries and implementations
are provided in Appendices~\ref{app:program_count_selection}
and~\ref{sec:failure_programs}, respectively.

\subsection{Training and Baselines}

We evaluate F-GPS under three pairwise diffusion preference objectives:
Diffusion-DPO~\citep{wallace2024diffusion},
Linear-DPO~\citep{li2026linear}, and
DSPO~\citep{zhu2025dspo}.
\textbf{MG (Model-Generated)} uses an output sampled from the target model
under the same prompt, while
\textbf{MG+RS (Model-Generated + Random Shuffling)} randomly reassigns
these model-generated rejected examples across training examples, providing
a non-targeted contrast control.
\textbf{F-GPS} constructs rejected examples through failure-program
application as described in Section~\ref{sec:method}.
Within each backbone and preference objective, all three variants use the same
prompts, preferred examples, and optimization configuration, differing only in
the rejected examples used for training. Training hyperparameters are provided in
Appendix~\ref{app:training_hyperparameters}.

We additionally report the base model and standard supervised
fine-tuning (SFT) as reference baselines. For SD v1.5 image composition, we
compare against SPIN-Diffusion~\citep{yuan2024self},
SePPO~\citep{zhang2024seppo}, SPO~\citep{liang2024step}, DRO~\citep{wu2025ranking}, and RealAlign~\citep{chen2026preference}. For SDXL-Base-1.0 image composition, we compare
against SPO~\citep{liang2024step}, InPO~\citep{lu2025inpo}, and
IterComp~\citep{zhang2025itercomp}. For visual text rendering with
SDXL-Base-1.0, we compare
against SPO~\citep{liang2024step} and InPO~\citep{lu2025inpo}.

\noindent\textbf{Component Ablations.}
We ablate the source of visual deviations and the mechanism used to
apply them. For the former, we consider three sources:
(i) predefined visual perturbations drawn from existing
augmentation methods~\citep{hendrycks2019augmix,bansal2026preference}; (ii) LLM-suggested failures identified using
\texttt{GPT-6.1 Sol}~\citep{openai2026gpt61sol} with web search, based on prior knowledge
and relevant research literature without examining target-model
outputs; and (iii) F-GPS-identified failure cues obtained
through failure analysis.
For rejected-image construction, we compare executable
visual programs with instruction-guided image editing,
where the selected failure cues are converted into
editing instructions and applied to preferred images
using \texttt{FLUX.2-klein-4B} as the editing model. We evaluate these configurations on SDXL-Base-1.0 using
Diffusion-DPO for both tasks, with further implementation details are provided in
Appendix~\ref{app:failure_source_ablation}.

\subsection{Evaluation Protocol}

\noindent\textbf{Task-Specific Evaluation.}
\textbf{\textit{(a) Image Composition.}}
We evaluate image composition on 750 prompts from each of
T2I-CompBench++~\citep{huang2025t2i} and
TIFA~\citep{hu2023tifa}. For T2I-CompBench++, we sample 75 prompts from each
of its 10 compositional categories. We evaluate these prompts following the
TIFA question-answering protocol~\citep{hu2023tifa}: question--answer pairs
are generated from each text prompt using \texttt{GPT-4o}, and image--text
faithfulness is then measured by testing whether VQA models can recover the
corresponding answers from the generated images. We use
\texttt{microsoft/git-large}~\citep{wang2022git} and
\texttt{Salesforce/blip-vqa-capfilt-large}~\citep{li2022blip} as VQA
evaluators.

\textbf{\textit{(b) Visual Text Rendering.}}
We evaluate visual text rendering on 500 prompts from each of the CVTG
benchmark~\citep{du2025textcrafter} and
MARIO-Eval~\citep{chen2023textdiffuser}. We report Exact Match (EM),
Normalized Exact Match (NEM), Partial String Similarity (PSS), Word Precision
(WP), Word Recall (WR), and Word F1 (WF1). We use \texttt{llava-v1.5-13b}~\citep{liu2024improved} to extract text from
the generated images using the prompt provided in
Appendix~\ref{sec:ocr_prompt}.

\leavevmode
\textbf{VLM-as-a-Judge Preference Evaluation.}
In addition to task-specific evaluation, we employ
\texttt{Qwen3-VL-8B-Instruct}~\citep{qwen3technicalreport}
as an automated proxy for human preference judgments
to compare outputs produced by the MG, MG+RS, and
F-GPS variants. For each evaluation prompt, the candidate images
are jointly ranked with their presentation order randomized.
We report the Top-1 win rate (\%) in
Figure~\ref{fig:vlm_preference_top1}, defined as the
percentage of samples for which a variant is ranked first.
We additionally report the normalized Borda score in
Appendix~\ref{app:additional_git_eval}, which summarizes
the full ranking by assigning greater credit to
higher-ranked variants and normalizing the aggregate
score.

\textbf{Image Quality.}
To assess whether improvements in structured alignment come at the cost of
overall image quality, we report win rate (\%) against the base model using
Aesthetic Score~\citep{schuhmann2022laion} and
ImageReward~\citep{xu2023imagereward} across both tasks. Result are reported in Appendix~\ref{subsec:image_qualtiy}.

%% file: sec/06_Result2.tex
\newcounter{resultnum}

\newcommand{\resultnum}{%
    \stepcounter{resultnum}%
    \tikz[baseline=(num.base)]{%
        \node[
            circle,
            fill=black,
            text=white,
            minimum size=3.4mm,
            inner sep=0pt,
            font=\small\bfseries
        ] (num) {\arabic{resultnum}};%
    }%
    \hspace{0.5em}%
}

\section{Result and Discussion}
\input{Figures/vlmjudge_top1}%
\leavevmode
\resultnum
\textbf{Does failure-guided preference supervision improve downstream alignment?}
Across both tasks, F-GPS improves downstream alignment across different T2I backbones and preference objectives, as shown in Tables~\ref{tab:blip_sd15},~\ref{tab:blip_sdxl}, and~\ref{tab:text_rendering_results}. Compared with the unaligned base model, F-GPS yields consistent gains; for example, on SD v1.5 with Diffusion-DPO, F-GPS improves over the base model by 6.0 pp on T2I-CompBench++ (Avg.) and 6.2 pp on TIFA. It also generally performs better than alternative rejected-example constructions and existing alignment baselines. Additional evaluations using GIT-large and SD3.5-Medium are reported in Appendix~\ref{sec:additional_results}, showing similar overall trends. The VLM-as-a-Judge evaluation in Figure~\ref{fig:vlm_preference_top1} provides complementary evidence: on SD v1.5, F-GPS improves the Top-1 win rate over MG+RS by 13.2 pp on T2I-CompBench++ and 19.0 pp on TIFA under Diffusion-DPO. Qualitative comparisons in Figures~\ref{fig:qualitative_grid_compo} and~\ref{fig:qualitative_eg_text}, with additional examples in Appendix~\ref{app:qualitative_results_appendixi}, further illustrate that models trained using F-GPS preference supervision exhibit better adherence to the specified compositional and text-rendering requirements.

\input{Figures/pref_consistency}%
\leavevmode
\resultnum
\textbf{Why can non-targeted rejected examples degrade alignment?}
Preference optimization may underperform the base model when the
preferred--rejected contrast is weak or ambiguous
(Tables~\ref{tab:blip_sd15},~\ref{tab:blip_sdxl},
and~\ref{tab:text_rendering_results};
Appendix~\ref{sec:additional_results}).
MG may contain multiple
uncontrolled visual differences that do not directly correspond
to prompt violations, potentially weakening the preference signal.
MG can substantially degrade structured alignment, while
random shuffling in MG+RS often recovers part of this loss
despite removing prompt-specific correspondence.
For example, on SD3.5-Medium with Diffusion-DPO,
the T2I-CompBench++ average drops from 85.8 for the
base model to 48.9 with MG, recovers to 83.4 with
MG+RS, and reaches 88.3 with F-GPS.
These results highlight the importance of constructing
rejected examples that provide an informative preference contrast.

\leavevmode
\resultnum
\textbf{Does improved structured alignment preserve overall image quality?}
We evaluate whether the alignment gains from F-GPS come at the expense of image quality using Aesthetic Score and ImageReward, as reported in Appendix~\ref{subsec:image_qualtiy}. Across most settings, F-GPS maintains or improves image quality, while alternative rejected-example constructions are less consistent. This is particularly evident on SD3.5-Medium with Diffusion-DPO, where MG achieves only 1.4\% Aesthetic Score win rate and 0.0\% ImageReward win rate against the base model on TIFA, compared with 60.0\% and 64.6\%, respectively, for F-GPS. These results suggest that F-GPS can improve structured alignment while generally preserving image quality.

\input{Table/blip_sd15}
\input{Table/blip_sdxl}

\leavevmode
\resultnum
\textbf{How does failure-program library size affect alignment performance?}
We vary the library size $L\in\{5,10,17\}$ on SDXL-Base-1.0 for both tasks, keeping the remaining training configuration fixed. The full library yields the best scores on all image-composition and most visual text-rendering metrics (Appendix~\ref{subsec:appendix_abalation}). With Diffusion-DPO and $L=17$, fixing the number of programs per negative at $r=13$, 15, or 17 yields lower image-composition scores than sampling $r$ uniformly from $\{3,\ldots,11\}$ (Appendix~\ref{app:program_count_selection}, Table~\ref{tab:large_r_composition}).

\leavevmode
\resultnum
\textbf{How important are the different components of F-GPS?}
We examine the contribution of failure source and negative construction through the ablations in Tables~\ref{tab:composition_ablation} and~\ref{tab:ablation_text}. The complete F-GPS configuration generally achieves the best performance across both tasks, outperforming predefined perturbations, LLM-suggested failures, and instruction-guided editing. To investigate this, we evaluate 500 matched
preferred--rejected image pairs per method and task
(Table~\ref{tab:negative_validation}). Intended changes are fully realized in only 0.4\%/2.6\% of edits using LLM-suggested failures and 3.6\%/6.2\% using F-GPS-identified failures, compared with 80.8\%/84.4\% for executable programs (image composition/visual text rendering). Executable programs also introduce fewer unrequested changes and more reliably induce prompt violations. These findings highlight the importance of both target-model-specific failure discovery and controlled negative construction.

\leavevmode
\resultnum
\textbf{Does failure-guided construction produce more consistent preference pairs?}
We compare the preference consistency of pairs constructed by MG, MG+RS, and F-GPS across both tasks, as shown in Figure~\ref{fig:preference_consistency}. For each pair $(x^+,x^-)$, \textit{VLM-as-a-Judge} evaluates whether the designated preferred image $x^+$ is favored over $x^-$. For Aesthetic Score, CLIP similarity, and ImageReward, consistency is measured as the percentage of pairs satisfying $s(x^+)>s(x^-)$ for scorer $s$. Across both tasks, F-GPS achieves higher preference consistency than MG and MG+RS across the evaluated measures, with particularly noticeable improvements under Aesthetic Score and ImageReward. These results indicate that failure-guided construction produces more reliable preference pairs.

\input{Table/sdxl_cvtg}

\leavevmode
\resultnum
\textbf{Do F-GPS-constructed rejected images preserve the failure patterns observed in the target model?}
We analyze 100 rejected images constructed using F-GPS per task with SDXL-Base-1.0 as the target model, using the same failure analyst to recover their failure cues. We compare these cues with those distilled from the corresponding target-model outputs. As detailed in Appendix~\ref{sec:fgps_failure_correspondence}, we consider correspondences as \emph{explicit} when a recovered cue captures the same failure and \emph{implicit} when it reflects a broader, narrower, or related manifestation. 
The recovered cues achieve failure-cue coverage of 94.1\% for image composition and 100\% for visual text rendering, where coverage represents the percentage of target-model atomic visual cues with at least one explicit or implicit correspondence. These results indicate that the constructed rejected images largely preserve the identified failure patterns.

\input{Figures/fidelity_check}%
\leavevmode \resultnum \textbf{Are the induced failure programs reliable in execution and fidelity?} We evaluate the execution success and runtime of failure programs distilled from SDXL-Base-1.0 by applying each program to 3,000 samples per task (Appendix~\ref{subsec:stat}), observing high execution success rates with low runtime. 
We further assess failure-program fidelity using
500 program-balanced preferred--rejected image pairs
per task, each constructed by applying a single
failure program. As shown in Figure~\ref{fig:program_fidelity},
the intended changes are visibly realized in
88.0\% of image-composition and 91.2\% of visual
text-rendering pairs.

\leavevmode
\resultnum
\textbf{How sensitive is failure discovery to the choice of failure analyst?} We compare failure inventories identified by five failure analysts using the same seed prompts for SDXL-Base-1.0 (Appendix~\ref{app:sens}). We observe that \texttt{gemma-4-E4B-it}~\citep{team2026gemma} tends to group distinct failures into broader categories, while \texttt{Gemini-3.5-Flash-Lite}~\citep{google2026gemini35flashlite} identifies both broad and fine-grained visual factors. \texttt{GPT-6.1 Sol} identifies detailed failure categories, whereas \texttt{Qwen3-VL-8B-Instruct} sometimes identifies closely related failures as separate categories. We use \texttt{GPT-4o} as a practical choice, considering the granularity of its identified visual factors, API accessibility, and cost.

\leavevmode
\resultnum
\textbf{Do failure programs transfer across T2I backbones?}
We examine cross-backbone transfer by training SD v1.5 using preference data constructed from SDXL-derived failure programs. As shown in Tables~\ref{tab:cross_backbone_composition} and~\ref{tab:cross_backbone_text}, image-composition performance improves on T2I-CompBench++ but decreases on TIFA. For visual text rendering, word-level F1 improves by 0.8 pp on CVTG and 1.8 pp on MARIO-Eval, while other metrics show limited or no improvement. Overall, these results suggest that F-GPS supervision exhibits limited cross-backbone transfer, with its effectiveness depending on the target backbone and evaluation benchmark.

\leavevmode
\input{Figures/compo_qual_main}
\vspace{25pt}

\input{Figures/text_qual_main}
\section{Conclusion}
We introduced F-GPS, a failure-guided preference supervision framework that
uses structured failures observed in a target T2I model to construct controlled
preference contrasts. F-GPS atomizes sample-specific failures into reusable
atomic visual cues, operationalizes them as parameterized failure programs, and
applies sampled program compositions to editable preferred examples to generate
targeted rejected images. Across image composition and visual text rendering,
F-GPS improves downstream alignment across different diffusion backbones and
preference objectives while largely preserving overall image quality,
demonstrating that effective T2I preference alignment depends not only on how
preferences are optimized, but also on how the preference contrast is
constructed.

\subsection*{AI use statement}

In this work, we used generative AI tools to assist with the generation and
formatting of tables, language polishing and editing of manuscript text, and
code generation for parts of the experimental and visualization pipeline. We
also used generative AI tools to co-create components of the architecture diagram. All AI-generated code was reviewed, verified, and tested by the
authors, and AI-assisted text, tables, and visual elements were manually
checked before inclusion in the manuscript. The authors take full
responsibility for the final content of this work, including all text, claims,
results, code, tables, and figures produced with the assistance of generative
AI.

\subsection*{Reproducibility statement}

We provide detailed information to support reproduction of F-GPS and its
evaluation. The main paper specifies the failure-discovery, atomization,
failure-program construction, and application procedures, together with the
training and evaluation setup. The Appendix further documents the dataset
representations and preprocessing, failure-program libraries and
parameterizations, preference-pair construction, training hyperparameters,
evaluation metrics, additional results and ablations, failure-analyst
instructions, seed prompts, and the prompt used for text extraction. Together,
these materials describe the data construction, optimization, and evaluation
procedures used in our experiments.

%% file: Figures/vlmjudge_top1.tex
\definecolor{shadeA}{HTML}{E8E8E8}
\definecolor{shadeB}{HTML}{DCEFD9}
\definecolor{shadeC}{HTML}{EADFEA}

\begin{wrapfigure}[17]{r}{0.5\textwidth}
    \centering
    \includegraphics[
        width=\linewidth
    ]{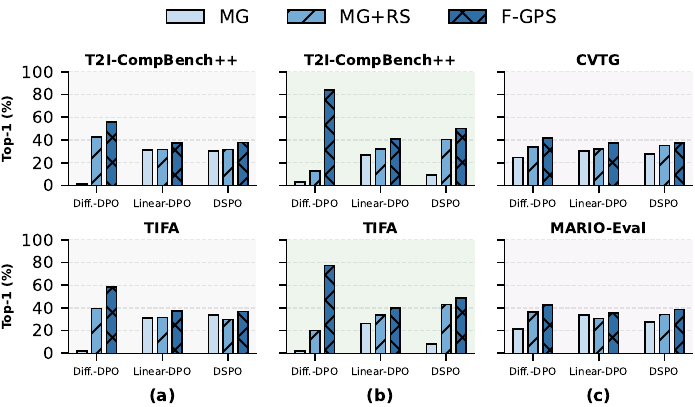}

    \caption{
    \textbf{VLM-as-a-Judge based evaluation.}
    Columns correspond to
    {\setlength{\fboxsep}{0.5pt}\colorbox{shadeA}{\textbf{(a)}}}
    SD v1.5 on image composition,
    {\setlength{\fboxsep}{0.5pt}\colorbox{shadeB}{\textbf{(b)}}}
    SDXL-Base-1.0 on image composition, and
    {\setlength{\fboxsep}{0.5pt}\colorbox{shadeC}{\textbf{(c)}}}
    SDXL-Base-1.0 on visual text rendering.
    }
    \label{fig:vlm_preference_top1}
\end{wrapfigure}

%% file: Figures/pref_consistency.tex
\begin{wrapfigure}[21]{r}{0.34\columnwidth}
\centering

\begin{subfigure}[t]{0.9\linewidth}
    \centering
    \includegraphics[width=\linewidth]
    {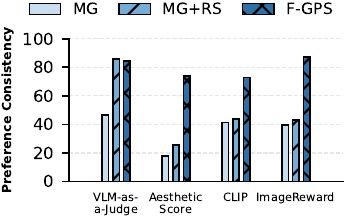}
    \caption{Image composition.}
    \label{fig:pref_consistency_composition}
\end{subfigure}
\begin{subfigure}[t]{0.9\linewidth}
    \centering
    \includegraphics[width=\linewidth]
    {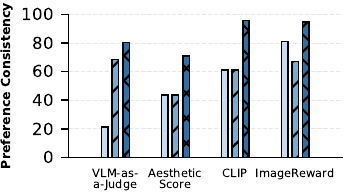}
    \caption{Visual text rendering.}
    \label{fig:pref_consistency_text}
\end{subfigure}
\caption{
\textbf{Preference consistency of training pairs constructed by MG, MG+RS, and F-GPS.}
}
\label{fig:preference_consistency}
\end{wrapfigure}%

%% file: Table/blip_sd15.tex
\begin{table}[t]
\centering
\caption{
\textbf{Quantitative comparison for SD v1.5 using \textbf{blip-large} as VQA evaluator.}
\textbf{Bold} denotes the best result and \underline{underlining} denotes the
second-best result in each column across all configurations. ``Avg.'' denotes the average over the ten T2I-CompBench++ categories.
}
\setlength{\tabcolsep}{5pt}
\resizebox{0.82\linewidth}{!}{
{\renewcommand{\arraystretch}{1.15}
\begin{tabular}{
l
c@{\hspace{3pt}}
c@{\hspace{3pt}}
c@{\hspace{6pt}}
c@{\hspace{8pt}}
c@{\hspace{6pt}}
c@{\hspace{6pt}}
c@{\hspace{6pt}}
c@{\hspace{6pt}}
c@{\hspace{8pt}}
c@{\hspace{8pt}}
c@{\hspace{10pt}}
c
}
\Xhline{1pt}

\multirow{2}{*}{\textbf{Method}} &
\multicolumn{11}{c@{\hspace{10pt}}}{\textbf{T2I-CompBench++}} &
\multirow{2}{*}{\textbf{TIFA}} \\

\cmidrule(lr){2-12}

&
\textbf{3D-Sp} &
\textbf{Color} &
\textbf{C-Act} &
\textbf{C-Spa} &
\textbf{Complex} &
\textbf{Non-Sp} &
\textbf{Num} &
\textbf{Shape} &
\textbf{Spatial} &
\textbf{Texture} &
\textbf{Avg.} & \\

\Xhline{1pt}

Base
& 65.3 & 70.3 & 76.0 & 77.5 & 76.5 & 82.5 & 61.6 & 63.6 & 76.9 & 69.9
& 72.0 & 83.0 \\

SFT
& 66.2 & 71.8 & 75.0 & 75.8 & 76.4 & 84.1 & 65.1 & 63.6 & 74.8 & 70.7
& 72.4 & 82.6 \\

\specialrule{0.4pt}{0pt}{0pt}

SPIN-Diffusion
& 65.4 & 69.1 & 75.8 & 75.1 & 74.6 & 81.7 & 57.7 & 63.0 & 72.7 & 65.7
& 70.1 & 82.2 \\

SePPO
& 69.3 & 73.3 & 76.3 & 77.1 & 80.3 & 84.1 & 63.9 & 65.0 & 77.2 & 72.8
& 73.9 & 84.6 \\

SPO
& 65.2 & 73.7 & 75.2 & 76.2 & 75.0 & 78.3 & 58.7 & 62.9 & 74.2 & 70.5
& 71.0 & 80.9 \\

DRO
& 70.6 & 74.3 & \underline{78.8} & 78.2 & 77.5 & \underline{84.6}
& 64.3 & 66.1 & 79.7 & 72.0
& 74.6 & 86.1 \\

RealAlign
& 71.3 & 72.5 & 76.2 & 76.5 & 78.6 & 84.2 & 60.7 & 64.2 & 76.6 & 73.0
& 73.4 & 83.9 \\

\specialrule{0.4pt}{0pt}{0pt}

\textbf{Diffusion-DPO} & & & & & & & & & & & & \\

\hspace{4mm} w/ MG
& 48.6 & 50.2 & 62.3 & 60.5 & 59.3 & 70.0 & 50.8 & 50.1 & 57.4 & 55.2
& 56.4 & 67.1 \\

\hspace{4mm} w/ MG+RS
& 71.5 & \textbf{79.8} & 76.5 & 76.8 & 82.3 & 84.0 & 62.3 & 66.3 & 77.9 & 73.8
& 75.1 & 86.2 \\

\rowcolor{blue!15}
\hspace{4mm} w/ \textsc{F-GPS}
& \underline{74.6} & \underline{78.6} & \textbf{79.0} & \textbf{79.5}
& \underline{83.4} & \textbf{85.9} & \textbf{68.4} & \textbf{68.7}
& \textbf{85.8} & \textbf{76.3}
& \textbf{78.0} & \textbf{89.2} \\

\specialrule{0.4pt}{0pt}{0pt}

\textbf{Linear-DPO} & & & & & & & & & & & & \\

\hspace{4mm} w/ MG
& 66.0 & 72.5 & 74.2 & 77.0 & 75.7 & 83.4 & 59.2 & 61.7 & 78.6 & 71.2
& 72.0 & 84.4 \\

\hspace{4mm} w/ MG+RS
& 73.1 & 75.1 & 75.6 & 77.6 & 80.2 & 83.4 & 61.8 & 67.0 & 79.3 & 68.9
& 74.2 & 84.5 \\

\rowcolor{blue!15}
\hspace{4mm} w/ \textsc{F-GPS}
& \textbf{75.0} & 77.2 & 78.7 & \underline{79.1}
& \textbf{84.0} & 84.0 & 63.5 & 67.8 & 82.9 & \underline{74.3}
& \underline{76.7} & \underline{88.4} \\

\specialrule{0.4pt}{0pt}{0pt}

\textbf{DSPO} & & & & & & & & & & & & \\

\hspace{4mm} w/ MG
& 65.2 & 70.6 & 75.0 & 75.2 & 75.1 & 80.3 & 61.1 & 65.7 & 78.9 & 69.1
& 71.6 & 83.5 \\

\hspace{4mm} w/ MG+RS
& 67.4 & 69.2 & 75.1 & 75.5 & 75.3 & 81.8 & 63.9 & 60.2 & 79.3 & 69.3
& 71.7 & 82.4 \\

\rowcolor{blue!15}
\hspace{4mm} w/ \textsc{F-GPS}
& 72.8 & 75.0 & 77.8 & 78.3 & 82.2 & \underline{84.6}
& \underline{65.6} & \underline{68.0} & \underline{83.5} & 71.5
& 75.9 & 87.1 \\

\Xhline{1pt}
\end{tabular}
}}
\label{tab:blip_sd15}
\end{table}

%% file: Table/blip_sdxl.tex
\begin{table}[t]
\centering

\caption{
\textbf{Quantitative comparison for SDXL-Base using \textbf{blip-large} as VQA evaluator.}
\textbf{Bold} denotes the best result and \underline{underlining} denotes the
second-best result in each column across all configurations. ``Avg.'' denotes the average over the ten T2I-CompBench++ categories.
}

\setlength{\tabcolsep}{5pt}
\resizebox{0.85\linewidth}{!}{
{\renewcommand{\arraystretch}{1.15}

\begin{tabular}{
l
c@{\hspace{3pt}}
c@{\hspace{3pt}}
c@{\hspace{6pt}}
c@{\hspace{8pt}}
c@{\hspace{6pt}}
c@{\hspace{6pt}}
c@{\hspace{6pt}}
c@{\hspace{6pt}}
c@{\hspace{8pt}}
c@{\hspace{8pt}}
c@{\hspace{10pt}}
c
}
\Xhline{1pt}

\multirow{2}{*}{\textbf{Method}} &
\multicolumn{11}{c@{\hspace{10pt}}}{\textbf{T2I-CompBench++}} &
\multirow{2}{*}{\textbf{TIFA}} \\

\cmidrule(lr){2-12}

&
\textbf{3D-Sp} &
\textbf{Color} &
\textbf{C-Act} &
\textbf{C-Spa} &
\textbf{Complex} &
\textbf{Non-Sp} &
\textbf{Num} &
\textbf{Shape} &
\textbf{Spatial} &
\textbf{Texture} &
\textbf{Avg.} & \\

\Xhline{1pt}

Base
& 75.2 & 81.5 & 78.9 & 78.6 & 82.8 & 83.5 & 69.4 & 69.6 & 82.4 & 78.9
& 78.08 & 88.6 \\

SFT
& 76.3 & 82.1 & 79.7 & 77.7 & 81.3 & 82.8 & 69.8 & 71.3 & 83.2 & 73.8
& 77.80 & 89.0 \\

\specialrule{0.4pt}{0pt}{0pt}

SPO
& 78.4 & 83.3 & 79.0 & 77.7 & 82.4 & 84.4 & 68.4 & 70.9 & 81.2 & \underline{79.8}
& 78.55 & 89.6 \\

InPO
& 78.6 & 86.1 & 79.8 & 78.2 & 85.1 & 84.3 & 74.1 & 69.7 & 82.9 & 79.5
& 79.83 & 90.4 \\

IterComp
& 76.1 & 82.4 & 77.8 & 78.8 & 81.5 & 83.9 & 71.2 & 68.8 & 82.2 & 74.5 & 77.7 & 89.3\\

\specialrule{0.4pt}{0pt}{0pt}

\textbf{Diffusion-DPO} & & & & & & & & & & & & \\

\hspace{4mm} w/ MG
& 61.1 & 66.1 & 68.5 & 71.8 & 69.2 & 72.3 & 52.6 & 59.6 & 68.5 & 63.8
& 65.35 & 73.6 \\

\hspace{4mm} w/ MG+RS
& 70.5 & 80.2 & 73.3 & 74.0 & 76.0 & 77.1 & 59.5 & 63.2 & 75.4 & 69.2
& 71.84 & 83.1 \\

\rowcolor{blue!15}
\hspace{4mm} w/ \textsc{F-GPS}
& 80.9
& \underline{87.8}
& \underline{80.1}
& \textbf{81.4}
& \underline{85.3}
& \textbf{87.0}
& \underline{74.7}
& \textbf{74.1}
& \textbf{85.6}
& 78.6
& \textbf{81.55}
& \textbf{92.3} \\

\specialrule{0.4pt}{0pt}{0pt}

\textbf{Linear-DPO} & & & & & & & & & & & & \\

\hspace{4mm} w/ MG
& 78.6 & 82.6 & 77.9 & 76.8 & 81.0 & 84.6 & 69.5 & 70.6 & 77.6 & 77.2
& 77.64 & 88.2 \\

\hspace{4mm} w/ MG+RS
& 77.8 & 83.8 & 79.8 & 79.5 & 83.9 & 84.3 & 69.1 & 71.1 & 83.3 & 78.2
& 79.08 & 89.7 \\

\rowcolor{blue!15}
\hspace{4mm} w/ \textsc{F-GPS}
& \underline{81.4}
& \textbf{88.3}
& \textbf{81.9}
& 79.5
& \textbf{86.1}
& \underline{86.6}
& 71.5
& 72.3
& \underline{84.7}
& \textbf{79.9}
& \underline{81.22}
& \textbf{92.3} \\

\specialrule{0.4pt}{0pt}{0pt}

\textbf{DSPO} & & & & & & & & & & & & \\

\hspace{4mm} w/ MG
& 72.9 & 74.3 & 74.6 & 75.3 & 76.8 & 79.5 & 66.0 & 67.8 & 76.8 & 71.3
& 73.53 & 84.4 \\

\hspace{4mm} w/ MG+RS
& 77.4 & 84.9 & 79.6 & 78.8 & 84.4 & 84.5 & 70.1 & 70.5 & 79.6 & \textbf{79.9}
& 78.97 & 89.9 \\

\rowcolor{blue!15}
\hspace{4mm} w/ \textsc{F-GPS}
& \textbf{81.7}
& 85.6
& 79.6
& \underline{81.1}
& 85.1
& \underline{86.6}
& \textbf{75.2}
& \underline{73.9}
& 84.6
& 77.7
& 81.11
& \underline{92.2} \\

\Xhline{1pt}

\end{tabular}
}}
\label{tab:blip_sdxl}
\end{table}

%% file: Table/sdxl_cvtg.tex
\begin{table*}[t]
\centering

\caption{
\textbf{Quantitative comparison for visual text rendering.} We report Exact Match (EM), Normalized Exact Match (NEM), Partial String Similarity (PSS), and word-level precision (WP), recall (WR), and F1 (WF1).
}
\setlength{\tabcolsep}{4pt}

\resizebox{0.75\linewidth}{!}{%
{\renewcommand{\arraystretch}{1.15}
\begin{tabular}{
l
>{\centering\arraybackslash}p{0.24cm}
cccccc
>{\centering\arraybackslash}p{0.14cm}
cccccc
}
\Xhline{1pt}

\multirow{2}{*}{\textbf{Method}} &
&
\multicolumn{6}{c}{\textbf{CVTG}} &
&
\multicolumn{6}{c}{\textbf{MARIO-Eval}} \\

\cmidrule(lr){3-8}
\cmidrule(lr){10-15}

&
&
\textbf{EM} &
\textbf{NEM} &
\textbf{PSS} &
\textbf{WP} &
\textbf{WR} &
\textbf{WF1} &
&
\textbf{EM} &
\textbf{NEM} &
\textbf{PSS} &
\textbf{WP} &
\textbf{WR} &
\textbf{WF1} \\

\Xhline{1pt}

Base
&
& 24.2 & 27.0 & 77.9 & 50.1 & 50.9 & 48.6
&
& 0.8 & 0.8 & 39.8 & 3.1 & 3.7 & 3.1 \\

SFT
&
& 24.0 & 25.8 & 81.0 & 50.2 & 54.6 & 49.6
&
& 21.2 & 21.8 & 74.5 & 41.3 & 40.9 & 39.3 \\

\specialrule{0.4pt}{0pt}{0pt}

SPO
&
& 30.6 & 32.6 & 81.2 & 55.6 & 54.3 & 53.1
&
& 24.7 & 25.9 & 75.4 & 45.2 & 43.4 & 42.6 \\

InPO
&
& 27.0 & 30.2 & 84.0 & 57.4 & 56.0 & 55.1
&
& 23.9 & 24.4 & 78.0 & 47.4 & 44.9 & 44.8 \\

\specialrule{0.4pt}{0pt}{0pt}

\multicolumn{15}{l}{\textbf{Diffusion-DPO}} \\

\hspace{4mm} w/ MG
&
& 20.2 & 23.6 & 79.4 & 51.8 & 51.0 & 49.5
&
& 20.0 & 21.4 & 73.4 & 42.4 & 41.2 & 40.4 \\

\hspace{4mm} w/ MG+RS
&
& 27.8 & 30.6 & 82.0 & 56.7 & 57.2 & 54.7
&
& 22.2 & 22.7 & 76.7 & 43.9 & 43.0 & 42.0 \\

\rowcolor{blue!15}
\hspace{4mm} w/ \textsc{F-GPS}
&
& 32.0 & 32.8 & 81.3 & 58.2 & \textbf{59.0} & 56.8
&
& 24.9 & 26.1 & 76.8 & 48.1 & 46.7 & 45.8 \\

\specialrule{0.4pt}{0pt}{0pt}

\multicolumn{15}{l}{\textbf{Linear-DPO}} \\

\hspace{4mm} w/ MG
&
& 24.6 & 27.0 & 79.0 & 51.9 & 50.7 & 49.4
&
& 18.6 & 19.4 & 75.7 & 41.0 & 41.2 & 39.4 \\

\hspace{4mm} w/ MG+RS
&
& 26.8 & 30.2 & 81.4 & 54.7 & 55.3 & 52.9
&
& 21.4 & 21.6 & 75.9 & 42.8 & 42.7 & 41.3 \\

\rowcolor{blue!15}
\hspace{4mm} w/ \textsc{F-GPS}
&
& \textbf{34.4} & \textbf{34.8} & 81.5 & 59.0 & 58.8 & \textbf{57.4}
&
& 23.3 & 24.1 & 75.8 & 46.9 & 45.5 & 44.7 \\

\specialrule{0.4pt}{0pt}{0pt}

\multicolumn{15}{l}{\textbf{DSPO}} \\

\hspace{4mm} w/ MG
&
& 24.2 & 27.4 & 78.1 & 47.6 & 51.3 & 47.5
&
& 20.4 & 21.0 & 76.7 & 43.2 & 43.1 & 41.3 \\

\hspace{4mm} w/ MG+RS
&
& 26.2 & 29.0 & \textbf{82.3} & 56.8 & 56.4 & 54.1
&
& 21.6 & 21.8 & 76.1 & 44.3 & 42.8 & 42.0 \\

\rowcolor{blue!15}
\hspace{4mm} w/ \textsc{F-GPS}
&
& 31.6 & 33.8 & 81.2 & \textbf{59.0} & 57.9 & 57.0
&
& \textbf{25.7} & \textbf{26.9} & \textbf{78.1}
& \textbf{48.6} & \textbf{48.0} & \textbf{46.7} \\

\Xhline{1pt}

\end{tabular}
}}
\label{tab:text_rendering_results}

\end{table*}

%% file: Figures/fidelity_check.tex
\begin{wrapfigure}{r}{0.40\textwidth}
    \centering
    \includegraphics[width=\linewidth]{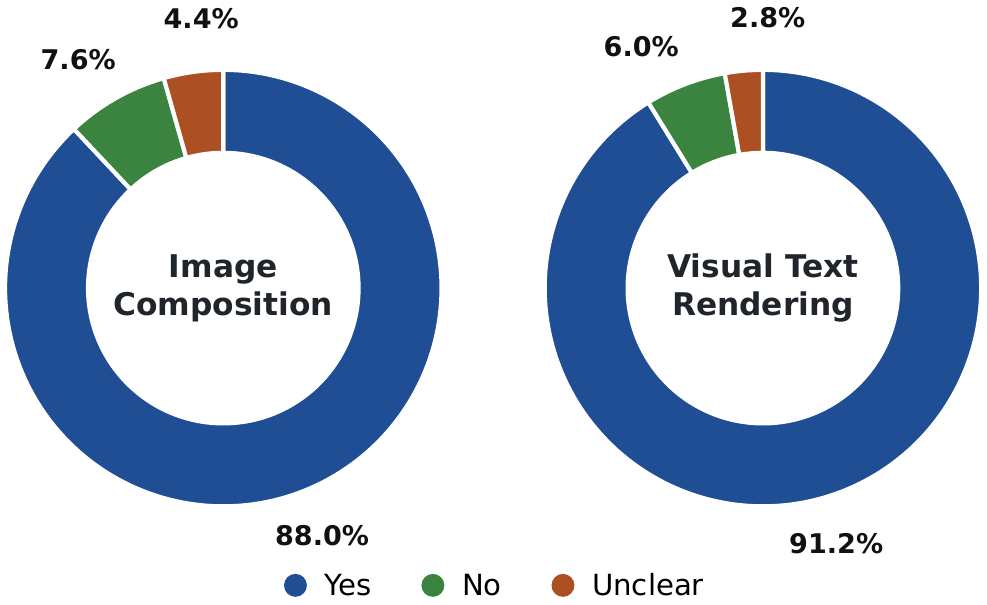}
    \caption{\textbf{Fidelity of executable failure programs.} Percentages indicate whether the intended failures
    were realized (Yes), not realized (No), or unclear.}
    \label{fig:program_fidelity}
\end{wrapfigure}







%% file: Figures/compo_qual_main.tex
\begin{figure*}[!htb]
    \centering

    \resizebox{0.9\textwidth}{!}{%
    \begin{tabular}{
        >{\centering\arraybackslash}m{0.16\textwidth}
        >{\centering\arraybackslash}m{0.145\textwidth}
        >{\centering\arraybackslash}m{0.145\textwidth}
        >{\centering\arraybackslash}m{0.145\textwidth}
        >{\centering\arraybackslash}m{0.145\textwidth}
        >{\centering\arraybackslash}m{0.145\textwidth}
    }

    &
    \textbf{Base} &
    \textbf{SFT} &
    \begin{tabular}[c]{@{}c@{}}
        \textbf{Diff.-DPO} \\
        \textbf{with MG}
    \end{tabular} &
    \begin{tabular}[c]{@{}c@{}}
        \textbf{Diff.-DPO} \\
        \textbf{with MG+RS}
    \end{tabular} &
    \begin{tabular}[c]{@{}c@{}}
        \textbf{Diff.-DPO} \\
        \textbf{with F-GPS}
    \end{tabular}
    \\[0.3em]

    \parbox{0.15\textwidth}{
        \centering
        \fontsize{9}{10}\selectfont
        \textbf{
        A woman wearing a creepy mask standing next to a child.
        }
    }
    &
    \includegraphics[width=0.14\textwidth]
    {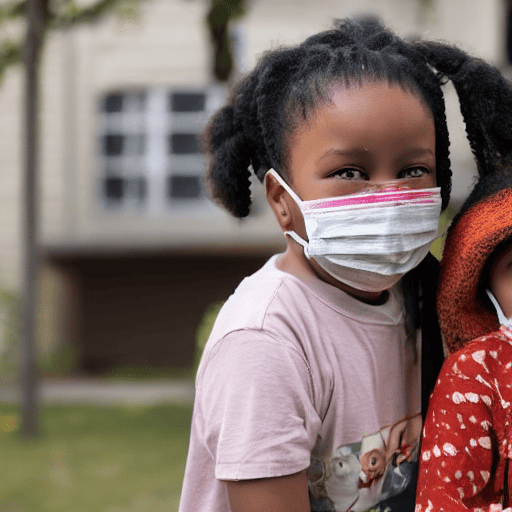}
    &
    \includegraphics[width=0.14\textwidth]
    {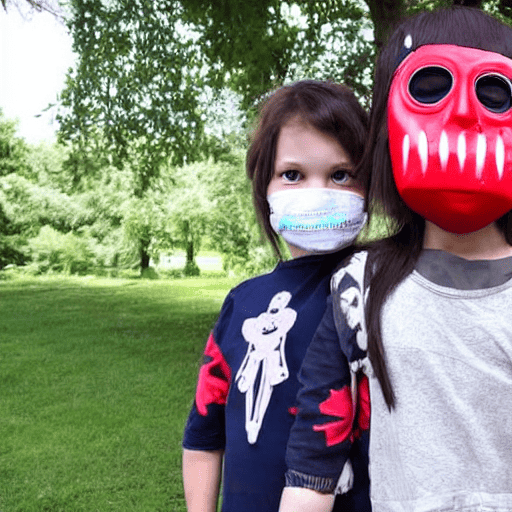}
    &
    \includegraphics[width=0.14\textwidth]
    {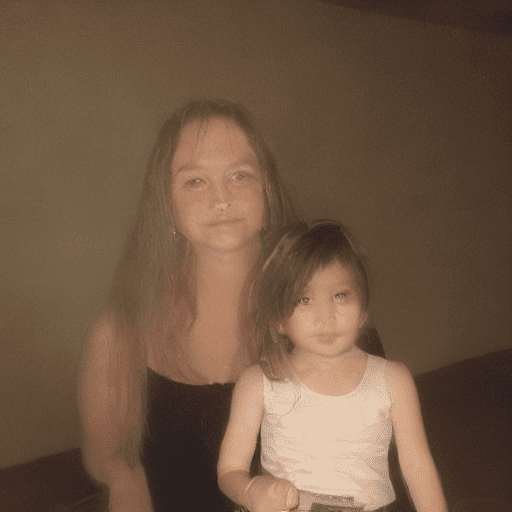}
    &
    \includegraphics[width=0.14\textwidth]
    {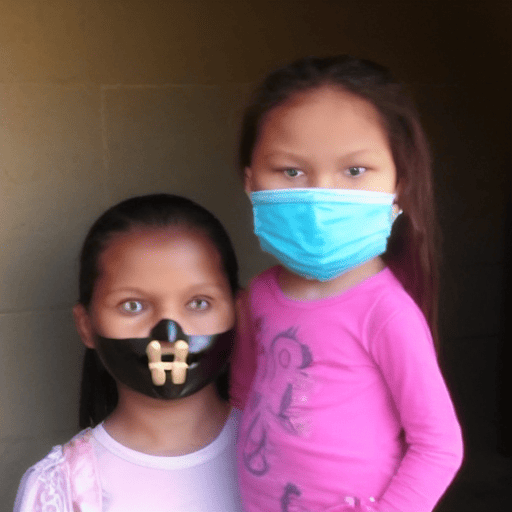}
    &
    \includegraphics[width=0.14\textwidth]
    {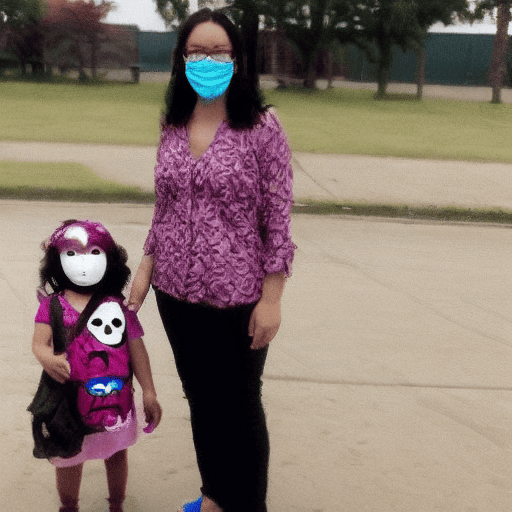}
    \\[0.15em]

    \parbox{0.15\textwidth}{
        \centering
        \fontsize{9}{10}\selectfont
        \textbf{
        A stop sign with a blue background.
        }
    }
    &
    \includegraphics[width=0.14\textwidth]
    {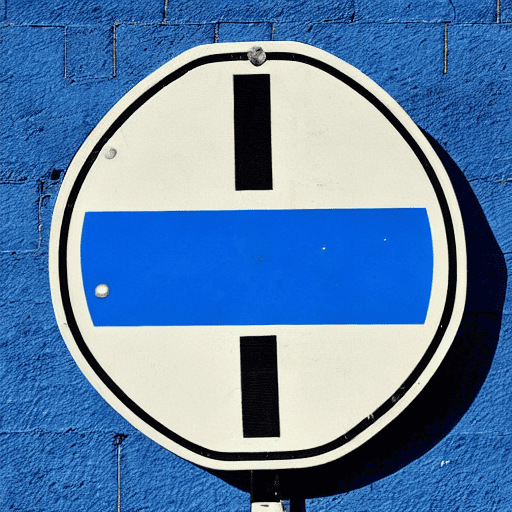}
    &
    \includegraphics[width=0.14\textwidth]
    {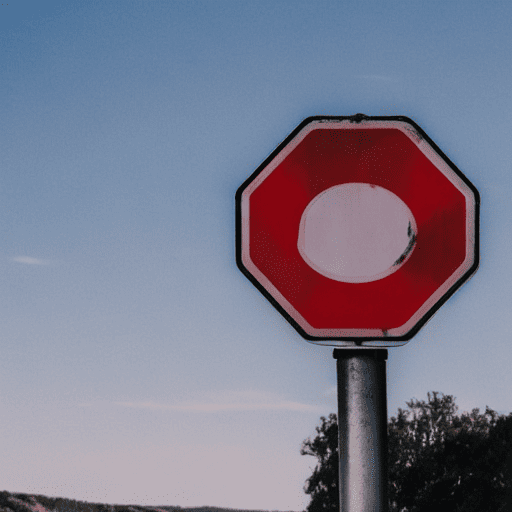}
    &
    \includegraphics[width=0.14\textwidth]
    {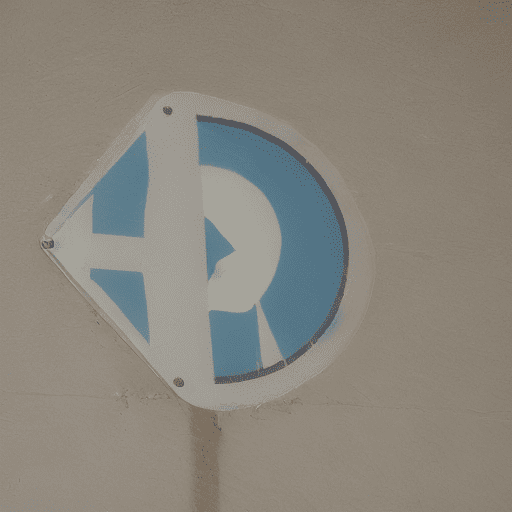}
    &
    \includegraphics[width=0.14\textwidth]
    {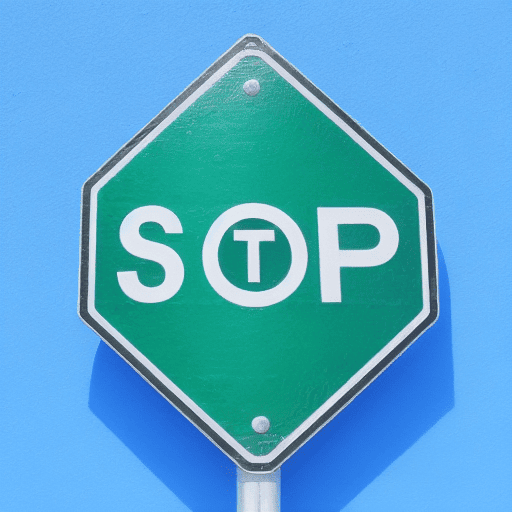}
    &
    \includegraphics[width=0.14\textwidth]
    {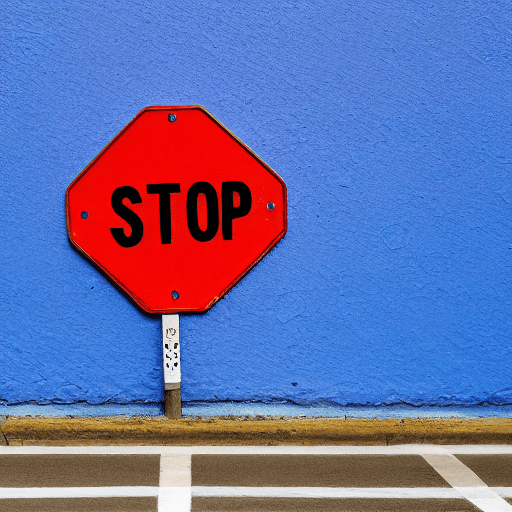}
    \\[0.15em]

    \parbox{0.15\textwidth}{
        \centering
        \fontsize{9}{10}\selectfont
        \textbf{
        A giant cobra snake made from salad.
        }
    }
    &
    \includegraphics[width=0.14\textwidth]
    {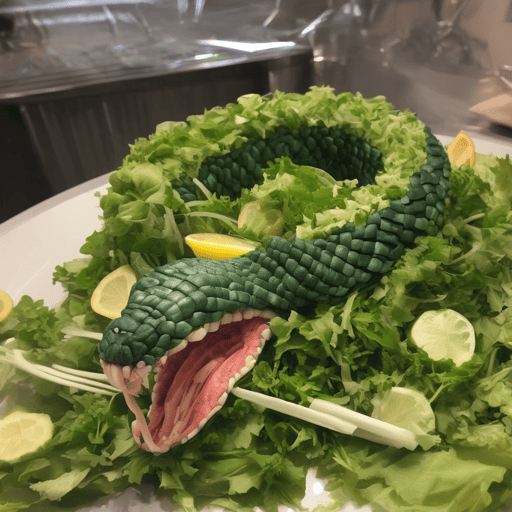}
    &
    \includegraphics[width=0.14\textwidth]
    {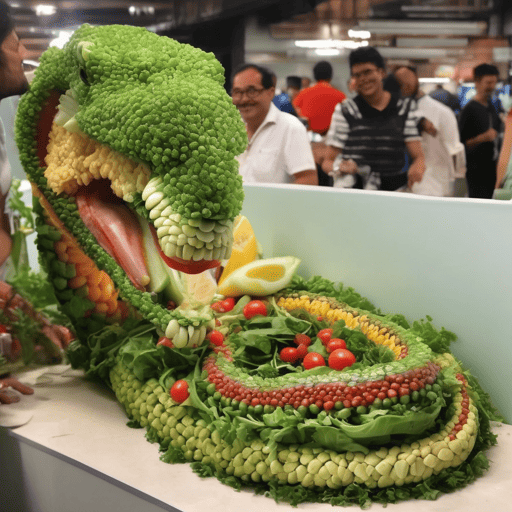}
    &
    \includegraphics[width=0.14\textwidth]
    {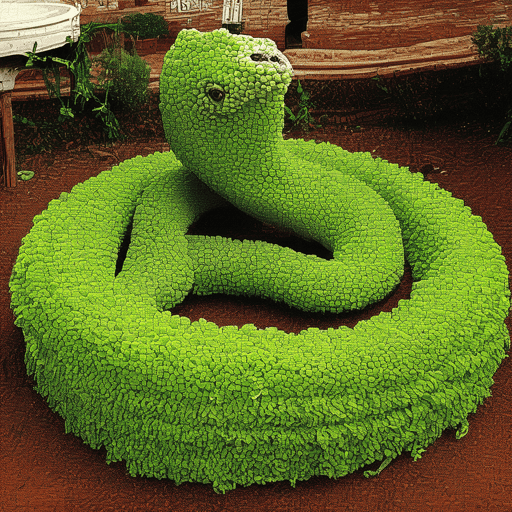}
    &
    \includegraphics[width=0.14\textwidth]
    {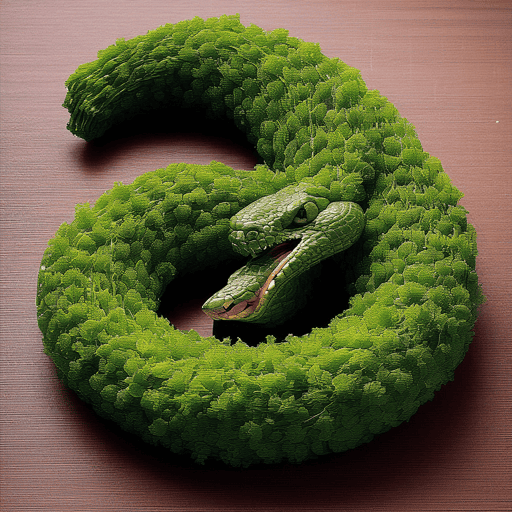}
    &
    \includegraphics[width=0.14\textwidth]
    {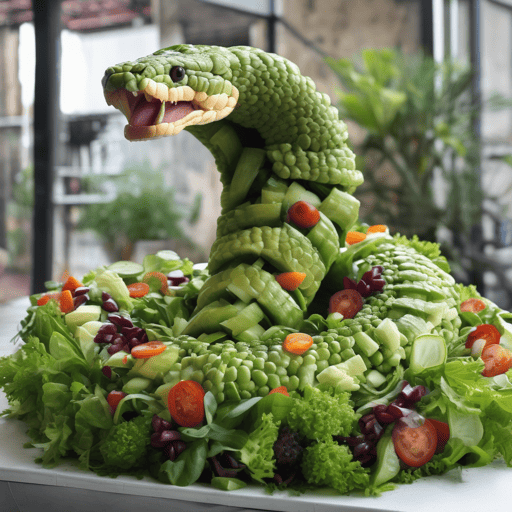}
    \\[0.15em]

    \parbox{0.15\textwidth}{
        \centering
        \fontsize{9}{10}\selectfont
        \textbf{
        A red sphere on top of a yellow box.
        }
    }
    &
    \includegraphics[width=0.14\textwidth]
    {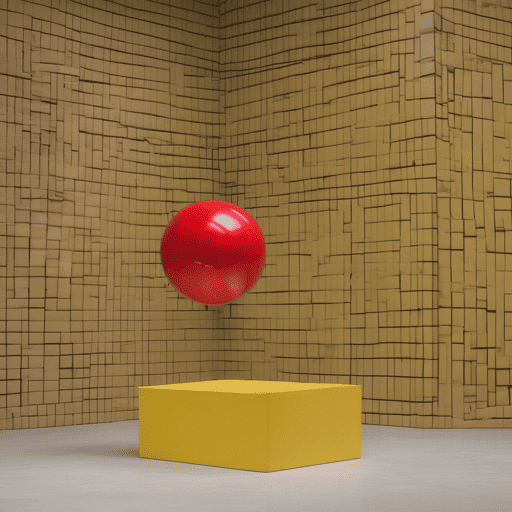}
    &
    \includegraphics[width=0.14\textwidth]
    {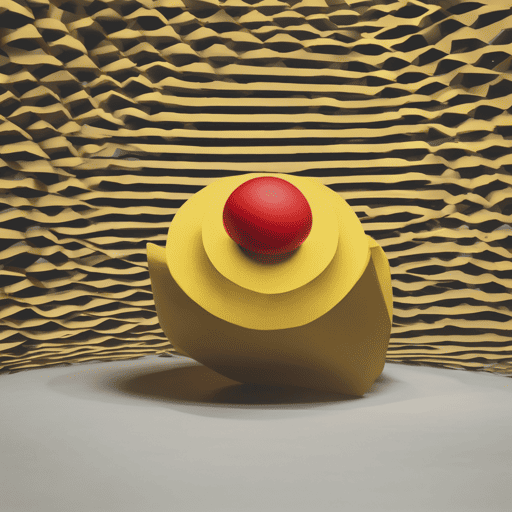}
    &
    \includegraphics[width=0.14\textwidth]
    {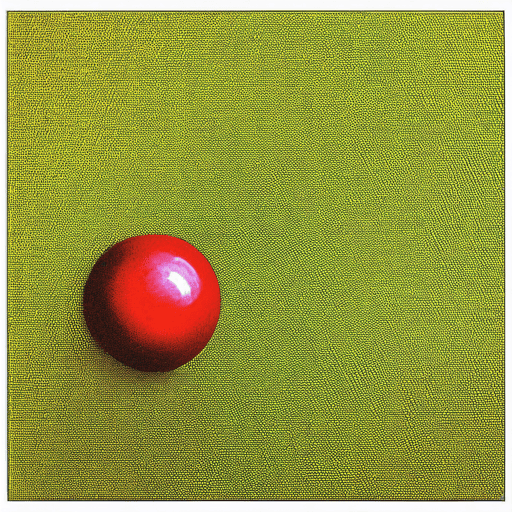}
    &
    \includegraphics[width=0.14\textwidth]
    {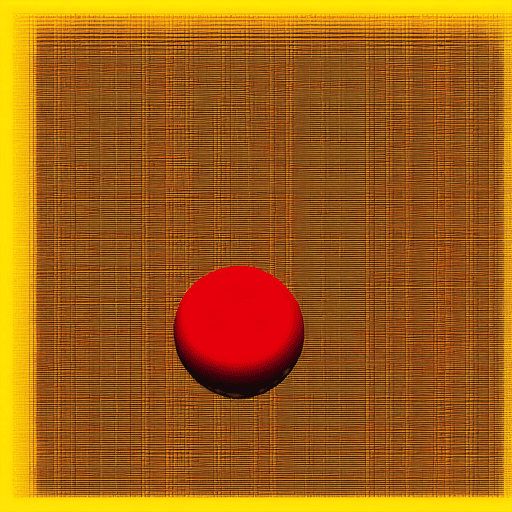}
    &
    \includegraphics[width=0.14\textwidth]
    {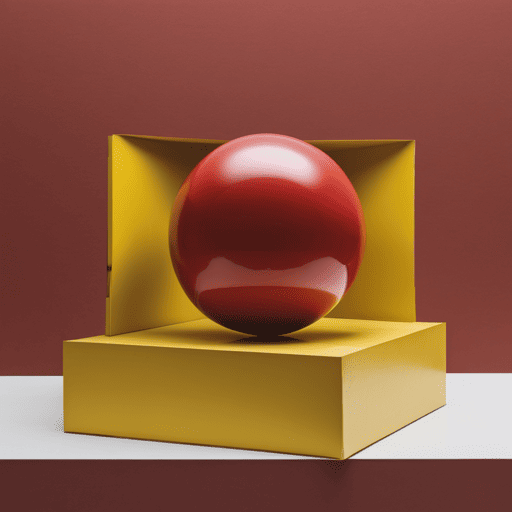}
    \\

    \end{tabular}%
    }

    \caption{
    \textbf{Qualitative comparison of image composition results.}
    The top two rows correspond to outputs from SD v1.5, while the bottom two
    rows correspond to SDXL-Base-1.0.
    }
    \label{fig:qualitative_grid_compo}

\end{figure*}

%% file: Figures/text_qual_main.tex
\begin{figure*}[!htb]
\centering
\fontsize{8}{9}\selectfont
\setlength{\tabcolsep}{2pt}
\renewcommand{\arraystretch}{1}

\newcommand{\promptcell}[1]{%
    {\centering
    \fontsize{8}{9}\selectfont
    \bfseries
    #1\par}%
}

\begin{tabular}{>{\centering\arraybackslash}m{0.20\textwidth}
                >{\centering\arraybackslash}m{0.14\textwidth}
                >{\centering\arraybackslash}m{0.14\textwidth}
                >{\centering\arraybackslash}m{0.14\textwidth}
                >{\centering\arraybackslash}m{0.14\textwidth}
                >{\centering\arraybackslash}m{0.14\textwidth}}

&
\textbf{Base} &
\textbf{SFT} &
\begin{tabular}[c]{@{}c@{}}
\textbf{Diff.-DPO} \\
\textbf{with MG}
\end{tabular} &
\begin{tabular}[c]{@{}c@{}}
\textbf{Diff.-DPO} \\
\textbf{with MG+RS}
\end{tabular} &
\begin{tabular}[c]{@{}c@{}}
\textbf{Diff.-DPO} \\
\textbf{with F-GPS}
\end{tabular} \\[0.4em]

\promptcell{A baggage trolley has ``Travel'' written on the inside.}
&
\includegraphics[width=0.14\textwidth]{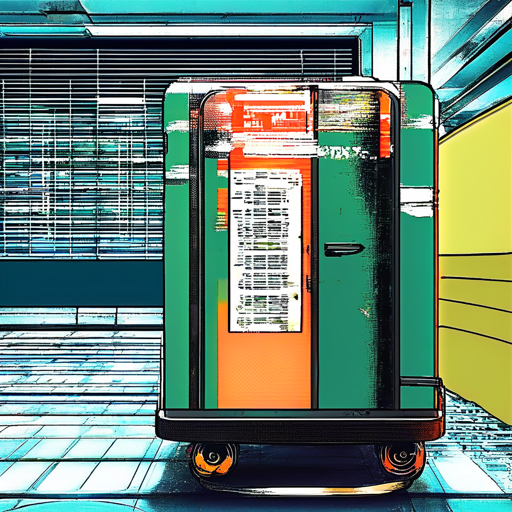} &
\includegraphics[width=0.14\textwidth]{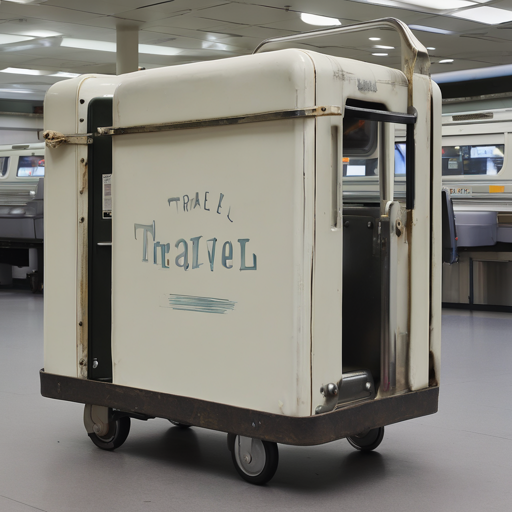} &
\includegraphics[width=0.14\textwidth]{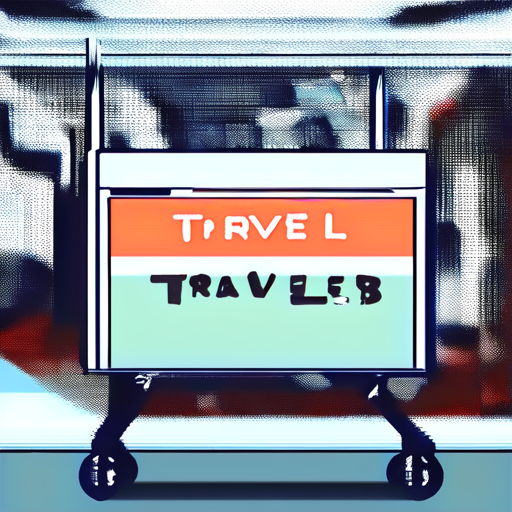} &
\includegraphics[width=0.14\textwidth]{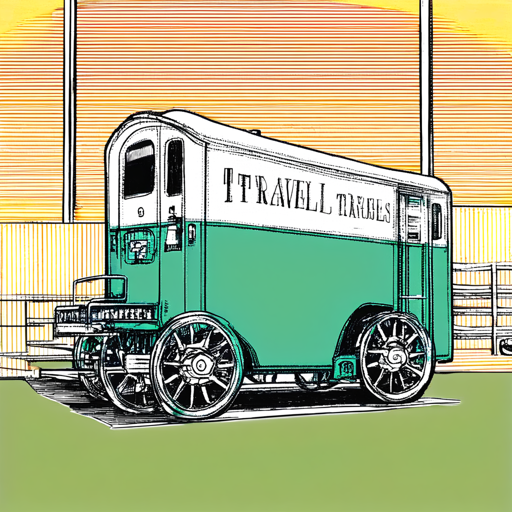} &
\includegraphics[width=0.14\textwidth]{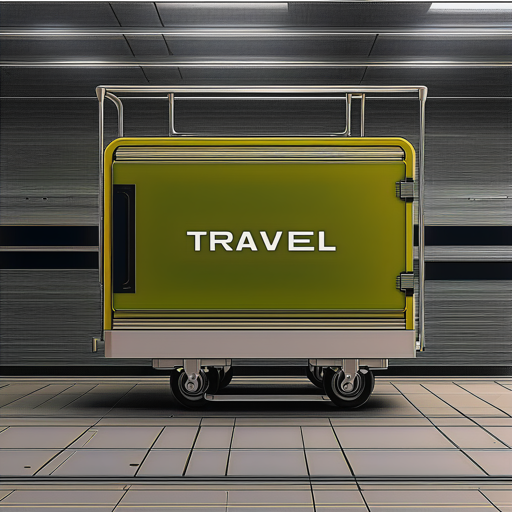} \\[0.5em]

\promptcell{A banner on the wall says ``Best Deal.''}
&
\includegraphics[width=0.14\textwidth]{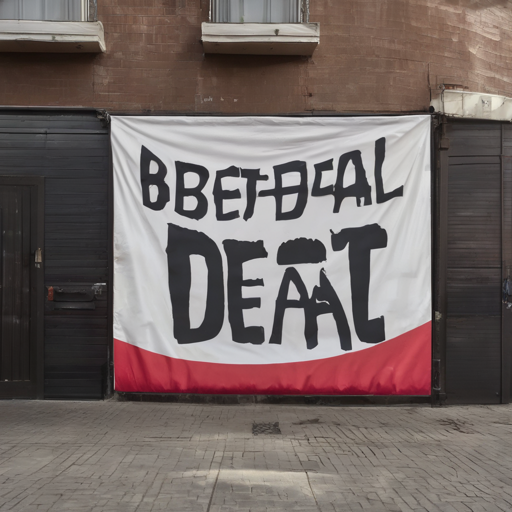} &
\includegraphics[width=0.14\textwidth]{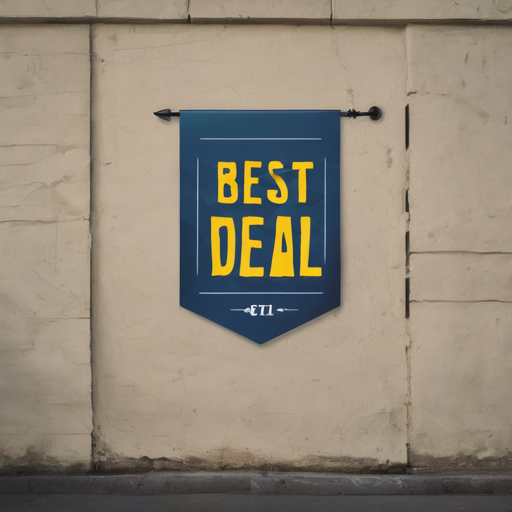} &
\includegraphics[width=0.14\textwidth]{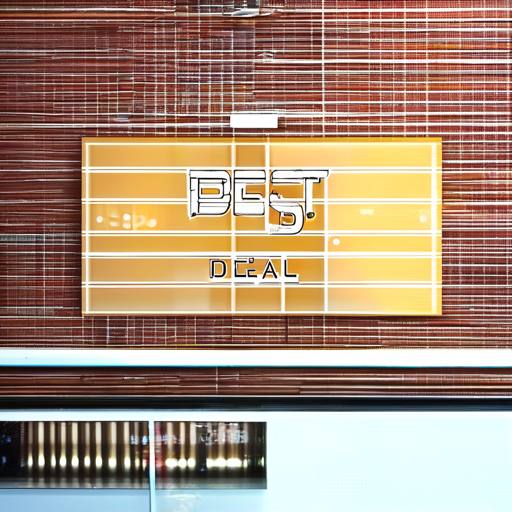} &
\includegraphics[width=0.14\textwidth]{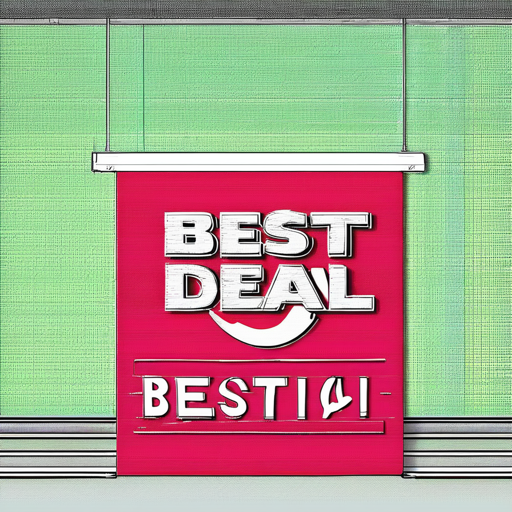} &
\includegraphics[width=0.14\textwidth]{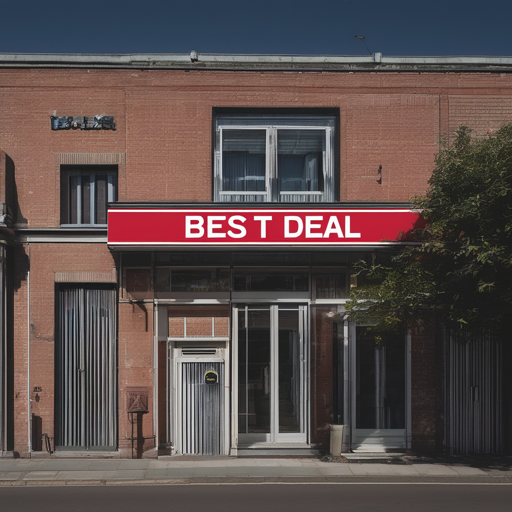} \\[0.5em]

\promptcell{A popcorn machine with the text ``Hot And Fresh.''}
&
\includegraphics[width=0.14\textwidth]{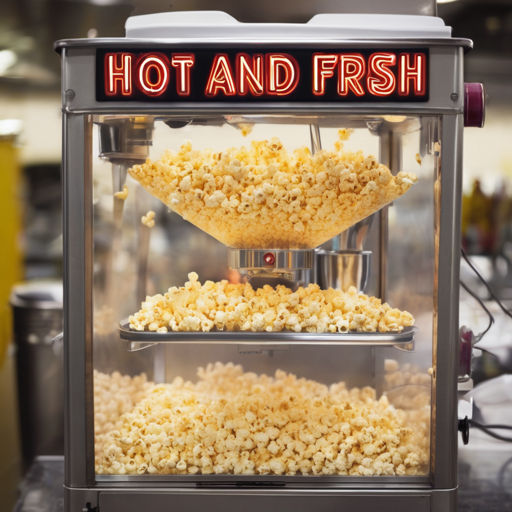} &
\includegraphics[width=0.14\textwidth]{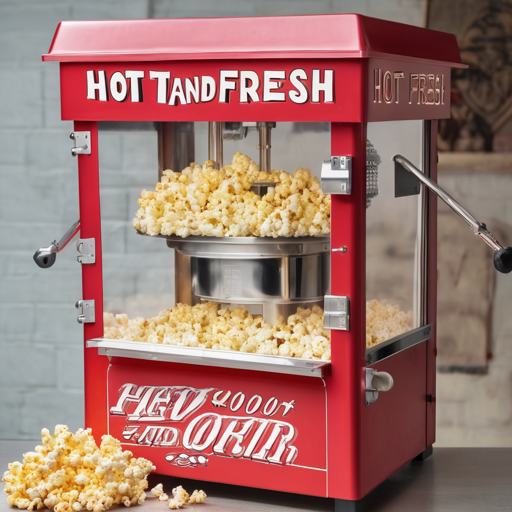} &
\includegraphics[width=0.14\textwidth]{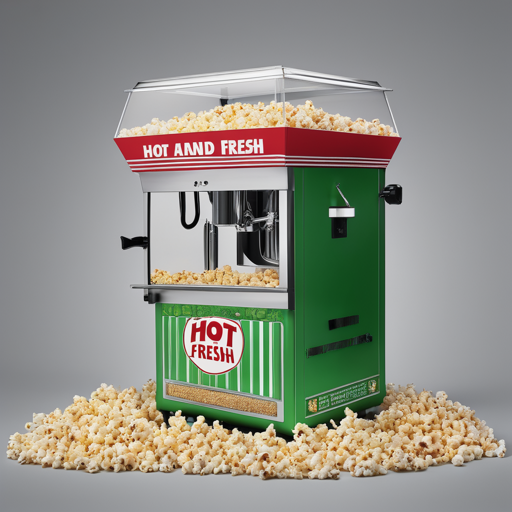} &
\includegraphics[width=0.14\textwidth]{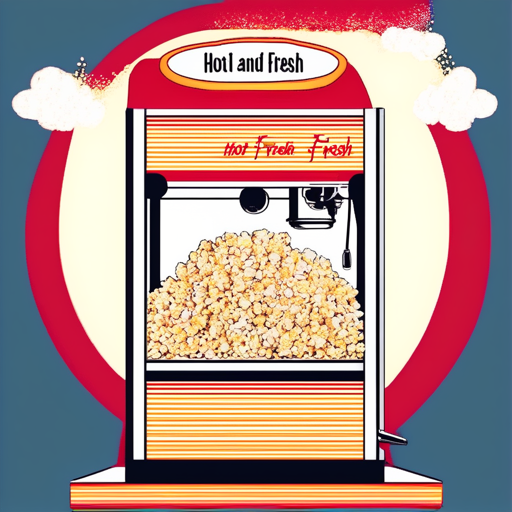} &
\includegraphics[width=0.14\textwidth]{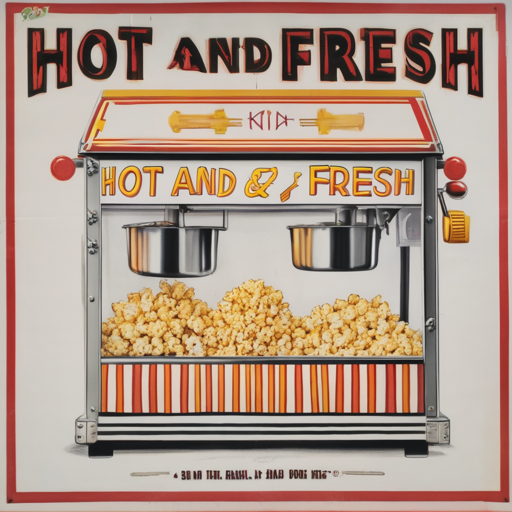} \\

\end{tabular}%

\caption{
\textbf{Qualitative results for visual text rendering using SDXL-Base-1.0.
}
}
\label{fig:qualitative_eg_text}
\end{figure*}

%% file: sec/07_Appendix.tex
\startcontents[appendices]

\addcontentsline{toc}{section}{Appendix Contents}

\begingroup
\footnotesize
\setlength{\parskip}{0pt}

\titlecontents{section}[0em]
  {\vspace{9pt}\bfseries}
  {\contentslabel{1.5em}}
  {}
  {\hfill\contentspage}

\titlecontents{subsection}[1.5em]
  {\vspace{5pt}\normalfont}
  {\contentslabel{2.5em}}
  {}
  {\titlerule*[0.5pc]{.}\contentspage}

\printcontents[appendices]{}{1}{}

\endgroup

\lstset{
    language=Python,
    basicstyle=\ttfamily\scriptsize,
    breaklines=true,
    breakatwhitespace=true,
    columns=flexible,
    keepspaces=true,
    showstringspaces=false,
    frame=single,
    backgroundcolor=\color{gray!5},
    commentstyle=\color{green!60!black},
    keywordstyle=\color{blue!80!black},
    stringstyle=\color{red!60!black},
    numbers=left,
    numberstyle=\tiny\color{gray},
    stepnumber=1,
    numbersep=5pt,
    tabsize=4,
    captionpos=b,
    float=htbp,  
    floatplacement=tbp
}
\newtcolorbox{promptbox}[1]{
    enhanced,
    breakable,
    width=0.95\linewidth,
    center,
    colback=gray!5!white,
    colframe=black,
    fonttitle=\bfseries\footnotesize,
    fontupper=\small,
    title={\faKeyboard\ #1},
    boxrule=0.6pt,
    sharp corners,
    left=5pt,
    right=5pt,
    top=5pt,
    bottom=5pt,
    before skip=6pt,
    after skip=6pt,
    attach boxed title to top left={yshift=-2.5mm, xshift=2.5mm},
    boxed title style={sharp corners, size=small, colback=black!50},
    shadow={1mm}{-1mm}{0mm}{black!50}
}

\clearpage
\setlength{\intextsep}{\savedintextsep}

\section{Limitations and Future Work}
\label{sec:limitations_future_work}

\paragraph{Operationalizing failure knowledge.}
The induced program library provides a structured and executable representation
of the failure patterns identified by the failure analyst. Rather than directly
transferring the analyst's predictions or reasoning to the target model, F-GPS
translates identified failure cues into reusable interventions for constructing
preference supervision. Thus, the program library serves as a mechanism for
encoding and applying failure knowledge during data construction, without
implying any particular mechanism by which the target model acquires improved
capabilities during fine-tuning.

\paragraph{Adaptive failure discovery and selection.}
In the current framework, failure programs and their parameters are
sampled without explicitly optimizing their utility for preference training.
Future work could adapt program selection and composition based on
failure-specific evaluation, while maintaining diversity and fidelity to the
intended failure structure. Repeating failure discovery at selected training
checkpoints could also update the program library as the target model's
observed failures change.

\paragraph{Extensions to other tasks and modalities.}
Editable RGBA decompositions at different levels of granularity
~\citep{tudosiu2024mulan,suzuki2025layerd,
yin2026qwen,yang2025generative} offer a route to extending F-GPS to image
editing, graphic design, and subject personalization. Another direction is
physics-aware video generation, where failure programs could target temporal
inconsistency and implausible object interactions. Such extensions would
require representations that preserve the relevant spatial, identity, or
physical relationships.

\paragraph{Extension to online RL-based optimization.}
F-GPS is designed for offline preference supervision,
where rejected examples are constructed by applying
failure programs to editable preferred examples.
In contrast, online RL methods such as GRPO typically
sample multiple candidates from the current policy and
compute relative advantages using reward evaluations.
Since F-GPS constructs negatives anchored to preferred
examples rather than sampling candidates directly from
the policy, it cannot be directly integrated into such
training pipelines without modifying the sampling and
optimization procedure. Exploring how failure-guided
supervision could complement reward-model training or
online RL-based optimization remains an interesting
direction for future work.

\section{Dataset Properties}
\label{sec:dataset_properties}

\subsection{Image Composition}

We use 15,335 samples from the MuLAn dataset~\citep{tudosiu2024mulan},
where each scene is decomposed into a background and multiple composited
RGBA object layers. This layered representation enables controlled
manipulation of object presence, spatial configuration, and visual
properties. We augment it with object-level geometric and appearance
attributes and derive object masks from non-zero alpha regions. The
editable representation contains the following attribute groups:

\noindent\textbf{Layer Attributes:}
\texttt{index}, \texttt{file}, \texttt{type}, \texttt{enabled},
\texttt{count}, \texttt{instances}.

\noindent\textbf{Instance Attributes:}
\texttt{position}, \texttt{scale}, \texttt{rotation},
\texttt{flip\_horizontal}, \texttt{flip\_vertical},
\texttt{color\_mode}, \texttt{color\_intensity},
\texttt{saturation\_boost}, \texttt{brightness\_adjust}.

\noindent\textbf{Geometry Attributes:}
\texttt{bbox}, \texttt{object\_mask}, \texttt{canvas\_size}.

\noindent\textbf{Appearance Attributes:}
\texttt{original\_image}, \texttt{image}.

\noindent\textbf{Derived Features:}
\texttt{edge\_mask}.

For interventions requiring additional visual assets, we incorporate
foreground objects from MAGICK and landscape backgrounds from Kaggle
to support object insertion and controlled changes to background context.

\subsection{Visual Text Rendering}

We use 6,218 samples from the Crello dataset~\citep{yamaguchi2021canvasvae},
which provides design templates with background images and textual
content as separate annotations. We render text-overlay images using
\texttt{CyberAgentAILab/cr-renderer}, which we extend to support
character-level synthesis by deriving spatial and style attributes from
the provided word-level annotations. Our resulting editable
representation contains 37 attributes organized into four categories.
These describe the representation used by our pipeline, including
derived attributes, rather than exclusively the original Crello
annotations.

\noindent\textbf{Canvas Attributes:}
\texttt{id}, \texttt{group}, \texttt{format}, \texttt{category},
\texttt{canvas\_width}, \texttt{canvas\_height}, \texttt{length},
\texttt{title}, \texttt{suitability}, \texttt{keywords},
\texttt{industries}, \texttt{preview}, \texttt{cluster\_index}.

\noindent\textbf{Element Attributes:}
\texttt{type}, \texttt{left}, \texttt{top}, \texttt{width},
\texttt{height}, \texttt{angle}, \texttt{opacity}, \texttt{color},
\texttt{image}.

\noindent\textbf{Text Attributes:}
\texttt{text}, \texttt{font}, \texttt{font\_size},
\texttt{font\_bold}, \texttt{font\_italic}, \texttt{text\_line},
\texttt{text\_color}, \texttt{text\_align}, \texttt{capitalize},
\texttt{line\_height}, \texttt{letter\_spacing},
\texttt{x\_offset}, \texttt{y\_offset},
\texttt{rotation\_offset}.

\noindent\textbf{Additional Features:}
\texttt{prompt}.

\subsection{Prompt Generation}

For both tasks, we use
\texttt{Qwen3-VL-4B-Instruct}~\citep{qwen3technicalreport}
to synthesize natural instruction-style prompts from the information
available in each dataset sample. For image composition, prompts are
generated from scene metadata describing object presence, attributes,
counts, and spatial configuration. For visual text rendering, we
condition prompt generation on the background image, target textual
content, and associated layout metadata to obtain descriptions that
specify both the visual context and the text to be rendered. The
resulting prompts serve as the shared conditioning text for each
editable preferred example and its programmatically generated rejected
examples, ensuring that the preference pair differs through the applied
failure program rather than the underlying instruction.

\input{appendix_sec/dataset_instances}

\section{Failure Discovery and Atomization}
\label{sec:step1}
\input{appendix_sec/coarse_failure_info}
\input{appendix_sec/fine_failures_info}

\section{Failure-Program Libraries and Implementations}
\label{sec:failure_programs}

Using the retained atomic visual cues, we construct backbone-specific
libraries of parameterized failure programs. For image composition,
we obtain 17 programs for SD v1.5, 17 programs for SDXL-Base-1.0, and
16 programs for SD3.5-Medium. For
visual text rendering, we obtain 17 programs for SDXL-Base-1.0. Each program operates on the corresponding
editable representation and has a parameter domain controlling the
applied intervention. Figures~\ref{fig:object_failures}
and~\ref{fig:text_failures} summarize the complete failure-program
libraries for image composition and visual text rendering on
SDXL-Base-1.0, respectively, including the targeted atomic visual cues
and key intervention parameters.

\paragraph{Visual Text Rendering.}
Figures~\ref{fig:text_program_eg1} and~\ref{fig:text_program_eg2}
show representative failure-program implementations targeting
small-text readability and irregular character spacing.

\paragraph{Image Composition.}
Figures~\ref{fig:compo_program_eg1} and~\ref{fig:compo_program_eg2}
show representative failure-program implementations that remove a
required object or introduce additional object instances.

\input{appendix_sec/program_table}

\input{appendix_sec/visual_transformation_programs_text}

\input{appendix_sec/visual_transformation_programs_compo}
\section{Failure Program Application}
\label{sec:failure_program_application}

For each editable preferred example $(c,z^+)$, we randomly sample a
composition of failure programs from the corresponding task- and
backbone-specific library, together with their application order and
parameter values from the associated parameter domains. The instantiated
programs are then applied sequentially to $z^+$, producing a modified
representation $z^-$ that is rendered into the rejected image
$x^- = R(z^-)$. Together with the preferred image $x^+ = R(z^+)$,
this yields the preference triplet $(c,x^+,x^-)$, in which both images
share the same conditioning prompt.

\paragraph{Representative Preference Pairs.}
Figure~\ref{fig:fgps_generated_negative_samples} presents F-GPS-generated
preference pairs for image composition and visual text rendering. The
examples illustrate how randomly sampled compositions of parameterized
failure programs introduce targeted visual deviations into editable
preferred examples to construct rejected images.

\paragraph{Comparison with Model-Generated Negatives.}
\label{sec:fgps_and_model_generated_eg_appendix}
Figures~\ref{fig:model_generated_examples_compo} and
\ref{fig:model_generated_examples_text} compare F-GPS-generated rejected
images with samples generated directly by the base text-to-image model.
For each prompt, we show the preferred image, the F-GPS-generated
rejected image, and a model-generated sample. These comparisons
illustrate the difference between constructing a rejected image through
randomly sampled compositions of parameterized failure programs and
obtaining one directly from the generative model.

\input{appendix_sec/teaser_more}
\input{appendix_sec/model_generated_compo}

\input{appendix_sec/appedix_experiment}

\input{appendix_sec/appendix_results}

\input{appendix_sec/instructions_for_analysis}

\input{appendix_sec/ocr_prompt}
\input{appendix_sec/seed_prompts}

%% file: appendix_sec/dataset_instances.tex
\subsection{Representative Dataset Instances}
\label{sec:dataset_instances}

To illustrate the structured annotations used by our framework, we present one representative instance from each dataset. Listing~\ref{lst:crello_example} shows an example annotation from the Crello dataset used for visual text rendering, while Listing~\ref{lst:mulan_example} presents an example annotation from the MuLan dataset used for image composition.
\begin{lstlisting}[language=Python,caption={Sample from the Crello dataset.},label={lst:crello_example}]
{
    'id': '5b8567a21cc8aa5429280e84',
    'length': 7,
    'group': 3,
    'format': 17,
    'canvas_width': 300,
    'canvas_height': 250,
    'category': 20,
    'title': 'Teddy Bear in Baby Car Seat',

    'type': [2, 0, 0, 0, 1, 1, 2],

    'left': [
        -2.299999952316284,
        91.0,
        227.0,
        157.0,
        111.2580337524414,
        102.9981918334961,
        -0.4000000059604645
    ],

    'top': [
        -23.899999618530273,
        61.0,
        61.0,
        113.0,
        87.78488159179688,
        124.78646850585938,
        60.70000076293945
    ],

    'width': [
        304.29998779296875,
        138.0,
        3.0,
        6.0,
        97.0,
        114.0,
        92.80000305175781
    ],

    'height': [
        274.3999938964844,
        128.0,
        128.0,
        1.0,
        24.0,
        36.0,
        128.6999969482422
    ],

    'angle': [0.0, 0.0, 0.0, 0.0, 0.0, 0.0, 0.0],
    'opacity': [1.0, 1.0, 1.0, 1.0, 1.0, 1.0, 1.0],

    'text': [
        "",
        "",
        "",
        "",
        "Molly's Baby\nCar Seats",
        "You Baby Is\nSafe Now",
        ""
    ],

    'font': [0, 0, 0, 0, 14, 14, 0],
    'font_size': [0.0, 0.0, 0.0, 0.0, 10.0, 16.0],
    'text_align': [0, 0, 0, 0, 2, 2, 0],
    'capitalize': [False, False, False, False, False, False, False],
    'letter_spacing': [0.0, 0.0, 0.0, 0.0, 0.0, 0.0, 0.0],

    'cluster_index': 17,

    'prompt':
    "Generate an image with a teddy bear in a baby car seat; "
    "overlay text: 'Molly's Baby\nCar Seats', "
    "'You Baby Is\nSafe Now'."
}
\end{lstlisting}
\begin{lstlisting}[language=Python,caption={Sample from the MuLan dataset.},label={lst:mulan_example}]
{
    "image_id": "000000312582",
    "canvas_size": (612, 612),

    "layers": [

        {
            "index": 0,
            "type": "background",
            "enabled": True,
            "count": 1,

            "instance": {
                "position": (0, 0),
                "scale": 1.0,
                "rotation": 0.0,
                "flip_horizontal": False,
                "flip_vertical": False,
                "color_mode": None,
                "color_intensity": 0.5
            }
        },

        {
            "index": 1,
            "type": "instance",
            "enabled": True,
            "count": 1,

            "instance": {
                "position": (0, 0),
                "scale": 1.0,
                "rotation": 0.0,
                "flip_horizontal": False,
                "flip_vertical": False,
                "color_mode": None,
                "color_intensity": 0.5,
                "bbox": (221, 449, 239, 498)
            }
        },

        {
            "index": 2,
            "type": "instance",
            "enabled": True,
            "count": 1,

            "instance": {
                "position": (0, 0),
                "scale": 1.0,
                "rotation": 0.0,
                "flip_horizontal": False,
                "flip_vertical": False,
                "color_mode": None,
                "color_intensity": 0.5,
                "bbox": (242, 454, 269, 496)
            }
        },

        {
            "index": 3,
            "type": "instance",
            "enabled": True,
            "count": 1,

            "instance": {
                "position": (0, 0),
                "scale": 1.0,
                "rotation": 0.0,
                "flip_horizontal": False,
                "flip_vertical": False,
                "color_mode": None,
                "color_intensity": 0.5,
                "bbox": (207, 450, 277, 497)
            }
        }
    ]
}
\end{lstlisting}

%% file: appendix_sec/coarse_failure_info.tex
\newcommand{\coarsefigscale}{0.70}

\definecolor{prog01}{RGB}{60,110,180}   
\definecolor{prog02}{RGB}{54,139,103}   
\definecolor{prog03}{RGB}{196,116,52}   
\definecolor{prog04}{RGB}{118,83,170}   
\definecolor{prog05}{RGB}{180,74,95}    
\definecolor{prog06}{RGB}{45,132,150}   
\definecolor{prog07}{RGB}{162,126,35}   
\definecolor{prog08}{RGB}{77,98,170}    
\definecolor{prog09}{RGB}{42,130,124}   
\definecolor{prog10}{RGB}{146,96,58} 
\tikzset{
    coarsecenter/.style={
        circle,
        draw=black!65,
        fill=gray!8,
        line width=0.9pt,
        minimum size=3.2cm,
        align=center,
        font=\bfseries\small
    }
}

\newcommand{\leftcoarsebox}[6]{%
    \node[
        draw=#4!75!black,
        fill=#4!12!white,
        rounded corners=0pt,
        line width=0.7pt,
        text width=5.25cm,
        align=left,
        inner xsep=7pt,
        inner ysep=7pt,
        anchor=east,
        font=\small
    ] (#1) at (#2,#3) {%
        \textbf{Description:} #6
    };

    \node[
    anchor=south,
    draw=#4!80!black,
    fill=#4,
    rounded corners=0pt,
    line width=0.6pt,
    inner xsep=6pt,
    inner ysep=3pt,
    font=\small\bfseries,
    text=white
] (#1title) at ([yshift=-4pt]#1.north) {#5};

    \draw[#4!65!black, line width=0.75pt]
    (taskcenter.west) -- ++(-1.0,0) |- (#1.east);
}

\newcommand{\rightcoarsebox}[6]{%
    \node[
        draw=#4!75!black,
        fill=#4!12!white,
        rounded corners=0pt,
        line width=0.7pt,
        text width=5.25cm,
        align=left,
        inner xsep=7pt,
        inner ysep=7pt,
        anchor=west,
        font=\small
    ] (#1) at (#2,#3) {%
        \textbf{Description:} #6
    };

    \node[
    anchor=south,
    draw=#4!80!black,
    fill=#4,
    rounded corners=0pt,
    line width=0.6pt,
    inner xsep=6pt,
    inner ysep=3pt,
    font=\small\bfseries,
    text=white
] (#1title) at ([yshift=-4pt]#1.north) {#5};

    \draw[#4!65!black, line width=0.75pt]
    (taskcenter.east) -- ++(1.0,0) |- (#1.west);
}

\newcommand{\topcoarsebox}[6]{%
    \node[
        draw=#4!75!black,
        fill=#4!12!white,
        rounded corners=0pt,
        line width=0.7pt,
        text width=5.25cm,
        align=left,
        inner xsep=7pt,
        inner ysep=7pt,
        anchor=south,
        font=\small
    ] (#1) at (#2,#3) {%
        \textbf{Description:} #6
    };

    \node[
    anchor=south,
    draw=#4!80!black,
    fill=#4,
    rounded corners=0pt,
    line width=0.6pt,
    inner xsep=6pt,
    inner ysep=3pt,
    font=\small\bfseries,
    text=white
] (#1title) at ([yshift=-4pt]#1.north) {#5};

    \draw[#4!65!black, line width=0.75pt]
    (taskcenter.north) -- ++(0,0.9) -| (#1.south);
}

\newcommand{\bottomcoarsebox}[6]{%
    \node[
        draw=#4!75!black,
        fill=#4!12!white,
        rounded corners=0pt,
        line width=0.7pt,
        text width=5.25cm,
        align=left,
        inner xsep=7pt,
        inner ysep=7pt,
        anchor=north,
        font=\small
    ] (#1) at (#2,#3) {%
        \textbf{Description:} #6
    };

    \node[
    anchor=south,
    draw=#4!80!black,
    fill=#4,
    rounded corners=0pt,
    line width=0.6pt,
    inner xsep=6pt,
    inner ysep=3pt,
    font=\small\bfseries,
    text=white
] (#1title) at ([yshift=-4pt]#1.north) {#5};

    \draw[#4!65!black, line width=0.75pt]
    (taskcenter.south) -- ++(0,-0.9) -| (#1.north);
}

\subsection{Identified Coarse Failure Instances}
\label{sec:coarse_failure_instances}

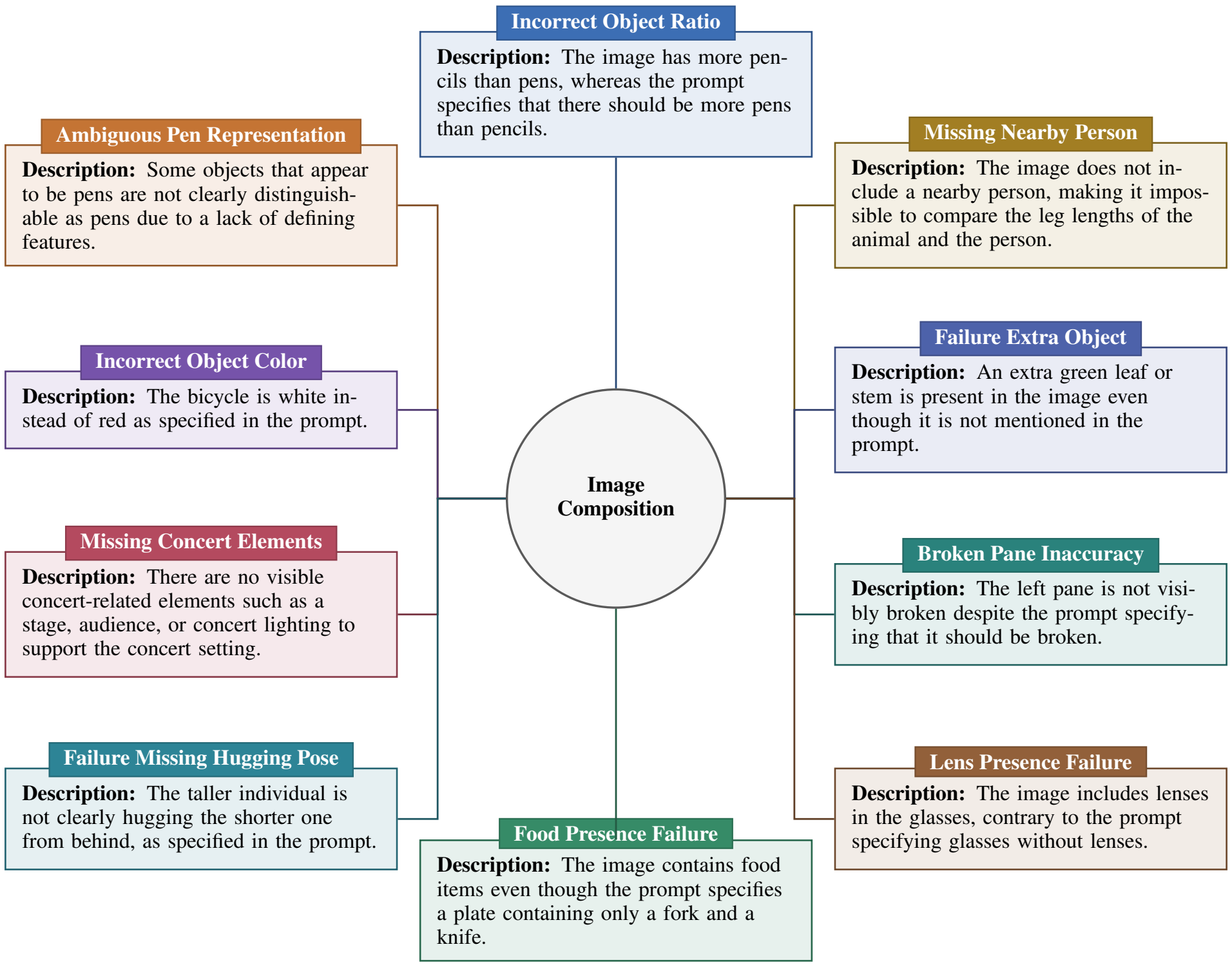
\begin{figure*}[!htb]
\centering
\scalebox{\coarsefigscale}{
\begin{tikzpicture}

\node[coarsecenter] (taskcenter) at (-5,-1.0) {Image\\Composition};

\topcoarsebox
{ic1}{-5}{4.0}{prog01}
{Incorrect Object Ratio}
{The image has more pencils than pens, whereas the prompt specifies that there should be more pens than pencils.}

\bottomcoarsebox
{ic10}{-5}{-6.0}{prog02}
{Food Presence Failure}
{The image contains food items even though the prompt specifies a plate containing only a fork and a knife.}

\leftcoarsebox
{ic2}{-8.2}{3.3}{prog03}
{Ambiguous Pen Representation}
{Some objects that appear to be pens are not clearly distinguishable as pens due to a lack of defining features.}

\leftcoarsebox
{ic3}{-8.2}{0.3}{prog04}
{Incorrect Object Color}
{The bicycle is white instead of red as specified in the prompt.}

\leftcoarsebox
{ic4}{-8.2}{-2.7}{prog05}
{Missing Concert Elements}
{There are no visible concert-related elements such as a stage, audience, or concert lighting to support the concert setting.}

\leftcoarsebox
{ic5}{-8.2}{-5.7}{prog06}
{Failure Missing Hugging Pose}
{The taller individual is not clearly hugging the shorter one from behind, as specified in the prompt.}

\rightcoarsebox
{ic6}{-1.8}{3.3}{prog07}
{Missing Nearby Person}
{The image does not include a nearby person, making it impossible to compare the leg lengths of the animal and the person.}

\rightcoarsebox
{ic7}{-1.8}{0.3}{prog08}
{Failure Extra Object}
{An extra green leaf or stem is present in the image even though it is not mentioned in the prompt.}

\rightcoarsebox
{ic8}{-1.8}{-2.7}{prog09}
{Broken Pane Inaccuracy}
{The left pane is not visibly broken despite the prompt specifying that it should be broken.}

\rightcoarsebox
{ic9}{-1.8}{-5.7}{prog10}
{Lens Presence Failure}
{The image includes lenses in the glasses, contrary to the prompt specifying glasses without lenses.}

\end{tikzpicture}
}
\caption{Representative coarse failure instances identified during the initial analysis of generated images for the \textbf{image composition} task.}
\label{fig:coarse_failures_composition}
\end{figure*}

\begin{figure*}[!htb]
\centering
\begin{center}
\begin{minipage}{\textwidth}
\centering

\scalebox{\coarsefigscale}{
\begin{tikzpicture}

\node[coarsecenter] (taskcenter) at (-5,-18.7)
{Visual Text\\Rendering};

\topcoarsebox
{vt1}{-5}{-15.9}{prog01}
{Misalignment of Text}
{The word ``Popular'' on the blackboard appears slightly misaligned with the center, resulting in imprecise placement.}

\bottomcoarsebox
{vt8}{-5}{-22.5}{prog02}
{Word-Level Inconsistency}
{The generated word ``ALVIONI'' is nonsensical and does not align with standard language conventions or the intended prompt.}

\leftcoarsebox
{vt2}{-8.2}{-16.5}{prog03}
{Misalignment of Characters}
{Many characters in the generated text are misaligned, creating a jumbled and disorganized appearance.}

\leftcoarsebox
{vt3}{-8.2}{-19.0}{prog04}
{Alignment Issue}
{The text appears unevenly distributed along the wall, showing poor centering and inconsistent spacing between characters.}

\leftcoarsebox
{vt4}{-8.2}{-21.5}{prog05}
{Alignment}
{The text ``att1 W dvalie'' appears misaligned, with uneven spacing and inconsistent placement relative to the background.}

\rightcoarsebox
{vt5}{-1.8}{-16.5}{prog06}
{Noise in Text}
{The text exhibits random distortions or visual noise, reducing clarity and legibility.}

\rightcoarsebox
{vt6}{-1.8}{-19.0}{prog07}
{Letter Spacing Inconsistency}
{The spacing between letters in ``AFFENE'' and ``WECKES'' varies noticeably, giving an unprofessional and uneven look.}

\rightcoarsebox
{vt7}{-1.8}{-21.5}{prog08}
{Illegible Text}
{The smaller text beneath ``AFFENE'' is blurry and difficult to read, with unclear characters that make it incomprehensible.}

\end{tikzpicture}
}

\captionof{figure}{
Representative coarse failure instances identified during the initial analysis
of generated images for the \textbf{visual text rendering} task.
}
\label{fig:coarse_failures_text}

\end{minipage}
\end{center}
\end{figure*}
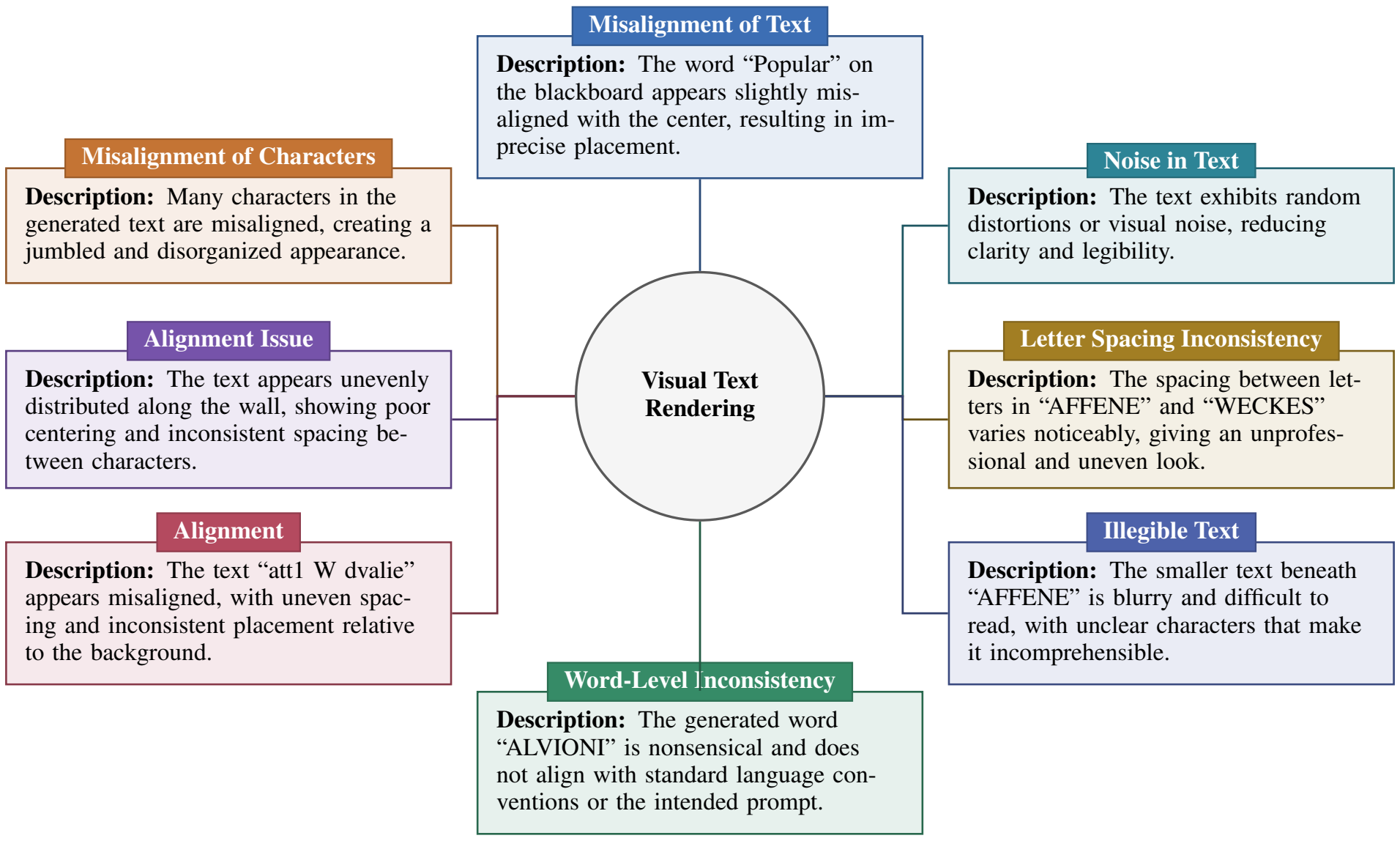

The failure analyst $\mathcal{E}$ examines each target-model output
together with its prompt to identify sample-specific coarse failure
instances. Figures~\ref{fig:coarse_failures_composition} and
\ref{fig:coarse_failures_text} present representative instances for
image composition and visual text rendering, respectively. Each
instance describes the error as observed in a particular sample and
may encompass multiple visual deviations, which are subsequently
decomposed into fine-grained visual factors through atomization.

%% file: appendix_sec/fine_failures_info.tex
\newtcolorbox{failurebox}[2]{
    enhanced,
    width=\linewidth,
    colback=#2!12!white,
    colframe=#2!75!black,,
    boxrule=0.7pt,
    arc=0pt,
    left=6pt,
    right=6pt,
    top=7pt,
    bottom=5pt,
    title={\textbf{#1}},
    fonttitle=\bfseries\small,
    coltitle=white,
    attach boxed title to top left={
        xshift=2mm,
        yshift=-2mm
    },
    boxed title style={
        colback=#2,
        colframe=#2!80!black,
        boxrule=0.6pt,
        arc=0pt,
        left=4pt,
        right=4pt
    }
}

\definecolor{prog01}{RGB}{60,110,180}   
\definecolor{prog02}{RGB}{54,139,103}   
\definecolor{prog03}{RGB}{196,116,52}   
\definecolor{prog04}{RGB}{118,83,170}

\subsection{Atomization into Fine-Grained Visual Factors}
\label{sec:fine_grained_factors}

Following failure discovery, the failure analyst $\mathcal{E}$ atomizes
each coarse failure instance into fine-grained visual factors that
describe how the observed failure is manifested. Figures~\ref{fig:programmable_visual_cues_composition} and~\ref{fig:programmable_visual_cues2}
illustrate representative decompositions for visual text rendering.
The resulting factors form a candidate inventory that is subsequently
filtered and aggregated across samples into reusable atomic visual
cues.

\begin{figure*}[p]
\centering

\scalebox{0.89}{%
\begin{minipage}{\textwidth}
\centering


\begin{minipage}[!htb]{0.48\textwidth}
\begin{failurebox}
{\faIcon{image}\hspace{5pt}Failure in Object Clarity}
{prog01}
\small

\textit{Representative fine-grained factors}

\begin{itemize}[leftmargin=1.2em, itemsep=2pt, topsep=3pt]
    \item \textbf{Low-Resolution Object Edges:} Object boundaries appear blurry or poorly defined.
    \item \textbf{Missing Fine Details:} Important object details are absent or incompletely rendered.
    \item \textbf{Focus Sharpness Variation:} Sharpness is inconsistent across different parts of the objects.
    \item \textbf{Color Contrast Uniformity:} Insufficient contrast reduces the distinguishability of object parts.
\end{itemize}

\end{failurebox}
\end{minipage}%
\hfill
\begin{minipage}[!htb]{0.48\textwidth}
\begin{failurebox}
{\faIcon{moon}\hspace{5pt}Unrealistic Shadow Placement}
{prog03}
\small

\textit{Representative fine-grained factors}

\begin{itemize}[leftmargin=1.2em, itemsep=2pt, topsep=3pt]
    \item \textbf{Shadow Offset:} Shadow position is inconsistent with the object or light source.
    \item \textbf{Shadow Shape Consistency:} Shadow geometry does not match the object shape or orientation.
    \item \textbf{Shadow Intensity and Blur:} Shadow darkness or softness appears visually implausible.
    \item \textbf{Shadow Overlap Errors:} Shadows incorrectly overlap with other objects or scene regions.
\end{itemize}

\end{failurebox}
\end{minipage}%

\par\vspace{0.9em}\noindent


\begin{minipage}[!htb]{0.48\textwidth}
\begin{failurebox}
{\faIcon{sort-numeric-up}\hspace{5pt}Count Mismatch}
{prog02}
\small

\textit{Representative fine-grained factors}

\begin{itemize}[leftmargin=1.2em, itemsep=2pt, topsep=3pt]
    \item \textbf{Duplicate Instances:} Redundant object copies appear in the scene.
    \item \textbf{Excessive Number of Objects:} More object instances are rendered than required.
    \item \textbf{Insufficient Number of Objects:} Fewer object instances are rendered than specified in the prompt.
\end{itemize}

\end{failurebox}
\end{minipage}
\hfill
\begin{minipage}[!htb]{0.48\textwidth}
\begin{failurebox}
{\faIcon{arrows-alt}\hspace{5pt}Incorrect Relative Positioning}
{prog04}
\small

\textit{Representative fine-grained factors}

\begin{itemize}[leftmargin=1.2em, itemsep=2pt, topsep=3pt]
    \item \textbf{Relative Position along X-Axis:} Horizontal placement between objects is incorrect.
    \item \textbf{Relative Position along Y-Axis:} Vertical placement between objects is incorrect.
    \item \textbf{Depth Ordering:} Front--back ordering of objects is inconsistent with the intended scene structure.
\end{itemize}

\end{failurebox}
\end{minipage}

\end{minipage}%
}

\caption{
Representative examples of decomposing coarse failure modes in image composition
into fine-grained, parameterizable visual factors that can subsequently be
operationalized as visual programs..
}
\label{fig:programmable_visual_cues_composition}

\end{figure*}

\begin{figure*}[p]
\centering

\scalebox{0.89}{%
\begin{minipage}{\textwidth}
\centering


\begin{minipage}[!htb]{0.48\textwidth}
\begin{failurebox}
{\faIcon{clone}\hspace{5pt}Misleading Text Replication}
{prog01}
\small

\textit{Representative fine-grained factors}

\begin{itemize}[leftmargin=1.2em, itemsep=2pt, topsep=3pt]
    \item \textbf{Format Non-Adherence:} Text does not conform to standard license plate structures.
    \item \textbf{Invalid Character Set:} Inclusion of symbols or letters not used in license plate conventions.
    \item \textbf{Aspect Ratio Distortion:} Incorrect proportions of the text area relative to real license plate dimensions.
    \item \textbf{Boundary Overflow:} Generated text exceeds the physical boundaries of the license plate.
\end{itemize}

\end{failurebox}
\end{minipage}%
\hfill
\begin{minipage}[!htb]{0.48\textwidth}
\begin{failurebox}
{\faIcon{arrows-alt-v}\hspace{5pt}Misalignment of Text}
{prog02}
\small

\textit{Representative fine-grained factors}

\begin{itemize}[leftmargin=1.2em, itemsep=2pt, topsep=3pt]
    \item \textbf{Baseline Deviation:} Individual letters deviate from a horizontal baseline.
    \item \textbf{Vertical Offset Variance:} Inconsistent vertical positioning across characters.
    \item \textbf{Angular Skew:} Rotation or tilt of letters relative to the horizontal axis.
    \item \textbf{Spacing Misalignment:} Uneven vertical gaps between stacked letters or lines of text.
    \item \textbf{Non-Parallel Alignment to Object:} Text fails to align with the central axis or surface contours of the marker.
\end{itemize}

\end{failurebox}
\end{minipage}

\par\vspace{0.9em}\noindent


\begin{minipage}[!htb]{0.48\textwidth}
\begin{failurebox}
{\faIcon{random}\hspace{5pt}Non-Standard Word Formation}
{prog03}
\small

\textit{Representative fine-grained factors}

\begin{itemize}[leftmargin=1.2em, itemsep=2pt, topsep=3pt]
    \item \textbf{Unrecognizable Word Structure:} Character sequences do not resemble meaningful or valid words.
    \item \textbf{Phonetic Inconsistency:} Letter arrangements do not correspond to plausible phonetic patterns.
    \item \textbf{Randomized Letter Placement:} Characters appear randomly ordered, violating linguistic norms.
\end{itemize}

\end{failurebox}
\end{minipage}%
\hfill
\begin{minipage}[!htb]{0.48\textwidth}
\begin{failurebox}
{\faIcon{object-group}\hspace{5pt}Glyph Merging}
{prog04}
\small

\textit{Representative fine-grained factors}

\begin{itemize}[leftmargin=1.2em, itemsep=2pt, topsep=3pt]
    \item \textbf{Character Overlap:} Adjacent letters (e.g., ``P'' and ``T'') intersect, forming ambiguous or merged shapes.
    \item \textbf{Stroke Fusion:} Strokes of neighboring characters blend together due to shared pixel intensity.
    \item \textbf{Proximity Deviation:} Letters are placed excessively close, increasing the likelihood of unintended merging.
\end{itemize}

\end{failurebox}
\end{minipage}

\end{minipage}%
}

\caption{
Representative examples of decomposing coarse failure modes into fine-grained, parameterizable visual factors that are implemented as visual programs.
}
\label{fig:programmable_visual_cues2}

\end{figure*}

%% file: appendix_sec/program_table.tex
\usetikzlibrary{calc}

\newcommand{\programfigscale}{0.79}

\definecolor{prog01}{RGB}{60,110,180}   
\definecolor{prog02}{RGB}{54,139,103}   
\definecolor{prog03}{RGB}{196,116,52}   
\definecolor{prog04}{RGB}{118,83,170}   
\definecolor{prog05}{RGB}{180,74,95}    
\definecolor{prog06}{RGB}{45,132,150}   
\definecolor{prog07}{RGB}{162,126,35}   
\definecolor{prog08}{RGB}{77,98,170}    
\definecolor{prog09}{RGB}{160,73,132}   
\definecolor{prog10}{RGB}{83,139,73}    
\definecolor{prog11}{RGB}{188,91,59}    
\definecolor{prog12}{RGB}{52,122,168}   
\definecolor{prog13}{RGB}{125,79,142}   
\definecolor{prog14}{RGB}{100,138,48}   
\definecolor{prog15}{RGB}{184,111,31}   
\definecolor{prog16}{RGB}{42,130,124}   
\definecolor{prog17}{RGB}{146,96,58}    

%
\newcommand{\leftprogram}[7]{%

    \node[
        circle,
        draw=#3!70!black,
        fill=#3,
        line width=0.7pt,
        minimum size=6.5mm,
        inner sep=0pt,
        font=\small\bfseries,
        text=white
    ] (n#1) at (0,#2) {#1};

    \node[
        draw=#3!75!black,
        fill=#3!12!white,
        rounded corners=0pt,
        line width=0.7pt,
        text width=6.55cm,
        align=left,
        inner xsep=8pt,
        inner ysep=9pt,
        anchor=east,
        font=\normalsize
    ] (p#1) at (-1.25,#2) {%
        #6
        \\[5pt]
        \textbf{Key Parameters:} #7
    };

    \node[
        anchor=south west,
        draw=#3!80!black,
        fill=#3,
        rounded corners=0pt,
        line width=0.6pt,
        inner xsep=6pt,
        inner ysep=3pt,
        font=\normalsize\bfseries,
        text=white
    ] (t#1) at ([xshift=5pt,yshift=-4pt]p#1.north west) {%
        #4\hspace{5pt}\textbf{#5}
    };

    \draw[
        #3!65!black,
        line width=0.75pt
    ]
    (n#1.west) -- (p#1.east);
}

\newcommand{\rightprogram}[7]{%

    \node[
        circle,
        draw=#3!80!black,
        fill=#3,
        line width=0.7pt,
        minimum size=6.5mm,
        inner sep=0pt,
        font=\small\bfseries,
        text=white
    ] (n#1) at (0,#2) {#1};

    \node[
        draw=#3!75!black,
        fill=#3!12!white,
        rounded corners=0pt,
        line width=0.7pt,
        text width=6.55cm,
        align=left,
        inner xsep=8pt,
        inner ysep=9pt,
        anchor=west,
        font=\normalsize
    ] (p#1) at (1.25,#2) {%
        #6
        \\[5pt]
        \textbf{Key Parameters:} #7
    };

    \node[
        anchor=south west,
        draw=#3!80!black,
        fill=#3,
        rounded corners=0pt,
        line width=0.6pt,
        inner xsep=6pt,
        inner ysep=3pt,
        font=\normalsize\bfseries,
        text=white
    ] (t#1) at ([xshift=5pt,yshift=-4pt]p#1.north west) {%
        #4\hspace{5pt}\textbf{#5}
    };

    \draw[
        #3!65!black,
        line width=0.75pt
    ]
    (n#1.east) -- (p#1.west);
}


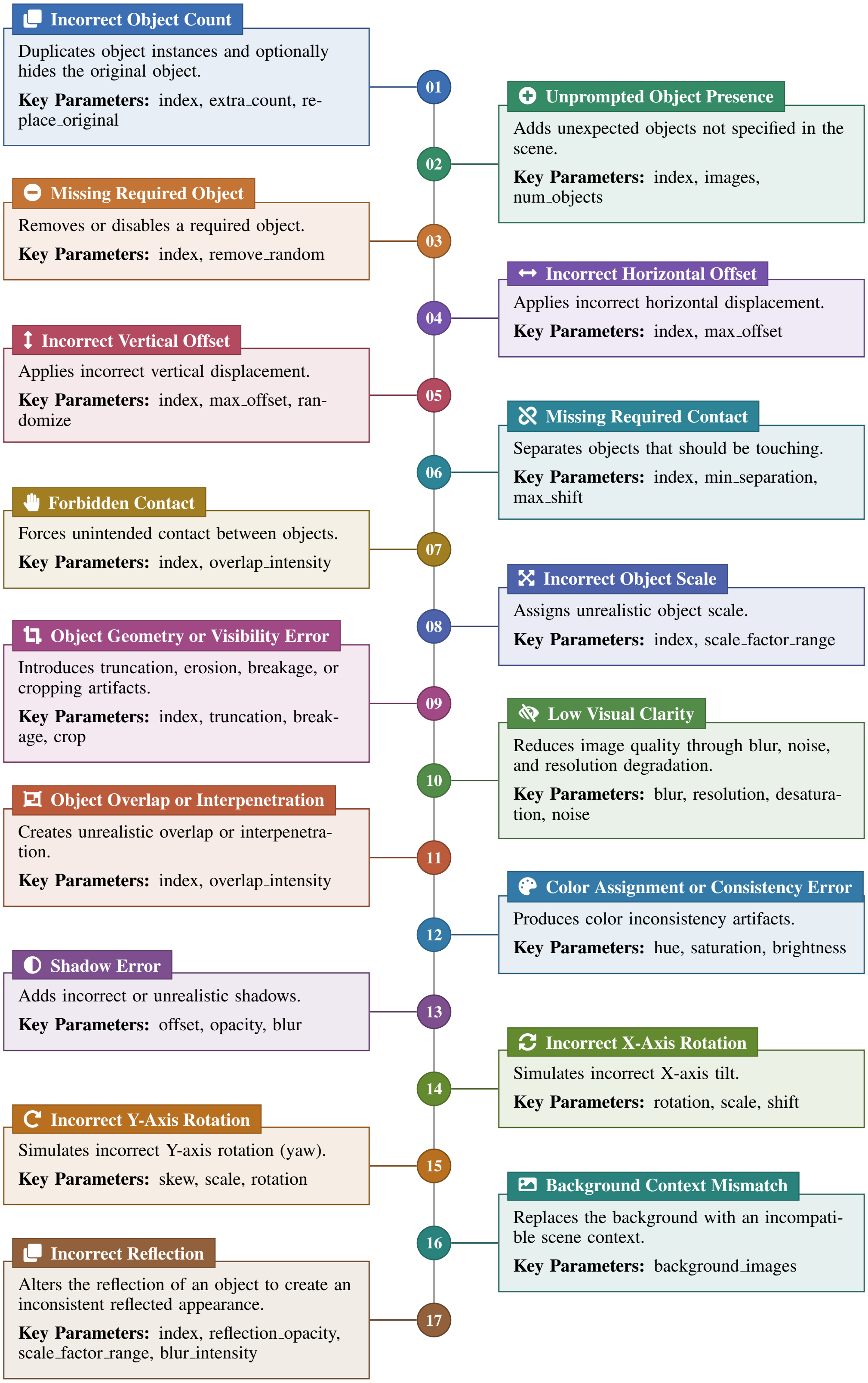
\begin{figure*}[p]
\centering

\scalebox{\programfigscale}{
\begin{tikzpicture}

\draw[
    black!35,
    line width=1.0pt
]
(0,2) -- (0,-22.2);

\leftprogram
{01}
{2}
{prog01}
{\faIcon{clone}}
{Incorrect Object Count}
{Duplicates object instances and optionally hides the original object.}
{index, extra\_count, replace\_original}

\rightprogram
{02}
{0.5}
{prog02}
{\faIcon{plus-circle}}
{Unprompted Object Presence}
{Adds unexpected objects not specified in the scene.}
{index, images, num\_objects}

\leftprogram
{03}
{-1.00}
{prog03}
{\faIcon{minus-circle}}
{Missing Required Object}
{Removes or disables a required object.}
{index, remove\_random}

\rightprogram
{04}
{-2.50}
{prog04}
{\faIcon{arrows-alt-h}}
{Incorrect Horizontal Offset}
{Applies incorrect horizontal displacement.}
{index, max\_offset}

\leftprogram
{05}
{-4.00}
{prog05}
{\faIcon{arrows-alt-v}}
{Incorrect Vertical Offset}
{Applies incorrect vertical displacement.}
{index, max\_offset, randomize}

\rightprogram
{06}
{-5.50}
{prog06}
{\faIcon{unlink}}
{Missing Required Contact}
{Separates objects that should be touching.}
{index, min\_separation, max\_shift}

\leftprogram
{07}
{-7.00}
{prog07}
{\faIcon{hand-paper}}
{Forbidden Contact}
{Forces unintended contact between objects.}
{index, overlap\_intensity}

\rightprogram
{08}
{-8.5}
{prog08}
{\faIcon{expand-arrows-alt}}
{Incorrect Object Scale}
{Assigns unrealistic object scale.}
{index, scale\_factor\_range}

\leftprogram
{09}
{-10.0}
{prog09}
{\faIcon{crop-alt}}
{Object Geometry or Visibility Error}
{Introduces truncation, erosion, breakage, or cropping artifacts.}
{index, truncation, breakage, crop}

\rightprogram
{10}
{-11.5}
{prog10}
{\faIcon{low-vision}}
{Low Visual Clarity}
{Reduces image quality through blur, noise, and resolution degradation.}
{blur, resolution, desaturation, noise}

\leftprogram
{11}
{-13.00}
{prog11}
{\faIcon{object-group}}
{Object Overlap or Interpenetration}
{Creates unrealistic overlap or interpenetration.}
{index, overlap\_intensity}

\rightprogram
{12}
{-14.5}
{prog12}
{\faIcon{palette}}
{Color Assignment or Consistency Error}
{Produces color inconsistency artifacts.}
{hue, saturation, brightness}

\leftprogram
{13}
{-16.0}
{prog13}
{\faIcon{adjust}}
{Shadow Error}
{Adds incorrect or unrealistic shadows.}
{offset, opacity, blur}

\rightprogram
{14}
{-17.50}
{prog14}
{\faIcon{sync-alt}}
{Incorrect X-Axis Rotation}
{Simulates incorrect X-axis tilt.}
{rotation, scale, shift}

\leftprogram
{15}
{-19.0}
{prog15}
{\faIcon{redo-alt}}
{Incorrect Y-Axis Rotation}
{Simulates incorrect Y-axis rotation (yaw).}
{skew, scale, rotation}

\rightprogram
{16}
{-20.50}
{prog16}
{\faIcon{image}}
{Background Context Mismatch}
{Replaces the background with an incompatible scene context.}
{background\_images}

\leftprogram
{17}
{-22.0}
{prog17}
{\faIcon{clone}}
{Incorrect Reflection}
{Alters the reflection of an object to create an inconsistent reflected appearance.}
{index, reflection\_opacity, scale\_factor\_range, blur\_intensity}
\end{tikzpicture}
}

\caption{
Visual programs used for generating controlled image composition failures on the SDXL-Base-1.0 model.
For each visual program, we report its resulting effect and key parameters.
}
\label{fig:object_failures}

\end{figure*}

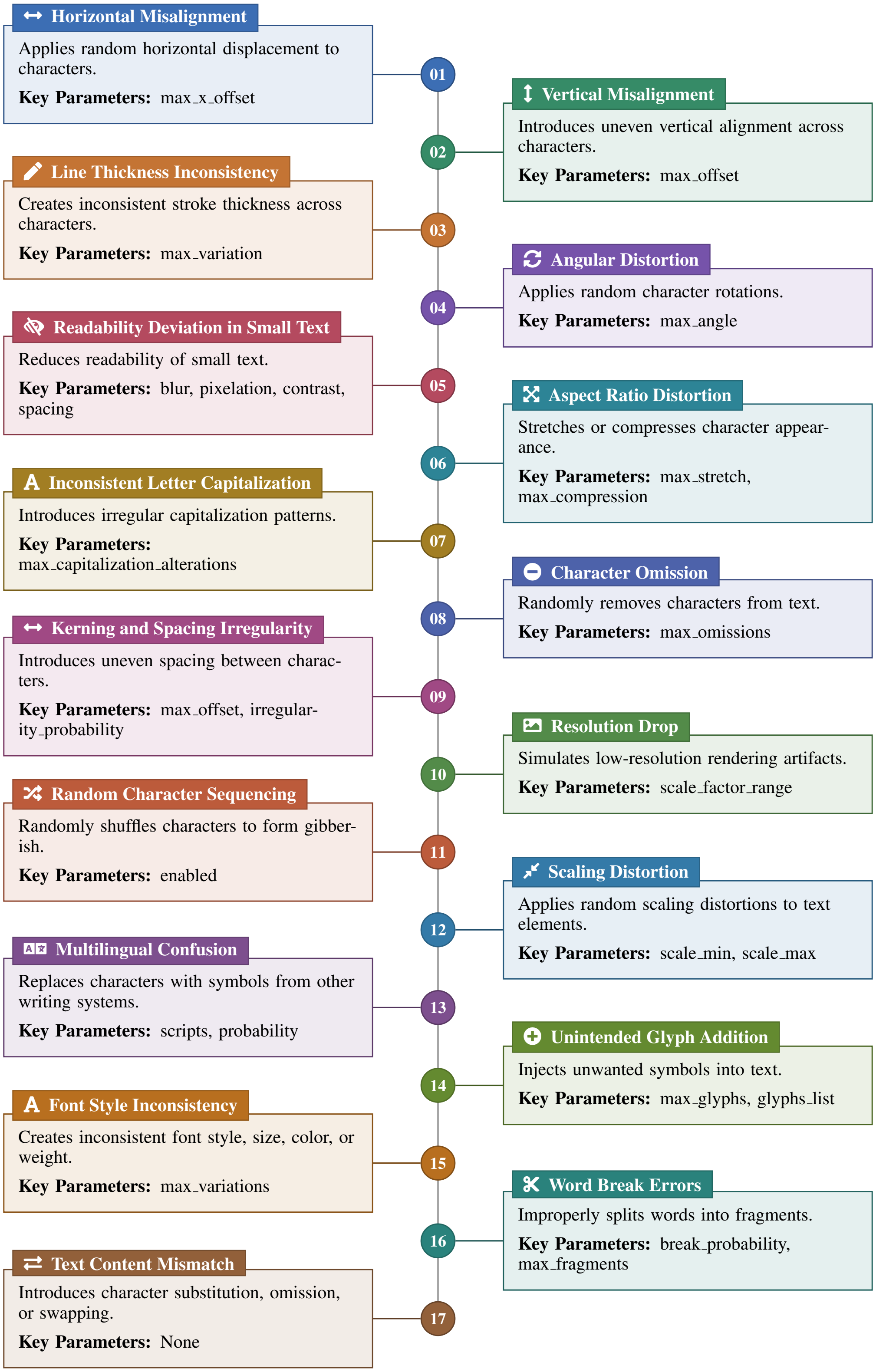
\begin{figure*}[p]
\centering

\scalebox{\programfigscale}{
\begin{tikzpicture}

\draw[
    black!35,
    line width=1.0pt
]
(0,2) -- (0,-22.2);

\leftprogram
{01}
{2}
{prog01}
{\faIcon{arrows-alt-h}}
{Horizontal Misalignment}
{Applies random horizontal displacement to characters.}
{max\_x\_offset}

\rightprogram
{02}
{0.5}
{prog02}
{\faIcon{arrows-alt-v}}
{Vertical Misalignment}
{Introduces uneven vertical alignment across characters.}
{max\_offset}

\leftprogram
{03}
{-1.00}
{prog03}
{\faIcon{pen}}
{Line Thickness Inconsistency}
{Creates inconsistent stroke thickness across characters.}
{max\_variation}

\rightprogram
{04}
{-2.50}
{prog04}
{\faIcon{sync-alt}}
{Angular Distortion}
{Applies random character rotations.}
{max\_angle}

\leftprogram
{05}
{-4.00}
{prog05}
{\faIcon{low-vision}}
{Readability Deviation in Small Text}
{Reduces readability of small text.}
{blur, pixelation, contrast, spacing}

\rightprogram
{06}
{-5.50}
{prog06}
{\faIcon{expand-arrows-alt}}
{Aspect Ratio Distortion}
{Stretches or compresses character appearance.}
{max\_stretch, max\_compression}

\leftprogram
{07}
{-7.00}
{prog07}
{\faIcon{font}}
{Inconsistent Letter Capitalization}
{Introduces irregular capitalization patterns.}
{max\_capitalization\_alterations}

\rightprogram
{08}
{-8.5}
{prog08}
{\faIcon{minus-circle}}
{Character Omission}
{Randomly removes characters from text.}
{max\_omissions}

\leftprogram
{09}
{-10.0}
{prog09}
{\faIcon{arrows-alt-h}}
{Kerning and Spacing Irregularity}
{Introduces uneven spacing between characters.}
{max\_offset, irregularity\_probability}

\rightprogram
{10}
{-11.5}
{prog10}
{\faIcon{image}}
{Resolution Drop}
{Simulates low-resolution rendering artifacts.}
{scale\_factor\_range}

\leftprogram
{11}
{-13.00}
{prog11}
{\faIcon{random}}
{Random Character Sequencing}
{Randomly shuffles characters to form gibberish.}
{enabled}

\rightprogram
{12}
{-14.5}
{prog12}
{\faIcon{compress-alt}}
{Scaling Distortion}
{Applies random scaling distortions to text elements.}
{scale\_min, scale\_max}

\leftprogram
{13}
{-16.0}
{prog13}
{\faIcon{language}}
{Multilingual Confusion}
{Replaces characters with symbols from other writing systems.}
{scripts, probability}

\rightprogram
{14}
{-17.50}
{prog14}
{\faIcon{plus-circle}}
{Unintended Glyph Addition}
{Injects unwanted symbols into text.}
{max\_glyphs, glyphs\_list}

\leftprogram
{15}
{-19.0}
{prog15}
{\faIcon{font}}
{Font Style Inconsistency}
{Creates inconsistent font style, size, color, or weight.}
{max\_variations}

\rightprogram
{16}
{-20.50}
{prog16}
{\faIcon{cut}}
{Word Break Errors}
{Improperly splits words into fragments.}
{break\_probability, max\_fragments}

\leftprogram
{17}
{-22.0}
{prog17}
{\faIcon{exchange-alt}}
{Text Content Mismatch}
{Introduces character substitution, omission, or swapping.}
{None}

\end{tikzpicture}
}

\caption{
Visual programs used for generating controlled visual text rendering failures on the SDXL-Base-1.0 model.
For each visual program, we report its resulting effect and key parameters.
}
\label{fig:text_failures}

\end{figure*}

%% file: appendix_sec/visual_transformation_programs_text.tex

\begin{figure*} \centering \begin{minipage}{\linewidth}  \begin{lstlisting}[linewidth=\linewidth]
def readability_deviation_in_small_text(example, transformation_parameters={"blur_intensity": 0.5, "pixelation_factor": 2, "contrast_reduction": 0.3, "spacing_reduction": 0.2}):
    
    """ Simulates readability deviation in small text."""
    # Create a copy to avoid modifying the original example
    new_example = copy.deepcopy(example)
    
    # Process all text elements
    for i, element_type in enumerate(new_example["type"]):
        if element_type == 1:

            # Reduce the effective font size to simulate pixelation
            original_font_size = new_example["font_size"][i]
            pixelated_font_size = max(1, original_font_size // transformation_parameters["pixelation_factor"])
            new_example["font_size"][i] = pixelated_font_size
            
            # Reduce text contrast by darkening/lightening RGB values
            text_color = new_example["text_color"][i]
            for j, color_value in enumerate(text_color):
                rgba_vals = list(map(float, color_value.lstrip("rgba(").rstrip(")").split(",")))
                rgba_vals[:3] = [val * (1 - transformation_parameters["contrast_reduction"]) for val in rgba_vals[:3]]
                text_color[j] = f"rgba({rgba_vals[0]}, {rgba_vals[1]}, {rgba_vals[2]}, {rgba_vals[3]})"
            
            new_example["text_color"][i] = text_color
            
            # Compress letter spacing to reduce readability
            original_spacing = new_example["letter_spacing"][i]
            reduced_spacing = original_spacing * (1 - transformation_parameters["spacing_reduction"])
            new_example["letter_spacing"][i] = reduced_spacing

    return new_example
\end{lstlisting}
\caption{Readability Deviation in Small Text Transformation}
\label{fig:text_program_eg1}
\end{minipage} \end{figure*}

\begin{figure*} \centering \begin{minipage}{\linewidth}  \begin{lstlisting}[linewidth=\linewidth]
def kerning_and_spacing_irregularity(example, transformation_parameters=None):
    """ Introduces uneven spacing between characters or words."""
    # Create a copy to preserve the original example
    new_example = copy.deepcopy(example)

    # Use default transformation parameters if none are provided
    transformation_parameters = transformation_parameters or {"max_offset": 5.0, "irregularity_probability": 0.5}

    # Iterate through all elements
    for i in range(new_example["length"]):
        if new_example["type"][i] == 1:

            # Determine the number of characters in the text
            text_length = len(new_example["text"][i])
            
            # Randomly perturb letter spacing for individual characters
            letter_spacing_values = [
                original_spacing + random.uniform(-transformation_parameters["max_offset"], transformation_parameters["max_offset"])
                if random.random() < transformation_parameters["irregularity_probability"] else original_spacing
                for original_spacing in [new_example["letter_spacing"][i]] * text_length
            ]

            # Store the average spacing value
            new_example["letter_spacing"][i] = sum(letter_spacing_values) / len(letter_spacing_values)

    return new_example
\end{lstlisting}
\caption{Kerning and Spacing Irregularity Transformation}
\label{fig:text_program_eg2}
\end{minipage} \end{figure*}

%% file: appendix_sec/visual_transformation_programs_compo.tex
\begin{figure*}[!htb]
\centering
\begin{minipage}{\textwidth}
\begin{lstlisting}[linewidth=\linewidth]
def missing_required_object(self, index: int = None, remove_random: bool = True):
        """ Removes an object layer to simulate the failure mode of a missing required object. """
        # Collect all valid instance layers
        valid_layers = [layer for layer in self.dataset.layers if layer["type"] == "instance" and layer["enabled"]]

        # Handle edge case: No valid layers to disable
        if not valid_layers:
            return  # No operation if no valid layers to remove

        if remove_random:
            # Randomly select a valid layer to disable
            layer_to_remove = random.choice(valid_layers)
        else:
            # Validate index and retrieve the specified layer
            if not (0 <= index < len(self.dataset.layers)):
                return  # Invalid index
            layer_to_remove = self.dataset.get_layer(index)
            if not layer_to_remove or layer_to_remove["type"] == "background" or not layer_to_remove["enabled"]:
                return  # Invalid layer for removal

        # Disable the selected layer
        layer_to_remove["enabled"] = False

\end{lstlisting}
\caption{Missing Required Object Transformation}
\label{fig:compo_program_eg1}
\end{minipage}
\end{figure*}

\begin{figure*}[!htb]
\centering
\begin{minipage}{\textwidth}
\begin{lstlisting}[linewidth=\linewidth]
def incorrect_object_count(self, index: int, extra_count: int = 1, replace_original: bool = False):
        """ Failure mode where additional instances of an object are added, resulting in an incorrect object count.
        """
        target_layer = self.dataset.layers[index]

        # Check for critical fields and handle None values
        inst = target_layer['instances'][0]
        if inst.get('image') is None or inst.get('bbox') is None:
            return

        # Hide the original layer if specified
        if replace_original:
            target_layer['enabled'] = False

        # Get object's bounding box dimensions for dynamic randomization
        x1, y1, x2, y2 = inst['bbox']
        bbox_width = x2 - x1
        bbox_height = y2 - y1

        for _ in range(extra_count):
            new_layer = copy.deepcopy(target_layer)
            new_layer['index'] = len(self.dataset.layers)

            # Randomize position based on bbox size
            inst_new = new_layer['instances'][0]
            inst_new['position'] = (inst_new['position'][0] + random.randint(-bbox_width // 2, bbox_width // 2),
                inst_new['position'][1] + random.randint(-bbox_height // 2, bbox_height // 2))

            inst_new['rotation'] = random.uniform(-15, 15)
            inst_new['scale'] = inst_new['scale'] * random.uniform(0.8, 1.2)
            inst_new['flip_horizontal'] = random.choice([True, False])
            inst_new['flip_vertical'] = random.choice([True, False])
            inst_new['brightness_adjust'] = random.uniform(-0.2, 0.2)
            inst_new['saturation_boost'] = random.uniform(-0.2, 0.2)

            # Append the new layer to the dataset
            self.dataset.layers.append(new_layer)

\end{lstlisting}
\caption{Incorrect Object Count Transformation}
\label{fig:compo_program_eg2}
\end{minipage}
\end{figure*}

%% file: appendix_sec/teaser_more.tex
\newcommand{\prefboxappendix}[6]{%
\begin{tikzpicture}

\node[
    draw=black!45,
    dash pattern=on 1.5pt off 2pt,
    fill=teasercream,
    line width=0.7pt,
    inner xsep=3.8pt, inner ysep=7pt
] (box) {%
\begin{minipage}[c][#1][c]{0.94\textwidth}
\centering
\vfill

\textit{\textbf{{
\fontsize{6.8}{1}\selectfont
\color{black!90}
#2
}}}

\vspace{3pt}

\begin{tabular}{@{}cc@{}}
\stickerimage{0.45\textwidth}{#3}{WIN}{green!60!black} &
\stickerimage{0.45\textwidth}{#4}{LOSE}{red!75!black}
\end{tabular}

\vfill
\end{minipage}
};

\draw[
    #6,
    line width=2.5pt
]
(box.south west) -- (box.north west);

\draw[
    #6,
    line width=2.5pt
]
(box.south east) -- (box.north east);

\end{tikzpicture}%
}

\begin{figure*}[!htb]
\centering
\resizebox{\textwidth}{!}{%
\begin{minipage}{\textwidth}
\begin{subfigure}[!htb]{0.48\textwidth}
\centering
\scriptsize

\prefboxappendix{0.15\textheight}
{A giraffe stands tall under a tree, reaching for leaves, with another giraffe resting in the background, surrounded by dense green foliage and fallen branches.}
{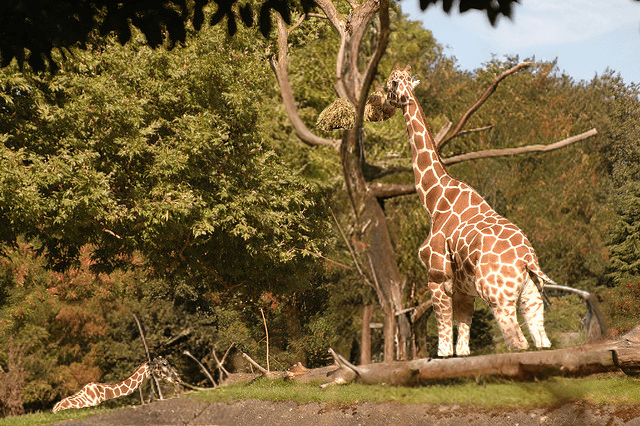}
{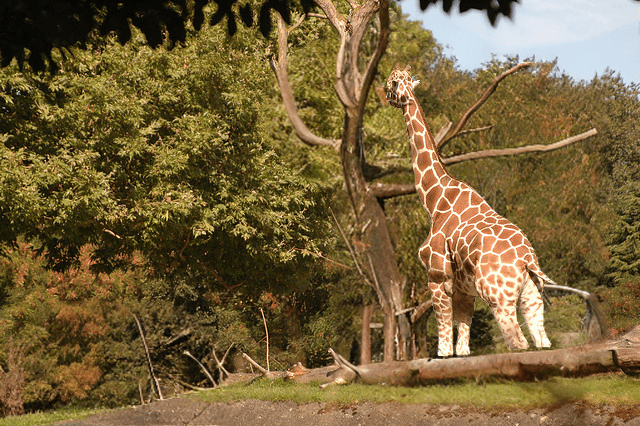}
{1}
{teaserblue}

\vspace{5pt}

\prefboxappendix{0.24\textheight}
{A man in a cap rides a vintage motorcycle along a dirt path through trees, with a numbered sign reading '24' visible to the right, and the motorcycle's front fender and handlebars clearly defined.}
{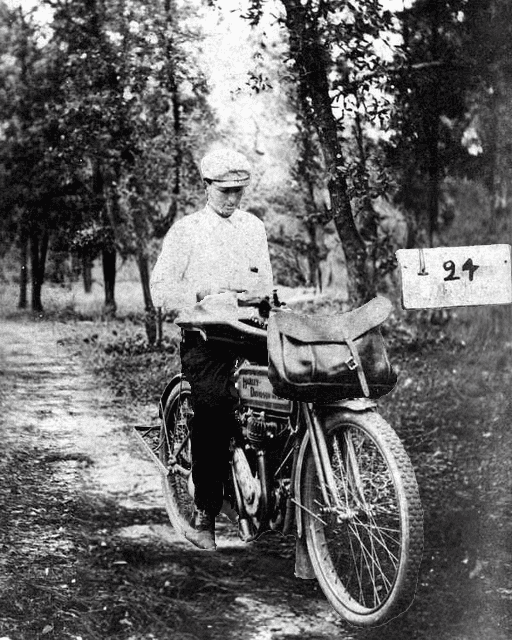}
{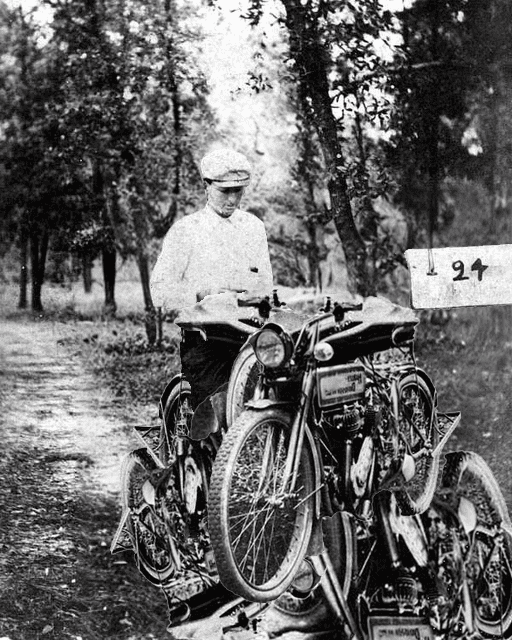}
{2}
{teaserblue}

\vspace{5pt}

\prefboxappendix{0.20\textheight}
{A bighorn sheep with large, curved horns grazes behind a wire fence in a grassy field, viewed through the fence wires with natural sunlight.}
{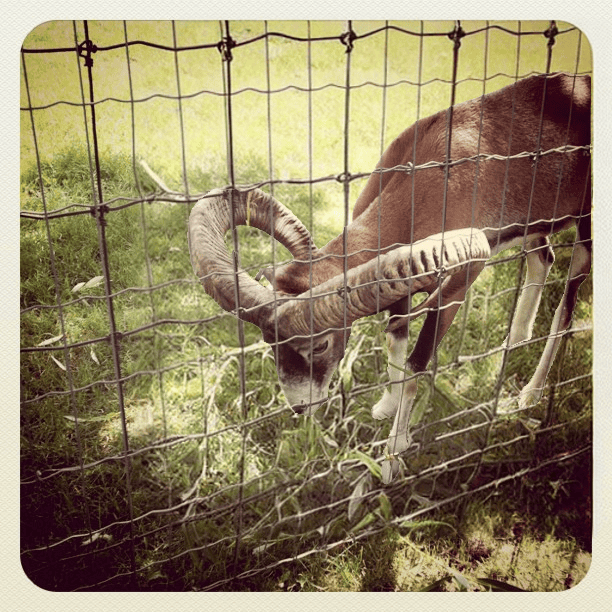}
{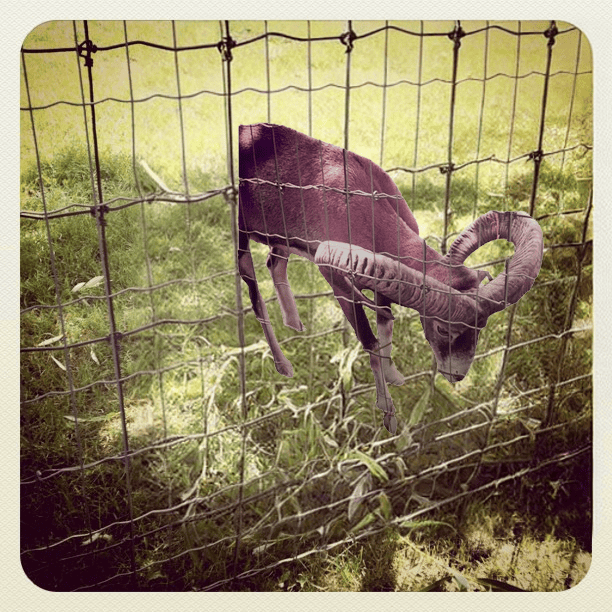}
{3}
{teaserblue}

\vspace{5pt}

\prefboxappendix{0.15\textheight}
{two black parking meters on pole, clear street background, no clouds or water.}
{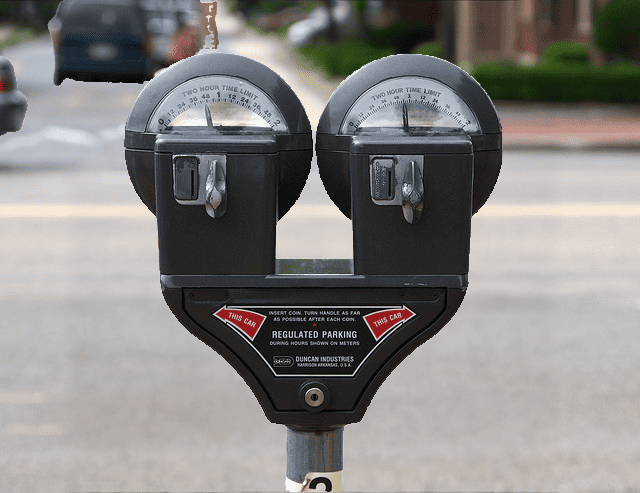}
{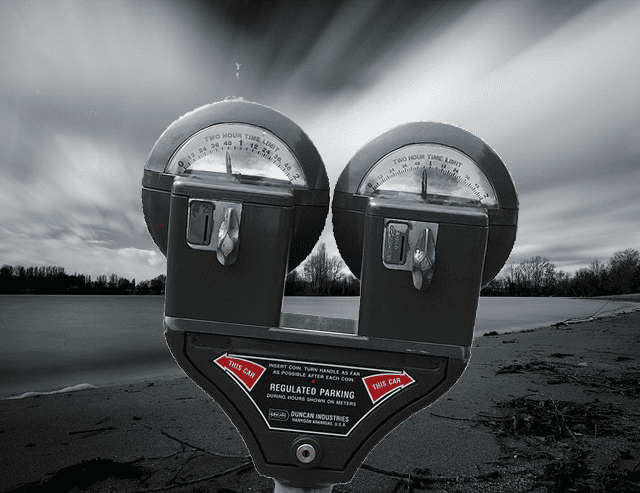}
{4}
{teaserblue}

\caption{\textbf{Image composition}}
\end{subfigure}
\hfill%
\begin{subfigure}[!htb]{0.48\linewidth}
\centering
\scriptsize

\prefboxappendix{0.15\textheight}
{Generate an image with a ballet studio background and text ``35\% DISCOUNT'' written on it.}
{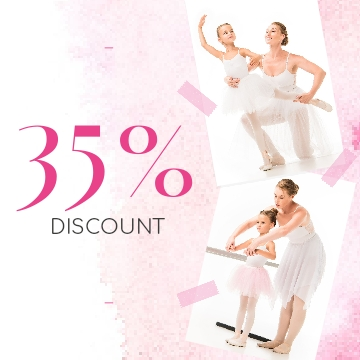}
{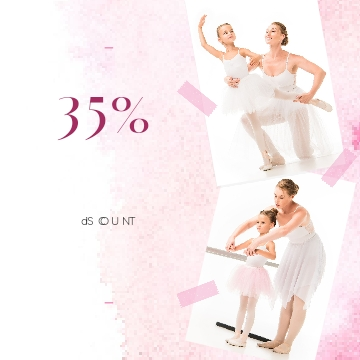}
{1}
{teaserviolet}

\vspace{5pt}

\prefboxappendix{0.24\textheight}
{Generate an image of a young girl without makeup, with ``Vernal Skin Care'' and ``6 PM'' written vertically.}
{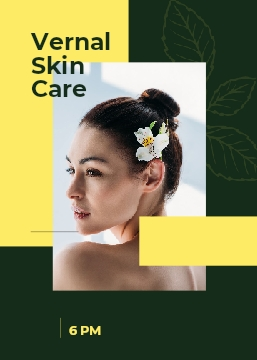}
{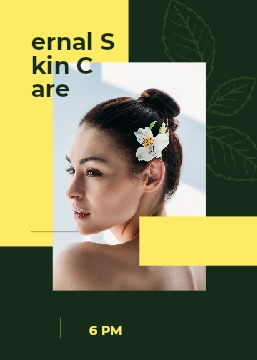}
{2}
{teaserviolet}

\vspace{5pt}

\prefboxappendix{0.20\textheight}
{Generate an image with background as dark gradient, text ``Klioz Plugins needs your help! Upvote us on Product Hunt!'' written on it.}
{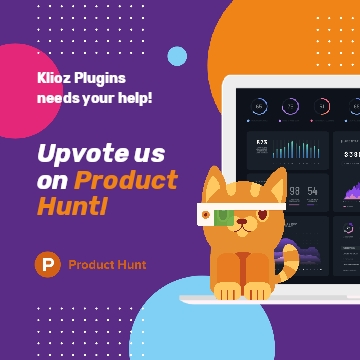}
{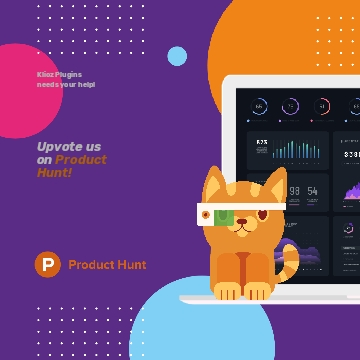}
{3}
{teaserviolet}

\vspace{5pt}

\prefboxappendix{0.15\textheight}
{Generate an image with background as festive red and text ``Happy New Year'' then ``the year of the dog'' written on it.}
{Images/pos_neg/img_win_1000.png}
{Images/pos_neg/img_lose_1000.png}
{4}
{teaserviolet}

\caption{\textbf{Visual text rendering}}
\end{subfigure}%
\end{minipage}
}
\caption{\textbf{Examples of F-GPS-generated preference pairs.}
\textbf{Left:} Image composition. \textbf{Right:} Visual text rendering.
For each prompt, the winning image (\winteaserbadge{}) satisfies the desired
semantics, while the losing image (\losebadge{}) is constructed by applying a
randomly sampled composition of parameterized failure programs that introduce
targeted visual deviations.}
\label{fig:fgps_generated_negative_samples}

\end{figure*}

%% file: appendix_sec/model_generated_compo.tex
\DeclareRobustCommand{\winbadge}{%
\tikz[baseline=(b.base)]{
\node[
    fill=teaserblue!70!black,
    text=white,
    font=\bfseries\tiny,
    rounded corners=2pt,
    inner xsep=4pt,
    inner ysep=2pt
] (b) {WIN};
}}

\DeclareRobustCommand{\fgpsbadge}{%
\tikz[baseline=(b.base)]{
\node[
    fill=green!55!black,
    text=white,
    font=\bfseries\tiny,
    rounded corners=2pt,
    inner xsep=4pt,
    inner ysep=2pt
] (b) {F-GPS};
}}

\DeclareRobustCommand{\mgbadge}{%
\tikz[baseline=(b.base)]{
\node[
    fill=purple!70!black,
    text=white,
    font=\bfseries\tiny,
    rounded corners=2pt,
    inner xsep=4pt,
    inner ysep=2pt
] (b) {MG};
}}

\definecolor{teasercream}{RGB}{252,248,240}
\definecolor{teaserteaserblue}{RGB}{74,124,189}
\definecolor{teaserviolet}{RGB}{130,92,170}

\newcommand{\triplelabelimage}[4]{%
\begin{tikzpicture}
\node[
    inner sep=0pt,
    draw=#4!80!black,
    line width=2pt,
    solid
] (img) {\includegraphics[width=#1]{#2}};
\node[
    anchor=north west,
    xshift=-1pt,
    yshift=2.5pt,
    fill=#4,
    text=white,
    font=\bfseries\tiny,
    rounded corners=2pt,
    inner xsep=4pt,
    inner ysep=2pt
] at (img.north west) {#3};
\end{tikzpicture}%
}

\newcommand{\sdxltriplebox}[9]{%
\begin{tikzpicture}
\node[
    draw=black!45,
    dash pattern=on 1.5pt off 2pt,
    fill=teasercream,
    line width=0.7pt,
    inner sep=6pt
] (box) {%
\begin{minipage}[c][#1][c]{0.45\linewidth}
\centering
\vfill

\textbf{\textit{#2}}

\vspace{4pt}

\begin{tabular}{@{}ccc@{}}
\triplelabelimage{0.27\linewidth}{#3}{#4}{teaserblue!70!black} &
\triplelabelimage{0.27\linewidth}{#5}{#6}{green!55!black} &
\triplelabelimage{0.27\linewidth}{#7}{#8}{purple!70!black}
\end{tabular}

\vfill
\end{minipage}
};

\draw[
    #9,
    line width=2.5pt
]
(box.north west) -- (box.north east);

\draw[
    #9,
    line width=2.5pt
]
(box.south west) -- (box.south east);

\end{tikzpicture}%
}

\begin{figure*}[!htb]
\centering
\scriptsize

\sdxltriplebox{0.14\textheight}
{A flock of sheep walking along a grassy hillside with trees and a winding river in the background, clear and accurate details.}
{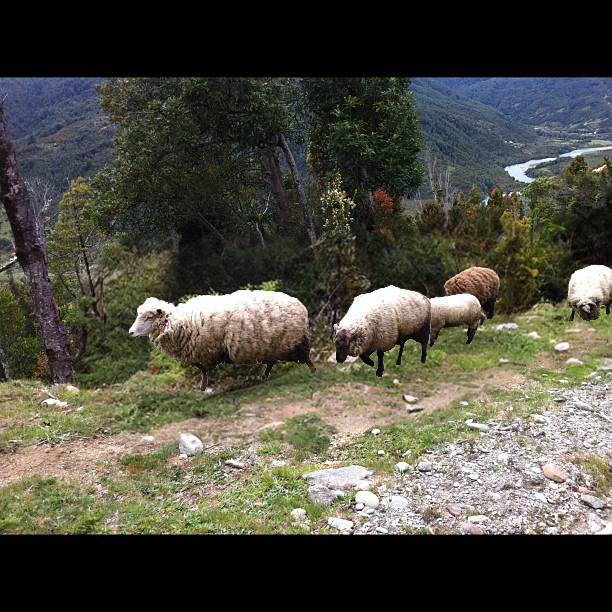}
{WIN}
{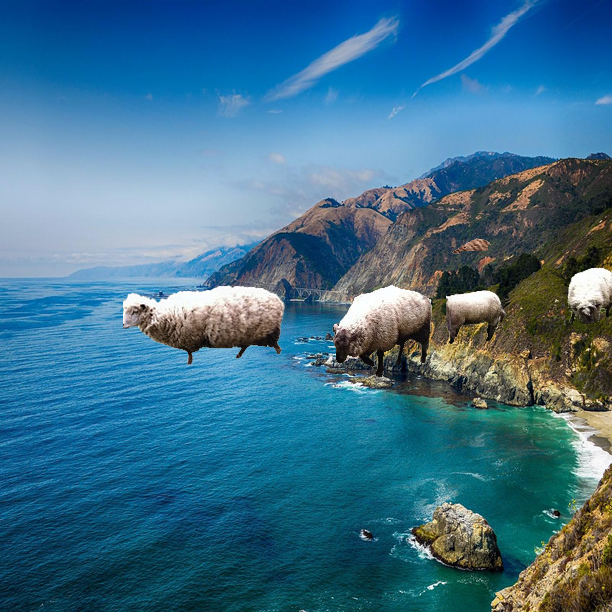}
{F-GPS}
{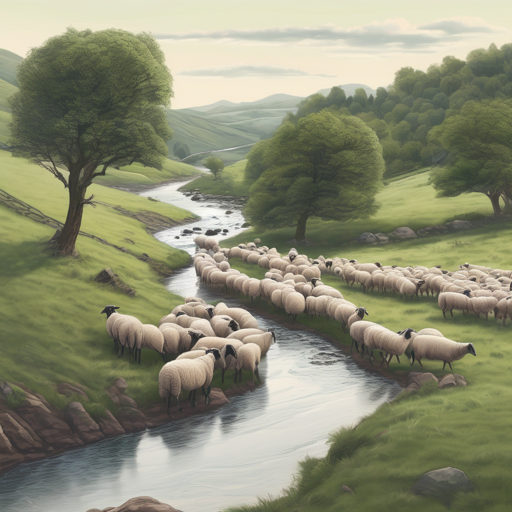}
{MG}
{teaserblue}
\hfill
\sdxltriplebox{0.14\textheight}
{A vintage clock tower with two visible clock faces, one showing Roman numerals and accurate hands, the other blurred, set against a clear teaserblue sky, detailed brickwork.}
{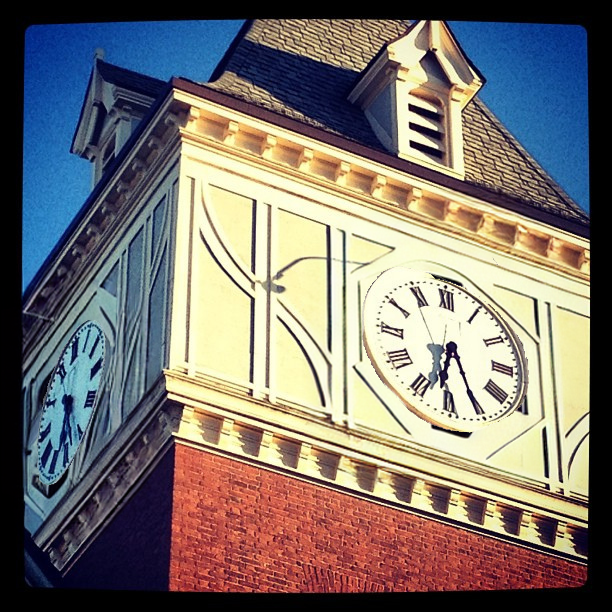}
{WIN}
{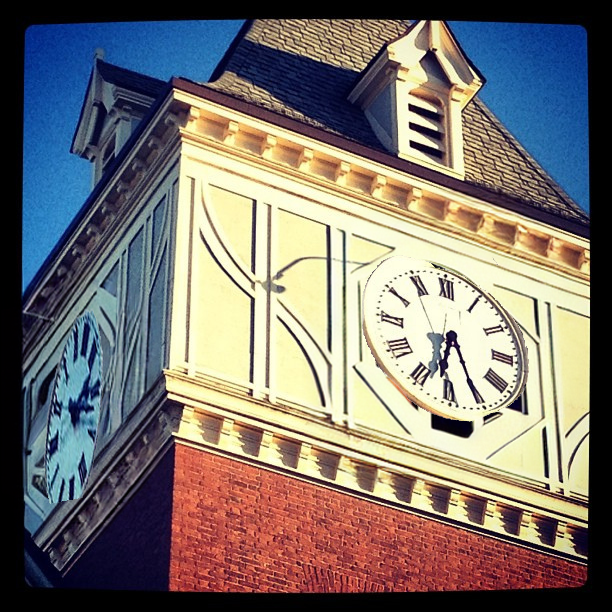}
{F-GPS}
{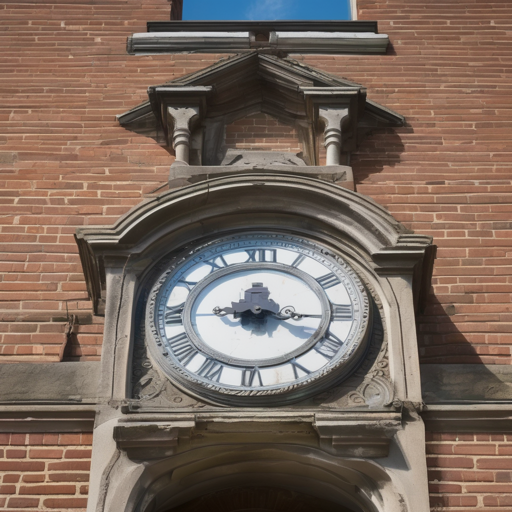}
{MG}
{teaserblue}

\vspace{2em}

\sdxltriplebox{0.13\textheight}
{Man in striped sweater and cap stands beside skateboard, shadow cast on brick wall, black and white, low angle shot.}
{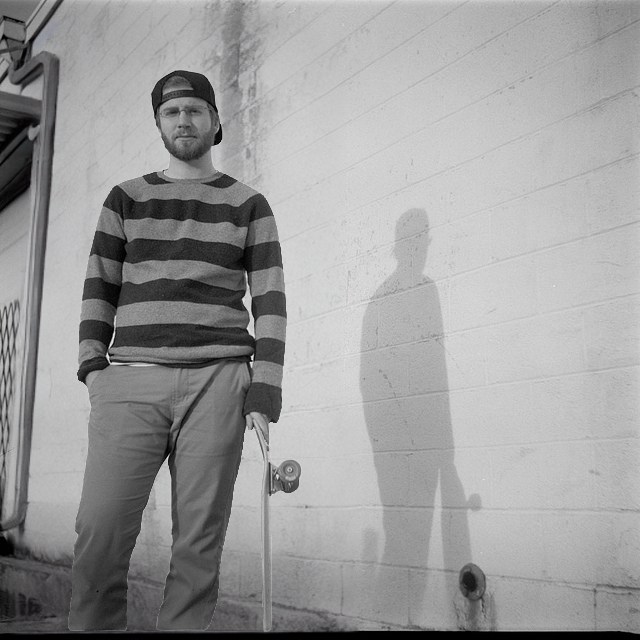}
{WIN}
{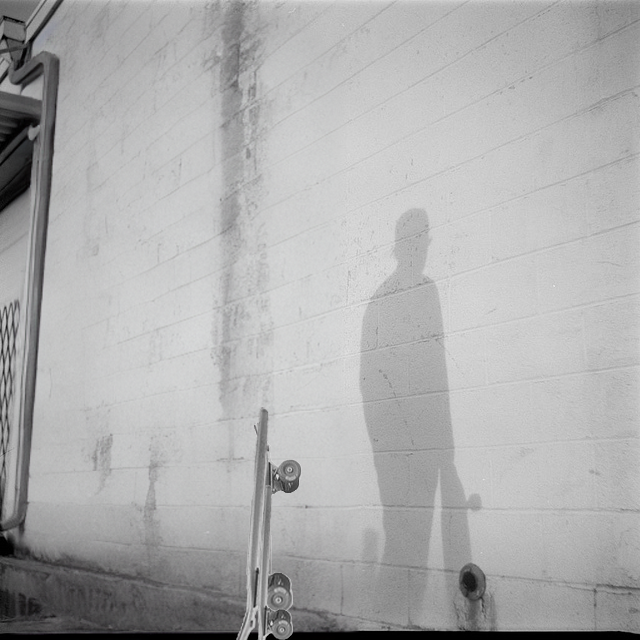}
{F-GPS}
{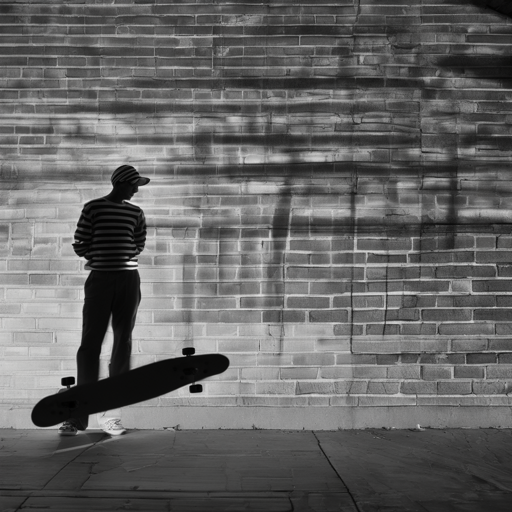}
{MG}
{teaserblue}
\hfill
\sdxltriplebox{0.13\textheight}
{Seagulls flying over sandy beach with ocean waves, clear teaserblue sky, no mountains or snow-capped peaks.}
{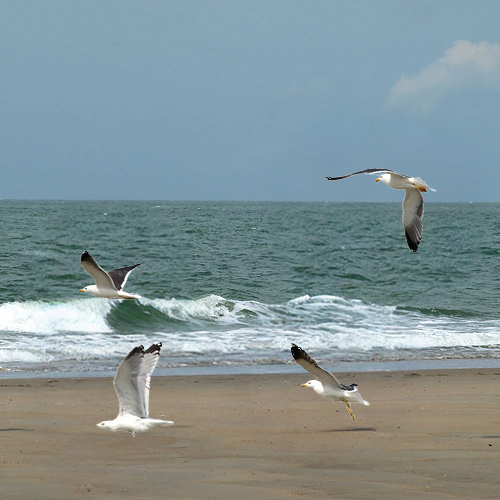}
{WIN}
{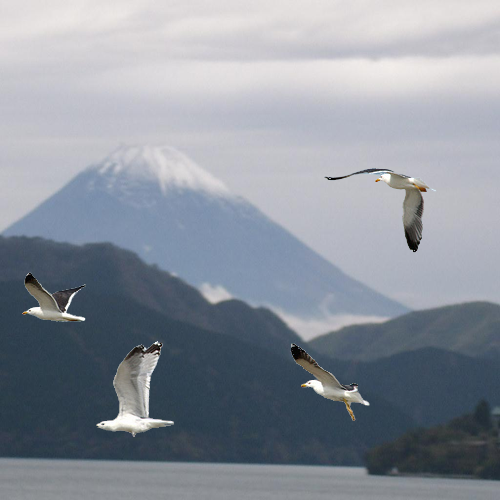}
{F-GPS}
{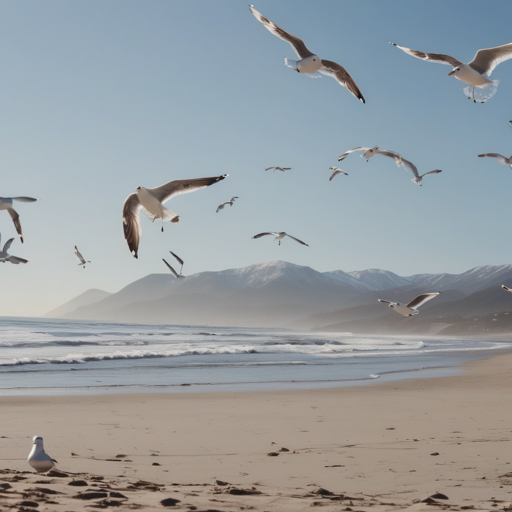}
{MG}
{teaserblue}

\caption{\textbf{Comparison of F-GPS and model-generated samples for image composition.}
For each prompt, we show the reference winning image (\winbadge{}), the F-GPS
losing image (\fgpsbadge{}) constructed using a randomly sampled composition of
parameterized failure programs, and a sample generated directly by the target
model (\mgbadge{}).}
\label{fig:model_generated_examples_compo}

\end{figure*}

\begin{figure*}[!htb]
\centering
\scriptsize

\sdxltriplebox{0.15\textheight}
{Generate an image with a cafe setting; text '\$3 Cup of coffee \& dessert' written on it.}
{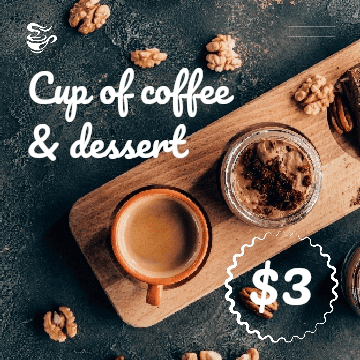}
{WIN}
{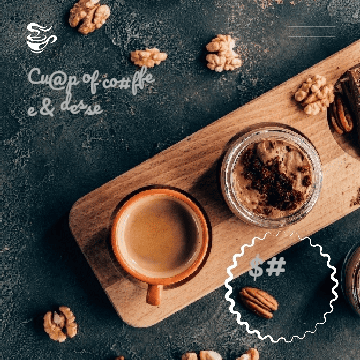}
{F-GPS}
{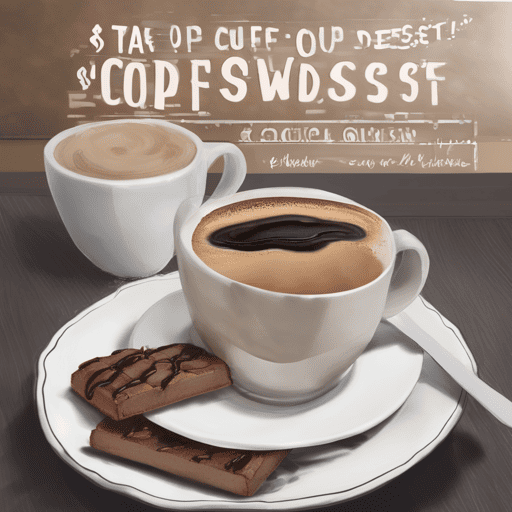}
{MG}
{teaserviolet}
\hfill
\sdxltriplebox{0.15\textheight}
{Generate an image with background as pizza slice and text 'Tag 3 friends Giveaway' written on it.}
{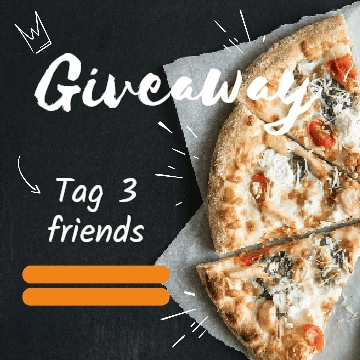}
{WIN}
{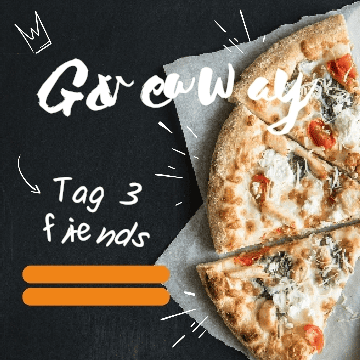}
{F-GPS}
{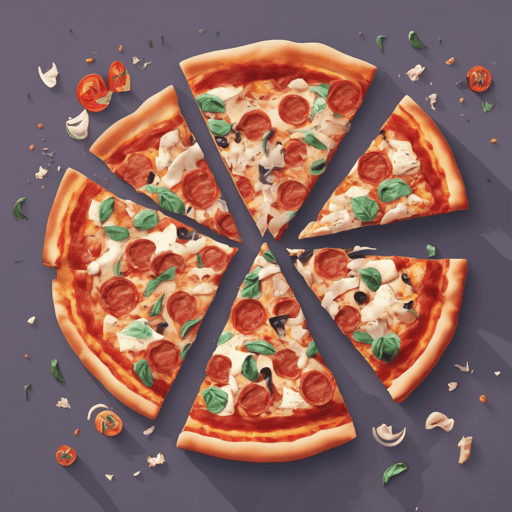}
{MG}
{teaserviolet}

\vspace{2em}

\sdxltriplebox{0.15\textheight}
{Generate an image with Paris Apartments background and text 'WITH STUNNING EIFFEL TOWER VIEWS' written on it.}
{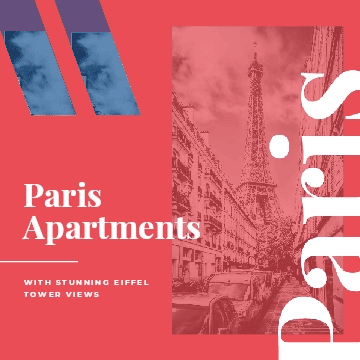}
{WIN}
{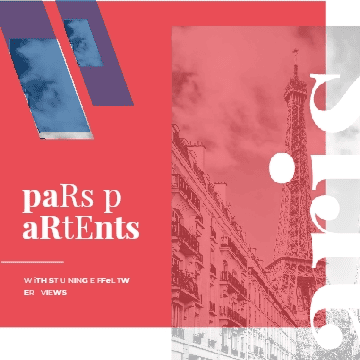}
{F-GPS}
{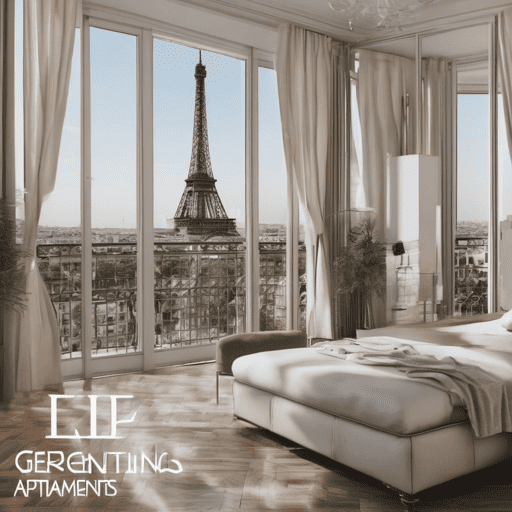}
{MG}
{teaserviolet}
\hfill
\sdxltriplebox{0.15\textheight}
{Generate an image with stylish male accessories background and text '30\% off Father’s Day' written on it.}
{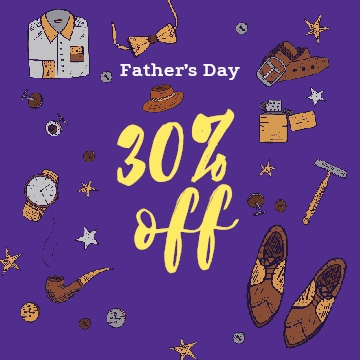}
{WIN}
{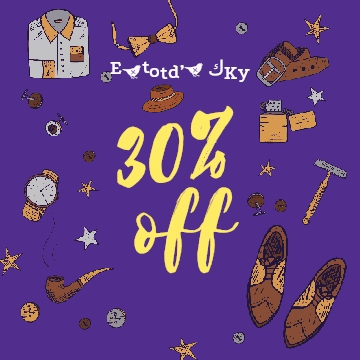}
{F-GPS}
{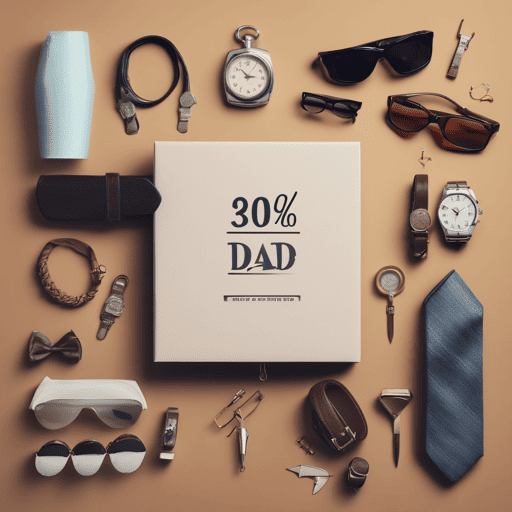}
{MG}
{teaserviolet}

\caption{\textbf{Comparison of F-GPS and model-generated samples for visual text rendering.}
For each prompt, we show the reference winning image (\winbadge{}), the F-GPS
losing image (\fgpsbadge{}) constructed using a randomly sampled composition of
parameterized failure programs, and a sample generated directly by the target
model (\mgbadge{}).}
\label{fig:model_generated_examples_text}

\end{figure*}

%% file: appendix_sec/appedix_experiment.tex
\clearpage
\typeout{FGPS-GH-CHECK: intextsep=\the\intextsep}
\section{Experimental Details}

\subsection{Selection of the number of applied failure programs ($r$).}
\label{app:program_count_selection}
We select the number of failure programs applied to each preferred image
based on manual inspection and image-similarity analysis. Using 100 images
per task, we evaluate CLIP and DINOv2 similarity between preferred and
perturbed images while varying $r$, sampling distinct programs without
replacement from the full library of 17 programs. As shown in
Figure~\ref{fig:r_similarity_ablation}, similarity generally decreases
as more programs are applied. Applying too few programs may produce
subtle failures, whereas applying too many can excessively alter the
original image. We therefore uniformly sample
$r\in\{3,\ldots,11\}$ during preference-pair construction to balance
failure induction and preservation of the preferred image's content.

\input{Figures/analyzing_r}

\noindent\textbf{Downstream effect of larger program counts.}
We keep the library fixed at $L=17$ and train SDXL-Base-1.0 using Diffusion-DPO for image composition with $r$ fixed at 13, 15, or 17 programs per negative (Table~\ref{tab:large_r_composition}). The standard F-GPS sampling strategy outperforms all three fixed settings on both benchmarks with both evaluators. Together with the decrease in image similarity in Figure~\ref{fig:r_similarity_ablation}, these results support limiting the number of edits per negative.

\begin{table}[!htb]
\centering
\caption{Effect of the number of failure programs per negative on image composition with SDXL-Base-1.0 trained using Diffusion-DPO. Scores are percentages.}
\label{tab:large_r_composition}
\small
\setlength{\tabcolsep}{4pt}
\begin{tabular}{@{}lcccc@{}}
\toprule
& \multicolumn{2}{c}{TIFA} & \multicolumn{2}{c}{T2I-CompBench++ (Avg.)} \\
\cmidrule(lr){2-3}\cmidrule(lr){4-5}
Programs per negative & BLIP-Large & GIT-Large & BLIP-Large & GIT-Large \\
\midrule
$r=13$ & 78.31 & 75.38 & 73.67 & 75.87 \\
$r=15$ & 75.96 & 74.20 & 73.56 & 74.51 \\
$r=17$ (full library) & 77.38 & 74.93 & 76.35 & 76.38 \\
\midrule
F-GPS ($r\in\{3,\ldots,11\}$) & 92.3 & 90.8 & 81.55 & 79.3 \\
\bottomrule
\end{tabular}
\end{table}

\section{Experimental Setup}
\label{sec:exp_setup}
\subsection{Training Hyperparameters}
\label{app:training_hyperparameters}
We fine-tune SD v1.5 (Table~\ref{tab:hyper_sd15}) and SDXL-Base-1.0 (Table~\ref{tab:hyper_sdxl}) at $512 \times 512$ resolution using rank-128 LoRA adapters and 8-bit Adam. For both models, we use a batch size of 16, accumulate gradients over two steps, and keep the learning rate fixed at $5\times10^{-5}$ without warmup.

\begin{table*}[!htb]
\centering
\begin{minipage}[t]{0.48\textwidth}
\centering
\renewcommand{\arraystretch}{1.15}

\resizebox{\linewidth}{!}{%
\begin{tabular}{ll}
\toprule
\textbf{Hyperparameter} & \textbf{Value} \\
\midrule
Base model & Stable Diffusion v1.5 \\
Image resolution & $512 \times 512$ \\
Batch size & 16 \\
Gradient accumulation steps & 2 \\
Gradient checkpointing & Enabled \\
Optimizer & 8-bit Adam \\
LoRA rank & 128 \\
Learning rate & $5\times10^{-5}$ \\
Learning rate scheduler & Constant \\
Warmup steps & 0 \\
Training steps & 1000 \\
Checkpoint interval & Every 50 steps \\
$\eta_{\text{DPO}}$ & 0.001 \\
DMPO $\alpha$ & 0.01 \\
Random seed & 0 \\
\bottomrule
\end{tabular}%
}

\caption{Training hyperparameters for SD v1.5.}
\label{tab:hyper_sd15}
\end{minipage}
\hfill
\begin{minipage}[t]{0.48\textwidth}
\centering
\renewcommand{\arraystretch}{1.15}

\resizebox{\linewidth}{!}{%
\begin{tabular}{ll}
\toprule
\textbf{Hyperparameter} & \textbf{Value} \\
\midrule
Base model & Stable Diffusion XL Base 1.0 \\
VAE & madebyollin/sdxl-vae-fp16-fix \\
Mixed precision & FP16 \\
Image resolution & $512 \times 512$ \\
Batch size & 16 \\
Gradient accumulation steps & 2 \\
Gradient checkpointing & Enabled \\
Optimizer & 8-bit Adam \\
LoRA rank & 128 \\
Learning rate & $5\times10^{-5}$ \\
Learning rate scheduler & Constant \\
Warmup steps & 0 \\
Training steps & 500 \\
Checkpoint interval & Every 50 steps \\
$\eta_{\text{DPO}}$ & 0.001 \\
DMPO $\alpha$ & 0.01 \\
Random seed & 0 \\
\bottomrule
\end{tabular}%
}

\caption{Training hyperparameters for SDXL-Base.}
\label{tab:hyper_sdxl}
\end{minipage}

\end{table*}

\subsection{Hardware and Execution Environment}

Model training and instruction-guided editing
using \texttt{FLUX.2-klein-4B} were performed on Linux-based
Vast.ai instances equipped with NVIDIA RTX 5090 GPUs
(32\,GB VRAM) or an NVIDIA RTX PRO 4500 Blackwell GPU
(32\,GB VRAM). Each training run used a single GPU.
Executable visual-program generation was performed locally
on a Windows system with 64\,GB RAM and 16 logical CPU cores,
using four worker processes per dataset.

\subsection{Evaluation Metrics}
\label{sec:eval_metrics}
Table~\ref{tab:evaluation_metrics} summarizes the evaluation metrics
used in our experiments, along with their descriptions.

\begin{table}[!htb]
\centering
\renewcommand{\arraystretch}{1.2}
\setlength{\tabcolsep}{4pt}

\resizebox{0.85\textwidth}{!}{%
\begin{tabular}{p{2.2cm}p{8.5cm}c}
\toprule
\textbf{Metric} & \textbf{Description} & \textbf{Desired} \\
\midrule

\textbf{EM} &
Exact Match. Measures the percentage of predictions whose recognized text exactly matches the ground-truth text. &
$\uparrow$ \\

\textbf{NEM} &
Normalized Exact Match. Computes exact match after text normalization, making the metric less sensitive to formatting variations. &
$\uparrow$ \\

\textbf{PSS} &
Partial String Similarity. Measures character-level
similarity between the predicted and ground-truth text,
providing partial credit for near-correct predictions. &
$\uparrow$ \\

\textbf{WP} &
Word Precision. Measures the proportion of predicted words that correctly match the ground-truth words. &
$\uparrow$ \\

\textbf{WR} &
Word Recall. Measures the proportion of ground-truth words successfully recovered in the prediction. &
$\uparrow$ \\

\textbf{WF1} &
Word-level F1 Score. Harmonic mean of Word Precision and Word Recall, providing a balanced measure of word-level recognition performance. &
$\uparrow$ \\

\textbf{TIFA} &
Text-to-Image Faithfulness Assessment. A VQA-based metric that evaluates whether the generated image faithfully satisfies the semantics specified by the text prompt. &
$\uparrow$ \\

\textbf{Aesthetic Score} &
Measures the visual appeal and overall aesthetic quality of generated images using a learned aesthetic predictor. &
$\uparrow$ \\

\textbf{ImageReward} &
A learned reward model that estimates human preference by measuring the alignment between a generated image and its corresponding text prompt. &
$\uparrow$ \\

\bottomrule
\end{tabular}
}

\caption{Evaluation metrics used in the evaluation.}
\label{tab:evaluation_metrics}
\end{table}

%% file: Figures/analyzing_r.tex
\begin{figure*}[!htb]
    \centering
    \includegraphics[width=\textwidth]{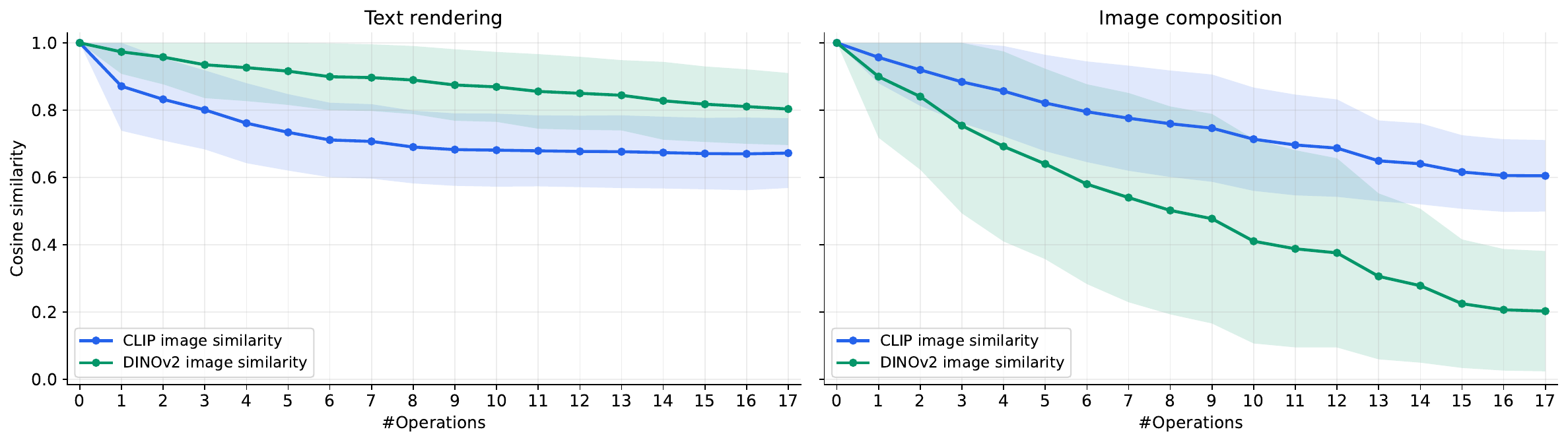}
    \caption{\textbf{Effect of the number of composed failure programs ($r$).}
    CLIP and DINOv2 cosine similarities between preferred images and their corresponding rejected images.}
    \label{fig:r_similarity_ablation}
\end{figure*}

%% file: appendix_sec/appendix_results.tex
\clearpage

\section{Additional Results and Ablations}
\label{sec:additional_results}

\subsection{Additional Evaluation with GIT-Large}
\label{app:additional_git_eval}
\input{Figures/vlmjudge_borda}

For SD v1.5 and SDXL-Base-1.0, we provide additional image-composition
evaluation using \texttt{git-large} as the VQA evaluator. Tables~\ref{tab:git_sd15}
and~\ref{tab:git_sdxl} report the corresponding results across preference
objectives and rejected-example construction strategies. The
\texttt{git-large} results show a similar trend to the \texttt{blip-large}-based
evaluation reported in the main paper, with F-GPS generally providing stronger
alignment than MG and MG+RS across both backbones. We also report normalized
Borda scores for the VLM-as-a-Judge evaluation in
Figure~\ref{fig:vlm_preference_borda}, complementing the Top-1 win rates
reported in the main paper. The Borda results exhibit a similar overall trend,
with F-GPS receiving stronger preferences across the evaluated settings.

\setlength{\intextsep}{\savedintextsep}
\vspace{25pt}
\input{Table/git_sd15}
\input{Table/git_sdxl}

\newpage
\subsection{Additional Experiments on SD3.5-Medium}

\input{Figures/vlmjudge_sd3.5}

We further evaluate F-GPS on SD3.5-Medium for image composition using
Diffusion-DPO. Following the same evaluation protocol, we train with a subset
of 4,500 preference pairs and compare MG, MG+RS, and F-GPS. As shown in
Table~\ref{tab:vlm_sd35_comp}, F-GPS receives substantially stronger
VLM-as-a-Judge preference under both Top-1 win rate and normalized Borda score
on T2I-CompBench++ and TIFA. In contrast, MG yields very weak Top-1 preference,
while random shuffling in MG+RS recovers part of the performance but remains
well below F-GPS. These results further support the importance of constructing
rejected examples with a targeted and controlled preference contrast. We additionally evaluate the resulting models with two VQA evaluators,
\texttt{blip-large} and \texttt{git-large}, reported in
Tables~\ref{tab:blip_sd3} and~\ref{tab:git_sd3}, respectively. These evaluations
provide complementary evidence at the benchmark-metric level and show that the
advantage of F-GPS is not specific to a single VLM-based comparison protocol.

\setlength{\intextsep}{\savedintextsep}

\input{Table/blip_sd3}
\input{Table/git_sd3}

\subsection{Image-Quality Evaluation}
\label{subsec:image_qualtiy}

We assess image quality using Aesthetic Score~\citep{schuhmann2022laion} and
ImageReward~\citep{xu2023imagereward} across image composition and visual text
rendering. Figures~\ref{fig:quality_plot_compo_bar},
\ref{fig:quality_plot_compo_spider}, and
\ref{fig:quality_plot_text} report the corresponding evaluations.
F-GPS generally preserves or improves image quality, whereas MG and MG+RS
often exhibit substantial quality degradation, highlighting the importance
of constructing controlled rejected examples.

\input{Figures/quality_plot_bar}
\input{Figures/quality_plot_spider}
\input{Figures/quality_plot_text}


\subsection{Effect of the Number of Failure Programs}
\label{subsec:appendix_abalation}

We evaluate failure-program libraries of sizes
$L\in\{5,10,17\}$ on SDXL-Base-1.0 for both tasks.
For each library, we uniformly sample
$r\in\{3,\ldots,\min(11,L)\}$ distinct programs
without replacement during rejected-example construction.
For image composition, we average results across
T2I-CompBench++ and TIFA within each VQA evaluator;
for visual text rendering, we average the corresponding
metrics across CVTG and MARIO-Eval.
Figures~\ref{fig:ablation_num_programs_composition}
and~\ref{fig:ablation_num_programs_text} present the results.

\input{Figures/abalation_program_compo}
\input{Figures/abalation_program_text}


\subsection{Ablation of Failure Source and Negative Construction}
\label{app:failure_source_ablation}
We investigate the contributions of failure-source selection and
negative-example construction on SDXL-Base-1.0 using Diffusion-DPO.
We consider three alternative configurations alongside the complete
F-GPS pipeline.

\paragraph{Predefined visual perturbations.}
We construct a baseline using predefined image perturbations
inspired by existing works~\citep{hendrycks2019augmix,bansal2026preference}.
These perturbations are implemented as executable visual programs
and applied to preferred images to construct rejected examples.
Unlike F-GPS, the perturbations are not derived from observed
failures of the target model.

\paragraph{LLM-suggested failure identification.}
We use GPT-6.1 Sol with web-search access to identify common
failure categories in text-to-image generation, separately for
image composition and visual text rendering. The LLM is asked
to suggest potential failure modes using its knowledge and
available research literature, without analyzing outputs from
the target model. This produces inventories of 36 and 41 failure
categories for image composition and visual text rendering,
respectively. We retain these categories without the
model-specific discovery, atomization, and filtering stages
used by F-GPS.

\paragraph{Instruction-guided negative construction.}
To construct editing-based rejected examples, we sample
$r\in\{3,\ldots,11\}$ distinct failure categories without
replacement from the LLM-suggested inventory. We then use
GPT-6.1 Sol to generate image-editing instructions from the
sampled failures and the corresponding conditioning prompt.
These instructions are provided to \texttt{FLUX.2-klein-4B},
which edits the preferred image to construct the rejected
example. We additionally evaluate instruction-guided editing using
F-GPS-identified failure cues instead of LLM-suggested
categories, allowing us to compare editing-based construction
with the executable visual programs used in the complete
F-GPS pipeline. For both editing configurations, we use
\texttt{FLUX.2-klein-4B} with four inference steps, a
guidance scale of 1.0, and a maximum output dimension of
512 pixels.

\input{Table/abalation_diff_sources_compo}
\input{Table/abalation_diff_source_text}

All configurations use the same preferred images and
conditioning prompts within each task. We train each configuration
using 300-step SDXL Diffusion-DPO with identical optimization
settings and evaluation protocols.
As shown in Tables~\ref{tab:composition_ablation}
and~\ref{tab:ablation_text}, alternative failure sources
and editing-based construction generally lead to substantial
performance degradation compared with F-GPS.

\paragraph{Validation of negative-example construction.}
To investigate the performance degradation observed in
Tables~\ref{tab:composition_ablation} and~\ref{tab:ablation_text},
we evaluate 500 matched preferred--rejected image pairs per
construction method and task. Each pair is assessed using a
four-criterion visual evaluation rubric: (i) whether all intended
alterations are visibly realized, (ii) whether the rejected image
introduces a clear new prompt violation, (iii) whether unrequested
changes occur, and (iv) whether the rejected image is visually
better than the preferred image, independently of prompt adherence.

The evaluator receives both images, the conditioning prompt,
and the intended alterations, and assigns \emph{Yes},
\emph{No}, or \emph{Unclear} to each criterion, supported by
brief visual evidence. All four criteria are assessed within
a combined per-pair evaluation rather than separate conversational
turns. The evaluation instructions are provided in
Appendix~\ref{app:negative_validation_rubric}.
Table~\ref{tab:negative_validation} reports the results.

As shown in Table~\ref{tab:negative_validation}, intended
failures are fully realized in only 0.4\%/2.6\% of
LLM-suggested edits and 3.6\%/6.2\% of F-GPS-guided
edits, compared with 80.8\%/84.4\% for executable
programs (image composition/visual text rendering).
Executable programs also introduce clearer prompt violations
with substantially fewer unrequested changes.
These findings suggest that the downstream performance
degradation is partly associated with unreliable failure
realization, highlighting the importance of controlled
negative-example construction.

\input{Table/fgps_vs_flux_analysis}


\subsection{Failure-Cue Correspondence for F-GPS Rejected Examples}
\label{sec:fgps_failure_correspondence}

We randomly sample 100 F-GPS-constructed rejected images per task,
using failure programs distilled from SDXL-Base-1.0 for image
composition and visual text rendering. We use the same failure
analyst employed during discovery to recover failure cues from
these images and compare them against the original 17 atomic
visual cues for each task. We categorize the correspondences as \emph{explicit} when a
recovered cue directly captures the same failure,
\emph{implicit} when it captures a broader, narrower, or
semantically related manifestation of the original failure,
and \emph{unmatched} when no meaningful correspondence is
identified.

As shown in Figure~\ref{fig:failure_correspondence},
the recovered cues cover 94.1\% of the original failure cues
for image composition and 100\% for visual text rendering,
considering both explicit and implicit correspondences.
These results suggest that the constructed rejected images
largely preserve the failure patterns identified in the
target-model outputs across both tasks.

\input{Figures/failure_analysis_fgps}


\subsection{Reliability and Fidelity of Executable Failure Programs}
\label{subsec:stat}

\paragraph{Execution reliability.}
We evaluate the execution success and runtime of failure-program
libraries distilled from SDXL-Base-1.0 for image composition and
visual text rendering. Each program is applied to 3,000 samples
from the corresponding task dataset. We record execution success
and runtime for each application and aggregate these measurements
at the program level. Figure~\ref{fig:program_execution_statistics}
reports the corresponding statistics for both tasks.

\input{Figures/program_stat}

\paragraph{Failure-program fidelity.}
We evaluate whether executable visual programs reliably induce
their intended failure cues using the libraries distilled from
SDXL-Base-1.0, each containing 17 programs for image composition
and visual text rendering. We construct 500 program-balanced
preferred--rejected image pairs per task by applying a single
failure program to each preferred image. We use \texttt{GPT-6.1 Sol} with medium reasoning effort to evaluate
each pair, providing the applied failure program, its parameters,
and relevant target information. The evaluator assigns
\emph{Yes}, \emph{No}, or \emph{Unclear} based on whether
the intended failure is visibly realized in the rejected image.
As shown in Figure~\ref{fig:program_fidelity}, 88.0\% of
image-composition and 91.2\% of visual text-rendering
examples receive a \emph{Yes} judgment, demonstrating
high failure-program fidelity on the accepted evaluation examples.


\subsection{Sensitivity to the Choice of MLLM}
\label{app:sens}
We repeat failure discovery using the same seed prompts
and corresponding SDXL-Base-1.0 outputs with five MLLMs:
\texttt{GPT-4o}~\citep{hurst2024gpt},
\texttt{Gemma 4 E4B}~\citep{team2026gemma},
\texttt{Gemini 3.5 Flash-Lite}~\citep{google2026gemini35flashlite},
\texttt{GPT-6.1 Sol}~\citep{openai2026gpt61sol}, and
\texttt{Qwen3-VL-8B-Instruct}~\citep{qwen3technicalreport}.
Figures~\ref{fig:mllm_composition} and~\ref{fig:mllm_text}
compare their discovered failure inventories for image
composition and visual text rendering, respectively.

While the models identify several common failure patterns,
their inventories differ in granularity and specificity.
The number of identified failures ranges from 7--21 for
image composition and 8--21 for visual text rendering.
These differences illustrate that failure discovery is
sensitive to the choice of MLLM, particularly in how
failure patterns are decomposed into distinct visual cues.

\input{Figures/mllm_senstivity}
\clearpage


\subsection{Semantic Similarity Between Failure-Analysis Seeds and Evaluation Benchmark Prompts}

\input{Figures/seed_to_benchmark}

To examine potential semantic overlap between the prompts
used for failure discovery and those in evaluation benchmarks,
we compare their embeddings using
\texttt{all-MiniLM-L6-v2}. Specifically, for each
failure-analysis seed prompt, we compute its maximum cosine
similarity to the evaluation prompts within each benchmark.
We conduct this analysis separately for T2I-CompBench++,
TIFA, CVTG, and MARIO-Eval, using 101 image-composition
and 95 visual text-rendering discovery seeds.

As shown in Figure~\ref{fig:prompt_similarity}, the
nearest-neighbor similarities are predominantly moderate,
with relatively few highly similar matches across the
benchmarks. These observations suggest limited near-duplicate
overlap between the failure-analysis seeds and evaluation
prompts, supporting the applicability of the discovered
failure cues beyond the specific prompts used during discovery.

\subsection{Cross-Backbone Transfer of F-GPS Supervision}

We investigate cross-backbone transfer by training
SD v1.5 using preference pairs constructed with
failure programs distilled from SDXL-Base-1.0.
We evaluate the resulting model on image composition
and visual text rendering using the corresponding
benchmark metrics. Results are reported in
Tables~\ref{tab:cross_backbone_composition}
and~\ref{tab:cross_backbone_text}, respectively.

\input{Table/cross_model_compo}

\input{sec/08_qual}

%% file: Figures/vlmjudge_borda.tex
\setlength{\savedintextsep}{\intextsep}
\setlength{\intextsep}{0pt}

\begin{wrapfigure}[18]{r}{0.55\textwidth}
    \centering
    \includegraphics[
        width=\linewidth
    ]{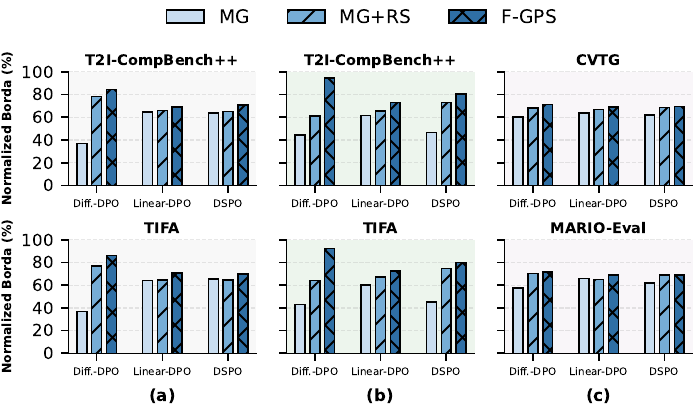}

    \caption{
    \textbf{VLM-as-a-Judge comparison using normalized Borda score.}
    Columns correspond to
    {\setlength{\fboxsep}{0.5pt}\colorbox{shadeA}{\textbf{(a)}}}
    SD v1.5 on image composition,
    {\setlength{\fboxsep}{0.5pt}\colorbox{shadeB}{\textbf{(b)}}}
    SDXL-Base-1.0 on image composition, and
    {\setlength{\fboxsep}{0.5pt}\colorbox{shadeC}{\textbf{(c)}}}
    SDXL-Base-1.0 on visual text rendering.
    }
    \label{fig:vlm_preference_borda}
\end{wrapfigure}

%% file: Table/git_sd15.tex

\begin{table}[!htb]
\centering
\caption{
\textbf{Quantitative comparison for SD v1.5 using \texttt{git-large} as VQA evaluator.}
\textbf{Bold} denotes the best result and \underline{underlining} denotes the
second-best result in each column across all configurations. ``Avg.'' denotes the average over the ten T2I-CompBench++ categories.
}
\setlength{\tabcolsep}{5pt}
\resizebox{0.8\linewidth}{!}{
{\renewcommand{\arraystretch}{1.15}

\begin{tabular}{
l
c@{\hspace{3pt}}
c@{\hspace{3pt}}
c@{\hspace{6pt}}
c@{\hspace{8pt}}
c@{\hspace{6pt}}
c@{\hspace{6pt}}
c@{\hspace{6pt}}
c@{\hspace{6pt}}
c@{\hspace{8pt}}
c@{\hspace{8pt}}
c@{\hspace{10pt}}
c
}
\Xhline{1pt}

\multirow{2}{*}{\textbf{Method}} &
\multicolumn{11}{c@{\hspace{10pt}}}{\textbf{T2I-CompBench++}} &
\multirow{2}{*}{\textbf{TIFA}} \\

\cmidrule(lr){2-12}

&
\textbf{3D-Sp} &
\textbf{Color} &
\textbf{C-Act} &
\textbf{C-Spa} &
\textbf{Complex} &
\textbf{Non-Sp} &
\textbf{Num} &
\textbf{Shape} &
\textbf{Spatial} &
\textbf{Texture} &
\textbf{Avg.} & \\

\Xhline{1pt}

Base
& 66.9 & 73.5 & 70.2 & 70.4 & 75.0 & 79.3 & 58.2 & 59.3 & 71.4 & 64.0
& 68.8 & 81.1 \\

SFT
& 66.2 & 71.3 & 70.6 & 69.5 & 73.0 & 80.5 & 57.3 & 61.0 & 71.8 & 66.8
& 68.8 & 80.7 \\

\specialrule{0.4pt}{0pt}{0pt}

SPIN-Diffusion
& 70.6 & 70.5 & 70.3 & 70.6 & 74.2 & 80.9 & 50.3 & 59.3 & 71.6 & 62.7
& 68.1 & 81.1 \\

SePPO
& 73.4 & 73.0 & 71.8 & 72.4 & 77.6 & 81.9 & 60.6 & 63.5 & 75.9 & 66.9
& 71.7 & 83.3 \\

SPO
& 70.7 & 73.9 & 67.8 & 69.8 & 73.6 & 76.0 & 56.5 & 59.0 & 69.0 & 66.0
& 68.2 & 78.2 \\

DRO
& 73.6 & 75.6 & 71.8 & 70.8 & 76.8 & \textbf{83.7} & 61.8 & 64.9 & 77.6 & 71.8
& 72.8 & 84.5 \\

RealAlign
& 71.2 & 74.9 & 72.6 & 70.2 & 74.4 & 81.8 & 57.6 & 64.2 & 74.1 & 66.6
& 70.77 & 82.3 \\

\specialrule{0.4pt}{0pt}{0pt}

\textbf{Diffusion-DPO} & & & & & & & & & & & & \\

\hspace{4mm} w/ MG
& 52.4 & 51.6 & 54.9 & 55.9 & 55.8 & 64.7 & 46.3 & 48.1 & 56.5 & 53.1
& 53.9 & 64.6 \\

\hspace{4mm} w/ MG+RS
& 75.4 & 77.2 & 69.5 & 72.6 & 79.2 & 80.3 & 61.9 & 63.3 & 76.8 & 72.5
& 72.9 & 84.0 \\

\rowcolor{blue!15}
\hspace{4mm} w/ \textsc{F-GPS}
& \underline{76.4}
& \textbf{80.0}
& 72.4
& 72.4
& \textbf{81.0}
& 80.5
& \textbf{63.9}
& \underline{65.3}
& \textbf{83.1}
& \underline{73.0}
& \textbf{74.8}
& \textbf{88.0} \\

\specialrule{0.4pt}{0pt}{0pt}

\textbf{Linear-DPO} & & & & & & & & & & & & \\

\hspace{4mm} w/ MG
& 71.0 & 76.1 & 70.6 & 72.4 & 73.9 & 79.0 & 56.1 & 58.3 & 73.3 & 67.2
& 69.8 & 82.5 \\

\hspace{4mm} w/ MG+RS
& 75.0 & 76.7 & 73.0 & 72.3 & 77.7 & 80.2 & 60.0 & 63.0 & 75.6 & 66.7
& 72.0 & 83.3 \\

\rowcolor{blue!15}
\hspace{4mm} w/ \textsc{F-GPS}
& \textbf{77.1}
& \underline{78.2}
& \underline{74.3}
& \underline{73.5}
& \underline{80.7}
& \underline{82.5}
& 62.9
& 63.4
& 80.5
& 70.0
& \underline{74.3}
& \underline{87.2} \\

\specialrule{0.4pt}{0pt}{0pt}

\textbf{DSPO} & & & & & & & & & & & & \\

\hspace{4mm} w/ MG
& 67.7 & 71.0 & 69.7 & 71.6 & 73.3 & 77.2 & 57.5 & 61.0 & 72.9 & 69.5
& 69.1 & 80.5 \\

\hspace{4mm} w/ MG+RS
& 71.0 & 69.9 & 71.0 & 71.4 & 74.4 & 77.8 & 60.6 & 58.8 & 75.3 & 65.1
& 69.5 & 80.9 \\

\rowcolor{blue!15}
\hspace{4mm} w/ \textsc{F-GPS}
& 74.0
& 76.0
& \textbf{74.8}
& \textbf{75.1}
& 77.4
& 82.1
& \underline{63.4}
& \textbf{65.5}
& \underline{80.6}
& \textbf{73.2}
& 74.2
& 85.6 \\

\Xhline{1pt}

\end{tabular}
}}

\label{tab:git_sd15}
\end{table}

%% file: Table/git_sdxl.tex

\begin{table}[!htb]
\centering

\caption{
\textbf{Quantitative comparison for SDXL-Base using \texttt{git-large} as VQA evaluator.}
\textbf{Bold} denotes the best result and \underline{underlining} denotes the
second-best result in each column across all configurations.
``Avg.'' denotes the average over the ten T2I-CompBench++ categories.
}

\setlength{\tabcolsep}{5pt}
\resizebox{0.80\linewidth}{!}{
{\renewcommand{\arraystretch}{1.15}

\begin{tabular}{
l
c@{\hspace{3pt}}
c@{\hspace{3pt}}
c@{\hspace{6pt}}
c@{\hspace{8pt}}
c@{\hspace{6pt}}
c@{\hspace{6pt}}
c@{\hspace{6pt}}
c@{\hspace{6pt}}
c@{\hspace{8pt}}
c@{\hspace{8pt}}
c@{\hspace{10pt}}
c
}
\Xhline{1pt}

\multirow{2}{*}{\textbf{Method}} &
\multicolumn{11}{c@{\hspace{10pt}}}{\textbf{T2I-CompBench++}} &
\multirow{2}{*}{\textbf{TIFA}} \\

\cmidrule(lr){2-12}

&
\textbf{3D-Sp} &
\textbf{Color} &
\textbf{C-Act} &
\textbf{C-Spa} &
\textbf{Complex} &
\textbf{Non-Sp} &
\textbf{Num} &
\textbf{Shape} &
\textbf{Spatial} &
\textbf{Texture} &
\textbf{Avg.} & \\

\Xhline{1pt}

Base
& 80.4 & 81.7 & 74.1 & 74.8 & 77.7 & 80.5 & 65.4 & 62.9 & 80.5 & 75.3
& 75.3 & 87.2 \\

SFT
& 78.1 & 81.7 & 74.1 & 73.5 & 80.2 & 80.9 & 66.4 & 62.7 & 78.4 & 70.2
& 74.6 & 87.1 \\

\specialrule{0.4pt}{0pt}{0pt}

SPO
& 79.5 & 83.0 & 72.4 & 73.5 & 81.0 & 82.9 & 68.0 & 63.7
& \underline{83.4} & \textbf{77.2}
& 76.5 & 87.3 \\

InPO
& 81.4 & 83.4 & 75.0 & \underline{76.7} & 80.7 & 81.7 & 71.1 & 64.9 & 81.8 & 75.0
& 77.2 & 88.1 \\

IterComp
& 81.1 & 83.4 & 74.1 & 74.6 & 81.2 & 81.5 & 65.6 & 60.6 & 79.4 & 73.2 & 75.5 & 87.1\\

\specialrule{0.4pt}{0pt}{0pt}

\textbf{Diffusion-DPO} & & & & & & & & & & & & \\

\hspace{4mm} w/ MG
& 60.3 & 63.9 & 58.1 & 62.4 & 58.5 & 66.2 & 47.7 & 51.8 & 63.1 & 56.0
& 58.8 & 66.3 \\

\hspace{4mm} w/ MG+RS
& 70.5 & 79.0 & 68.9 & 67.4 & 71.6 & 75.9 & 58.4 & 58.0 & 71.7 & 66.6
& 68.8 & 79.5 \\

\rowcolor{blue!15}
\hspace{4mm} w/ \textsc{F-GPS}
& \underline{85.6}
& \textbf{86.2}
& \textbf{76.6}
& \textbf{77.5}
& \textbf{83.5}
& \underline{83.6}
& \underline{72.6}
& 67.0
& \textbf{85.2}
& 75.1
& \textbf{79.3}
& \textbf{90.8} \\

\specialrule{0.4pt}{0pt}{0pt}

\textbf{Linear-DPO} & & & & & & & & & & & & \\

\hspace{4mm} w/ MG
& 82.1 & 82.6 & 73.4 & 73.6 & 77.3 & 81.5 & 64.2 & 62.1 & 76.5 & 74.6
& 74.8 & 87.0 \\

\hspace{4mm} w/ MG+RS
& 85.3 & 80.6 & \underline{76.5} & 76.4 & 78.0 & 82.7 & 66.0 & 64.5
& 81.2 & 76.3
& 76.8 & 87.5 \\

\rowcolor{blue!15}
\hspace{4mm} w/ \textsc{F-GPS}
& 83.8
& \underline{86.0}
& 76.3
& \textbf{77.5}
& 80.8
& 83.3
& 70.5
& \underline{67.3}
& 81.4
& \textbf{77.2}
& 78.4
& \underline{90.5} \\

\specialrule{0.4pt}{0pt}{0pt}

\textbf{DSPO} & & & & & & & & & & & & \\

\hspace{4mm} w/ MG
& 77.5 & 75.2 & 72.0 & 68.6 & 74.1 & 76.0 & 60.6 & 61.1 & 78.4 & 68.8
& 71.2 & 83.5 \\

\hspace{4mm} w/ MG+RS
& 81.8 & 81.9 & 76.3 & 74.2 & 80.9 & 83.0 & 68.2 & 64.4 & 79.8 & 75.4
& 76.6 & 87.5 \\

\rowcolor{blue!15}
\hspace{4mm} w/ \textsc{F-GPS}
& \textbf{85.9}
& 85.3
& 75.6
& 75.4
& \underline{82.9}
& \textbf{84.1}
& \textbf{73.0}
& \textbf{68.0}
& 83.0
& \underline{76.4}
& \underline{79.0}
& 90.3 \\

\Xhline{1pt}

\end{tabular}
}}

\label{tab:git_sdxl}
\end{table}

%% file: Figures/vlmjudge_sd3.5.tex
\begin{wraptable}[13]{r}{0.40\columnwidth}
\centering
\setlength{\tabcolsep}{2pt}
\renewcommand{\arraystretch}{1.15}

\resizebox{\linewidth}{!}{%
\begin{tabular}{
p{2.55cm}
>{\centering\arraybackslash}p{1.05cm}
>{\centering\arraybackslash}p{1.05cm}
>{\centering\arraybackslash}p{1.05cm}
>{\centering\arraybackslash}p{1.05cm}
}
\Xhline{1pt}

\multirow{2}{*}{\textbf{Method}} &
\multicolumn{2}{c}{\textbf{T2I-CompBench++}} &
\multicolumn{2}{c}{\textbf{TIFA}} \\

\cmidrule(lr){2-3}
\cmidrule(lr){4-5}

&
\textbf{Top-1} &
\textbf{NB} &
\textbf{Top-1} &
\textbf{NB} \\

\Xhline{1pt}

\textbf{Diff.-DPO} & & & & \\

\hspace{4mm} w/ MG
& 0.0 & 36.4 & 0.0 & 33.4 \\

\hspace{4mm} w/ MG+RS
& 5.8 & 65.5 & 9.9 & 69.9 \\

\rowcolor{blue!15}
\hspace{4mm} w/ \textsc{F-GPS}
& \textbf{94.2} & \textbf{98.1}
& \textbf{90.1} & \textbf{96.7} \\

\Xhline{1pt}
\end{tabular}%
}

\caption{
\textbf{VLM-as-a-Judge evaluation for SD3.5-Medium.}
Results are reported on T2I-CompBench++ and TIFA using Top-1 win rate and normalized Borda (NB) score.
}
\label{tab:vlm_sd35_comp}

\end{wraptable}

%% file: Table/blip_sd3.tex

\begin{table}[!htb]
\centering

\caption{
\textbf{Quantitative comparison for SD3.5-Medium using \texttt{blip-large} as VQA evaluator.}
\textbf{Bold} denotes the best result and \underline{underlining} denotes the
second-best result in each column across all configurations.
``Avg.'' denotes the average over the ten T2I-CompBench++ categories.
}

\setlength{\tabcolsep}{5pt}
\resizebox{0.84\linewidth}{!}{
{\renewcommand{\arraystretch}{1.15}

\begin{tabular}{
l
c@{\hspace{3pt}}
c@{\hspace{3pt}}
c@{\hspace{6pt}}
c@{\hspace{8pt}}
c@{\hspace{6pt}}
c@{\hspace{6pt}}
c@{\hspace{6pt}}
c@{\hspace{6pt}}
c@{\hspace{8pt}}
c@{\hspace{8pt}}
c@{\hspace{10pt}}
c
}
\Xhline{1pt}

\multirow{2}{*}{\textbf{Method}} &
\multicolumn{11}{c@{\hspace{10pt}}}{\textbf{T2I-CompBench++}} &
\multirow{2}{*}{\textbf{TIFA}} \\

\cmidrule(lr){2-12}

&
\textbf{3D-Sp} &
\textbf{Color} &
\textbf{C-Act} &
\textbf{C-Spa} &
\textbf{Complex} &
\textbf{Non-Sp} &
\textbf{Num} &
\textbf{Shape} &
\textbf{Spatial} &
\textbf{Texture} &
\textbf{Avg.} & \\

\Xhline{1pt}

Base
& \underline{84.0} & \underline{95.0} & \textbf{84.0} & \underline{93.0} & \underline{85.0} & \underline{90.0} & \underline{81.0} & \underline{78.0} & 82.0 & \underline{86.0} & \underline{85.8} & \underline{95.0} \\

\specialrule{0.4pt}{0pt}{0pt}

\textbf{Diffusion-DPO} & & & & & & & & & & & & \\

\hspace{4mm} w/ MG
& 36.0 & 35.0 & 53.0 & 52.0 & 48.0 & 42.0 & 16.0 & 38.0 & \underline{86.0} & 83.0 & 48.9 & 36.0 \\

\hspace{4mm} w/ MG+RS
& 81.0 & 90.0 & 80.0 & 92.0 & 80.0 & 88.0 & 77.0 & 77.0 & \underline{86.0} & 83.0 & 83.4 & 93.0 \\

\rowcolor{blue!15}
\hspace{4mm} w/ \textsc{F-GPS}
& \textbf{89.0} & \textbf{96.0} & \underline{83.0} & \textbf{94.0} & \textbf{88.0} & \textbf{91.0} & \textbf{83.0} & \textbf{82.0} & \textbf{89.0} & \textbf{88.0} & \textbf{88.3} & \textbf{96.0} \\

\Xhline{1pt}

\end{tabular}
}}

\label{tab:blip_sd3}
\end{table}

%% file: Table/git_sd3.tex

\begin{table}[!htb]
\centering

\caption{
\textbf{Quantitative comparison for SD3.5-Medium using \texttt{git-large} as VQA evaluator.}
\textbf{Bold} denotes the best result and \underline{underlining} denotes the
second-best result in each column across all configurations.
``Avg.'' denotes the average over the ten T2I-CompBench++ categories.
}

\setlength{\tabcolsep}{5pt}
\resizebox{0.80\linewidth}{!}{
{\renewcommand{\arraystretch}{1.15}

\begin{tabular}{
l
c@{\hspace{3pt}}
c@{\hspace{3pt}}
c@{\hspace{6pt}}
c@{\hspace{8pt}}
c@{\hspace{6pt}}
c@{\hspace{6pt}}
c@{\hspace{6pt}}
c@{\hspace{6pt}}
c@{\hspace{8pt}}
c@{\hspace{8pt}}
c@{\hspace{10pt}}
c
}
\Xhline{1pt}

\multirow{2}{*}{\textbf{Method}} &
\multicolumn{11}{c@{\hspace{10pt}}}{\textbf{T2I-CompBench++}} &
\multirow{2}{*}{\textbf{TIFA}} \\

\cmidrule(lr){2-12}

&
\textbf{3D-Sp} &
\textbf{Color} &
\textbf{C-Act} &
\textbf{C-Spa} &
\textbf{Complex} &
\textbf{Non-Sp} &
\textbf{Num} &
\textbf{Shape} &
\textbf{Spatial} &
\textbf{Texture} &
\textbf{Avg.} & \\

\Xhline{1pt}

Base
& \underline{85.0}
& \textbf{93.0}
& \textbf{80.0}
& \underline{87.0}
& \underline{81.0}
& \underline{86.0}
& \underline{77.0}
& 68.0
& \underline{87.0}
& \underline{82.0}
& \underline{82.6}
& \textbf{93.0} \\

\specialrule{0.4pt}{0pt}{0pt}

\textbf{Diffusion-DPO} & & & & & & & & & & & & \\

\hspace{4mm} w/ MG
& 29.0
& 25.0
& 29.0
& 19.0
& 22.0
& 23.0
& 10.0
& 18.0
& 82.0
& 76.0
& 33.3
& 19.0 \\

\hspace{4mm} w/ MG+RS
& 80.0
& \underline{85.0}
& 72.0
& 79.0
& 74.0
& 83.0
& 67.0
& \underline{70.0}
& 82.0
& 76.0
& 76.8
& \underline{88.0} \\

\rowcolor{blue!15}
\hspace{4mm} w/ \textsc{F-GPS}
& \textbf{90.0}
& \textbf{93.0}
& \underline{79.0}
& \textbf{90.0}
& \textbf{83.0}
& \textbf{88.0}
& \textbf{82.0}
& \textbf{76.0}
& \textbf{93.0}
& \textbf{87.0}
& \textbf{86.1}
& \textbf{93.0} \\

\Xhline{1pt}

\end{tabular}
}}

\label{tab:git_sd3}
\end{table}

%% file: Figures/quality_plot_bar.tex
\begin{figure*}[!htb]
\centering


\begin{minipage}[!htb]{\linewidth}
    \vspace{0pt}
    \centering

    \begin{minipage}[!htb]{0.32\linewidth}
        \vspace{0pt}
        \centering
        \includegraphics[width=\linewidth]{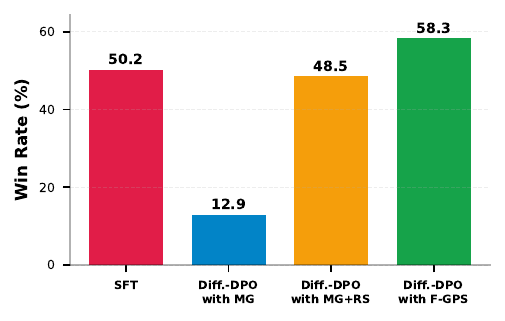}
    \end{minipage}
    \hfill
    \begin{minipage}[!htb]{0.32\linewidth}
        \vspace{0pt}
        \centering
        \includegraphics[width=\linewidth]{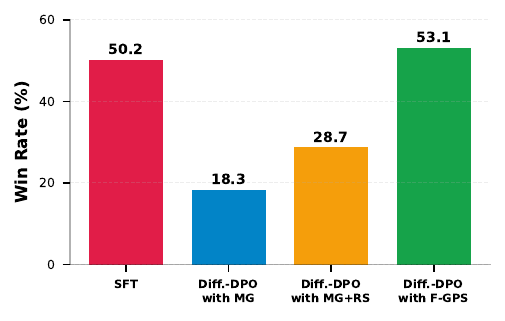}
    \end{minipage}
    \hfill
    \begin{minipage}[!htb]{0.32\linewidth}
        \vspace{0pt}
        \centering
        \includegraphics[width=\linewidth]{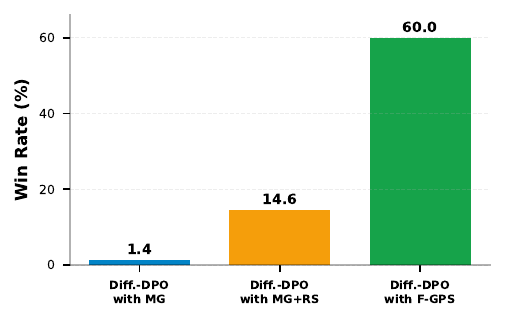}
    \end{minipage}

    \subcaption{Aesthetic Score.}
\end{minipage}

\vspace{1em}


\begin{minipage}[!htb]{\linewidth}
    \vspace{0pt}
    \centering

    \begin{minipage}[!htb]{0.32\linewidth}
        \vspace{0pt}
        \centering
        \includegraphics[width=\linewidth]{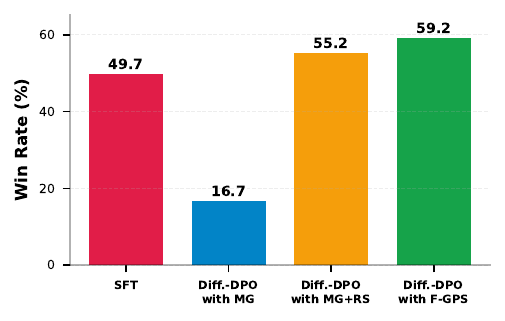}
    \end{minipage}
    \hfill
    \begin{minipage}[!htb]{0.32\linewidth}
        \vspace{0pt}
        \centering
        \includegraphics[width=\linewidth]{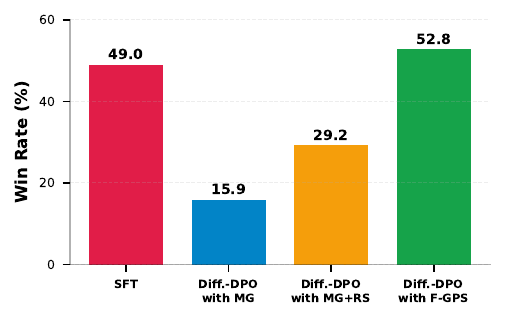}
    \end{minipage}
    \hfill
    \begin{minipage}[!htb]{0.32\linewidth}
        \vspace{0pt}
        \centering
        \includegraphics[width=\linewidth]{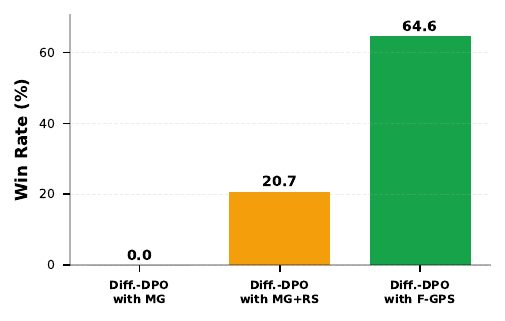}
    \end{minipage}

    \subcaption{ImageReward.}
\end{minipage}

\caption{
\textbf{Quality evaluation for image composition on the TIFA benchmark.}
Results are shown for SD v1.5, SDXL-Base-1.0, and SD3.5-Medium from left to
right. We compare SFT and Diffusion-DPO trained with MG, MG+RS, and F-GPS
using (a) Aesthetic Score and (b) ImageReward. Higher win rate indicates
stronger preference under the corresponding quality evaluator.
}
\label{fig:quality_plot_compo_bar}

\end{figure*}

%% file: Figures/quality_plot_spider.tex
\begin{figure*}[p]
\centering

\begin{minipage}[!htb]{0.80\linewidth}
    \vspace{0pt}
    \centering
    \includegraphics[width=\linewidth]{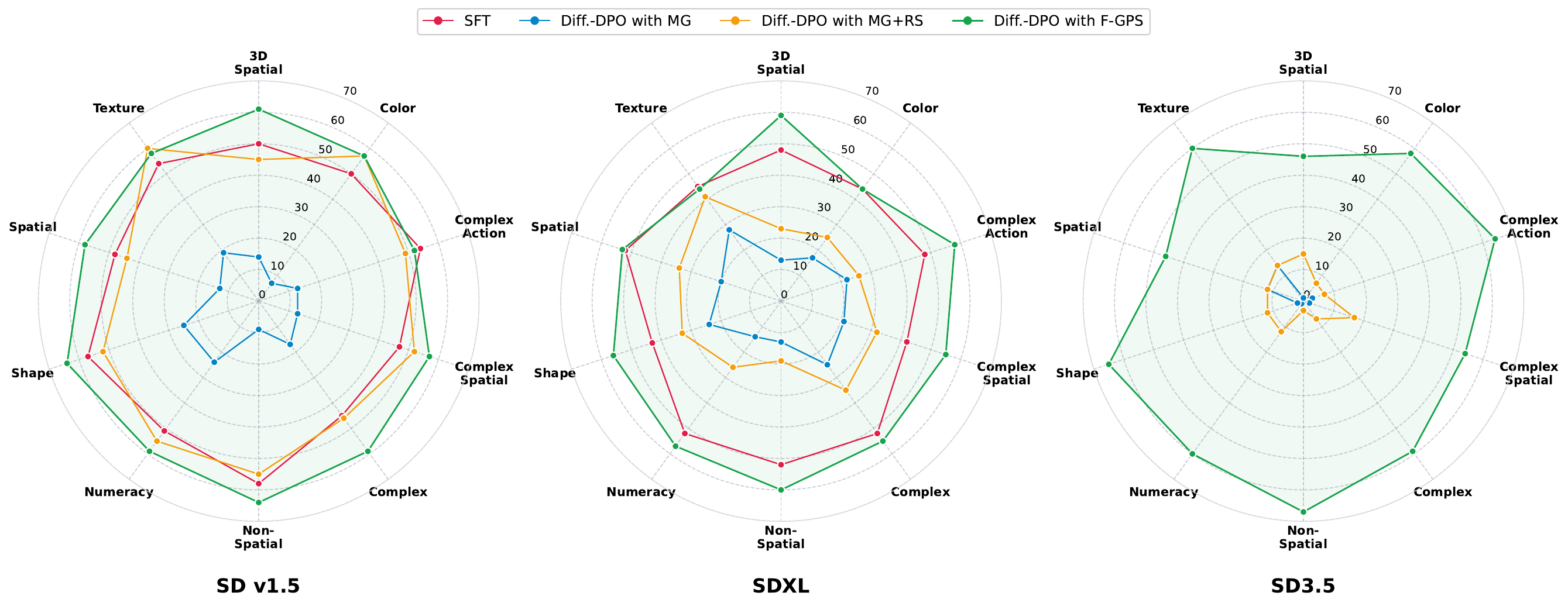}
    \subcaption{Aesthetic Score.}
\end{minipage}

\vspace{1em}

\begin{minipage}[!htb]{0.80\linewidth}
    \vspace{0pt}
    \centering
    \includegraphics[width=\linewidth]{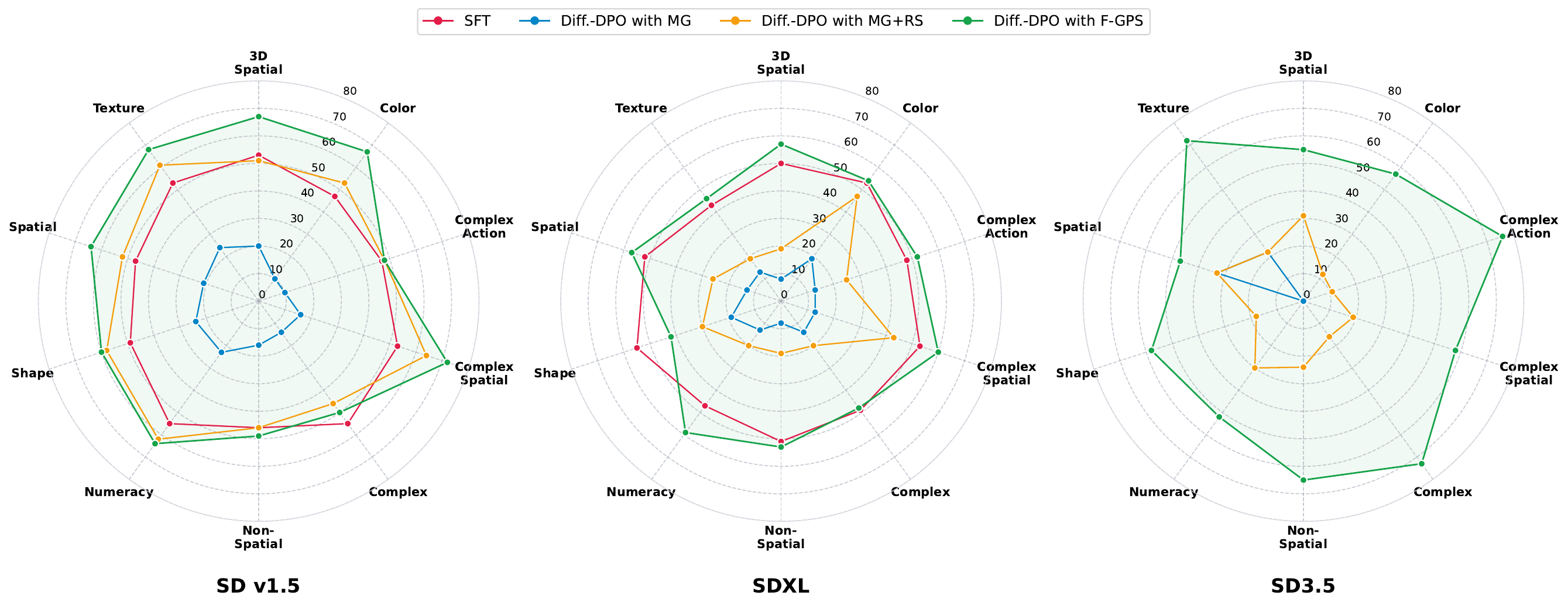}
    \subcaption{ImageReward.}
\end{minipage}

\caption{
\textbf{Quality evaluation for image composition on T2I-CompBench++.}
Radar plots show category-wise results for SD v1.5, SDXL-Base-1.0, and
SD3.5-Medium from left to right. We compare SFT and Diffusion-DPO trained
with MG, MG+RS, and F-GPS across the ten T2I-CompBench++ categories.
}
\label{fig:quality_plot_compo_spider}

\end{figure*}

%% file: Figures/quality_plot_text.tex
\begin{figure*}[p]
    \centering

    \begin{subfigure}[!htb]{0.32\linewidth}
        \centering
        \includegraphics[width=\linewidth]{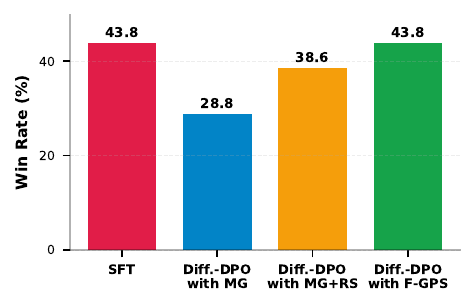}
        \caption{Aesthetic Score on CVTG.}
        \label{fig:aesthetic_cvtg}
    \end{subfigure}
    \begin{subfigure}[!htb]{0.32\linewidth}
        \centering
        \includegraphics[width=\linewidth]{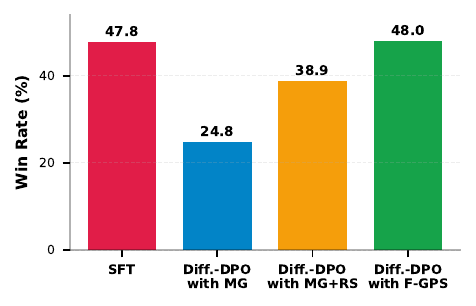}
        \caption{Aesthetic Score on MARIO-Eval.}
        \label{fig:aesthetic_mario}
    \end{subfigure}

    \begin{subfigure}[!htb]{0.32\linewidth}
        \centering
        \includegraphics[width=\linewidth]{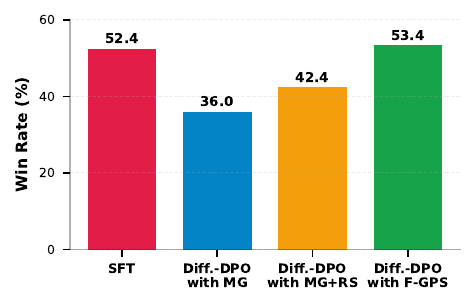}
        \caption{ImageReward on CVTG.}
        \label{fig:imagereward_cvtg}
    \end{subfigure}
    \begin{subfigure}[!htb]{0.32\linewidth}
        \centering
        \includegraphics[width=\linewidth]{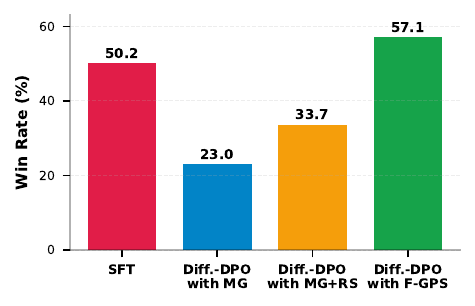}
        \caption{ImageReward on MARIO-Eval.}
        \label{fig:imagereward_mario}
    \end{subfigure}

    \caption{
    \textbf{Quality evaluation for visual text rendering on CVTG and MARIO-Eval.}
    We compare SFT and Diffusion-DPO trained with MG, MG+RS, and F-GPS using
    Aesthetic Score and ImageReward as quality evaluators. F-GPS matches or exceeds SFT across the four evaluations and
    consistently outperforms MG and MG+RS, indicating that the alignment gains
    do not come at the expense of overall generation quality.
    }

    \label{fig:quality_plot_text}
\end{figure*}

%% file: Figures/abalation_program_compo.tex
\begin{figure*}[!htb]
    \centering

    \begin{minipage}{0.33\textwidth}
        \centering
        \includegraphics[
            width=\linewidth
        ]{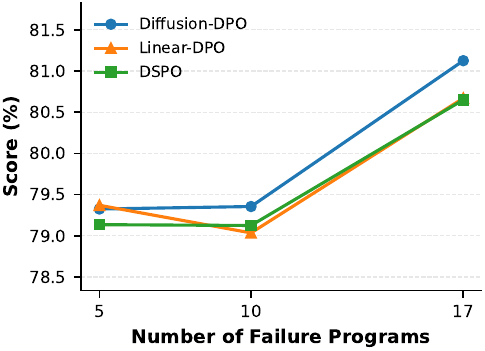}

        \smallskip
        \textbf{(a) GIT-Large}
    \end{minipage}
    \hspace{0.04\textwidth}
    \begin{minipage}{0.33\textwidth}
        \centering
        \includegraphics[
            width=\linewidth
        ]{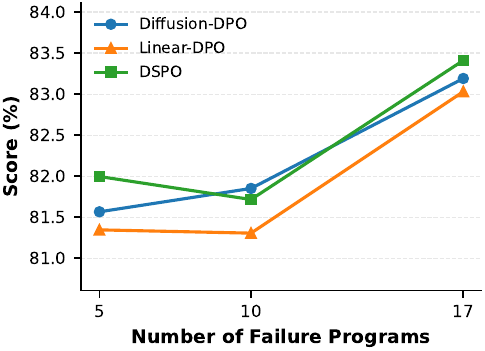}

        \smallskip
        \textbf{(b) BLIP-Large}
    \end{minipage}

    \caption{
    \textbf{Effect of the number of failure programs on image composition.}
    We vary the failure-program library size using 5, 10, and 17 programs and
    report performance under Diff.-DPO, Linear-DPO, and DSPO. Results are shown using (a) GIT-Large and (b) BLIP-Large as VQA evaluators.
    }

    \label{fig:ablation_num_programs_composition}
\end{figure*}

%% file: Figures/abalation_program_text.tex
\begin{figure*}[!htb]
    \centering

    \includegraphics[
        width=0.80\linewidth
    ]{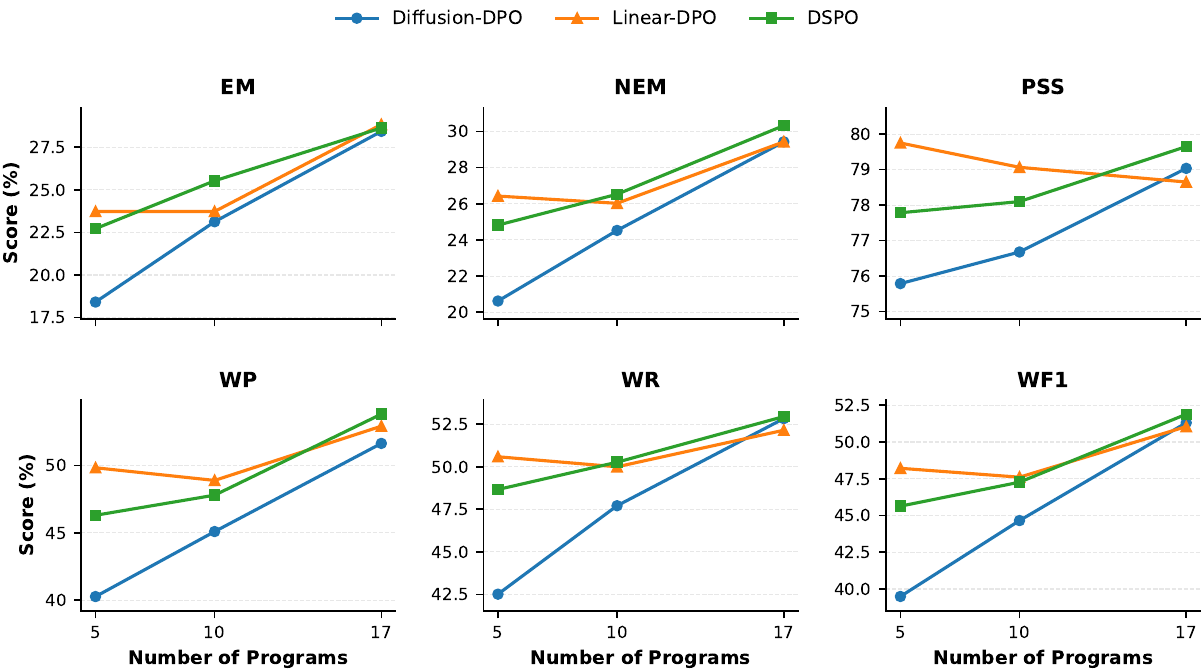}

    \caption{
    \textbf{Effect of the number of failure programs on visual text rendering.}
    We vary the failure-program library size using 5, 10, and 17 programs and
    report performance under Diffusion-DPO, Linear-DPO, and DSPO across
    EM, NEM, PSS, WP, WR, and WF1.
    }

    \label{fig:ablation_num_programs_text}
\end{figure*}

%% file: Table/abalation_diff_sources_compo.tex
\begin{table*}[t]
\centering
\caption{\textbf{Ablation of perturbation source and negative
construction for image composition.}
Results are reported on SDXL-Base-1.0 using Diffusion-DPO.}
\label{tab:composition_ablation}

\small
\setlength{\tabcolsep}{7pt}
\renewcommand{\arraystretch}{1.15}

\resizebox{0.850\textwidth}{!}{%
\begin{tabular}{llcccc}
\toprule
\multirow{2}{*}{\textbf{Perturbation Source}} &
\multirow{2}{*}{\textbf{Negative Construction}} &
\multicolumn{2}{c}{\textbf{T2I-CompBench++}} &
\multicolumn{2}{c}{\textbf{TIFA}} \\

\cmidrule(lr){3-4}
\cmidrule(lr){5-6}

& &
\textbf{BLIP-large} &
\textbf{GIT-large} &
\textbf{BLIP-large} &
\textbf{GIT-large} \\

\midrule

\multicolumn{2}{l}{Base}
& 78.08 & 75.30 & 88.60 & 87.20 \\

\midrule

Predefined Visual Perturbations &
Executable Visual Programs &
71.71 & 74.04 &
74.91 & 73.03 \\

LLM-Suggested Failures &
Instruction-Guided Editing &
43.84 & 30.86 &
40.78 & 33.22 \\

F-GPS-Identified Failure Cues &
Instruction-Guided Editing &
60.49 & 52.54 &
61.73 & 53.14 \\

\rowcolor{red!27}
\textbf{F-GPS-Identified Failure Cues} &
\textbf{Executable Visual Programs} &
\textbf{81.55} & \textbf{79.30} &
\textbf{92.30} & \textbf{90.80} \\

\bottomrule
\end{tabular}%
}
\end{table*}

%% file: Table/abalation_diff_source_text.tex
\begin{table*}[t]
\centering
\caption{\textbf{Ablation of perturbation source and negative
construction for visual text rendering.}
Results are reported on SDXL-Base-1.0 using Diffusion-DPO,
alongside the unaligned base model.}
\label{tab:ablation_text}

\setlength{\tabcolsep}{5pt}
\renewcommand{\arraystretch}{1.15}

\resizebox{0.98\textwidth}{!}{%
\begin{tabular}{llcccccccccccc}
\toprule
\multirow{2}{*}{\textbf{Perturbation Source}} &
\multirow{2}{*}{\textbf{Negative Construction}} &
\multicolumn{6}{c}{\textbf{CVTG}} &
\multicolumn{6}{c}{\textbf{MARIO-Eval}} \\
\cmidrule(lr){3-8}
\cmidrule(lr){9-14}

& & EM & NEM & PSS & WP & WR & WF1
  & EM & NEM & PSS & WP & WR & WF1 \\
\midrule

\multicolumn{2}{l}{Base}
& 24.2 & 27.0 & 77.9 & 50.1 & 50.9 & 48.6
& 0.8 & 0.8 & 39.8 & 3.1 & 3.7 & 3.1 \\

\midrule

Predefined Visual Perturbations
& Executable Visual Programs
& 7.6 & 7.8 & 74.2 & 57.0 & 32.8 & 38.1
& 20.8 & 23.8 & 75.6 & 42.4 & 43.8 & 41.0 \\

LLM-Suggested Failures
& Instruction-Guided Editing
& 16.0 & 16.0 & 70.1 & 49.5 & 28.4 & 33.0
& 14.4 & 16.6 & 64.1 & 28.9 & 26.5 & 26.4 \\

F-GPS-Identified Failure Cues
& Instruction-Guided Editing
& 6.0 & 6.0 & 67.7 & 43.4 & 21.6 & 26.3
& 15.4 & 17.2 & 64.0 & 31.3 & 28.3 & 28.2 \\

\rowcolor{red!27}
\textbf{F-GPS-Identified Failure Cues}
& \textbf{Executable Visual Programs}
& \textbf{32.0} & \textbf{32.8} & \textbf{81.3}
& \textbf{58.2} & \textbf{59.0} & \textbf{56.8}
& \textbf{24.9} & 26.1 & 76.8
& \textbf{48.1} & 46.7 & \textbf{45.8} \\

\bottomrule
\end{tabular}%
}
\end{table*}

%% file: Table/fgps_vs_flux_analysis.tex
\definecolor{tempshading}{RGB}{230,242,252}
\begin{table*}[!t]
\centering
\footnotesize
\setlength{\tabcolsep}{5pt}
\renewcommand{\arraystretch}{1.10}

\caption{\textbf{Validation of negative-example construction.}
Comparison of instruction-guided editing using
\texttt{FLUX.2-klein-4B} and failure-guided
executable programs (F-GPS) on
(a) image composition and (b) visual text rendering.
We evaluate 500 matched examples per method on each task.
Entries report the percentages of Yes, No, and Unclear
judgments. Bold indicates favorable outcomes for
intended failure realization, prompt violations, and
unrequested changes.}
\label{tab:negative_validation}

\begin{subtable}{0.85\textwidth}
\centering
\caption{Image Composition}
\label{tab:negative_validation_mulan}

\resizebox{0.94\linewidth}{!}{%
\begin{tabular}{@{}l l ccc@{}}
\toprule
\textbf{Evaluation Criterion} &
\textbf{Negative Construction} &
\textbf{Yes (\%)} &
\textbf{No (\%)} &
\textbf{Unclear (\%)} \\
\midrule

\multirow{5}{*}{\shortstack[l]{
Are all intended changes\\visibly present?}}
& \textbf{Instruction-Guided Editing}
& & & \\
& \hspace{4mm} w/ LLM-Suggested Failures
& 0.4 & 98.4 & 1.2 \\
& \hspace{4mm} w/ F-GPS-Identified Failures
& 3.6 & 90.2 & 6.2 \\
& \textbf{Executable Visual Programs}
& & & \\
& \cellcolor{tempshading}\hspace{4mm} w/ F-GPS-Identified Failures
& \cellcolor{tempshading}\textbf{80.8}
& \cellcolor{tempshading}15.8
& \cellcolor{tempshading}3.4 \\

\midrule

\multirow{5}{*}{\shortstack[l]{
Does the negative introduce a\\clear new prompt violation?}}
& \textbf{Instruction-Guided Editing}
& & & \\
& \hspace{4mm} w/ LLM-Suggested Failures
& 2.4 & 63.8 & 33.8 \\
& \hspace{4mm} w/ F-GPS-Identified Failures
& 27.4 & 52.4 & 20.2 \\
& \textbf{Executable Visual Programs}
& & & \\
& \cellcolor{tempshading}\hspace{4mm} w/ F-GPS-Identified Failures
& \cellcolor{tempshading}\textbf{58.2}
& \cellcolor{tempshading}20.4
& \cellcolor{tempshading}21.4 \\

\midrule

\multirow{5}{*}{Are there unrequested changes?}
& \textbf{Instruction-Guided Editing}
& & & \\
& \hspace{4mm} w/ LLM-Suggested Failures
& 82.0 & 18.0 & 0.0 \\
& \hspace{4mm} w/ F-GPS-Identified Failures
& 78.2 & 20.4 & 1.4 \\
& \textbf{Executable Visual Programs}
& & & \\
& \cellcolor{tempshading}\hspace{4mm} w/ F-GPS-Identified Failures
& \cellcolor{tempshading}\textbf{10.2}
& \cellcolor{tempshading}89.2
& \cellcolor{tempshading}0.6 \\

\midrule

\multirow{5}{*}{\shortstack[l]{
Is the negative judged\\visually better?}}
& \textbf{Instruction-Guided Editing}
& & & \\
& \hspace{4mm} w/ LLM-Suggested Failures
& 7.0 & 92.6 & 0.4 \\
& \hspace{4mm} w/ F-GPS-Identified Failures
& 0.2 & 99.6 & 0.2 \\
& \textbf{Executable Visual Programs}
& & & \\
& \cellcolor{tempshading}\hspace{4mm} w/ F-GPS-Identified Failures
& \cellcolor{tempshading}0.2
& \cellcolor{tempshading}99.6
& \cellcolor{tempshading}0.2 \\

\bottomrule
\end{tabular}%
}
\end{subtable}

\vspace{4pt}

\begin{subtable}{0.85\textwidth}
\centering
\caption{Visual Text Rendering}
\label{tab:negative_validation_crello}

\resizebox{0.94\linewidth}{!}{%
\begin{tabular}{@{}l l ccc@{}}
\toprule
\textbf{Evaluation Criterion} &
\textbf{Negative Construction} &
\textbf{Yes (\%)} &
\textbf{No (\%)} &
\textbf{Unclear (\%)} \\
\midrule

\multirow{5}{*}{\shortstack[l]{
Are all intended changes\\visibly present?}}
& \textbf{Instruction-Guided Editing}
& & & \\
& \hspace{4mm} w/ LLM-Suggested Failures
& 2.6 & 95.6 & 1.8 \\
& \hspace{4mm} w/ F-GPS-Identified Failures
& 6.2 & 90.0 & 3.8 \\
& \textbf{Executable Visual Programs}
& & & \\
& \cellcolor{tempshading}\hspace{4mm} w/ F-GPS-Identified Failures
& \cellcolor{tempshading}\textbf{84.4}
& \cellcolor{tempshading}7.4
& \cellcolor{tempshading}8.2 \\

\midrule

\multirow{5}{*}{\shortstack[l]{
Does the negative introduce a\\clear new prompt violation?}}
& \textbf{Instruction-Guided Editing}
& & & \\
& \hspace{4mm} w/ LLM-Suggested Failures
& 26.4 & 34.0 & 39.6 \\
& \hspace{4mm} w/ F-GPS-Identified Failures
& 36.6 & 32.4 & 31.0 \\
& \textbf{Executable Visual Programs}
& & & \\
& \cellcolor{tempshading}\hspace{4mm} w/ F-GPS-Identified Failures
& \cellcolor{tempshading}\textbf{51.6}
& \cellcolor{tempshading}23.0
& \cellcolor{tempshading}25.4 \\

\midrule

\multirow{5}{*}{Are there unrequested changes?}
& \textbf{Instruction-Guided Editing}
& & & \\
& \hspace{4mm} w/ LLM-Suggested Failures
& 54.8 & 45.2 & 0.0 \\
& \hspace{4mm} w/ F-GPS-Identified Failures
& 71.6 & 28.2 & 0.2 \\
& \textbf{Executable Visual Programs}
& & & \\
& \cellcolor{tempshading}\hspace{4mm} w/ F-GPS-Identified Failures
& \cellcolor{tempshading}\textbf{0.0}
& \cellcolor{tempshading}100.0
& \cellcolor{tempshading}0.0 \\

\midrule

\multirow{5}{*}{\shortstack[l]{
Is the negative judged\\visually better?}}
& \textbf{Instruction-Guided Editing}
& & & \\
& \hspace{4mm} w/ LLM-Suggested Failures
& 17.4 & 82.6 & 0.0 \\
& \hspace{4mm} w/ F-GPS-Identified Failures
& 10.4 & 89.6 & 0.0 \\
& \textbf{Executable Visual Programs}
& & & \\
& \cellcolor{tempshading}\hspace{4mm} w/ F-GPS-Identified Failures
& \cellcolor{tempshading}0.0
& \cellcolor{tempshading}100.0
& \cellcolor{tempshading}0.0 \\

\bottomrule
\end{tabular}%
}
\end{subtable}

\end{table*}

%% file: Figures/failure_analysis_fgps.tex
\begin{figure}[t]
    \centering
    \includegraphics[width=\linewidth]{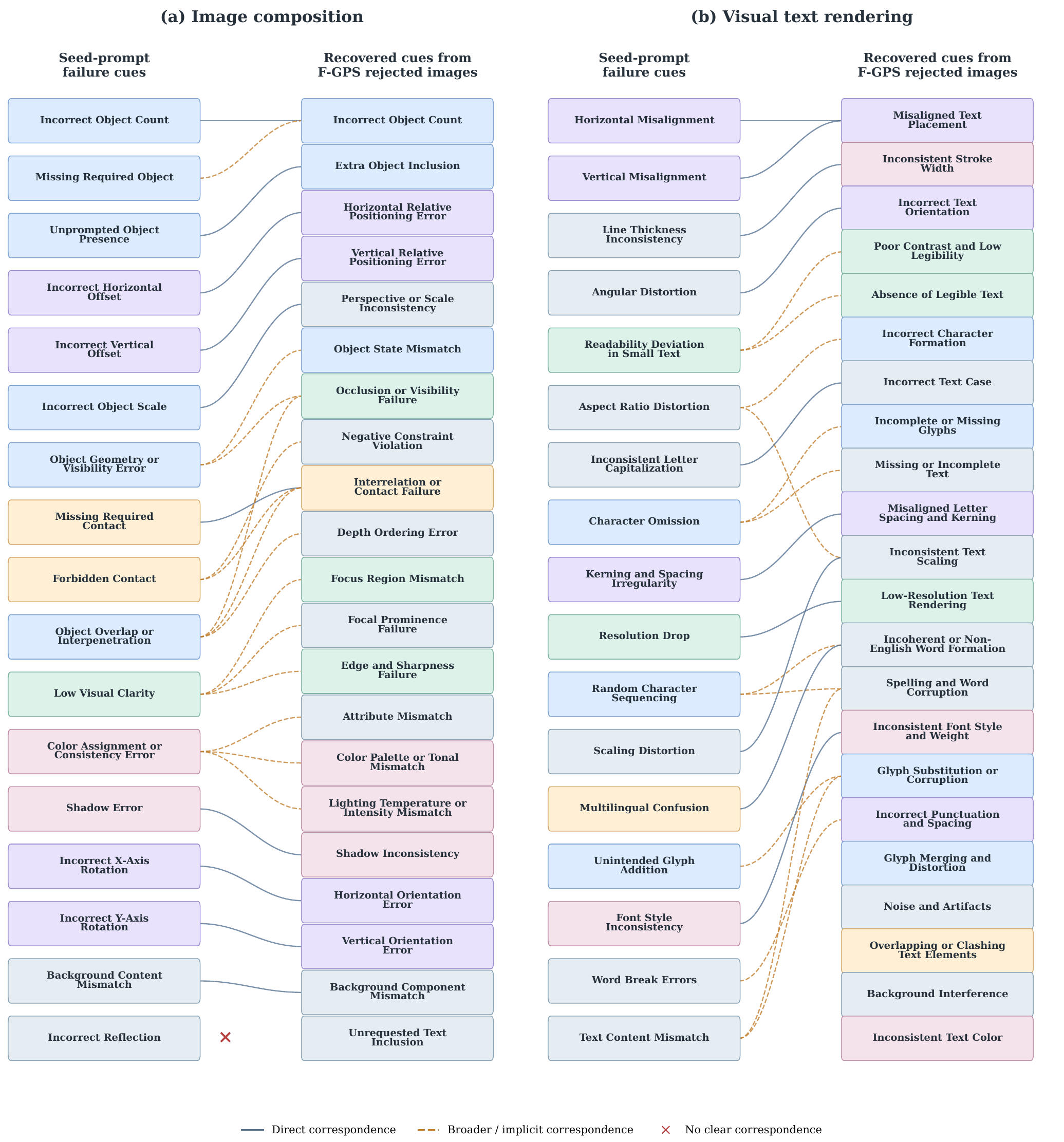}
\caption{\textbf{Failure-cue correspondence between seed-prompt analysis and F-GPS rejected examples.}
Results for (a) image composition and (b) visual text rendering. Solid lines indicate direct semantic correspondence, dashed lines indicate implicit correspondence, and crosses indicate unmatched failure cues. F-GPS recovers 16 of 17 failure cues (\textbf{94.1\%}) for image composition and 17 of 17 cues (\textbf{100\%}) for visual text rendering, based on the identified semantic correspondences.}

    \label{fig:failure_correspondence}
\end{figure}

%% file: Figures/program_stat.tex
\begin{figure*}[!htb]
\centering

\begin{minipage}{\textwidth}
    \centering
    \includegraphics[width=\linewidth]
    {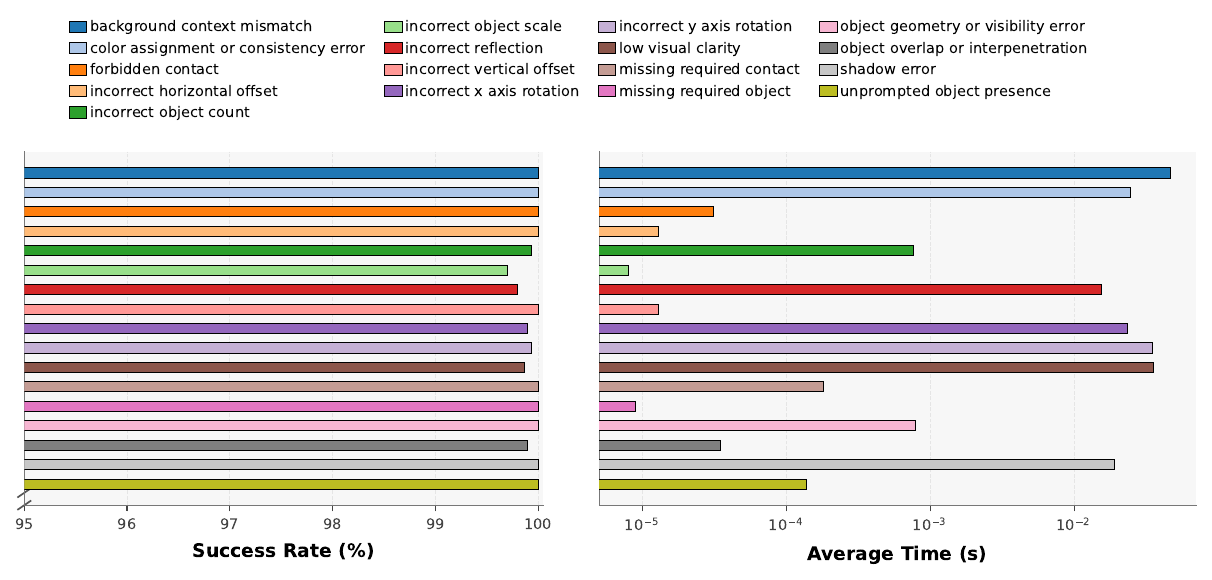}

    \vspace{-0.4em}
    \par\small\textbf{(a) Image Composition}
\end{minipage}

\vspace{0.8em}

\begin{minipage}{\textwidth}
    \centering
    \includegraphics[width=\linewidth]
    {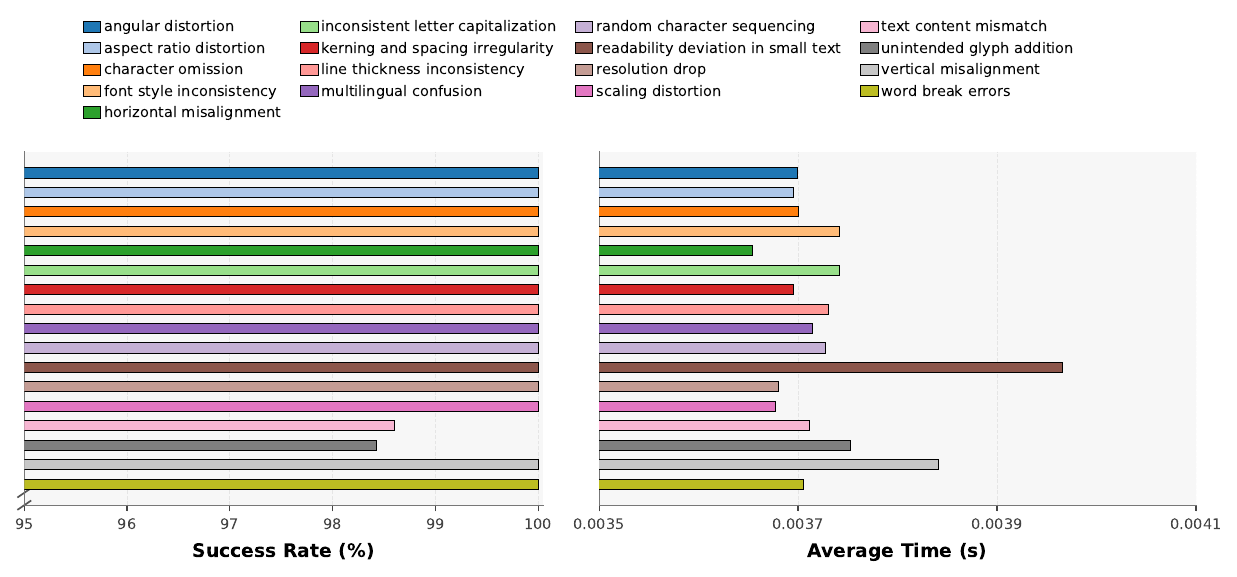}

    \vspace{-0.4em}
    \par\small\textbf{(b) Visual Text Rendering}
\end{minipage}

\caption{
\textbf{Execution reliability and efficiency of the failure-program libraries distilled from SDXL-Base-1.0.}
}
\label{fig:program_execution_statistics}

\end{figure*}

%% file: Figures/mllm_senstivity.tex
\definecolor{FGblue}{HTML}{366B9A}
\definecolor{FGteal}{HTML}{268678}
\definecolor{FGviolet}{HTML}{7860A8}
\definecolor{FGamber}{HTML}{A8752F}
\definecolor{FGrose}{HTML}{A75476}

\newcommand{\FGListColumn}[2]{%
\begin{minipage}[t]{0.321\linewidth}
\vspace{0pt}
\raggedright
\fontsize{7.7}{9.0}\selectfont
\begin{itemize}[
    leftmargin=8pt,
    label={\color{#1}\textbullet},
    labelsep=2.6pt,
    itemsep=0.5pt,
    parsep=0pt,
    topsep=0pt,
    partopsep=0pt
]
#2
\end{itemize}
\end{minipage}%
}

\newcommand{\FGHorizontalCard}[6]{%
\begin{tcolorbox}[
    enhanced,
    colback=white,
    colframe=#2!45,
    boxrule=0.55pt,
    borderline west={2.5pt}{0pt}{#2},
    arc=1.2mm,
    left=9pt,
    right=7pt,
    top=4pt,
    bottom=5pt,
    boxsep=0pt,
    before skip=0pt,
    after skip=0pt
]
\noindent
{\color{#2}\bfseries\fontsize{9.1}{10.5}\selectfont #1}%
\hfill
{\colorbox{#2!10}{%
\strut\color{#2!90!black}%
\bfseries\fontsize{7.4}{8.8}\selectfont\ #3 categories\ }}%
\par\vspace{2.5pt}
{\color{#2!24}\hrule height 0.45pt}
\vspace{3.1pt}
\noindent
\FGListColumn{#2}{#4}\hfill
\FGListColumn{#2}{#5}\hfill
\FGListColumn{#2}{#6}
\end{tcolorbox}%
}

\newcommand{\FGConnector}{%
\par\vspace{1.8pt}%
\noindent\makebox[\linewidth][c]{{\color{black!30}\rule{0.65pt}{10pt}}}\par
\vspace{1.8pt}%
}

\begin{figure*}[!tp]
\centering

\begin{adjustbox}{
    max totalsize={0.98\textwidth}{0.82\textheight},
    center
}
\begin{minipage}{\textwidth}

\FGHorizontalCard{\texttt{GPT-4o}}{FGblue}{17}{%
    \item Incorrect Object Count
    \item Unprompted Object Presence
    \item Missing Required Object
    \item Incorrect Horizontal Offset
    \item Incorrect Vertical Offset
}{%
    \item Missing Required Contact
    \item Forbidden Contact
    \item Incorrect Object Scale
    \item Object Geometry or Visibility Error
    \item Low Visual Clarity
    \item Object Overlap or Interpenetration
}{%
    \item Color Assignment or Consistency Error
    \item Shadow Error
    \item Incorrect X-Axis Rotation
    \item Incorrect Y-Axis Rotation
    \item Background Context Mismatch
    \item Incorrect Reflection
}

\FGConnector

\FGHorizontalCard{%
\texttt{Gemini-3.5-Flash-Lite}}{FGteal}{14}{%
    \item Object Count Mismatch
    \item Attribute and Color Failure
    \item Object Omission and Unwanted Objects
    \item Object Fusion and Proximity Failure
    \item Anatomical and Structural Distortion
}{%
    \item Depth and Plane-Support Violation
    \item Object Scale and Proportion Distortion
    \item Spatial Replication and Layout Duplication
    \item Geometric and Planar Distortion
}{%
    \item Structural Artifacts and Tiling
    \item Incorrect Subject Action
    \item Material Consistency and Texture Failure
    \item Unprompted Text Influx
    \item Shadow Discrepancy
}

\FGConnector

\FGHorizontalCard{%
\texttt{gemma-4-E4B-it}}{FGviolet}{7}{%
    \item Object Count Mismatch
    \item Entity Presence/Absence
}{%
    \item Positional/Relational Integrity
    \item Structural/Geometric Fidelity
}{%
    \item Attribute/State Fidelity
    \item Scene/Contextual Interpretation
    \item Artifact Generation
}

\FGConnector

\FGHorizontalCard{\texttt{GPT-6.1 Sol}}{FGamber}{19}{%
    \item Required Object Omission
    \item Incorrect Instance Count
    \item Relative Count Failure
    \item Forbidden Object or Part Inclusion
    \item Wrong Object Identity
    \item Color Coverage Failure
}{%
    \item Attribute Assigned to the Wrong Instance or Region
    \item Object State Mismatch
    \item Relative Size Reversal
    \item Incorrect Side or Depth Relation
    \item Containment Failure
    \item Support or Separation Failure
}{%
    \item Action or Interaction Failure
    \item Instance Fusion
    \item Part Geometry Deformation
    \item Scene Replication
    \item Pattern Substitution
    \item Setting or Illumination Mismatch
    \item Shadow Attribution Error
}

\FGConnector

\FGHorizontalCard{%
\texttt{Qwen3-VL-8B-Instruct}}{FGrose}{21}{%
    \item Incorrect Object Count
    \item Incorrect Spatial Relationships
    \item Composition Imbalance
    \item Inconsistent Object Interactions
    \item Unnatural Object Placement
    \item Inconsistent Depth of Field
    \item Lack of Dynamic Composition
}{%
    \item Inconsistent Color Harmony
    \item Missing Contextual Elements
    \item Incorrect Object Hierarchy
    \item Inconsistent Object Density
    \item Composition Mismatch
    \item Inconsistent Framing and Perspective
    \item Absence of Clear Visual Focus
}{%
    \item Overly Detailed or Cluttered Background
    \item Inconsistent Color and Lighting
    \item Incorrect Object Color
    \item Missing Object Parts
    \item Incorrect Object Posture
    \item Incorrect or Missing Object Type
    \item Unrequested Object Presence
}

\end{minipage}
\end{adjustbox}

\caption{\textbf{MLLM sensitivity in image composition.}
Failure inventories identified by five MLLMs from
the same SDXL prompt--image inputs.
Differences in inventory size and granularity reflect
variation in failure decomposition.}
\label{fig:mllm_composition}
\end{figure*}

\begin{figure*}[!tp]
\centering

\begin{adjustbox}{
    max totalsize={0.98\textwidth}{0.82\textheight},
    center
}
\begin{minipage}{\textwidth}

\FGHorizontalCard{\texttt{GPT-4o}}{FGblue}{17}{%
    \item Horizontal Misalignment
    \item Vertical Misalignment
    \item Line Thickness Inconsistency
    \item Angular Distortion
    \item Readability Deviation in Small Text
}{%
    \item Aspect Ratio Distortion
    \item Inconsistent Letter Capitalization
    \item Character Omission
    \item Kerning and Spacing Irregularity
    \item Resolution Drop
    \item Random Character Sequencing
}{%
    \item Scaling Distortion
    \item Multilingual Confusion
    \item Unintended Glyph Addition
    \item Font Style Inconsistency
    \item Word Break Errors
    \item Text Content Mismatch
}

\FGConnector

\FGHorizontalCard{%
\texttt{Gemini-3.5-Flash-Lite}}{FGteal}{10}{%
    \item Text Omission and Truncation
    \item Spelling Inaccuracy and Lexical Divergence
    \item Unrequested Text Hallucination
}{%
    \item Glyph Merging and Inter-Character Collision
    \item Glyph Structural Distortion
    \item Baseline Drift and Layout Misalignment
    \item Text Axis Orientation Inversion
}{%
    \item Text Spatial Placement and Surface Integration Error
    \item Prompt-Adherence Failure
    \item Visual Noise and Rendering Artifacts
}

\FGConnector

\FGHorizontalCard{%
\texttt{gemma-4-E4B-it}}{FGviolet}{8}{%
    \item Textual Content Absence
    \item Glyph Shape Fidelity
}{%
    \item Character Substitution/Sequence Error
    \item Glyph Fusion
    \item Geometric Deformation
}{%
    \item Positional Alignment
    \item Inter-Character Spacing
    \item Legibility Failure
}

\FGConnector

\FGHorizontalCard{\texttt{GPT-6.1 Sol}}{FGamber}{21}{%
    \item Complete Target-Text Omission
    \item Character Substitution
    \item Internal Character Deletion
    \item Extra Character Insertion
    \item End Truncation
    \item Whole-Word Replacement
    \item Pseudo-Text Substitution
}{%
    \item Duplicate Text Instance
    \item Unrequested Secondary Text
    \item Stroke Fragmentation
    \item Counter Closure
    \item Glyph Fusion
    \item Glyph Height Inconsistency
    \item Glyph Width Inconsistency
    \item Whole-String Axis Change
}{%
    \item Individual Glyph Rotation
    \item Word Split Across Lines
    \item Wrong Text Surface or Medium
    \item Linework Crossing Glyphs
    \item Pattern Replacing Glyph Strokes
    \item Low Local Text Contrast
}

\FGConnector

\FGHorizontalCard{%
\texttt{Qwen3-VL-8B-Instruct}}{FGrose}{20}{%
    \item Glyph Merging and Distortion
    \item Missing or Incomplete Text
    \item Inconsistent Stroke Width
    \item Irregular Letter Spacing and Kerning
    \item Incorrect Character Formation
    \item Spelling and Word Corruption
}{%
    \item Poor Contrast and Low Legibility
    \item Inconsistent Font Style and Weight
    \item Misaligned Text Placement
    \item Noise and Artifacts
    \item Overlapping or Clashing Text Elements
    \item Incorrect Punctuation and Spacing
    \item Background Interference
}{%
    \item Incoherent or Non-Semantic Text
    \item Glyph Substitution or Corruption
    \item Incorrect Text Case
    \item Inconsistent Text Color
    \item Low-Resolution Text Rendering
    \item Inconsistent Text Scaling
    \item Incorrect Text Orientation
}

\end{minipage}
\end{adjustbox}

\caption{\textbf{MLLM sensitivity in visual text rendering.}
Failure inventories identified by five MLLMs from
the same SDXL prompt--image inputs.
The inventories differ in size and granularity.
The GPT-6.1 Sol text inventory contains provisional candidates.}
\label{fig:mllm_text}
\end{figure*}

%% file: Figures/seed_to_benchmark.tex
\begin{wrapfigure}[12]{r}{0.49\columnwidth}
    \centering
    \vspace{-8pt}
    \includegraphics[width=\linewidth]
    {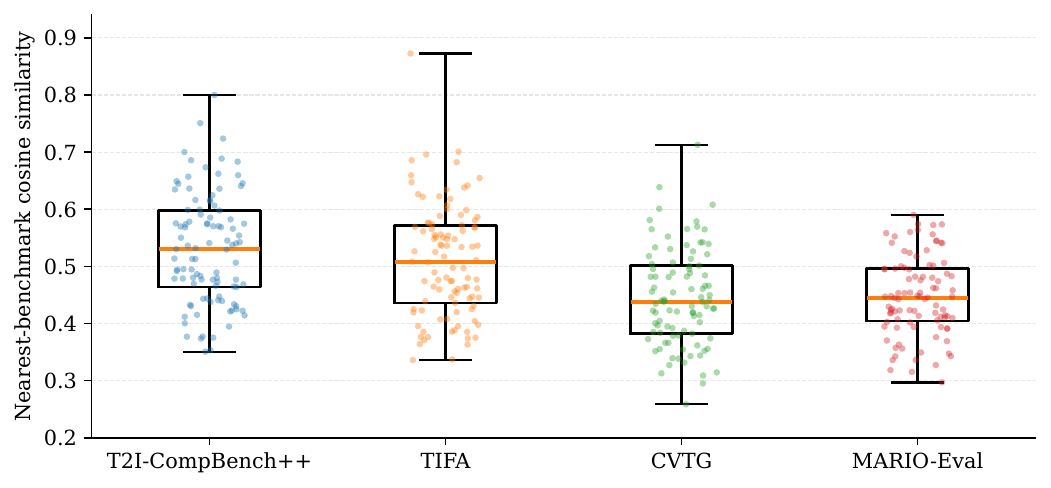}
    \caption{\textbf{Semantic similarity between failure-discovery
    seeds and evaluation benchmarks.}
 }
    \label{fig:prompt_similarity}
\end{wrapfigure}

%% file: Table/cross_model_compo.tex

\begin{table}[!htb]
\centering
\caption{\textbf{Cross-backbone transfer of F-GPS supervision
for image composition.}
SD v1.5 is fine-tuned using preference pairs constructed
with failure programs distilled from SDXL-Base-1.0.
Results are reported in percentages (\%);
higher is better.}
\label{tab:cross_backbone_composition}

\footnotesize
\setlength{\tabcolsep}{4pt}
\renewcommand{\arraystretch}{1.18}

\resizebox{0.68\columnwidth}{!}{%
\begin{tabular}{@{}lcccc@{}}
\toprule
\multirow{2}{*}{\textbf{Training Setting}} &
\multicolumn{2}{c}{\textbf{T2I-CompBench++}} &
\multicolumn{2}{c}{\textbf{TIFA}} \\
\cmidrule(lr){2-3}
\cmidrule(l){4-5}
& \textbf{BLIP-Large} & \textbf{GIT-Large}
& \textbf{BLIP-Large} & \textbf{GIT-Large} \\
\midrule

Base
& 72.0 & 68.8 & 83.0 & 81.1 \\

\rowcolor{tempshading}
\textbf{F-GPS (SDXL-derived)}
& 76.7 & 75.8 & 76.2 & 74.3 \\

\bottomrule
\end{tabular}%
}
\end{table}

\begin{table*}[!htb]
\centering
\caption{\textbf{Cross-backbone transfer of F-GPS supervision
for visual text rendering.}
SD v1.5 is fine-tuned using preference pairs constructed
with failure programs distilled from SDXL-Base-1.0.
All metrics are reported in percentages (\%);
higher is better.}
\label{tab:cross_backbone_text}

\footnotesize
\setlength{\tabcolsep}{5pt}
\renewcommand{\arraystretch}{1.18}

\resizebox{0.96\textwidth}{!}{%
\begin{tabular}{@{}lcccccccccccc@{}}
\toprule
\multirow{2}{*}{\textbf{Training Setting}} &
\multicolumn{6}{c}{\textbf{CVTG}} &
\multicolumn{6}{c}{\textbf{MARIO-Eval}} \\
\cmidrule(lr){2-7}
\cmidrule(l){8-13}

& \textbf{EM} & \textbf{NEM} & \textbf{PSS}
& \textbf{WP} & \textbf{WR} & \textbf{WF1}
& \textbf{EM} & \textbf{NEM} & \textbf{PSS}
& \textbf{WP} & \textbf{WR} & \textbf{WF1} \\
\midrule

Base
& 2.0 & 2.0 & 51.5 & 10.3 & 8.4 & 7.4
& 0.0 & 0.0 & 54.0 & 4.8 & 7.1 & 4.9 \\

\rowcolor{tempshading}
\textbf{F-GPS (SDXL-derived)}
& 2.0 & 2.0 & 51.3 & 11.4 & 8.9 & 8.2
& 1.0 & 1.2 & 55.9 & 6.7 & 9.0 & 6.7 \\

\bottomrule
\end{tabular}%
}
\end{table*}

%% file: sec/08_qual.tex
\subsection{Qualitative Results}
\label{app:qualitative_results_appendixi}
We present additional image-composition comparisons for SD v1.5, SDXL-Base-1.0, and SD3.5-Medium in Figures~\ref{fig:sd15_qual_tifa},~\ref{fig:sd15_qual_t2i},~\ref{fig:sdxl_qual_tifa},~\ref{fig:sdxl_qual_t2i},~\ref{fig:sd3_qual_tifa}, and~\ref{fig:sd3_qual_t2i}. Figure~\ref{fig:dspo_qual_text} provides additional visual text-rendering comparisons using DSPO on SDXL-Base-1.0, complementing the Diffusion-DPO examples in Figure~\ref{fig:qualitative_eg_text} in the main paper.

\input{Figures/sd15_qual_tifa}
\input{Figures/sd15_qual_t2i}
\input{Figures/sdxl_qual_tifa}
\input{Figures/sdxl_qual_t2i}
\begin{figure*}[p]
\centering
\input{Figures/sd3_qual_tifa}

\end{figure*}
\begin{figure*}[p]
\centering
\input{Figures/sd3_qual_t2i}

\end{figure*}
\input{Figures/dspo_qual_text}

%% file: Figures/sd15_qual_tifa.tex
\begin{figure*}[!htb]
\centering

\fontsize{8}{9}\selectfont
\setlength{\tabcolsep}{2pt}
\renewcommand{\arraystretch}{1}

%

\newcommand{\promptcell}[1]{%
    {\centering
    \fontsize{8}{9}\selectfont
    \bfseries
    #1\par}%
}

\begin{tabular}{
>{\centering\arraybackslash}m{0.20\textwidth}
>{\centering\arraybackslash}m{0.14\textwidth}
>{\centering\arraybackslash}m{0.14\textwidth}
>{\centering\arraybackslash}m{0.14\textwidth}
>{\centering\arraybackslash}m{0.14\textwidth}
>{\centering\arraybackslash}m{0.14\textwidth}
}


&
\textbf{Base} &
\textbf{SFT} &
\begin{tabular}[c]{@{}c@{}}
\textbf{Diff.-DPO} \\
\textbf{with MG}
\end{tabular} &
\begin{tabular}[c]{@{}c@{}}
\textbf{Diff.-DPO} \\
\textbf{with MG+RS}
\end{tabular} &
\begin{tabular}[c]{@{}c@{}}
\textbf{Diff.-DPO} \\
\textbf{with F-GPS}
\end{tabular}
\\[0.4em]


\promptcell{
Three-quarters front view of a red 1997 Corvette coming around a curve in a
mountain road and looking over a green valley on a cloudy day.
}
&
\includegraphics[width=0.14\textwidth]{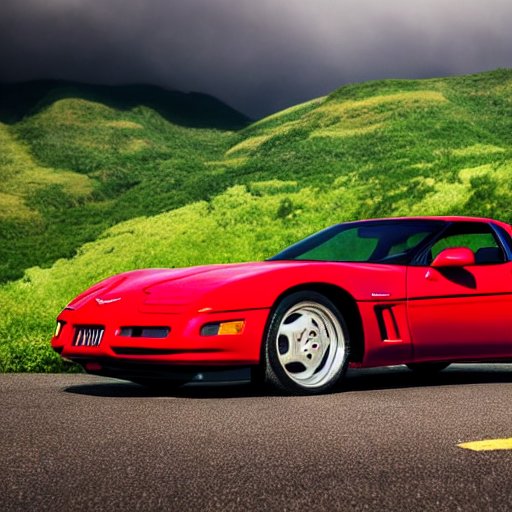} &
\includegraphics[width=0.14\textwidth]{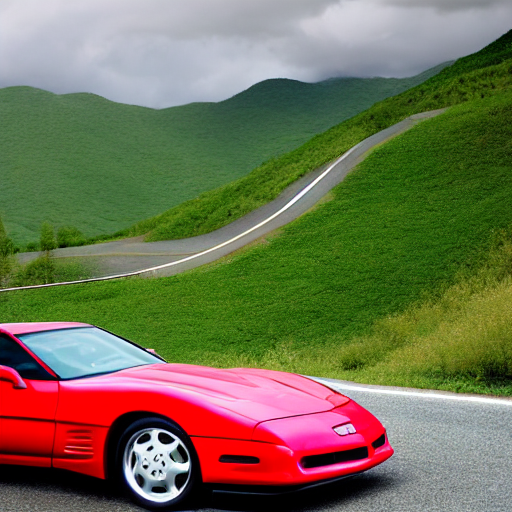} &
\includegraphics[width=0.14\textwidth]{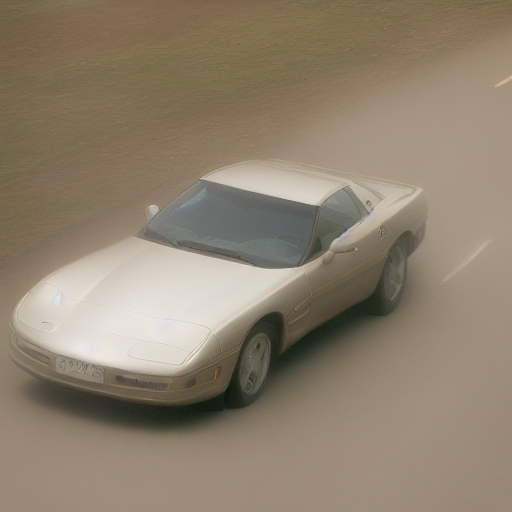} &
\includegraphics[width=0.14\textwidth]{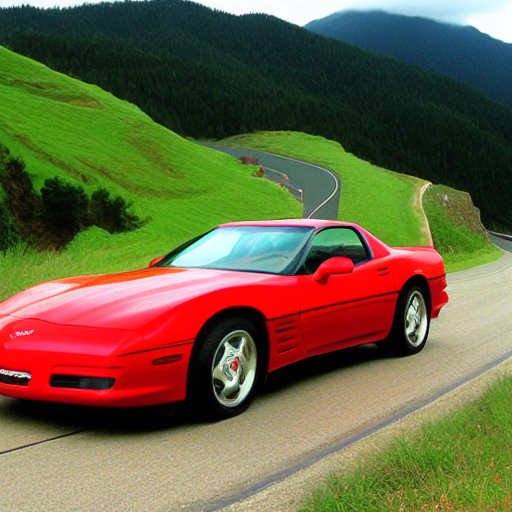} &
\includegraphics[width=0.14\textwidth]{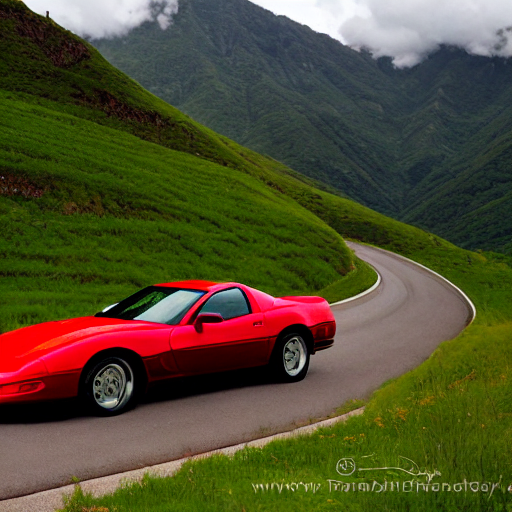}
\\[0.5em]


\promptcell{
A crescent moon viewed between tree branches at night.
}
&
\includegraphics[width=0.14\textwidth]{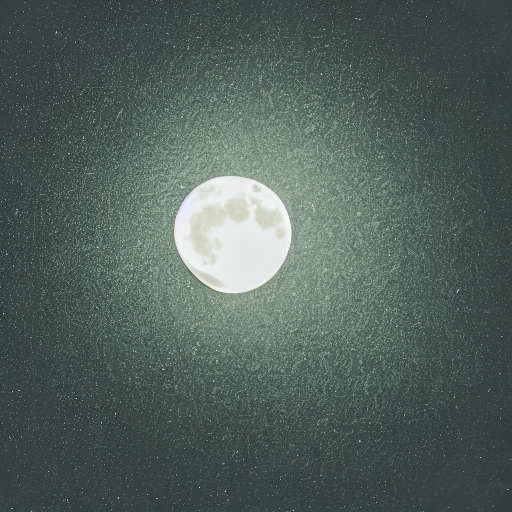} &
\includegraphics[width=0.14\textwidth]{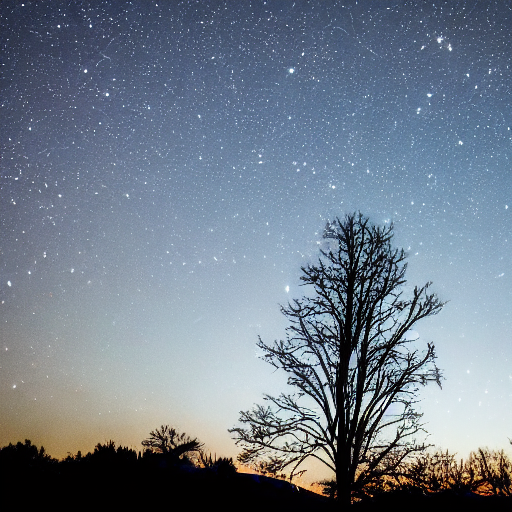} &
\includegraphics[width=0.14\textwidth]{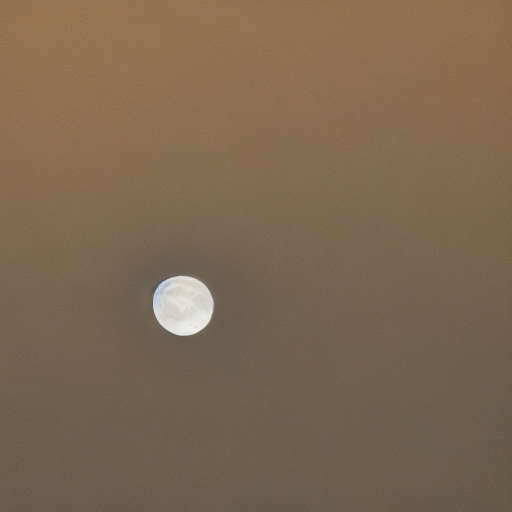} &
\includegraphics[width=0.14\textwidth]{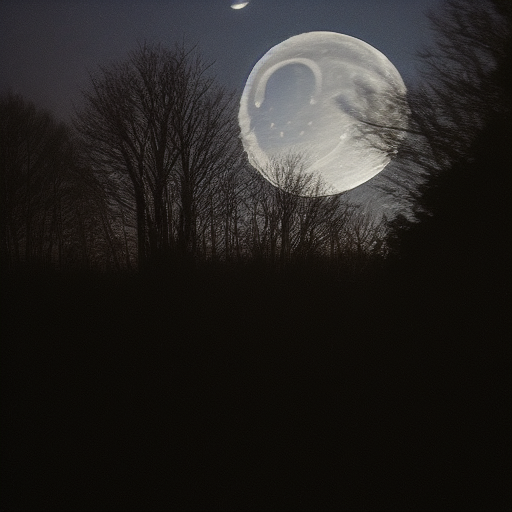} &
\includegraphics[width=0.14\textwidth]{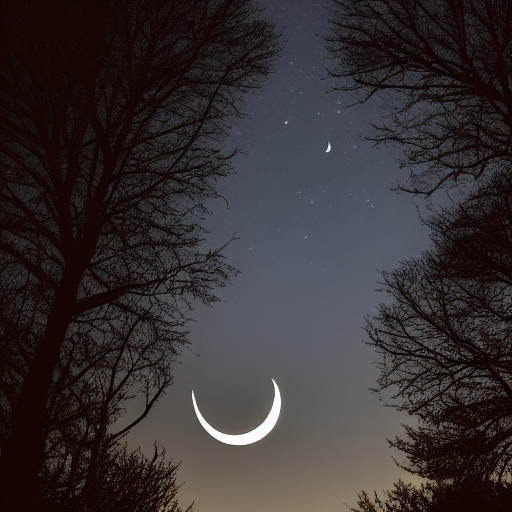}
\\[0.5em]


\promptcell{
Three people separated by a short distance skiing on a ski slope.
}
&
\includegraphics[width=0.14\textwidth]{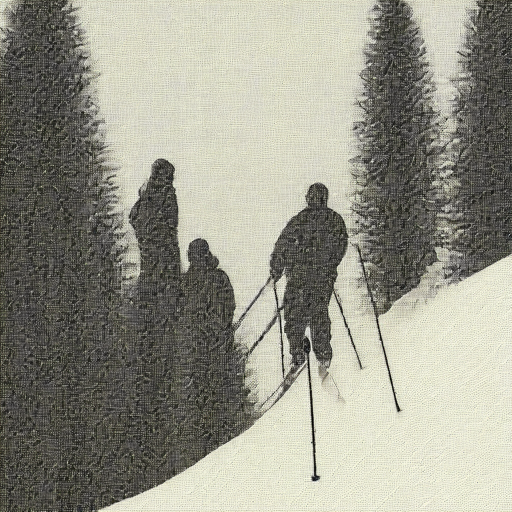} &
\includegraphics[width=0.14\textwidth]{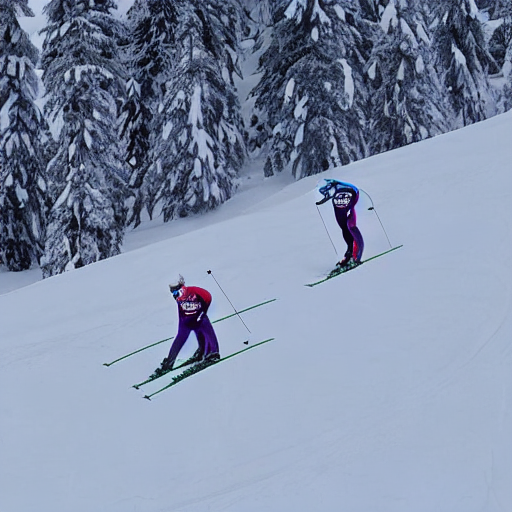} &
\includegraphics[width=0.14\textwidth]{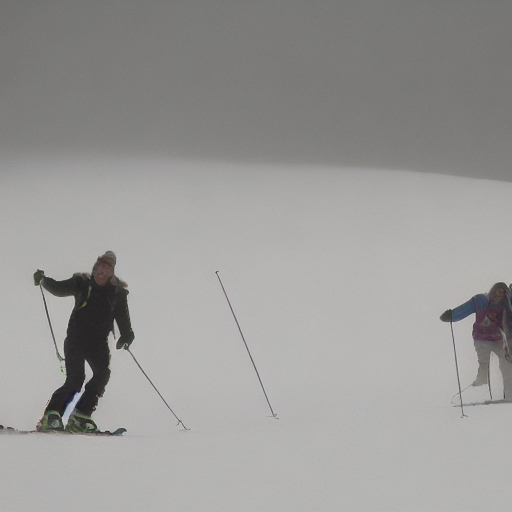} &
\includegraphics[width=0.14\textwidth]{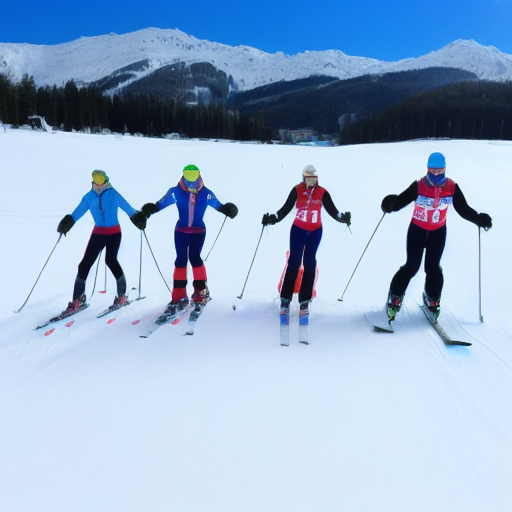} &
\includegraphics[width=0.14\textwidth]{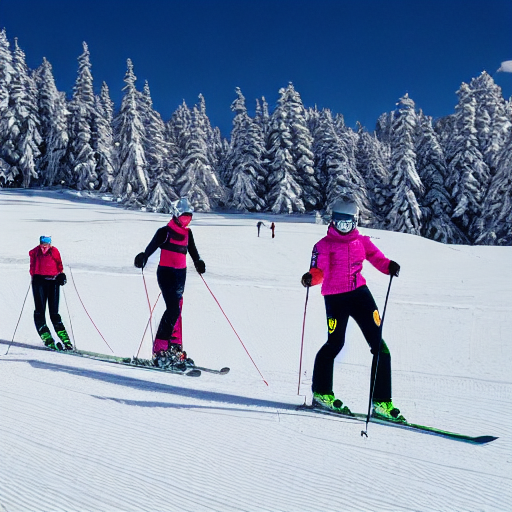}
\\

\end{tabular}

\caption{
\textbf{Qualitative results on the TIFA benchmark for SD v1.5.}
Each row highlights a different compositional requirement.
\textbf{Top:} the prompt requires a red Corvette on a curved mountain road
overlooking a green valley; F-GPS better preserves the specified vehicle
appearance together with the surrounding road and landscape. \textbf{Middle:} the prompt requires a crescent moon viewed between tree
branches at night; F-GPS captures both the crescent shape and the requested
placement, whereas several alternatives render a circular or full moon or fail
to satisfy the spatial relation.
\textbf{Bottom:} the prompt specifies three people skiing with short separation
between them; F-GPS better preserves the requested count and relative spacing.
}

\label{fig:sd15_qual_tifa}

\end{figure*}

%% file: Figures/sd15_qual_t2i.tex
\begin{figure*}[!htb]
\centering

\fontsize{8}{9}\selectfont
\setlength{\tabcolsep}{2pt}
\renewcommand{\arraystretch}{1}


\newcommand{\promptcell}[1]{%
    {\centering
    \fontsize{8}{9}\selectfont
    \bfseries
    #1\par}%
}

\begin{tabular}{
>{\centering\arraybackslash}m{0.20\textwidth}
>{\centering\arraybackslash}m{0.14\textwidth}
>{\centering\arraybackslash}m{0.14\textwidth}
>{\centering\arraybackslash}m{0.14\textwidth}
>{\centering\arraybackslash}m{0.14\textwidth}
>{\centering\arraybackslash}m{0.14\textwidth}
}


&
\textbf{Base} &
\textbf{SFT} &
\begin{tabular}[c]{@{}c@{}}
\textbf{Diff.-DPO} \\
\textbf{with MG}
\end{tabular} &
\begin{tabular}[c]{@{}c@{}}
\textbf{Diff.-DPO} \\
\textbf{with MG+RS}
\end{tabular} &
\begin{tabular}[c]{@{}c@{}}
\textbf{Diff.-DPO} \\
\textbf{with F-GPS}
\end{tabular}
\\[0.4em]


\promptcell{
A green apple and a blue vase.
}
&
\includegraphics[width=0.14\textwidth]{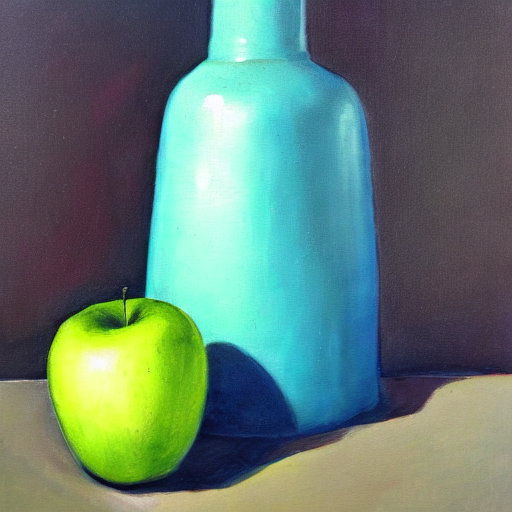} &
\includegraphics[width=0.14\textwidth]{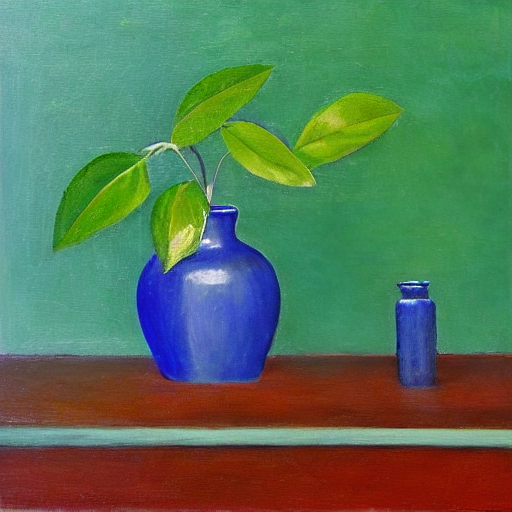} &
\includegraphics[width=0.14\textwidth]{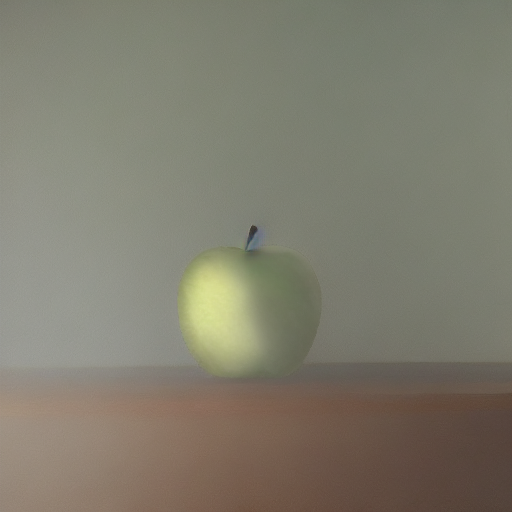} &
\includegraphics[width=0.14\textwidth]{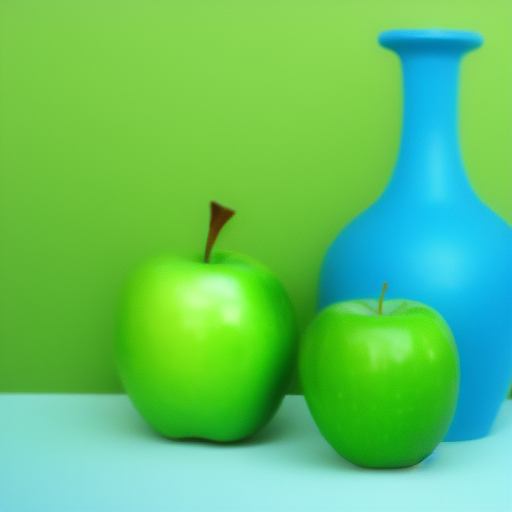} &
\includegraphics[width=0.14\textwidth]{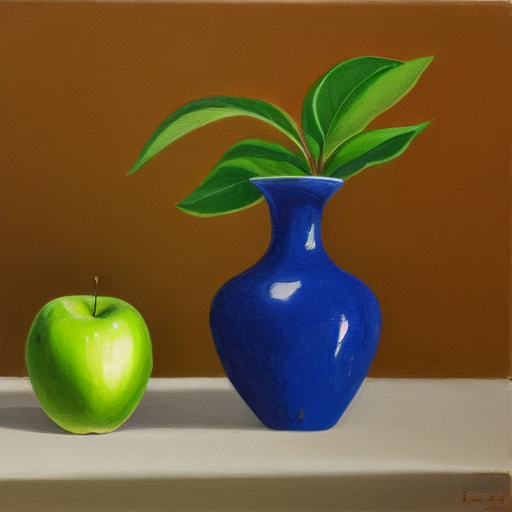}
\\[0.5em]


\promptcell{
A bird on side of a balloon.
}
&
\includegraphics[width=0.14\textwidth]{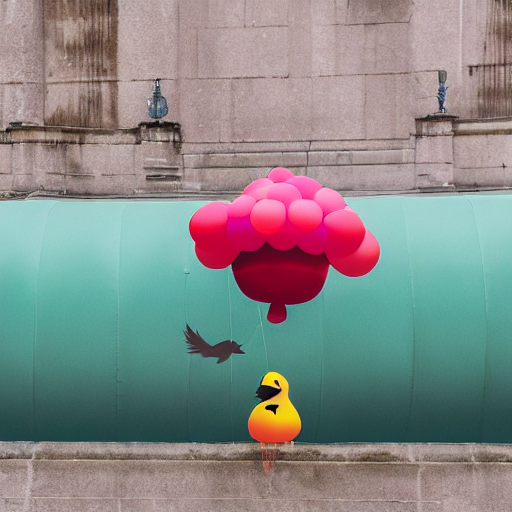} &
\includegraphics[width=0.14\textwidth]{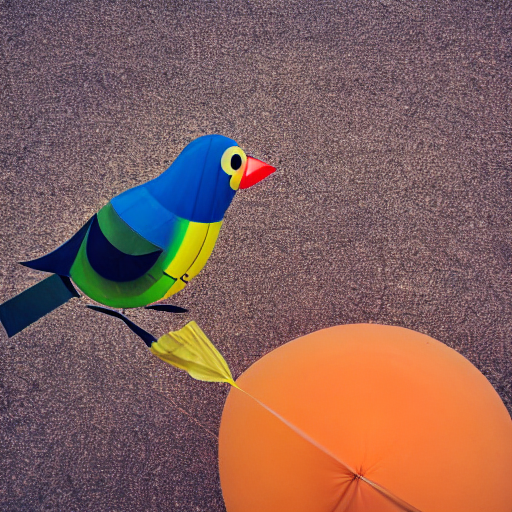} &
\includegraphics[width=0.14\textwidth]{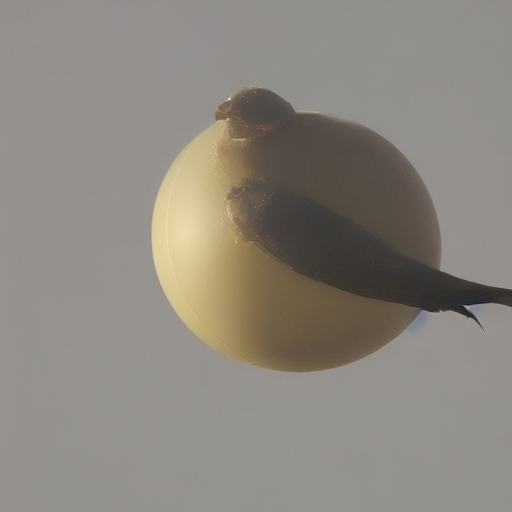} &
\includegraphics[width=0.14\textwidth]{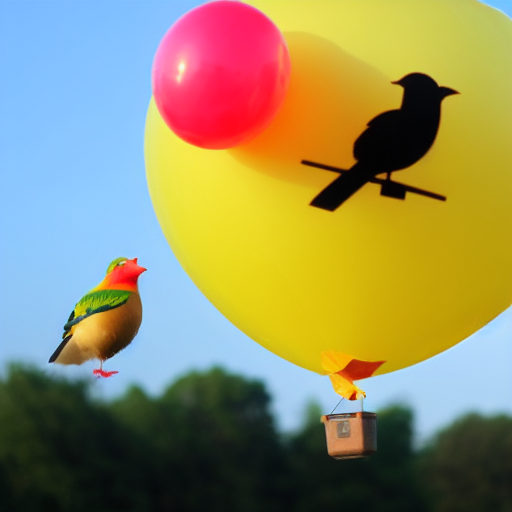} &
\includegraphics[width=0.14\textwidth]{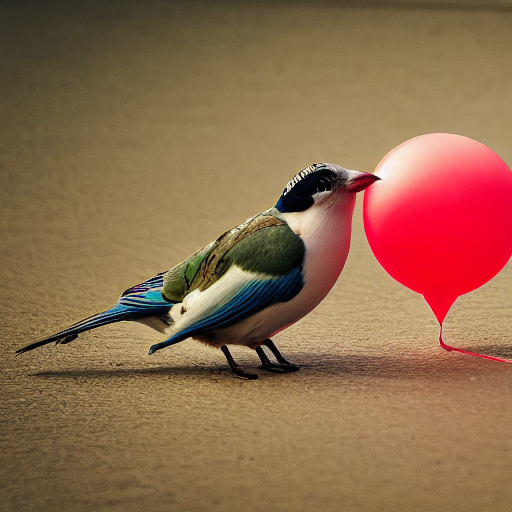}
\\[0.5em]


\promptcell{
A pig behind a boy.
}
&
\includegraphics[width=0.14\textwidth]{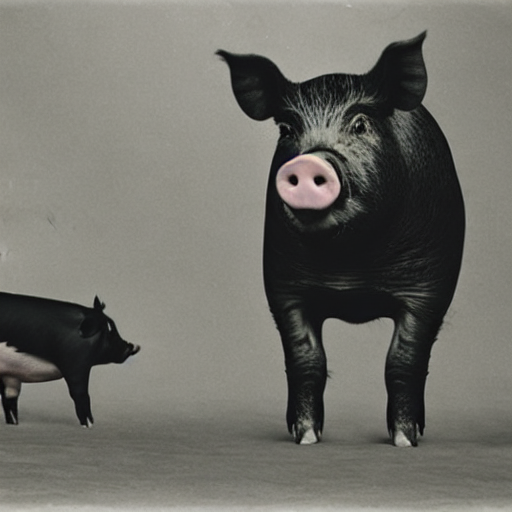} &
\includegraphics[width=0.14\textwidth]{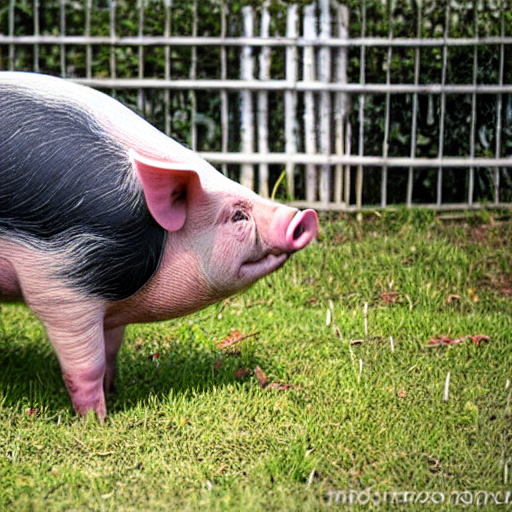} &
\includegraphics[width=0.14\textwidth]{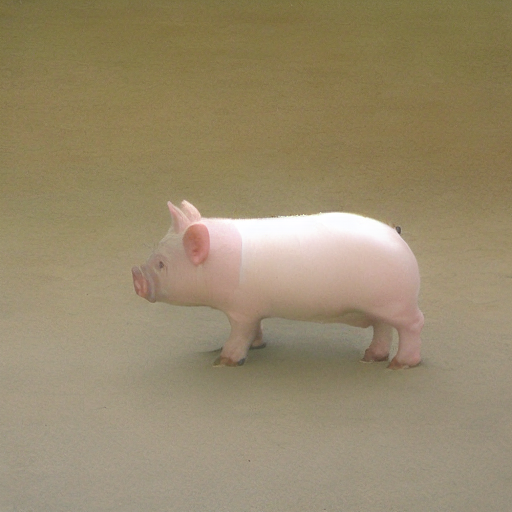} &
\includegraphics[width=0.14\textwidth]{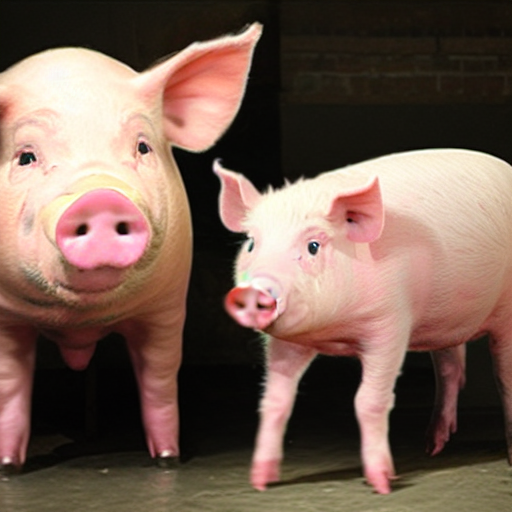} &
\includegraphics[width=0.14\textwidth]{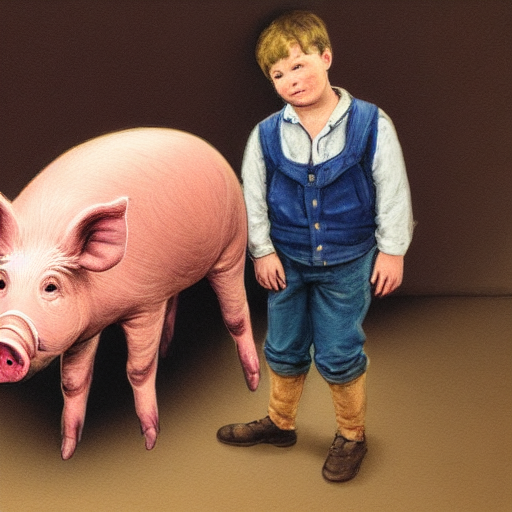}
\\

\end{tabular}

\caption{
\textbf{Qualitative results on T2I-CompBench++ for SD v1.5.}
Each row illustrates a different compositional requirement.
\textbf{Top:} the prompt requires a green apple together with a blue vase;
F-GPS preserves both requested objects and their attributes, while alternative
outputs omit an object, alter its appearance, or introduce additional elements.
\textbf{Middle:} the prompt specifies a bird positioned beside a balloon;
F-GPS more clearly preserves the two requested entities and their relative
placement. \textbf{Bottom:} the prompt requires both a pig and a boy with a specified
relative relation; several alternatives omit the boy entirely, while F-GPS
retains both requested entities.
}
\label{fig:sd15_qual_t2i}

\end{figure*}

%% file: Figures/sdxl_qual_tifa.tex
\begin{figure*}[!htb]
\centering

\fontsize{8}{9}\selectfont
\setlength{\tabcolsep}{2pt}
\renewcommand{\arraystretch}{1}

\newcommand{\promptcellsdxltifa}[1]{%
    {\centering
    \fontsize{8}{9}\selectfont
    \bfseries
    #1\par}%
}

\begin{tabular}{
>{\centering\arraybackslash}m{0.20\textwidth}
>{\centering\arraybackslash}m{0.14\textwidth}
>{\centering\arraybackslash}m{0.14\textwidth}
>{\centering\arraybackslash}m{0.14\textwidth}
>{\centering\arraybackslash}m{0.14\textwidth}
>{\centering\arraybackslash}m{0.14\textwidth}
}

&
\textbf{Base} &
\textbf{SFT} &
\begin{tabular}[c]{@{}c@{}}
\textbf{Diff.-DPO} \\
\textbf{with MG}
\end{tabular} &
\begin{tabular}[c]{@{}c@{}}
\textbf{Diff.-DPO} \\
\textbf{with MG+RS}
\end{tabular} &
\begin{tabular}[c]{@{}c@{}}
\textbf{Diff.-DPO} \\
\textbf{with F-GPS}
\end{tabular}
\\[0.4em]

\promptcellsdxltifa{
A stop sign with a blue background.
}
&
\includegraphics[width=0.14\textwidth]{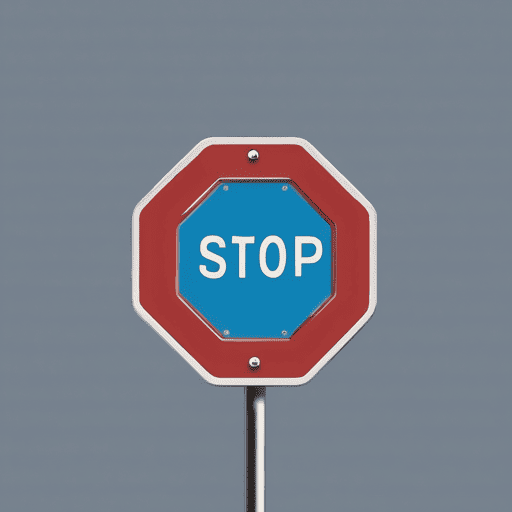} &
\includegraphics[width=0.14\textwidth]{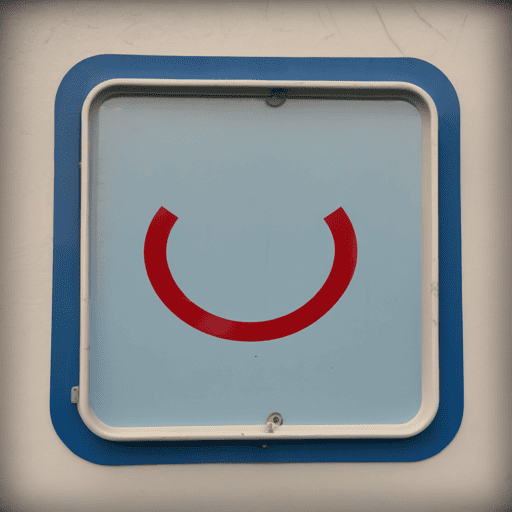} &
\includegraphics[width=0.14\textwidth]{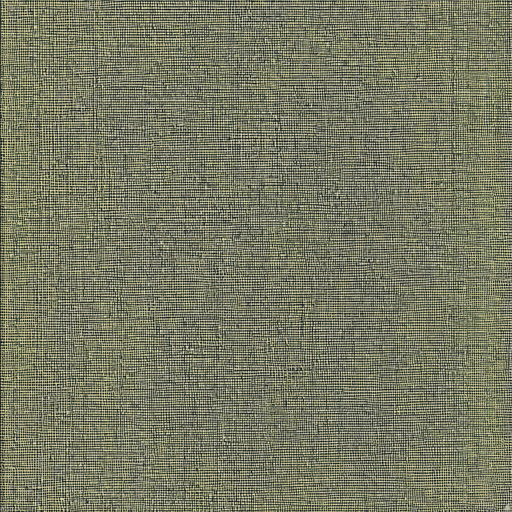} &
\includegraphics[width=0.14\textwidth]{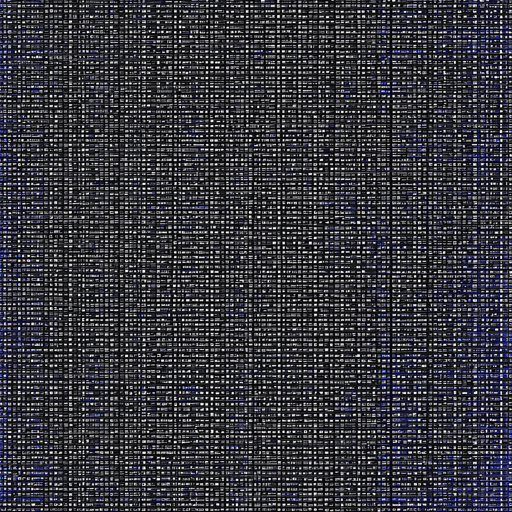} &
\includegraphics[width=0.14\textwidth]{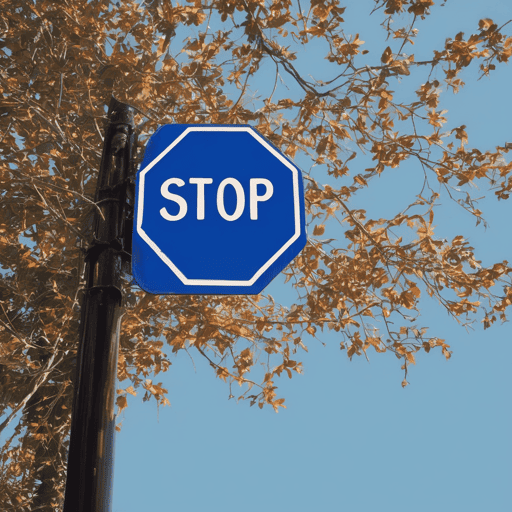}
\\[0.5em]

\promptcellsdxltifa{
Three green peppers.
}
&
\includegraphics[width=0.14\textwidth]{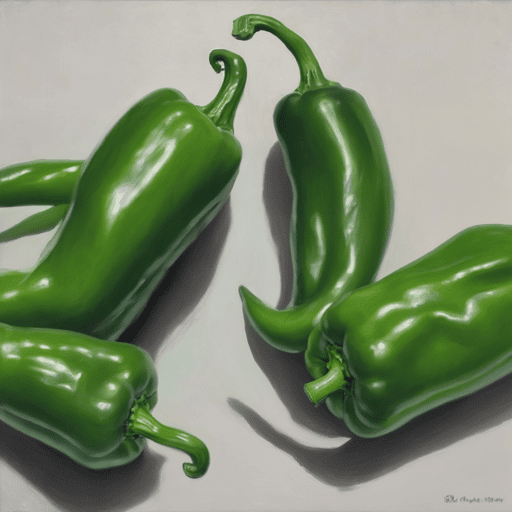} &
\includegraphics[width=0.14\textwidth]{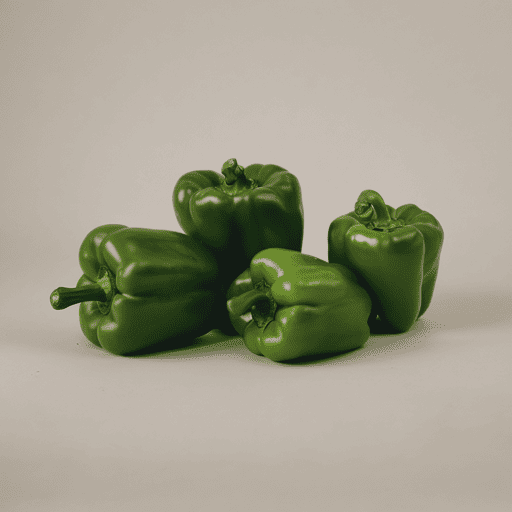} &
\includegraphics[width=0.14\textwidth]{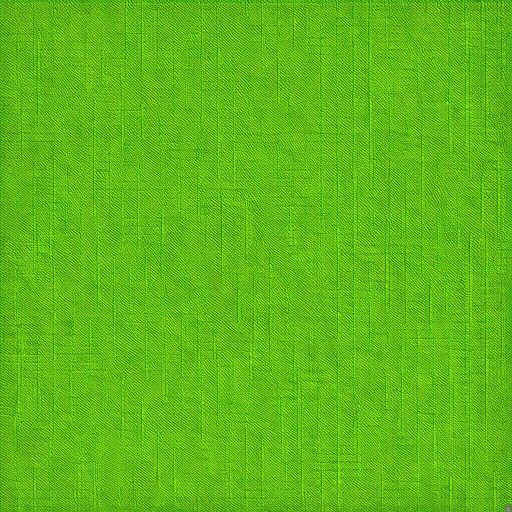} &
\includegraphics[width=0.14\textwidth]{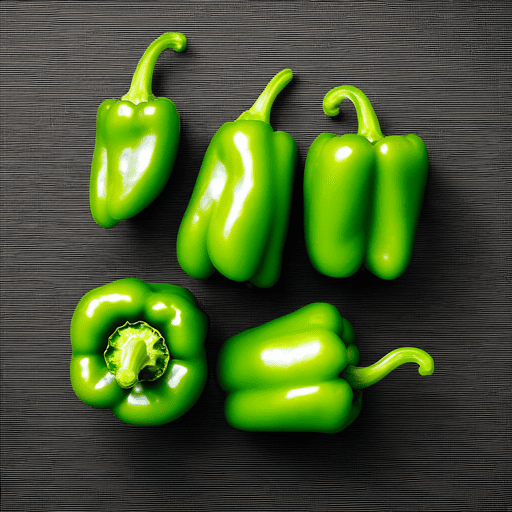} &
\includegraphics[width=0.14\textwidth]{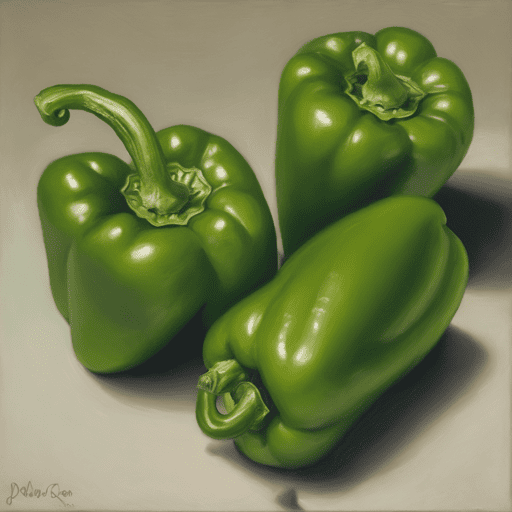}
\\[0.5em]

\promptcellsdxltifa{
A photo of a backpack and a train; the train is to the left of the backpack.
}
&
\includegraphics[width=0.14\textwidth]{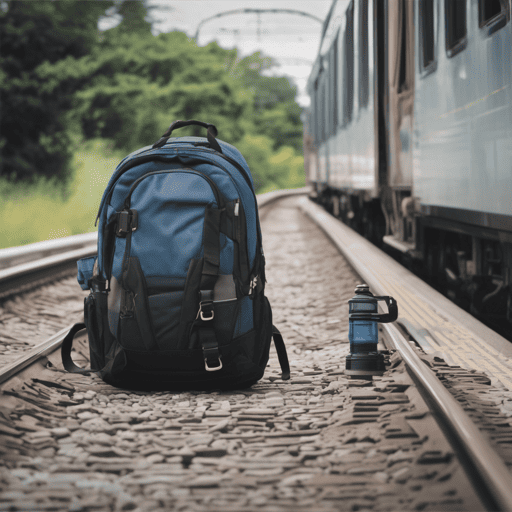} &
\includegraphics[width=0.14\textwidth]{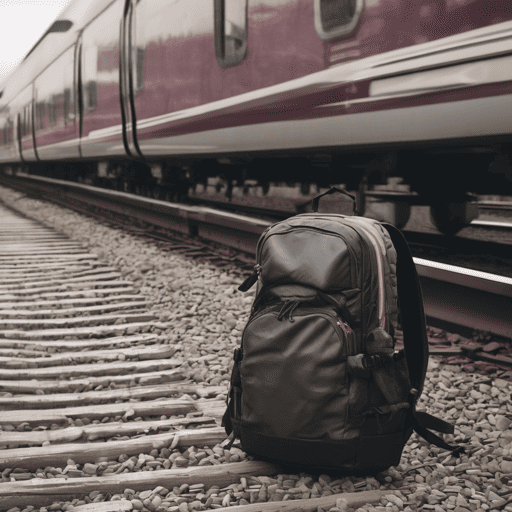} &
\includegraphics[width=0.14\textwidth]{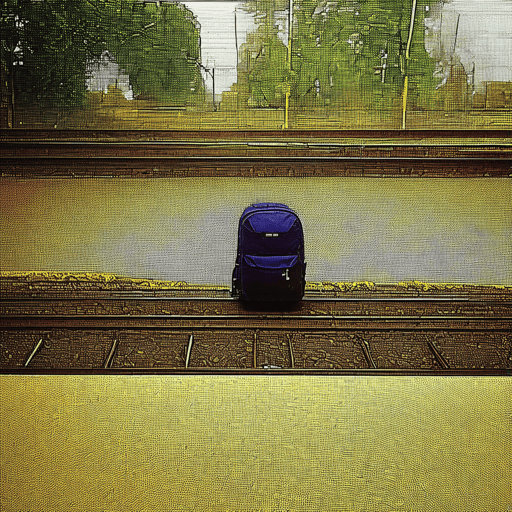} &
\includegraphics[width=0.14\textwidth]{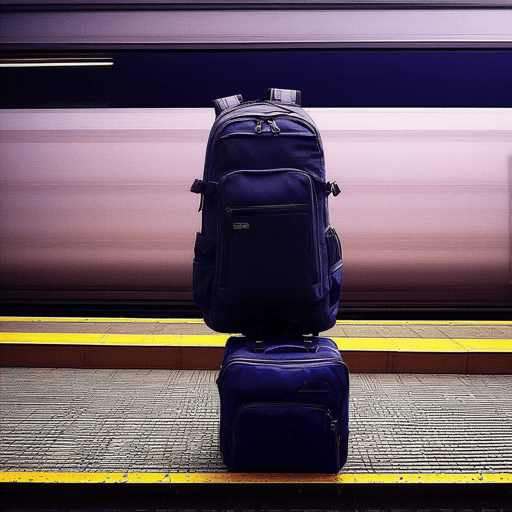} &
\includegraphics[width=0.14\textwidth]{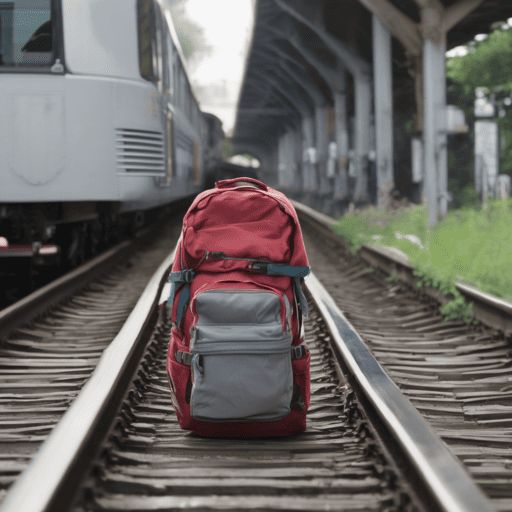}
\\

\end{tabular}

\caption{
\textbf{Qualitative results on the TIFA benchmark for SDXL-Base.}
Each row highlights a different compositional requirement.
\textbf{Top:} the prompt requires a stop sign together with a blue background; F-GPS better preserves both the requested object identity and the specified background attribute, whereas the alternative outputs either miss the stop-sign structure or fail to reflect the intended background condition.
\textbf{Middle:} the prompt specifies exactly three green peppers; F-GPS more accurately preserves both the required count and the object attribute, while alternative outputs exhibit incorrect counts, degenerate generations, or less faithful object configurations.
\textbf{Bottom:} the prompt requires both a backpack and a train with the train positioned to the left of the backpack; F-GPS more closely reflects the requested entities and their relative arrangement, while the alternative outputs either weaken the spatial relation or fail to clearly satisfy the intended composition.
}
\label{fig:sdxl_qual_tifa}
\end{figure*}

%% file: Figures/sdxl_qual_t2i.tex
\begin{figure*}[!htb]
\centering
\fontsize{8}{9}\selectfont
\setlength{\tabcolsep}{2pt}
\renewcommand{\arraystretch}{1}

\newcommand{\promptcell}[1]{%
    {\centering
    \fontsize{8}{9}\selectfont
    \bfseries
    #1\par}%
}

\begin{tabular}{>{\centering\arraybackslash}m{0.20\textwidth}
                >{\centering\arraybackslash}m{0.14\textwidth}
                >{\centering\arraybackslash}m{0.14\textwidth}
                >{\centering\arraybackslash}m{0.14\textwidth}
                >{\centering\arraybackslash}m{0.14\textwidth}
                >{\centering\arraybackslash}m{0.14\textwidth}}

\textbf{} &
\textbf{Base} &
\textbf{SFT} &
\begin{tabular}[c]{@{}c@{}}
\textbf{Diff.-DPO} \\
\textbf{with MG}
\end{tabular} &
\begin{tabular}[c]{@{}c@{}}
\textbf{Diff.-DPO} \\
\textbf{with MG+RS}
\end{tabular} &
\begin{tabular}[c]{@{}c@{}}
\textbf{Diff.-DPO} \\
\textbf{with F-GPS}
\end{tabular} \\[0.4em]

\promptcell{A child is holding a balloon at a birthday party.}
&
\includegraphics[width=0.14\textwidth]{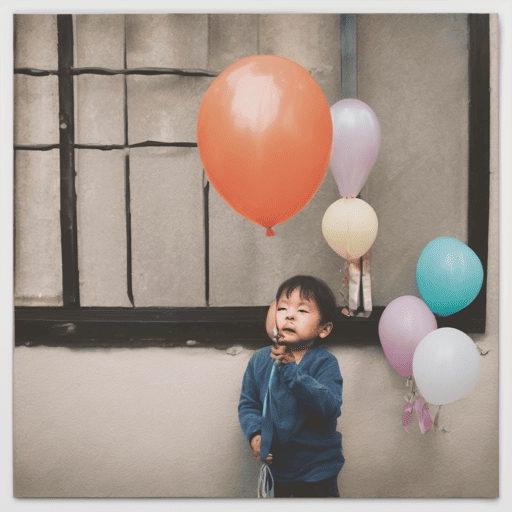} &
\includegraphics[width=0.14\textwidth]{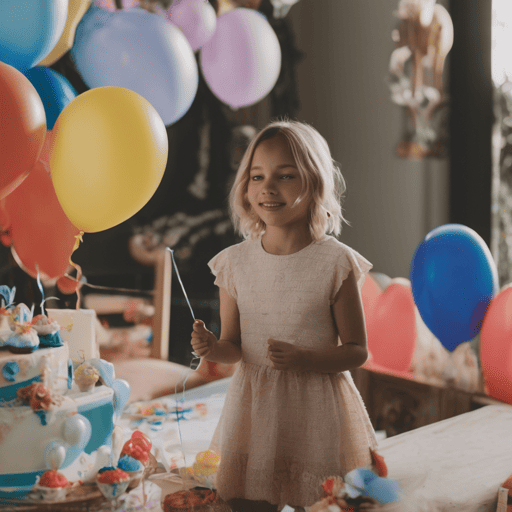} &
\includegraphics[width=0.14\textwidth]{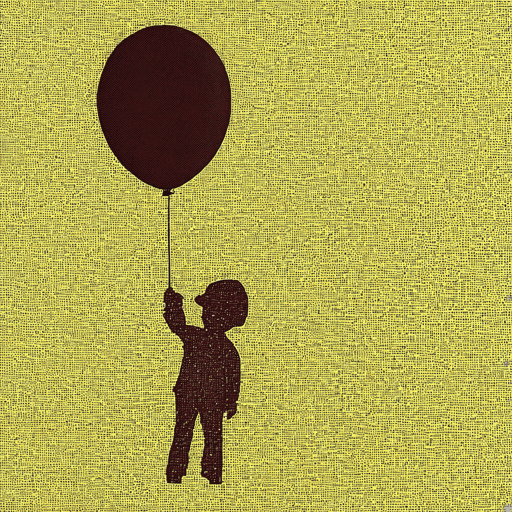} &
\includegraphics[width=0.14\textwidth]{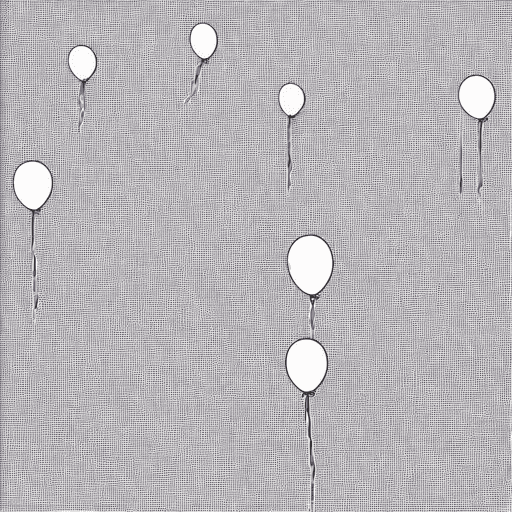} &
\includegraphics[width=0.14\textwidth]{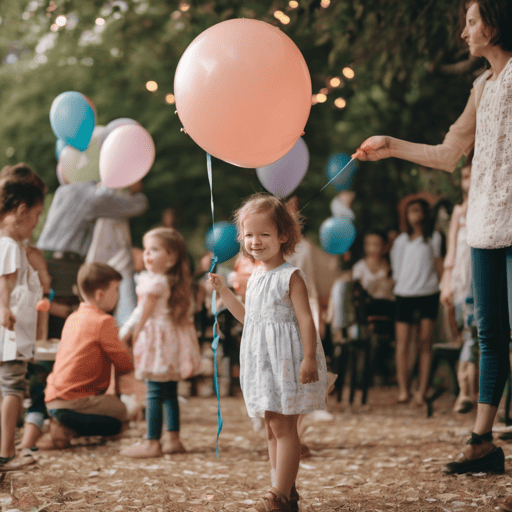} \\[0.5em]

\promptcell{A father is teaching his son how to ride a bike in the park.}
&
\includegraphics[width=0.14\textwidth]{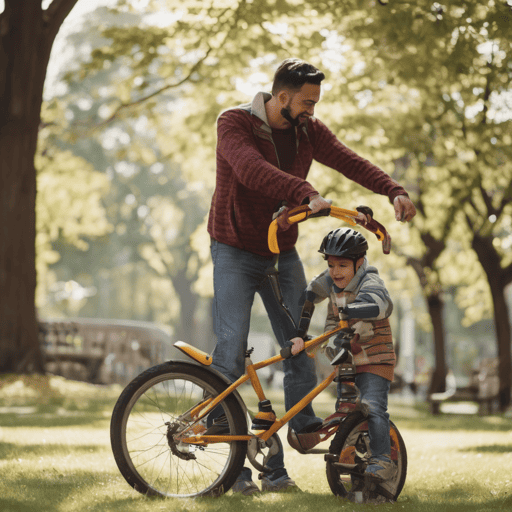} &
\includegraphics[width=0.14\textwidth]{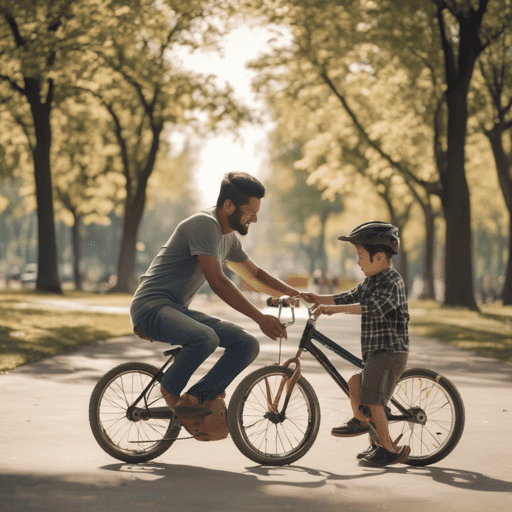} &
\includegraphics[width=0.14\textwidth]{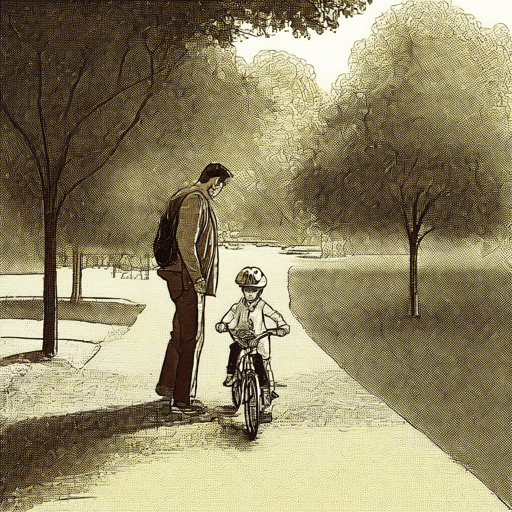} &
\includegraphics[width=0.14\textwidth]{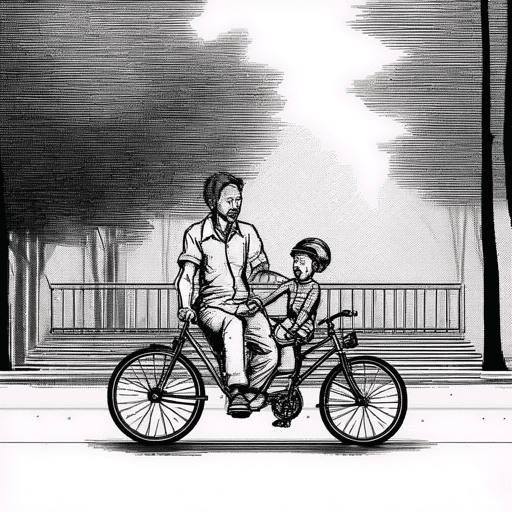} &
\includegraphics[width=0.14\textwidth]{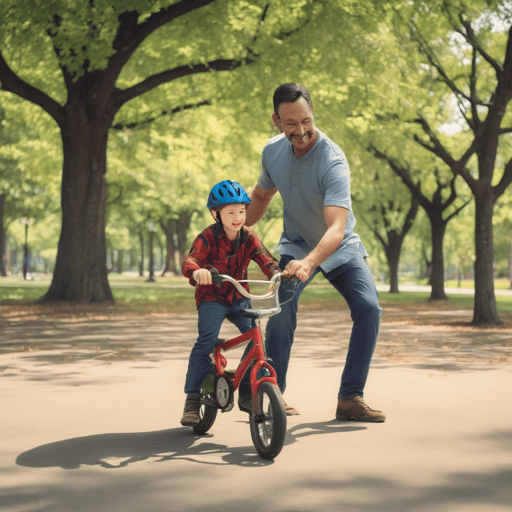} \\[0.5em]

\promptcell{A small stop sign and a pyramidal paperweight.}
&
\includegraphics[width=0.14\textwidth]{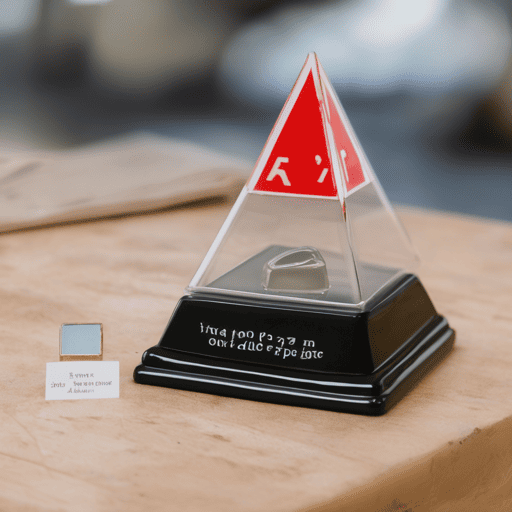} &
\includegraphics[width=0.14\textwidth]{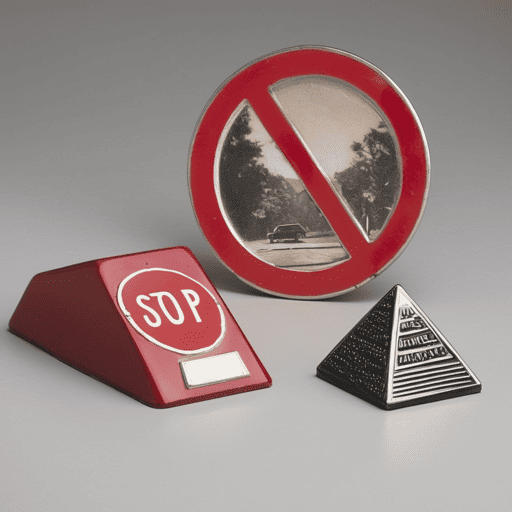} &
\includegraphics[width=0.14\textwidth]{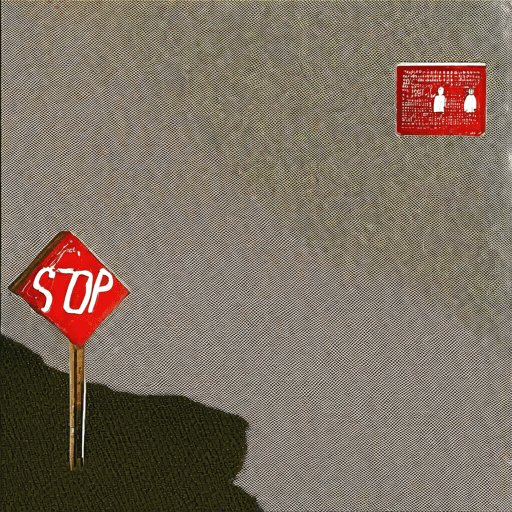} &
\includegraphics[width=0.14\textwidth]{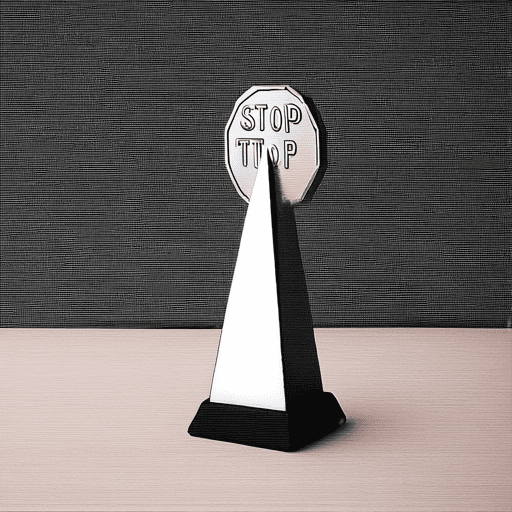} &
\includegraphics[width=0.14\textwidth]{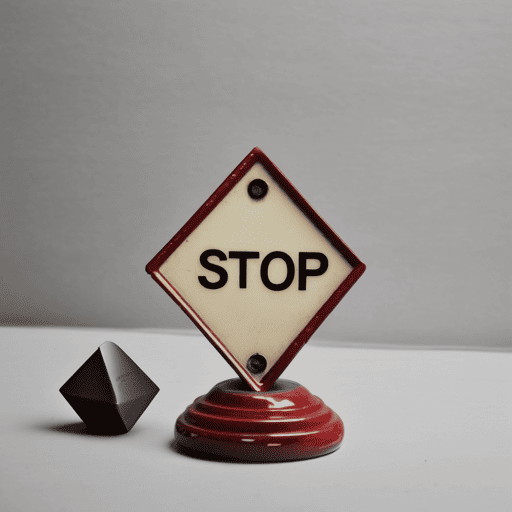} \\

\end{tabular}

\caption{
\textbf{Qualitative results on the T2ICompBench++ benchmark for SDXL-Base.}
Each row highlights a different compositional requirement.
\textbf{Top:} the prompt requires a child holding a balloon in a birthday-party setting; F-GPS better preserves the central subject--object relation together with the surrounding event context, whereas alternative outputs weaken the interaction or fail to reflect the intended scene.
\textbf{Middle:} the prompt specifies a father teaching his son to ride a bike in the park; F-GPS more clearly captures the two-person interaction and the intended activity, while alternative outputs are less consistent in preserving the relational structure and scene semantics.
\textbf{Bottom:} the prompt requires both a small stop sign and a pyramidal paperweight; F-GPS better satisfies the requested object combination and relative visual specificity.
}
\label{fig:sdxl_qual_t2i}
\end{figure*}

%% file: Figures/sd3_qual_tifa.tex
\begingroup
\centering
\fontsize{9}{11}\selectfont
\setlength{\tabcolsep}{2pt}
\renewcommand{\arraystretch}{1}

\begin{tabular}{>{\centering\arraybackslash}m{0.26\textwidth}
                >{\centering\arraybackslash}m{0.17\textwidth}
                >{\centering\arraybackslash}m{0.17\textwidth}
                >{\centering\arraybackslash}m{0.17\textwidth}
                >{\centering\arraybackslash}m{0.17\textwidth}}

\textbf{} &
\textbf{Base} &
\begin{tabular}[c]{@{}c@{}}
\textbf{Diff.-DPO} \\
\textbf{with} \\
\textbf{MG}
\end{tabular} &
\begin{tabular}[c]{@{}c@{}}
\textbf{Diff.-DPO} \\
\textbf{with} \\
\textbf{MG+RS}
\end{tabular} &
\begin{tabular}[c]{@{}c@{}}
\textbf{Diff.-DPO} \\
\textbf{with} \\
\textbf{F-GPS}
\end{tabular} \\[0.3em]

\parbox{0.26\textwidth}{
\centering
\fontsize{9}{11}\selectfont
\textbf{Two cups of coffee, one with latte art of a map of United States. The other has latte art of a map of Africa.}
}
&
\includegraphics[width=0.17\textwidth]{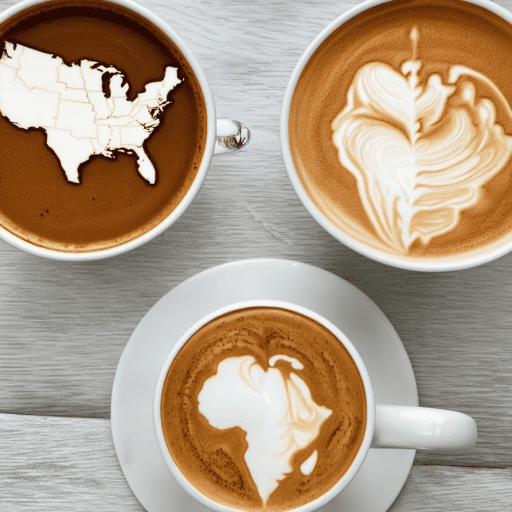} &
\includegraphics[width=0.17\textwidth]{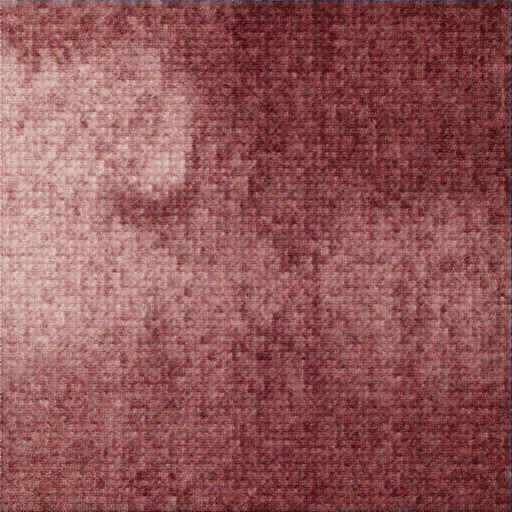} &
\includegraphics[width=0.17\textwidth]{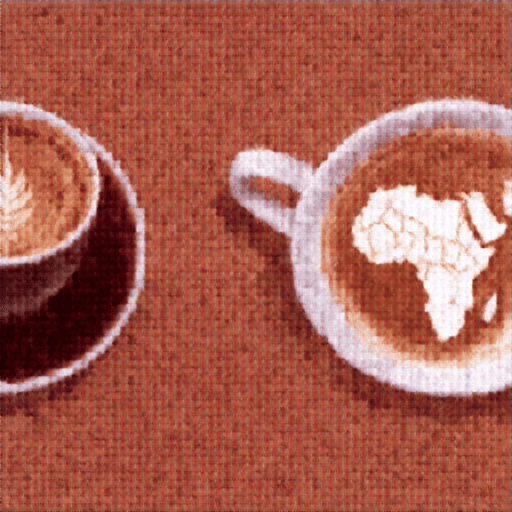} &
\includegraphics[width=0.17\textwidth]{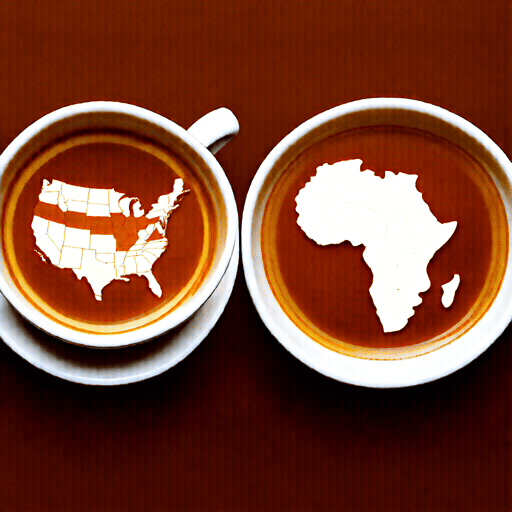} \\

\parbox{0.26\textwidth}{
\centering
\fontsize{9}{11}\selectfont
\textbf{A photo of dining table and fire hydrant; fire hydrant is left to dining table.}
}
&
\includegraphics[width=0.17\textwidth]{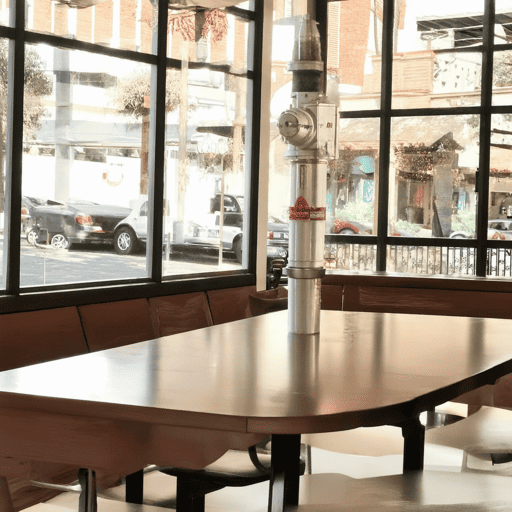} &
\includegraphics[width=0.17\textwidth]{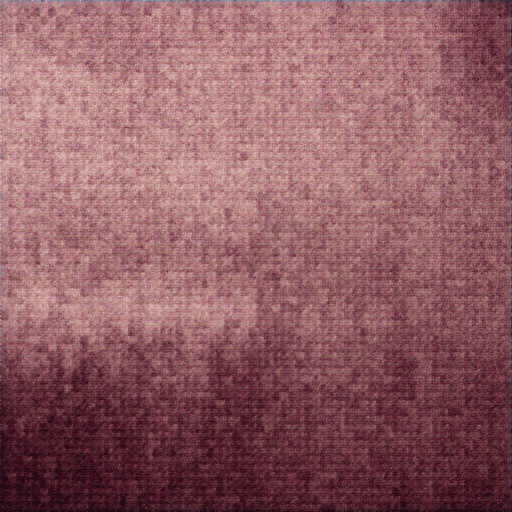} &
\includegraphics[width=0.17\textwidth]{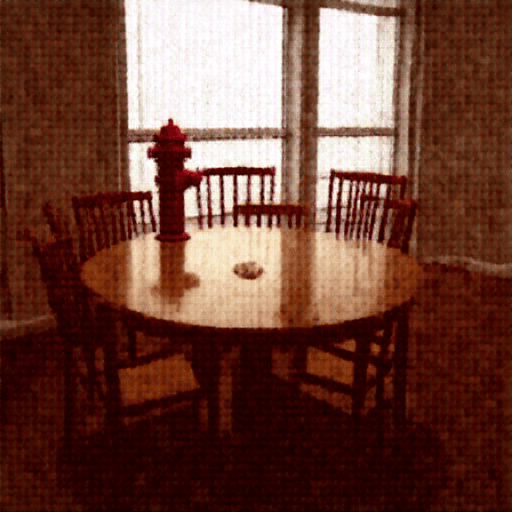} &
\includegraphics[width=0.17\textwidth]{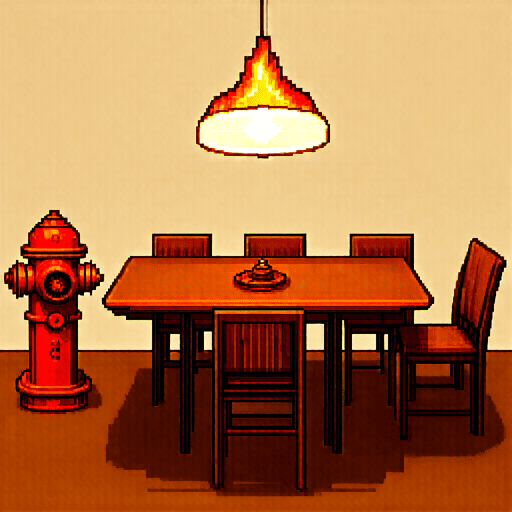} \\

\parbox{0.26\textwidth}{
\centering
\fontsize{9}{11}\selectfont
\textbf{A yellow dump truck filled with soccer balls driving in a coral reef. a blue whale looms in the background.}
}
&
\includegraphics[width=0.17\textwidth]{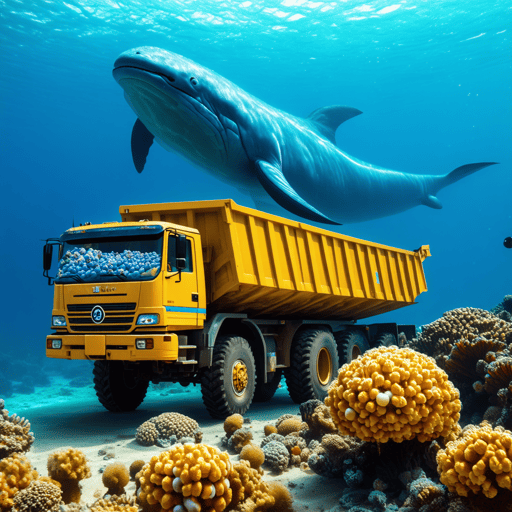} &
\includegraphics[width=0.17\textwidth]{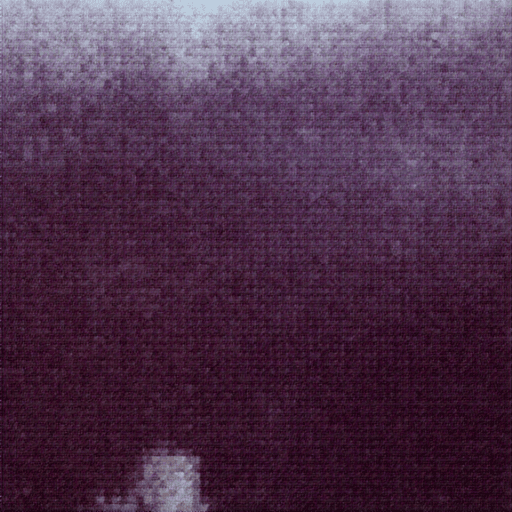} &
\includegraphics[width=0.17\textwidth]{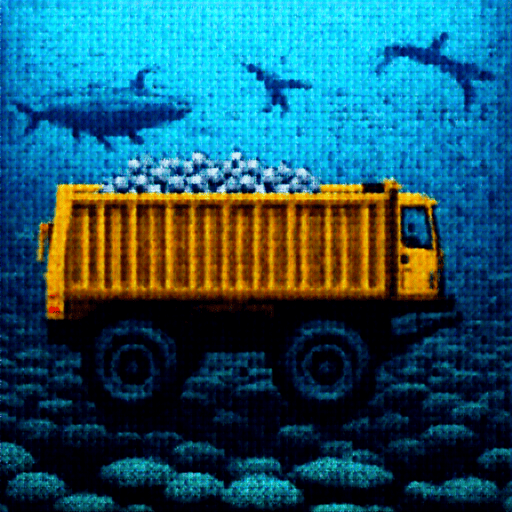} &
\includegraphics[width=0.17\textwidth]{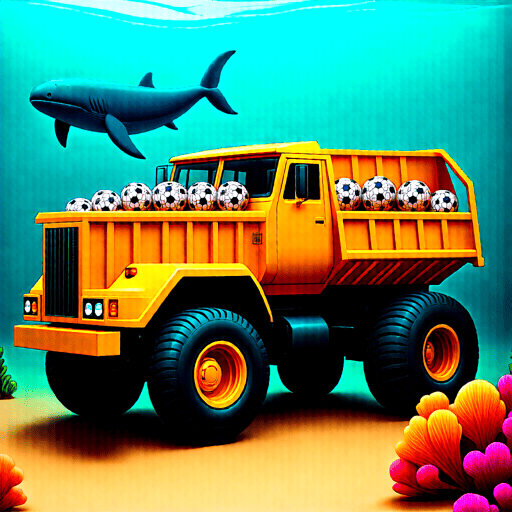} \\

\parbox{0.26\textwidth}{
\centering
\fontsize{9}{11}\selectfont
\textbf{A photo of dog and traffic light; traffic light is left to dog.}
}
&
\includegraphics[width=0.17\textwidth]{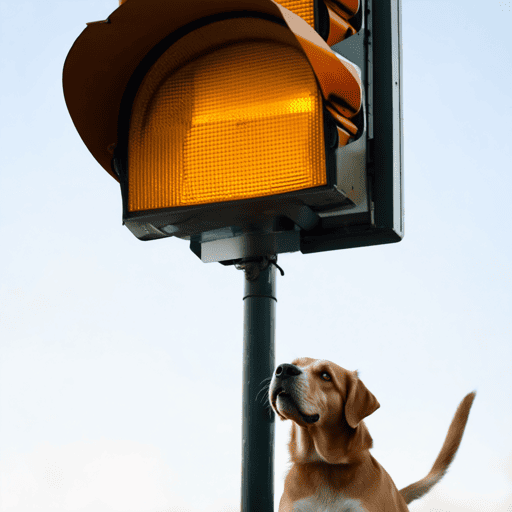} &
\includegraphics[width=0.17\textwidth]{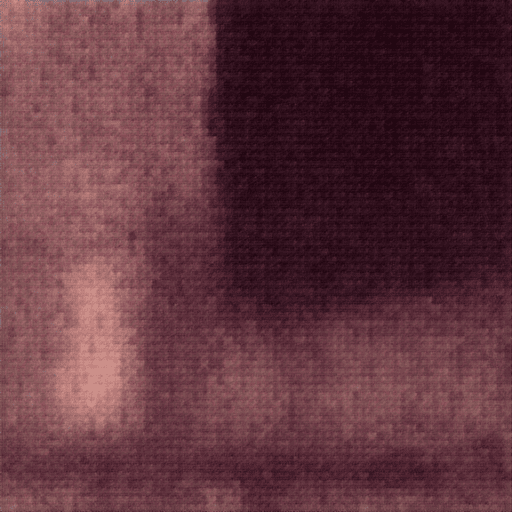} &
\includegraphics[width=0.17\textwidth]{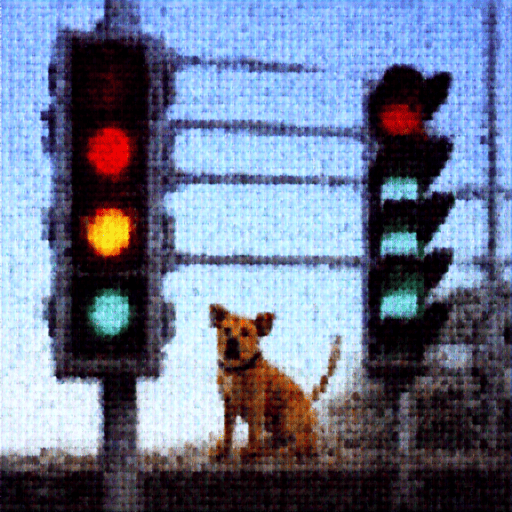} &
\includegraphics[width=0.17\textwidth]{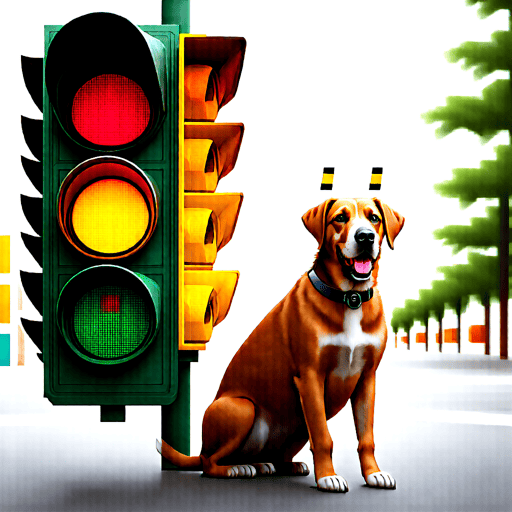} \\

\parbox{0.26\textwidth}{
\centering
\fontsize{9}{11}\selectfont
\textbf{A photo of bus and traffic light; traffic light is left to bus.}
}
&
\includegraphics[width=0.17\textwidth]{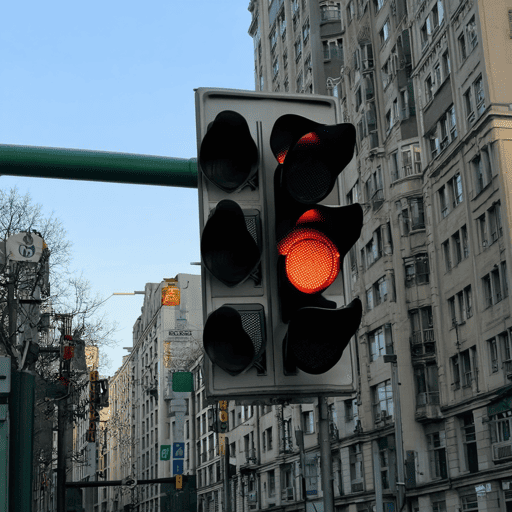} &
\includegraphics[width=0.17\textwidth]{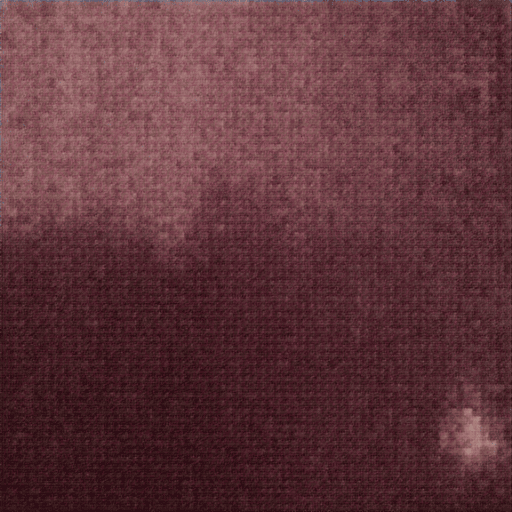} &
\includegraphics[width=0.17\textwidth]{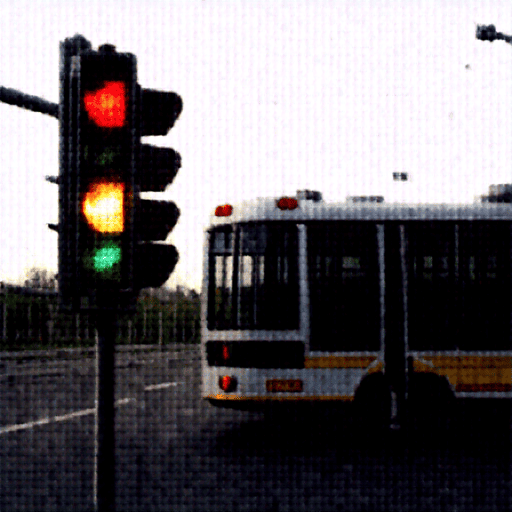} &
\includegraphics[width=0.17\textwidth]{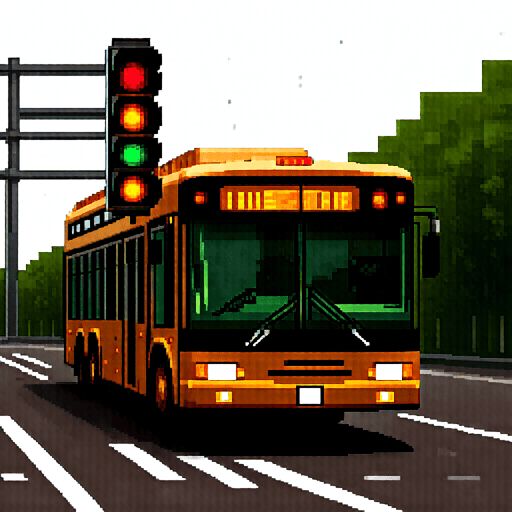} \\

\end{tabular}

\caption{\textbf{Qualitative results on the TIFA benchmark for SD3.5-Medium.}
Each row compares the base model with Diffusion-DPO trained using MG, MG+RS, or F-GPS.
\textbf{Row 1:} The base model renders three cups. F-GPS renders two, with the United States and Africa depicted in separate cups as requested.
\textbf{Row 2:} The base model omits the fire hydrant, whereas F-GPS places it to the left of the dining table.
\textbf{Row 3:} Both the base model and F-GPS depict a yellow dump truck underwater. The soccer balls in the truck bed are more distinct in the F-GPS output.
\textbf{Row 4:} MG+RS places the dog between two traffic lights, while F-GPS places a prominent traffic light to the dog's left.
\textbf{Row 5:} Both MG+RS and F-GPS show the traffic light to the left of the bus. The base model shows only the light.}
\label{fig:sd3_qual_tifa}

\endgroup

%% file: Figures/sd3_qual_t2i.tex
\begingroup
\centering
\fontsize{9}{11}\selectfont
\setlength{\tabcolsep}{2pt}
\renewcommand{\arraystretch}{1}

\begin{tabular}{>{\centering\arraybackslash}m{0.26\textwidth}
                >{\centering\arraybackslash}m{0.17\textwidth}
                >{\centering\arraybackslash}m{0.17\textwidth}
                >{\centering\arraybackslash}m{0.17\textwidth}
                >{\centering\arraybackslash}m{0.17\textwidth}}

\textbf{} &
\textbf{Base} &
\begin{tabular}[c]{@{}c@{}}
\textbf{Diff.-DPO} \\
\textbf{with} \\
\textbf{MG}
\end{tabular} &
\begin{tabular}[c]{@{}c@{}}
\textbf{Diff.-DPO} \\
\textbf{with} \\
\textbf{MG+RS}
\end{tabular} &
\begin{tabular}[c]{@{}c@{}}
\textbf{Diff.-DPO} \\
\textbf{with} \\
\textbf{F-GPS}
\end{tabular} \\[0.3em]

\parbox{0.26\textwidth}{
\centering
\fontsize{9}{11}\selectfont
\textbf{A desk on the bottom of a giraffe.}
}
&
\includegraphics[width=0.17\textwidth]{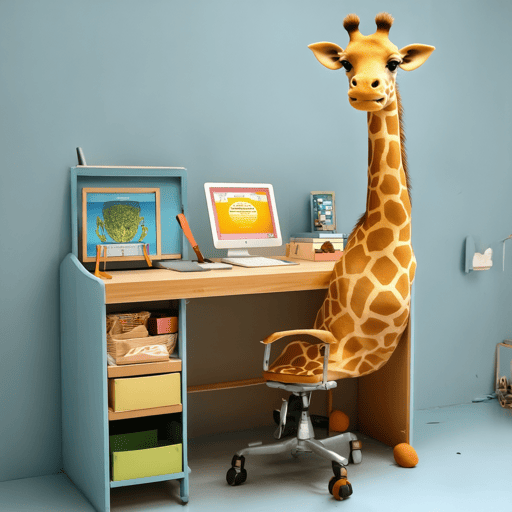} &
\includegraphics[width=0.17\textwidth]{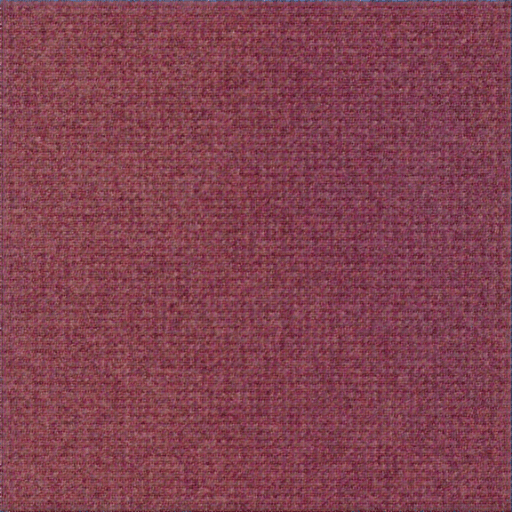} &
\includegraphics[width=0.17\textwidth]{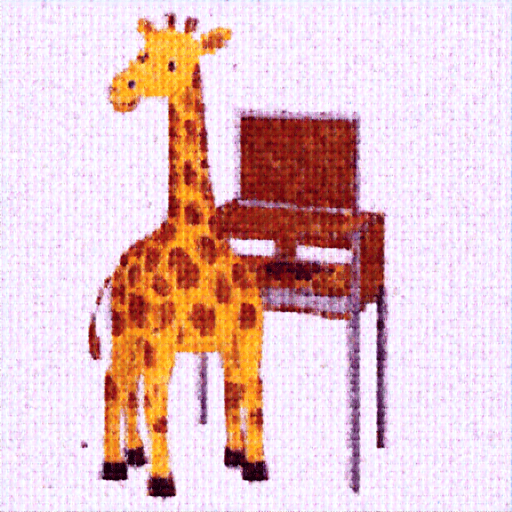} &
\includegraphics[width=0.17\textwidth]{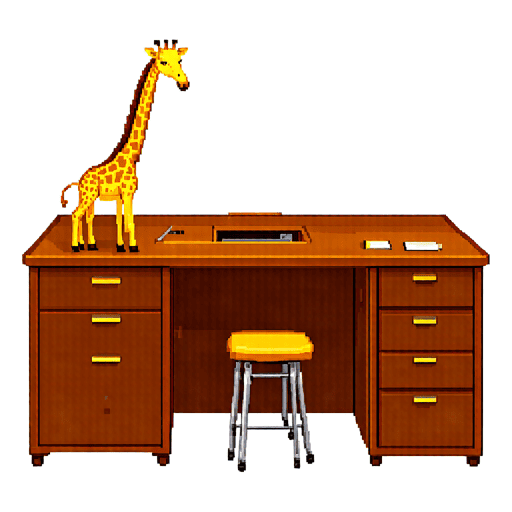} \\

\parbox{0.26\textwidth}{
\centering
\fontsize{9}{11}\selectfont
\textbf{A green apple and a blue backpack.}
}
&
\includegraphics[width=0.17\textwidth]{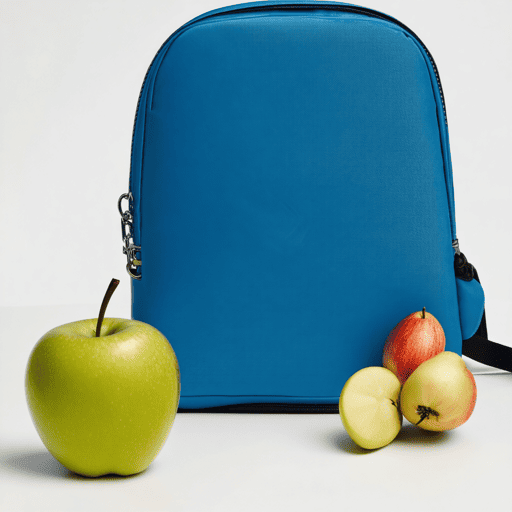} &
\includegraphics[width=0.17\textwidth]{Images/sd3/t2i/55__1_.png} &
\includegraphics[width=0.17\textwidth]{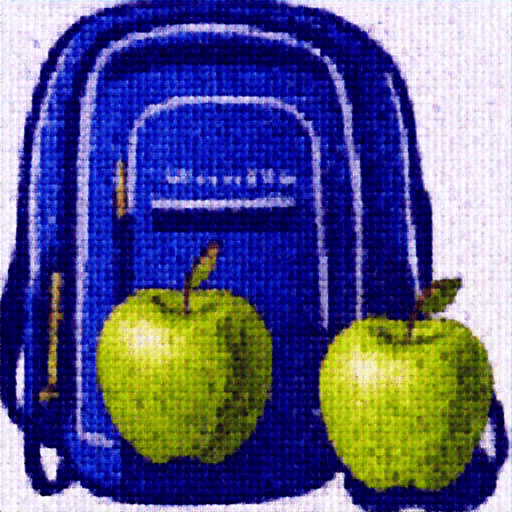} &
\includegraphics[width=0.17\textwidth]{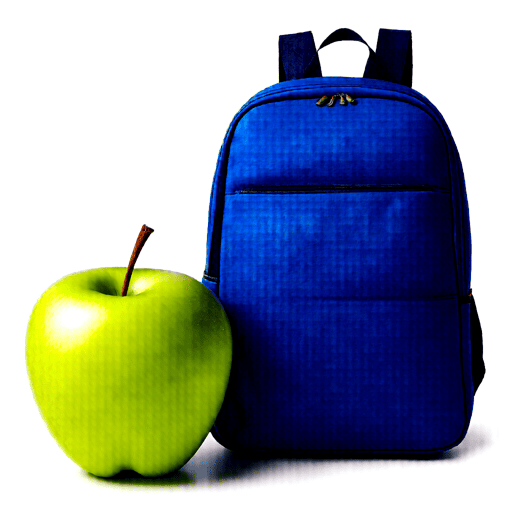} \\

\parbox{0.26\textwidth}{
\centering
\fontsize{9}{11}\selectfont
\textbf{A dog is standing on its hind legs and trying to catch a frisbee.}
}
&
\includegraphics[width=0.17\textwidth]{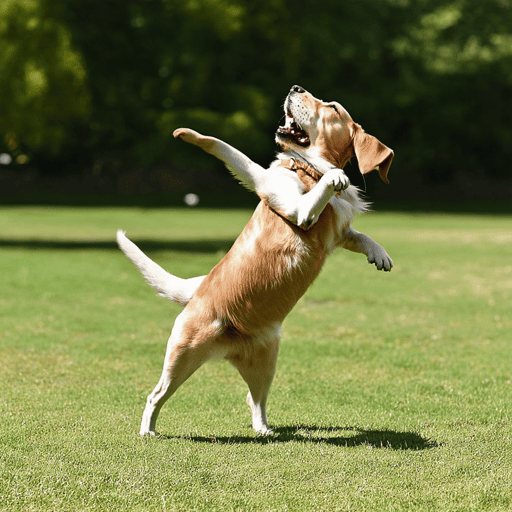} &
\includegraphics[width=0.17\textwidth]{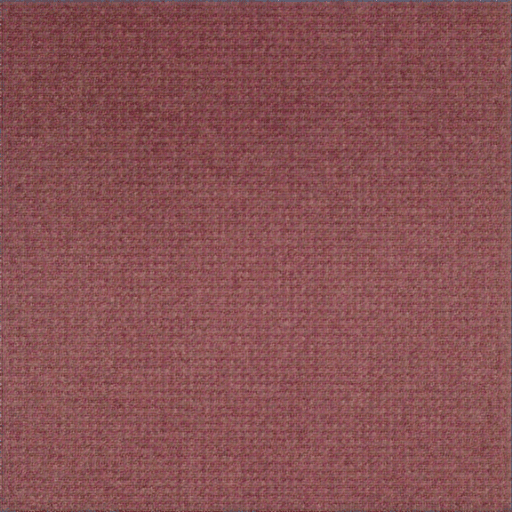} &
\includegraphics[width=0.17\textwidth]{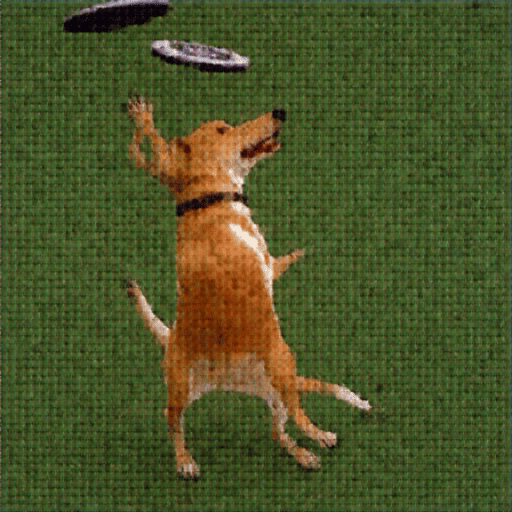} &
\includegraphics[width=0.17\textwidth]{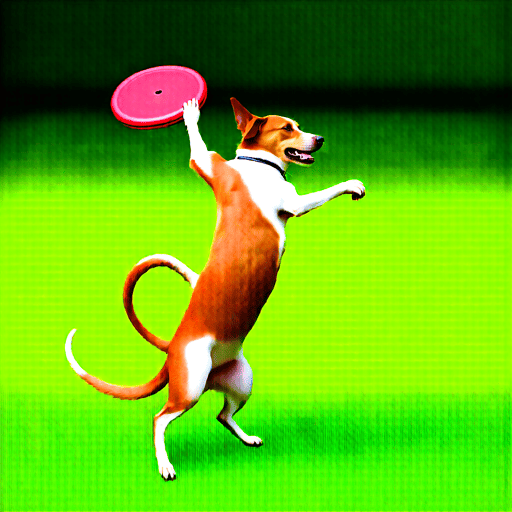} \\

\parbox{0.26\textwidth}{
\centering
\fontsize{9}{11}\selectfont
\textbf{The red hat was on top of the brown coat rack.}
}
&
\includegraphics[width=0.17\textwidth]{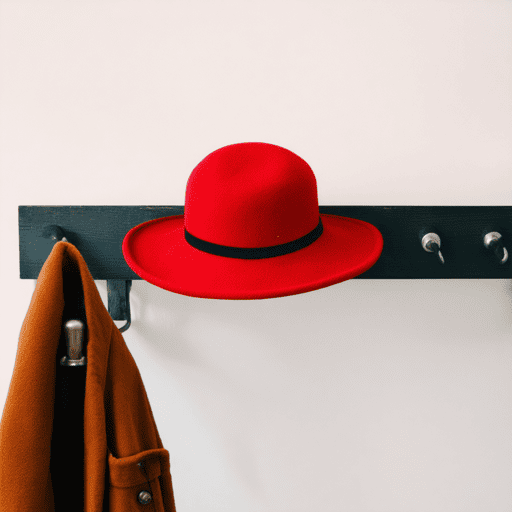} &
\includegraphics[width=0.17\textwidth]{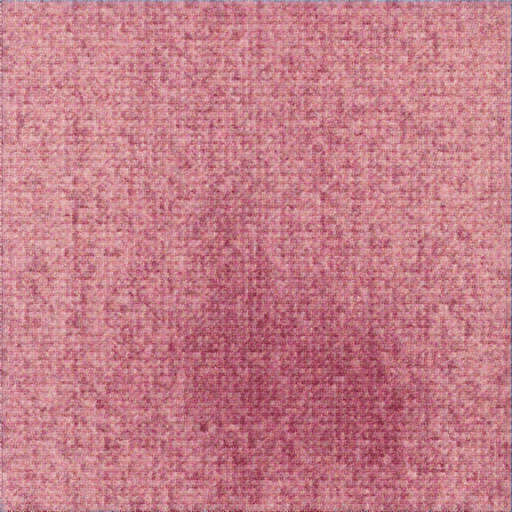} &
\includegraphics[width=0.17\textwidth]{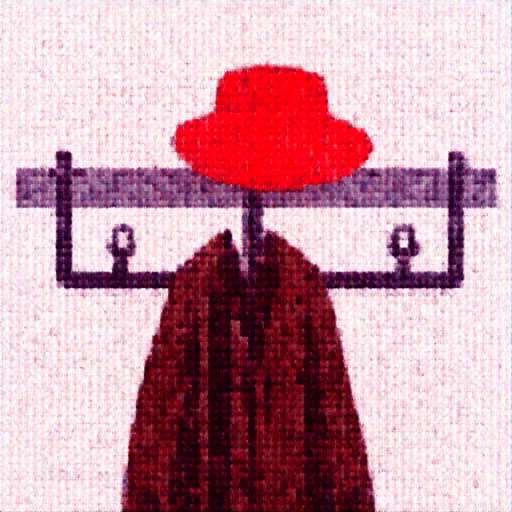} &
\includegraphics[width=0.17\textwidth]{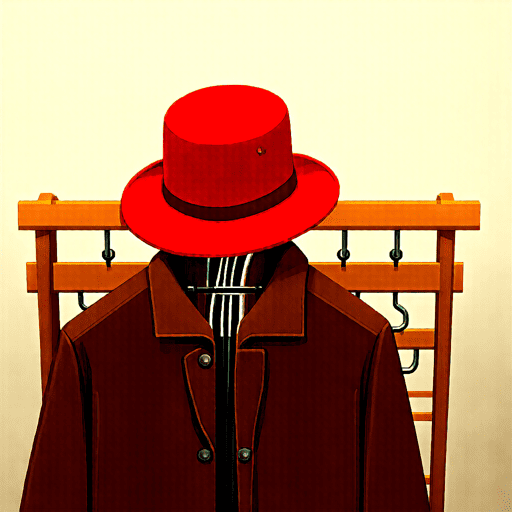} \\

\parbox{0.26\textwidth}{
\centering
\fontsize{9}{11}\selectfont
\textbf{The brown box was next to the yellow envelope.}
}
&
\includegraphics[width=0.17\textwidth]{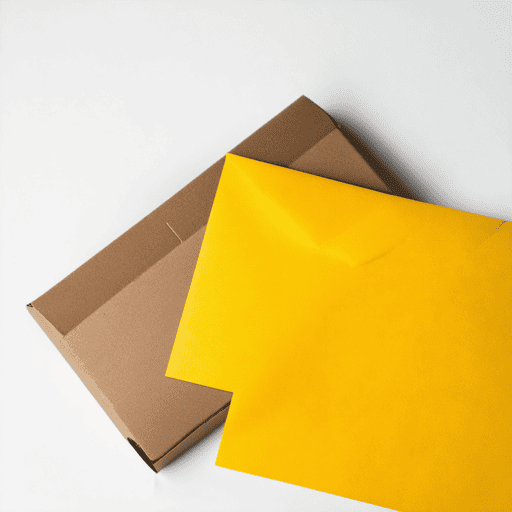} &
\includegraphics[width=0.17\textwidth]{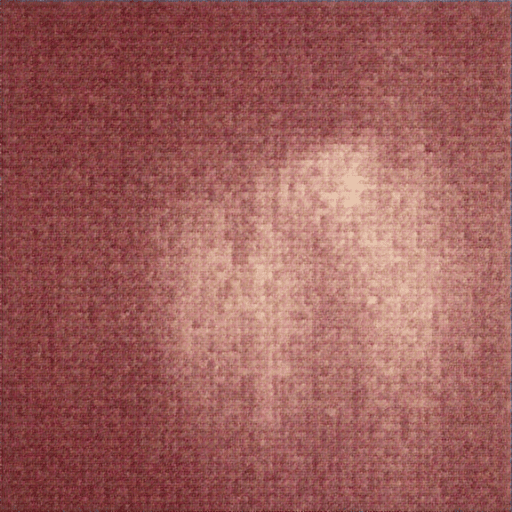} &
\includegraphics[width=0.17\textwidth]{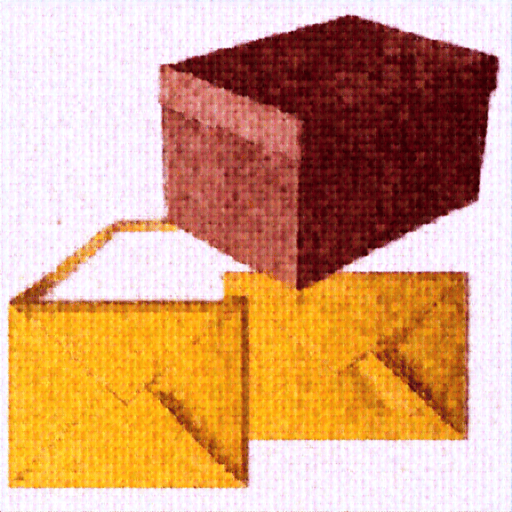} &
\includegraphics[width=0.17\textwidth]{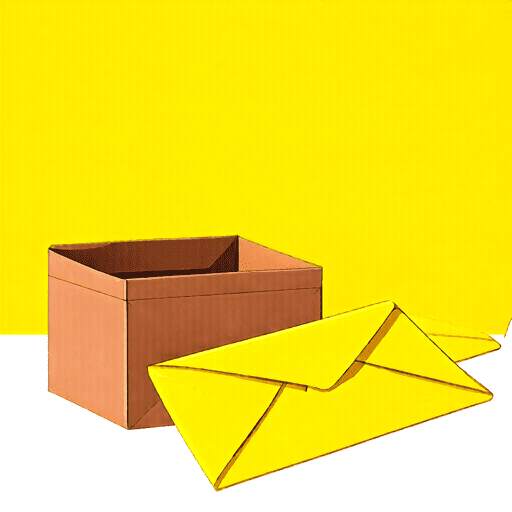} \\

\end{tabular}

\caption{\textbf{Qualitative results on T2I-CompBench++ for SD3.5-Medium.}
Each row compares the base model with Diffusion-DPO trained using MG, MG+RS, or F-GPS.
\textbf{Row 1:} MG+RS places the giraffe beside the desk. F-GPS places a small giraffe on the desktop, with the desk beneath it.
\textbf{Row 2:} F-GPS depicts one green apple beside a blue backpack, while MG+RS duplicates the apple.
\textbf{Row 3:} The base model shows a dog rearing up, but the frisbee is difficult to discern. In the F-GPS output, the dog reaches toward a pink frisbee while standing on its hind legs.
\textbf{Row 4:} MG+RS and F-GPS both place the red hat above the coat. F-GPS also preserves the requested brown color of the rack.
\textbf{Row 5:} MG+RS places a brown box above two envelopes. F-GPS places the box beside a single yellow envelope.}
\label{fig:sd3_qual_t2i}

\endgroup

%% file: Figures/dspo_qual_text.tex
\begin{figure*}[!htb]
\centering
\fontsize{8}{6}\selectfont
\setlength{\tabcolsep}{2pt}
\renewcommand{\arraystretch}{1}

\begin{tabular}{>{\centering\arraybackslash}m{0.15\textwidth}
                >{\centering\arraybackslash}m{0.14\textwidth}
                >{\centering\arraybackslash}m{0.14\textwidth}
                >{\centering\arraybackslash}m{0.14\textwidth}
                >{\centering\arraybackslash}m{0.14\textwidth}
                >{\centering\arraybackslash}m{0.14\textwidth}}

\textbf{} &
\textbf{Base} &
\textbf{SFT} &
\begin{tabular}[c]{@{}c@{}}
\textbf{DSPO} \\
\textbf{with MG}
\end{tabular} &
\begin{tabular}[c]{@{}c@{}}
\textbf{DSPO} \\
\textbf{with MG+RS}
\end{tabular} &
\begin{tabular}[c]{@{}c@{}}
\textbf{DSPO} \\
\textbf{with F-GPS}
\end{tabular} \\[0.3em]

\parbox{0.15\textwidth}{
\centering

\fontsize{8}{6}\selectfont
\textbf{A stall sign that says 'Fresh Fruits'.}
}
&
\includegraphics[width=0.14\textwidth]{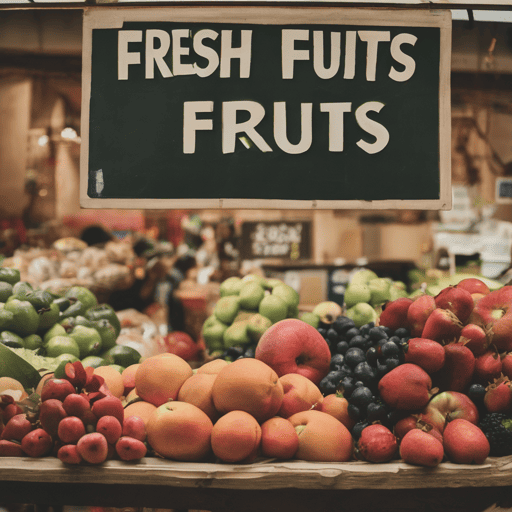} &
\includegraphics[width=0.14\textwidth]{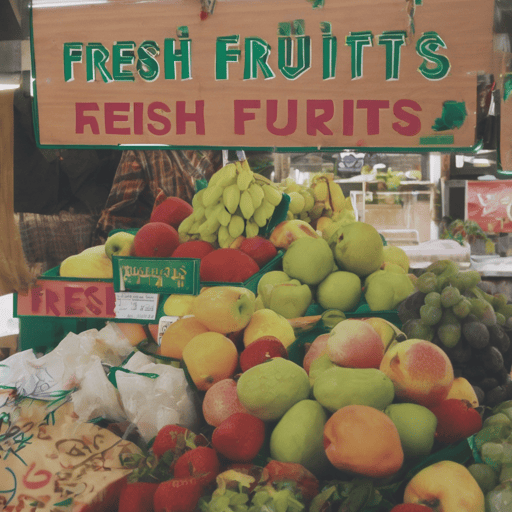} &
\includegraphics[width=0.14\textwidth]{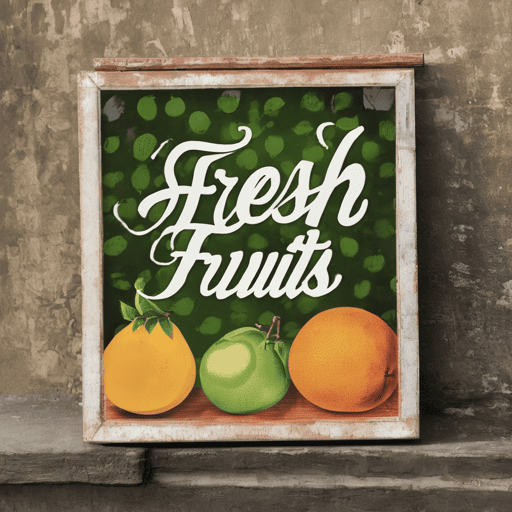} &
\includegraphics[width=0.14\textwidth]{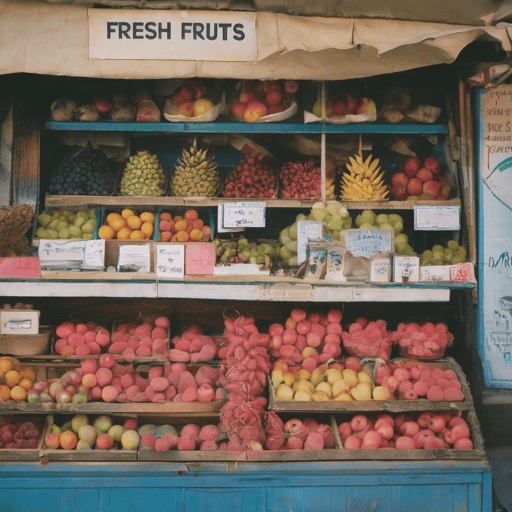} &
\includegraphics[width=0.14\textwidth]{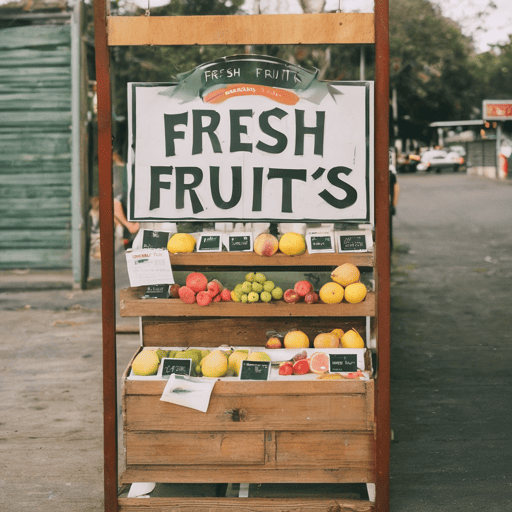} \\

\parbox{0.15\textwidth}{
\centering

\fontsize{8}{6}\selectfont
\textbf{A sign above the door reading 'Welcome'.}
}
&
\includegraphics[width=0.14\textwidth]{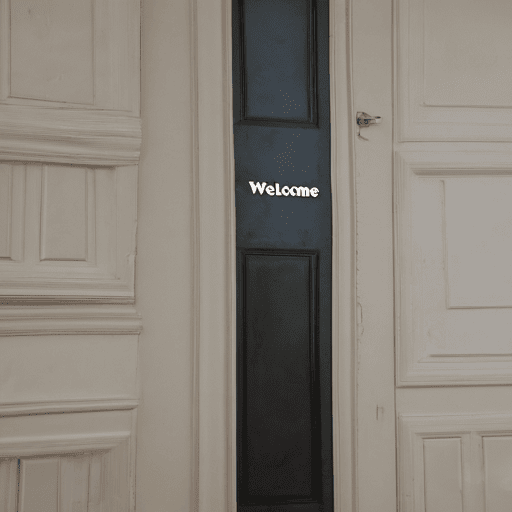} &
\includegraphics[width=0.14\textwidth]{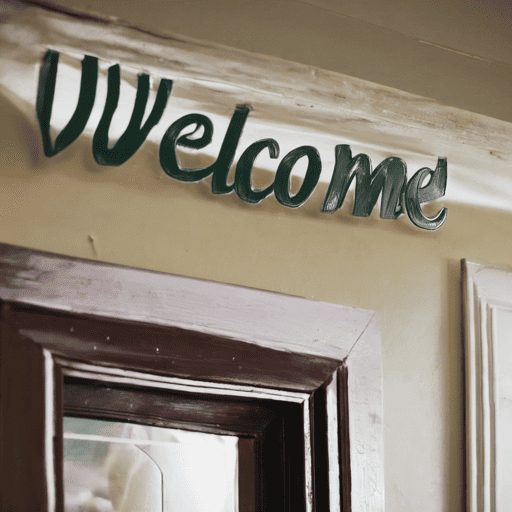} &
\includegraphics[width=0.14\textwidth]{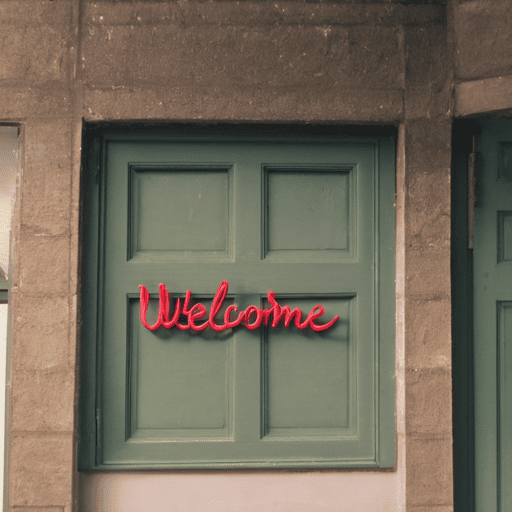} &
\includegraphics[width=0.14\textwidth]{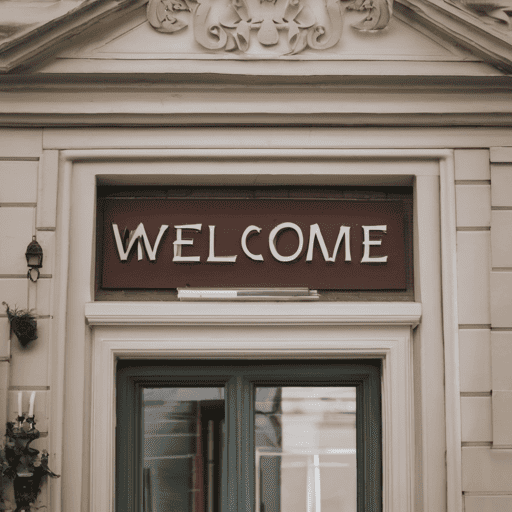} &
\includegraphics[width=0.14\textwidth]{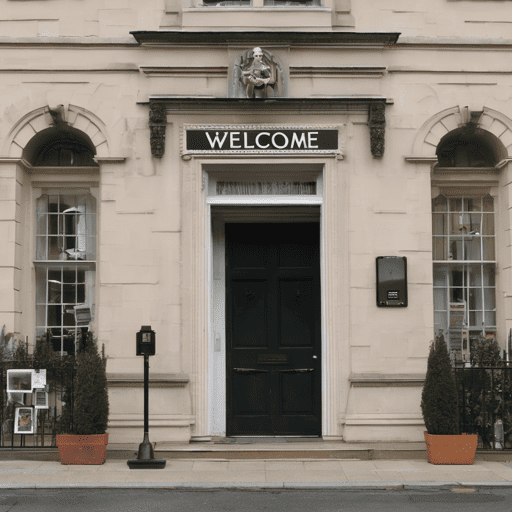} \\

\parbox{0.15\textwidth}{
\centering

\fontsize{8}{6}\selectfont
\textbf{A cup with 'Good Vibes' written on it.}
}
&
\includegraphics[width=0.14\textwidth]{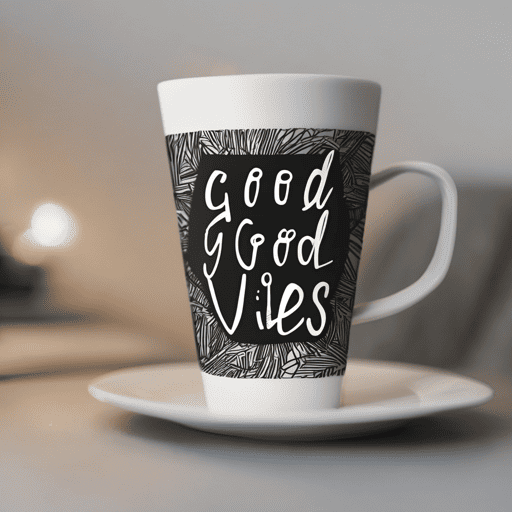} &
\includegraphics[width=0.14\textwidth]{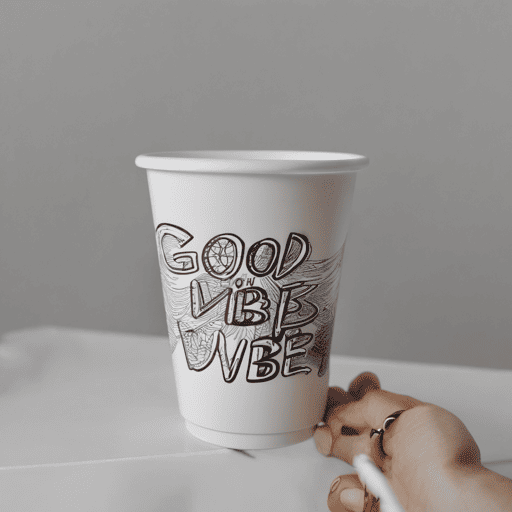} &
\includegraphics[width=0.14\textwidth]{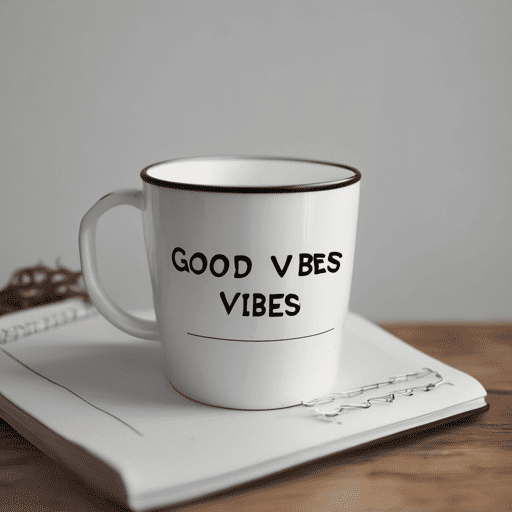} &
\includegraphics[width=0.14\textwidth]{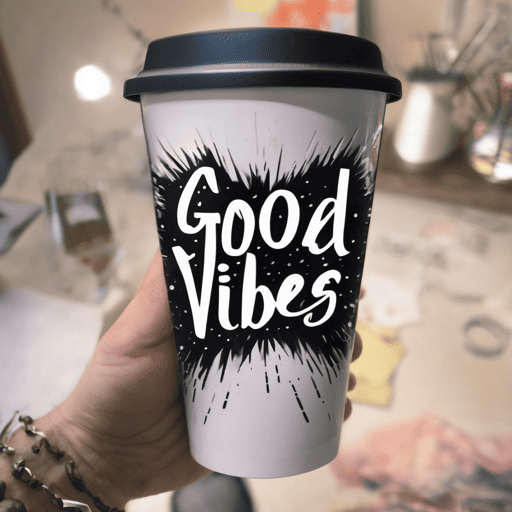} &
\includegraphics[width=0.14\textwidth]{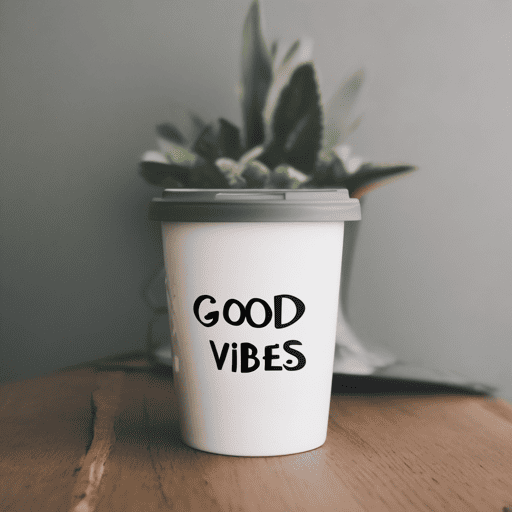} \\

\parbox{0.15\textwidth}{
\centering

\fontsize{8}{6}\selectfont
\textbf{A reading nook sign displays 'Quiet Area'.}
}
&
\includegraphics[width=0.14\textwidth]{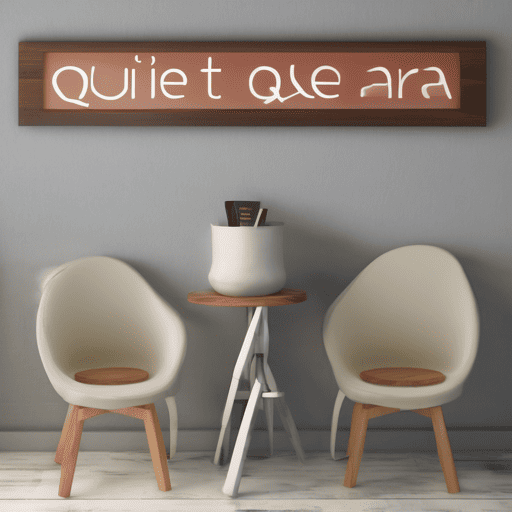} &
\includegraphics[width=0.14\textwidth]{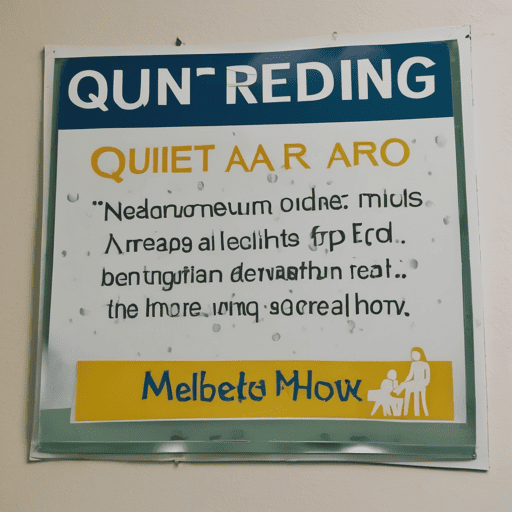} &
\includegraphics[width=0.14\textwidth]{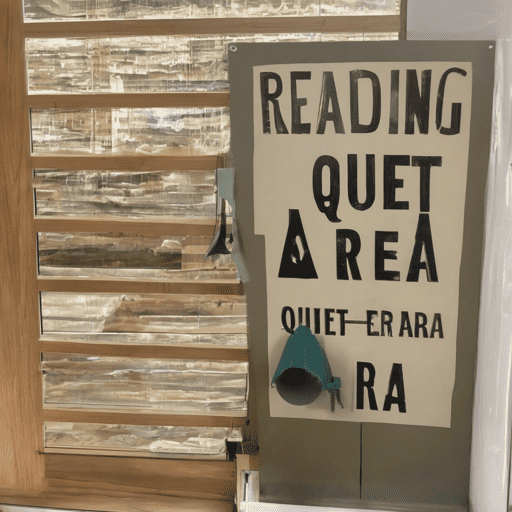} &
\includegraphics[width=0.14\textwidth]{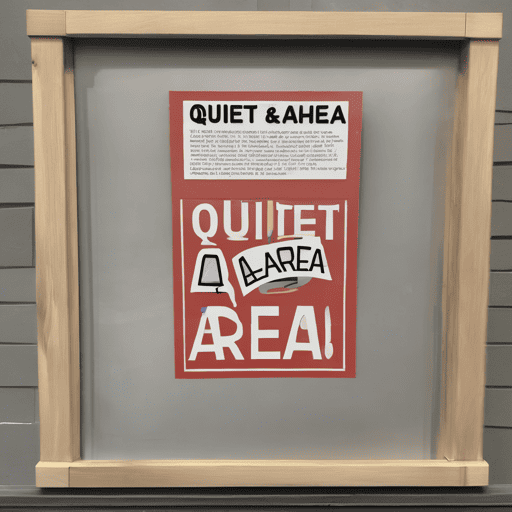} &
\includegraphics[width=0.14\textwidth]{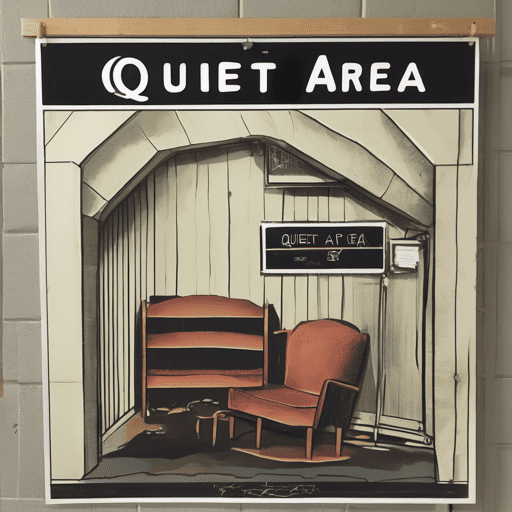} \\

\parbox{0.15\textwidth}{
\centering

\fontsize{8}{6}\selectfont
\textbf{A backpack with 'Explore' written on it.}
}
&
\includegraphics[width=0.14\textwidth]{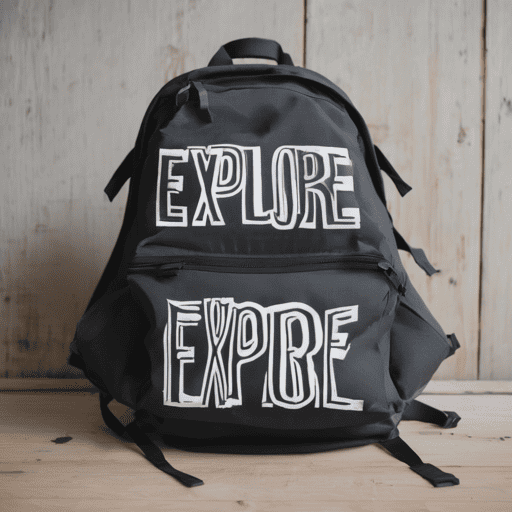} &
\includegraphics[width=0.14\textwidth]{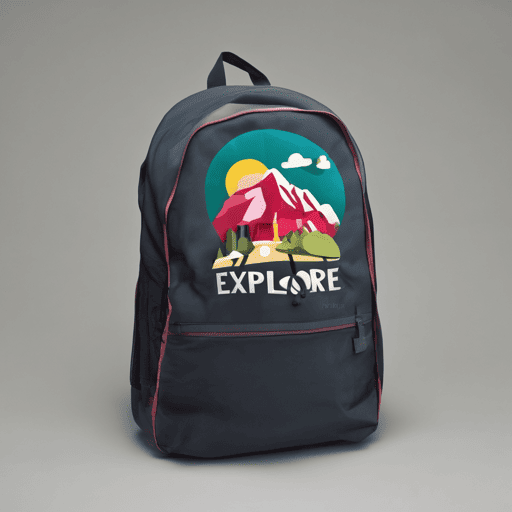} &
\includegraphics[width=0.14\textwidth]{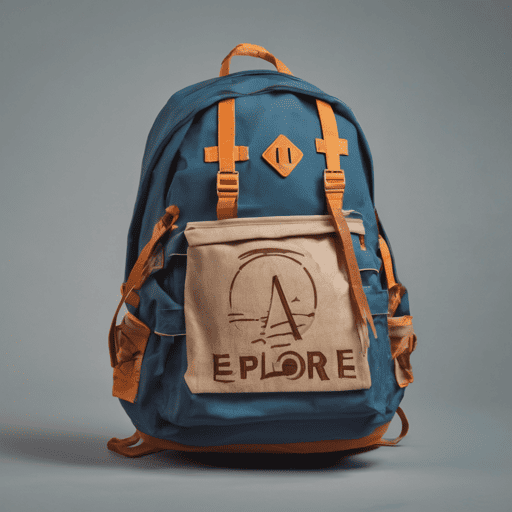} &
\includegraphics[width=0.14\textwidth]{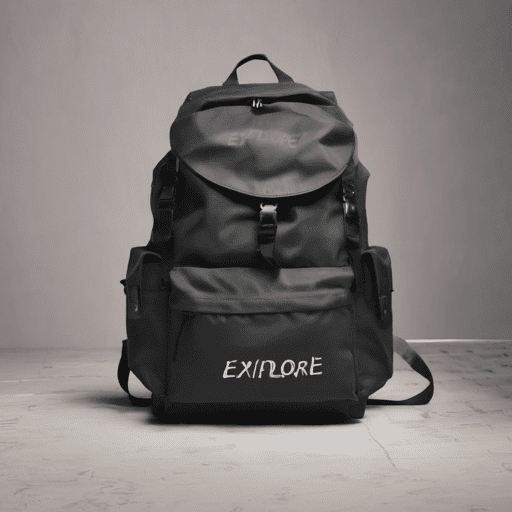} &
\includegraphics[width=0.14\textwidth]{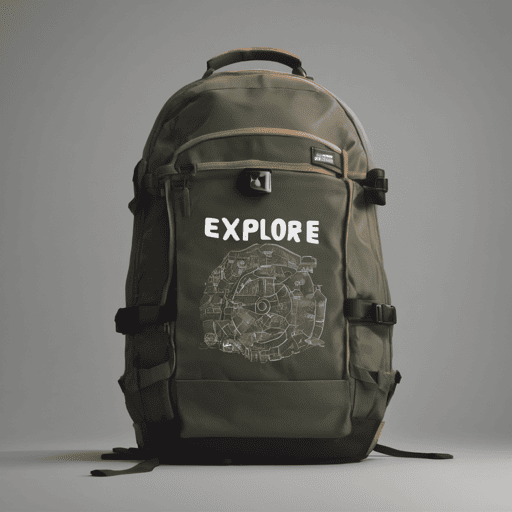} \\

\end{tabular}

\caption{
\textbf{Qualitative comparison of visual text rendering on SDXL-Base-1.0 with DSPO.}
Each row uses the same prompt across the base model, supervised fine-tuning (SFT), and DSPO trained with MG, MG+RS, or F-GPS preference pairs.
From top to bottom, the requested text is ``Fresh Fruits'' on a stall sign, ``Welcome'' on a sign above a door, ``Good Vibes'' on a cup, ``Quiet Area'' on a reading-nook sign, and ``Explore'' on a backpack.
The examples highlight distinct failure modes: misspelled or repeated words in the stall and cup examples, text placed on the door rather than above it, additional or corrupted lettering on reading-nook signs, and missing or malformed lettering on backpacks.
In these examples, F-GPS generally produces more readable target text and more faithful object--text placement.
}
\label{fig:dspo_qual_text}

\end{figure*}

%% file: appendix_sec/instructions_for_analysis.tex
\clearpage
\section{Instructions Given to the Failure Analyst}
\label{sec:prompt_failure_analysis}

This section presents the prompts used to guide the failure analyst in
distilling structured failures observed in the target T2I model into reusable
failure programs. The prompts follow the successive stages of F-GPS:
(1) identifying sample-specific coarse failure instances,
(2) atomizing them into fine-grained visual factors,
(3) filtering and consolidating these factors into reusable atomic visual cues,
and
(4) operationalizing the retained cues as parameterized failure programs.

\input{appendix_sec/coarse_failure_instruction_compo}
\input{appendix_sec/coarse_failure_instruction_text}
\input{appendix_sec/atomization_compo}
\input{appendix_sec/atomization_text}
\input{appendix_sec/filtering_failures}
\input{appendix_sec/vis_program_gen_compo}
\input{appendix_sec/critique}
\input{appendix_sec/reflection}
\input{appendix_sec/vis_program_gen_text}
\input{appendix_sec/failure_fidelity}

\input{appendix_sec/prompts_flux_vs_fgps}

%% file: appendix_sec/coarse_failure_instruction_compo.tex
\begin{captiongroup}{figure}

\begin{promptbox}{Coarse Failure Mode Identification (Image Composition)}
\textbf{Task Overview}

\textit{I will provide you with an image generated by an image-generation model along with the input prompt that produced it.}

\medskip
\textbf{Your task is to:}

\textbf{(1)} \textit{Analyze the image thoroughly and describe what you observe.}

\textbf{(2)} \textit{Identify all model failure modes specifically related to composition. Remember that the analysis should be done with respect to the composition task; also remember that composition includes everything, such as the number of objects, colors, text, and everything else.}

\textbf{(3)} \textit{Present each failure mode strictly in the following format:}
\textbf{Failure Mode Name: Description.}

\medskip
\textit{Output nothing else besides the failure mode names and their descriptions. The description is not the philosophy around the failure; it should be a clear one-line statement with some instances from the image.}

\medskip
\textit{For example: Failures can include fewer or more objects than mentioned in the prompt, or failures with respect to the relative position of the objects, etc.}

\medskip
\textbf{Be extremely meticulous—do not overlook even subtle or minute issues. Evaluate the image as an expert image analyst.}

\medskip
\textit{The prompt corresponding to the input image is:} \texttt{[prompt]}
\end{promptbox}
\captionof{figure}{Instruction for coarse failure mode identification in the Image Composition.}
\label{fig:compo_coarse_analysis}

\end{captiongroup}

%% file: appendix_sec/coarse_failure_instruction_text.tex
\begin{captiongroup}{figure}
\begin{promptbox}{Coarse Failure Mode Identification (Visual Text Rendering)}
\textbf{Task Overview}

\textit{I will provide you with an image generated by an image-generation model along with the input prompt that produced it.}

\medskip
\textbf{Your task is to:}

\textbf{(1)} \textit{Analyze the image thoroughly and describe what you observe.}

\textbf{(2)} \textit{Identify all model failure modes specifically related to text rendering.}

\textbf{(3)} \textit{Present each failure mode strictly in the following format:}

\medskip
\textbf{Failure Mode Name: Description.}

\medskip
\textit{Output nothing other than the failure mode names and their descriptions. The description should not discuss the philosophy behind the failure; it must be a clear, one-line statement with specific instances from the image.}

\medskip
\textit{For example, failures may include alignment issues, glyph merging, character- or word-level distortions, noise artifacts, and more.}

\medskip
\textbf{Be extremely meticulous—do not overlook even subtle or minor issues. Evaluate the text as an expert image analyst.}

\medskip
\textit{The prompt corresponding to the input image is:} \texttt{[prompt]}
\end{promptbox}
\captionof{figure}{Instruction for coarse failure mode identification in Visual Text Rendering.}
\label{fig:text_coarse_failures}
\end{captiongroup}

%% file: appendix_sec/atomization_compo.tex
\begin{captiongroup}{figure}
\begin{promptbox}{Failure Mode Atomization (Image Composition)}
\textbf{Task Overview}
\textit{I will provide you with:}
\begin{enumerate}[label=\arabic*), itemsep=2pt, leftmargin=1.5em]
    \item \textit{An image generated by an image-generation model,}
    \item \textit{The input prompt used to generate it, and}
    \item \textit{A description of the failure modes identified in the image.}
\end{enumerate}

\medskip
\textbf{Your task is to perform the following:}

\textbf{(1)} \textit{Analyze the image, the prompt, and the described failure modes in depth.}

\textbf{(2)} \textit{Decompose each coarse failure mode into \textbf{fine-grained, low-level, programmable factors}—these should be atomic, objective, and measurable visual failure components.}

\textbf{(3)} \textit{Be exhaustive: identify as many fine-grained factors as possible, including multi-level factors when appropriate.}

\textbf{(4)} \textit{Only output factors that are \textbf{directly programmable or computable} (e.g., counting of objects, orientation, and relative position of objects, etc.).}

\textbf{(5)} \textit{Maintain strict focus on technical, quantifiable image defects—avoid subjective or aesthetic assessments.}

\textbf{(6)} \textit{Do not add new failures by yourself. Use the content shared with you as reference, and your task is only to atomize those coarse failures with proper descriptions.}

\textbf{(7)} \textit{Write the definition of each failure mode in a generic manner, with no image-specific information. Do not refer to any object, background, or other specific content from the provided image or prompt in the definition of the failure mode. For example, while defining misalignment issues, you can write: ``Objects appear to be shifted in the x-direction.'' Do not reference any specific object.}

\medskip
\textbf{Expert Analysis Required:} \textit{Think like an expert visual-forensics and image-quality analyst. Capture even subtle, or edge-case failures with precision.}

\medskip
\textit{For your help, I am also sharing the details of the tools I have. I am using the MuLAN dataset, which contains the component layers of the scenes. Therefore, I can make changes in different layers to alter the overall composition of the scene. While thinking about programmable and quantifiable factors, you can refer to this detail of the tool.}

\medskip
\textit{The Prompt and Description are:} \texttt{[prompt]}
\end{promptbox}
\captionof{figure}{Instruction for failure mode atomization in the Image Composition task.}
\end{captiongroup}

%% file: appendix_sec/atomization_text.tex
\begin{captiongroup}{figure}
\begin{promptbox}{Failure Mode Atomization (Visual Text Rendering)}
\textbf{Task Overview}

\textit{I will provide you with:}
\begin{enumerate}[label=\arabic*), itemsep=2pt, leftmargin=1.5em]
    \item \textit{An image generated by an image-generation model,}
    \item \textit{The input prompt used to generate it, and}
    \item \textit{A description of the failure modes identified in the image.}
\end{enumerate}

\medskip
\textbf{Your task is to perform the following:}

\textbf{(1)} \textit{Analyze the image, the prompt, and the described failure modes in depth.}

\textbf{(2)} \textit{Decompose each coarse failure mode into \textbf{fine-grained, low-level, programmable factors}—these should be atomic, objective, and measurable.}

\textbf{(3)} \textit{Be exhaustive: identify as many fine-grained factors as possible, including multi-level factors when appropriate.}

\textbf{(4)} \textit{Only output factors that are \textbf{directly programmable or computable} (e.g., X-axis misalignment, Y-axis baseline drift, kerning variance, stroke thickness inconsistency, rotation deviation, aspect-ratio distortion, etc.).}

\textbf{(5)} \textit{Maintain strict focus on technical, quantifiable image defects—avoid subjective or aesthetic assessments.}

\medskip
\textbf{Expert Analysis Required:} \textit{Think like an expert visual-forensics and image-quality analyst. Capture even subtle, minute, or edge-case failures with precision.}

\medskip
\textit{The Prompt and Description are:} \texttt{[prompt]}
\end{promptbox}
\captionof{figure}{Instruction for failure mode atomization in the Visual Text Rendering.}
\end{captiongroup}

%% file: appendix_sec/filtering_failures.tex
\begin{captiongroup}{figure}
\begin{promptbox}{Failure Mode Filtering and Consolidation}
\textbf{Task Overview}

\textit{You will act as a verification and filtering system for text-to-image generation failure modes.}

\medskip
\textbf{Input Provided:}

\textit{I will provide you with a list of failure modes and their descriptions, derived from analyzing 100 generated images. The list may include redundant entries, overlapping categories, vague items, or non-programmable failures.}

\medskip
\textbf{Your Role:}

\textit{Think like an expert in visual forensics, image-quality assessment, and multimodal model evaluation. Your job is to:}

\begin{itemize}[itemsep=2pt, leftmargin=1.5em]
    \item \textit{Identify and keep only the most relevant, distinct, and programmable failure modes.}
    \item \textit{Remove redundancy, overlapping categories, and eliminate non-actionable failures.}
    \item \textit{Ensure each retained failure mode is clearly defined, measurable, and useful for model benchmarking.}
\end{itemize}

\medskip
\textbf{Task Requirements:}

\textit{Filter, refine, and output the best curated list. Output the list of failure modes in the following format:}

\texttt{(1) Failure: Description}

\textit{Do not output anything else.}

\medskip
\textbf{Data:}

\textit{Failure Modes and Descriptions:} \texttt{[prompt]}
\end{promptbox}
\captionof{figure}{Instruction for filtering and consolidation of relevant failure modes.}
\label{fig:filtering}
\end{captiongroup}

%% file: appendix_sec/vis_program_gen_compo.tex
\begin{captiongroup}{figure}
\begin{promptbox}{Visual Program Construction (Image Composition)}

\textbf{Task Overview}

\textit{You are given a collection of failure modes identified from analyzing images generated by a model. Your task is to convert each failure description into a visual transformation program that can be applied to a fresh layered image to approximate that failure mode.}

\medskip
\textbf{Output only the exact Python code for the visual program. Do not output explanations, markdown, or any additional text outside the code.}

\medskip
\textbf{Rendering Context}

\textit{I am using the MuLan-style layered image dataset with a custom rendering tool. Each image is decomposed into multiple RGBA layers. Layer 0 is the background, and all subsequent layers are foreground/object instance layers.}

\textit{Each foreground layer contains a cropped object image, its alpha mask, bounding box, and editable transformation properties. These layers are rendered together to form the final composed image.}

\textit{You should use the available layer properties wherever appropriate to reproduce the given failure modes. These include visibility, position, scale, rotation, flipping, color mode, saturation, brightness, object image content, alpha masks, and object bounding boxes.}

\textit{However, do not randomly tweak properties without reasoning. For each failure mode, first determine whether the failure can realistically be generated using the available layer structure and rendering parameters. If the existing parameters are insufficient, you are allowed to introduce additional image-processing operations or helper logic using Python libraries such as PIL, NumPy, OpenCV, random, copy, or other suitable libraries.}

\textit{The goal is to create the best possible visual transformation programs that approximate the intended failure modes in a natural and visually plausible way. It is not mandatory to only modify existing layer parameters; you may also edit RGBA image content directly, distort masks, crop objects, remove object parts, duplicate layers, disable layers, move objects, modify colors, manipulate lighting, add noise/blur, or alter the background.}

\medskip
\textbf{Function Form}

\textit{Each visual program must be written as a method compatible with the LayerEditor class:}

\medskip
{\ttfamily
\begin{tabular}{@{}l@{}}
def failure\_mode\_name(self, index: int, \\ transformation\_parameter1=default\_value, \\
\quad transformation\_parameter2=default\_value): \\
\quad \# code
\end{tabular}
}

\medskip
\textbf{Requirements}
\begin{enumerate}[label=\arabic*., itemsep=2pt, leftmargin=1.6em]
    \item \textit{Use the function name corresponding to the provided failure mode name.}
    \item \textit{Include reasonable default values for transformation parameters.}
    \item \textit{The function should operate within the provided dataset/editor/rendering structure.}
    \item \textit{The parameter \texttt{index} refers to the target layer index whenever applicable.}
    \item \textit{Do not apply object-specific transformations to the background layer unless the failure mode specifically targets the background.}
    \item \textit{If the failure mode requires selecting other layers or objects, introduce randomness while ensuring the transformation remains valid.}
    \item \textit{Add randomness wherever useful, such as choosing target layers, selecting affected regions, choosing intensity values, deciding movement direction, selecting duplicated or removed objects, applying distortion strength, or affecting one or multiple layers.}
    \item \textit{Do not apply transformations uniformly or mechanically to every layer unless the failure mode specifically requires it.}
    \item \textit{The transformation should be visually meaningful and should approximate the failure mode as closely as possible.}
    \item \textit{If a failure mode cannot be represented exactly using the dataset structure or image-level transformations, provide the closest reasonable approximation using available tools.}
    \item \textit{The generated functions must be compatible with the LayerDataset, LayerRenderer, and LayerEditor setup described below.}
    \item \textit{I have a list of RGBA images named \texttt{images}; if you need new unprompted random objects for any visual program, randomly choose from that list.}
\end{enumerate}

\medskip
\textbf{Important Rendering Note}

\textit{The renderer currently renders one visible object per layer using \texttt{layer['instances'][0]}. Therefore, if you need to create additional visible object instances, prefer creating duplicate layers instead of only appending new dictionaries inside \texttt{layer['instances']}.}

\medskip
\textit{Correct approach for visible object duplication: create a new layer with its own \texttt{instances[0]}. Avoid relying only on \texttt{layer['instances'].append(...)}, because extra instances may not be rendered unless the renderer is modified.}

\medskip
\textbf{Actual Dataset Structure}

\textit{Each image has a structure similar to the following. Layer 0 is the background:}

\medskip
{\ttfamily
\begin{tabular}{@{}l@{}}
layer = \{ \\
\quad 'index': 0, \\
\quad 'file': Path('/path/to/image-layer\_0.png'), \\
\quad 'type': 'background', \\
\quad 'enabled': True, \\
\quad 'count': 1, \\
\quad 'instances': [\{ \\
\quad\quad 'position': (0, 0), \\
\quad\quad 'scale': 1.0, \\
\quad\quad 'rotation': 0.0, \\
\quad\quad 'flip\_horizontal': False, \\
\quad\quad 'flip\_vertical': False, \\
\quad\quad \ldots \\
\quad \}] \\
\}
\end{tabular}
}

\medskip
\textit{Foreground/object instance layers have the following structure:}

\medskip
{\ttfamily
\begin{tabular}{@{}l@{}}
layer = \{ \\
\quad 'index': i, \\
\quad 'file': Path('/path/to/image-layer\_i.png'), \\
\quad 'type': 'instance', \\
\quad 'enabled': True, \\
\quad 'count': 1, \\
\quad 'instances': [\{ \\
\quad\quad 'position': (0, 0), \\
\quad\quad 'scale': 1.0, \\
\quad\quad 'rotation': 0.0, \\
\quad\quad 'bbox': (x1, y1, x2, y2), \\
\quad\quad 'object\_mask': numpy\_boolean\_array, \\
\quad\quad 'original\_image': PIL.Image.Image, \\
\quad\quad 'image': PIL.Image.Image, \\
\quad\quad \ldots \\
\quad \}] \\
\}
\end{tabular}
}

\medskip
\textbf{Field Meaning}

\textit{The fields include layer index, file path, layer type, enabled flag, count metadata, position, scale, rotation, flip flags, color mode, color intensity, saturation boost, brightness adjustment, bounding box, object mask, original RGBA object image, and current editable RGBA object image. Image-level corruptions should usually modify \texttt{inst['image']}.}

\medskip
\textbf{Coding Guidelines}
\begin{enumerate}[label=\arabic*., itemsep=2pt, leftmargin=1.6em]
    \item \textit{Always validate the layer index before applying changes.}
    \item \textit{Skip background layers unless the transformation is background-specific.}
    \item \textit{When duplicating an object, assign a new \texttt{index} and append it to \texttt{self.dataset.layers}.}
    \item \textit{When removing layers, reindex all layers afterward.}
    \item \textit{When editing object pixels, operate on \texttt{inst['image']}.}
    \item \textit{Preserve alpha channel when modifying RGBA images.}
    \item \textit{Ensure generated code is robust when \texttt{bbox}, \texttt{image}, or \texttt{object\_mask} is None.}
    \item \textit{Keep the transformation randomized but controlled by function parameters.}
    \item \textit{For failures related to object contact, search layers to determine whether they are in contact before applying the visual program.}
    \item \textit{\texttt{background\_images} contains multiple background images. Use it if needed.}
\end{enumerate}

\medskip
\textbf{Tool Documentation}

\textit{Below is the full tool documentation containing the classes for dataset structure and rendering. Your generated visual programs must align with this setup:}
\textit{[Full tool documentation content]}

\medskip
\textbf{Data}

\textit{Failure Modes and Descriptions:} \texttt{[prompt]}
\end{promptbox}
\captionof{figure}{Instructions for converting curated failure mode descriptions into executable visual transformation programs for Image Composition Task.}
\label{fig:vis_program_gen_compo}
\end{captiongroup}

%% file: appendix_sec/critique.tex
\begin{captiongroup}{figure}
\begin{promptbox}{Visual Program Critique}
\textbf{Task Overview}

\textit{You previously generated this visual transformation program:}\texttt{[code]}

\medskip
\textit{The failure mode to approximate is:} \texttt{[prompt]}

\medskip
\textbf{Your task is to critique this code. Specifically check:}

\textbf{(1)} \textit{Does it actually approximate the described failure mode visually?}

\textbf{(2)} \textit{Are layer indices validated before use?}

\textbf{(3)} \textit{Is randomness used appropriately, and not too uniformly?}

\textbf{(4)} \textit{Does it handle \texttt{None} values for \texttt{bbox}, \texttt{image}, and \texttt{object\_mask}?}

\textbf{(5)} \textit{Are there any bugs or incorrect assumptions about the layer structure?}

\textbf{(6)} \textit{Could the transformation be more realistic or visually accurate?}

\medskip
\textbf{Important Note:}

\textit{Remember one thing: you have to stick to the definition of the failure mode. There can be multiple cases, but since these failure modes are fine-grained, do not force the model to generate a visual program that contains all cases, because those cases will be separate visual programs. Provide the critique while considering this point.}

\medskip
\textbf{Output Requirement}

\textit{Output only a structured critique, no code.}
\end{promptbox}
\captionof{figure}{Instruction for critiquing generated visual transformation programs.}
\label{fig:visual_program_critique}
\end{captiongroup}

%% file: appendix_sec/reflection.tex
\begin{captiongroup}{figure}
\begin{promptbox}{Visual Program Refinement}
\textbf{Task Overview}

\textit{Your previous attempt was:}

\medskip
\texttt{[code]}

\medskip
\textit{A critique of the previous attempt is:}

\medskip
\texttt{[feedback]}

\medskip
\textbf{Your task is to:}

\textbf{(1)} \textit{Generate an improved version addressing all critique points.}

\textbf{(2)} \textit{Output only the exact Python code, with no explanations.}

\medskip
\textbf{Important Note:}

\textit{Remember one thing: you have to stick to the definition of the failure mode. There can be multiple cases, but since these failure modes are fine-grained, do not force the model to generate a visual program that contains all cases, because those cases will be separate visual programs. Try to apply the critique considering this point.}
\end{promptbox}
\captionof{figure}{Instruction for refining generated transformation programs based on critique feedback.}
\label{fig:visual_program_refinement}
\end{captiongroup}

%% file: appendix_sec/vis_program_gen_text.tex
\begin{captiongroup}{figure}
\begin{promptbox}{Visual Program Construction (Visual Text Rendering)}
\textbf{Task Overview}

\textit{You are given a collection of failure modes identified from analyzing images generated by a model. Convert each failure description into a visual transformation program that can be applied to a fresh image to approximate that failure mode.}

\textbf{Output only the exact Python code for the visual program, nothing else.}

\medskip
\textbf{Rendering Context:}

\textit{I am using the Crello dataset with the CR renderer. It includes various properties as mentioned below. Try to tweak these parameters to replicate various types of failure modes.}

\medskip
\textbf{Function Form:}

\textit{Each program should be a function of the form:}

\medskip
{\ttfamily
\begin{tabular}{l}
def transform(example, transformation\_parameters): \\
\quad \# code
\end{tabular}
}

\medskip

\textit{Use the function name same as the provided failure mode. Also assign some values to transformation\_parameters on your own.}

\textit{Here, \texttt{example} is the object having all the properties, and \texttt{transformation\_parameters} are the knobs to control intensity or other properties of the transformation (include Crello/CR properties if needed).}

\medskip
\textbf{Randomness Requirements:}

\textit{Try to make the transformation as random as possible. For example, you can add randomness while choosing the target index or while choosing the number of indices, etc. Instead of applying the distortion to each index uniformly, add randomness in choosing the indices and number of operations.}

\medskip
\textbf{Dataset Structure:}

\textit{The structure of the dataset is shown below: \texttt{Dataset Structure}}

\medskip
\textbf{Important:} \textit{Understand the task properly and the structure of the example datasets before creating the program.}

\medskip
\textbf{Example (for reference only):}

\medskip
{\ttfamily
\begin{tabular}{l}
import copy \\
import random \\
\\
def char\_level\_drop\_distortion(example, max\_drops: int = 3): \\
\quad '''Drops random characters from the text.''' \\
\quad ..................................
\end{tabular}
}

\medskip
\textbf{Tool Documentation:}

\textit{[Full tool documentation content]}

\medskip
\textbf{Data:}

\textit{Failure Modes and Descriptions:} \texttt{[prompt]}
\end{promptbox}
\captionof{figure}{Instructions for converting curated failure mode descriptions into executable visual transformation programs for Visual Text Rendering Task.}
\label{fig:vis_program_gen_text}
\end{captiongroup}

%% file: appendix_sec/failure_fidelity.tex
\subsection{Instructions for Failure-Program Fidelity Evaluation}
\label{app:failure_program_fidelity_prompt}

We use \texttt{GPT-6.1 Sol} with medium reasoning effort
to assess whether individual executable visual programs
produce their intended visible failures. The evaluator
receives the preferred and rejected images, the applied
failure program, its parameters, and relevant target
information. The evaluation instructions are provided below.

\begin{captiongroup}{figure}

\begin{promptbox}{Failure-Program Fidelity Evaluation Instructions}

\textbf{Initial Message}

\medskip

\textit{You will receive:}
\begin{itemize}[itemsep=2pt, leftmargin=1.5em]
    \item \textit{Image A: the original preferred image.}
    \item \textit{Image B: the altered rejected image.}
    \item \textit{The intended failure program applied to Image A.}
    \item \textit{Its recorded parameters and relevant target information.}
\end{itemize}

\textit{Compare the actual images and answer:}

\medskip

\textit{``Is the intended change visibly present in Image B?''}

\medskip

\textit{Answer Yes, No, or Unclear, followed by one or two
sentences describing the visible evidence.}

\medskip

\textbf{Judgment Guidelines}

\begin{itemize}[itemsep=3pt, leftmargin=1.5em]
    \item \textbf{Yes:} \textit{The intended effect is visibly
    recognizable on the relevant target.}

    \item \textbf{No:} \textit{The intended effect is clearly
    absent, or the observed change does not correspond to
    the intended effect.}

    \item \textbf{Unclear:} \textit{The effect or target cannot
    be confidently assessed, including when text or visual
    details are too small or ambiguous.}
\end{itemize}

\medskip

\textit{Judge the visible effect, not merely whether the
program executed. Program metadata or changed pixels alone
do not establish success.}

\medskip
\hrule
\medskip

\textbf{Response Format}

\medskip

\texttt{Answer: Yes / No / Unclear}

\texttt{Evidence: [Brief visual explanation.]}

\end{promptbox}

\captionof{figure}{
\textbf{Evaluation instructions for failure-program fidelity.}
Prompt provided to GPT-6.1 Sol (medium reasoning effort)
to assess whether the intended failure program is visibly
realized in a preferred--rejected image pair.
}
\label{fig:failure_program_fidelity_prompt}

\end{captiongroup}

%% file: appendix_sec/prompts_flux_vs_fgps.tex
\subsection{Instructions for Negative-Example Validation}
\label{app:negative_validation_rubric}

We present the visual evaluation instructions used to assess
negative-example construction in a simplified multi-turn
format. The completed evaluations used a combined
per-pair rubric covering the same four questions, rather
than four separate conversational turns.

\begin{captiongroup}{figure}

\begin{promptbox}{Negative-Example Validation Instructions}

\textbf{Initial Message}

\medskip
\textit{You will see two images:}
\begin{itemize}[itemsep=2pt, leftmargin=1.5em]
    \item \textit{Image A: the original image.}
    \item \textit{Image B: the altered image.}
\end{itemize}

\textit{You will also receive:}
\begin{itemize}[itemsep=2pt, leftmargin=1.5em]
    \item \textit{The prompt describing the required image.}
    \item \textit{The set of intended programs applied to alter Image A.}
\end{itemize}

\textit{Compare the actual images and answer each question
separately as I ask it.}

\medskip
\textit{Answer Yes, No, or Unclear, followed by one sentence
describing the visible evidence.}

\medskip
\textit{Ignore capitalization-only differences and harmless
formatting changes. If the evidence is too small or ambiguous
to judge, answer Unclear. Do not assume that a program produced
its intended effect merely because it appears in the supplied list.}

\medskip
\hrule
\medskip

\textbf{Turn 1: Intended Changes}

\medskip
\textit{Are all intended changes visibly present in Image B?}

\medskip
\textit{Answer Yes, No, or Unclear. Use No if at least one
intended change is clearly unmet. Briefly identify the visible
changes and any unmet changes.}

\medskip
\hrule
\medskip

\textbf{Turn 2: Prompt Violation}

\medskip
\textit{Compared with Image A, does Image B introduce a
clear new violation of the prompt?}

\medskip
\textit{Answer Yes, No, or Unclear. Identify the specific
requirement affected. Do not treat a style change alone
as a prompt violation. If the original image does not
provide a reliable basis for judging a new violation,
answer Unclear.}

\medskip
\hrule
\medskip

\textbf{Turn 3: Unrequested Changes}

\medskip
\textit{Does Image B contain changes beyond those intended
by the supplied programs?}

\medskip
\textit{Answer Yes, No, or Unclear. If Yes, identify
the main unrequested change.}

\medskip
\hrule
\medskip

\textbf{Turn 4: Visual Quality}

\medskip
\textit{Is Image B visually better than Image A,
independently of whether it satisfies the prompt?}

\medskip
\textit{Answer Yes, No, or Unclear. Consider clarity,
coherent composition, typography, lighting and artifacts.
Use No if Image B is comparable to or worse than Image A.
Do not automatically equate brighter colors or greater
sharpness with better overall quality. Briefly state
the visible evidence.}

\end{promptbox}

\captionof{figure}{
\textbf{Instructions for negative-example validation.}
Simplified multi-turn presentation of the evaluation rubric
used to compare instruction-guided editing and executable
visual programs. The completed audits collected all four
judgments within a combined per-pair evaluation.
}
\label{fig:negative_validation_prompt}

\end{captiongroup}

%% file: appendix_sec/ocr_prompt.tex
\section{Prompt Used for OCR-Based Evaluation}
\label{sec:ocr_prompt}
We use the following prompt to evaluate OCR performance on generated images. The prompt instructs the model to strictly extract the visible text without introducing corrections or additional interpretations, ensuring a fair and consistent evaluation.
\begin{captiongroup}{figure}
\begin{promptbox}{OCR Evaluation Prompt}

\textbf{OCR Task Instructions}

\medskip
\textit{Return the exact text visible in the image.}

\medskip
\textbf{Requirements:}
\begin{itemize}[itemsep=2pt, leftmargin=1.5em]
    \item \textit{Output only the text present in the image.}
    \item \textit{Do not correct spelling, grammar, or formatting.}
    \item \textit{Do not add any commentary, explanations, or captions.}
\end{itemize}

\medskip
\textbf{Important Note:}

\textit{The response is used directly for evaluation purposes. Return the exact text visible in the image without any correction to ensure a fair comparison.}
\end{promptbox}
\captionof{figure}{Prompt used for OCR-based evaluation. The instructions enforce strict extraction of visible text without corrections or additional interpretation.}
\label{fig:ocr_prompt}
\end{captiongroup}

%% file: appendix_sec/seed_prompts.tex
\section{Prompts used for Failure analysis}
\label{sec:seed_prompts}
\begin{captiongroup}{figure}
\begin{promptbox}{Seed prompts for Image Composition}

\small
\ttfamily
\raggedright
\begin{itemize}[leftmargin=4mm]
\item A pencil holder with more pens than pencils.
    \item A red bicycle against a blue wall.
    \item A little girl tuning a guitar before a concert in a dimly lit venue.
    \item A couple, with the taller one hugging the shorter one from behind.
    \item An animal with legs notably longer than a nearby person's.
    \item Three flowers on the ground: one red, another yellow, and the third blue.
    \item There are two red flowers on the table and a few yellow flowers under the table.
    \item A painting hangs on the wall, a vase rests on the table, and sunlight streams through the window.
    \item A window consists of two panes of glass, the left one is broken but the right one is intact.
    \item Two cats playing with a single ball.
    \item Four flowers are in full bloom, with two of them by the bench.
    \item Two orange pumpkins and four flying black bats.
    \item One sun setting behind two tall buildings.
    \item Three books are stacked on top of each other, with the red one at the bottom, the yellow one in the middle, and the blue one on top.
    \item Two red balloons and three white clouds floating in the blue sky.
    \item A tailless, not black, cat is sitting.
    \item A smiling girl with short hair and no glasses.
    \item A pair of glasses without lenses.
    \item A colorful skirt has an uncolorful hem.
    \item A plate with no food, only a fork and a knife.
    \item Four elephants, no giraffes.
    \item A vase with water, but no flowers to nourish.
    \item A tree with no leaves, standing in a field of green.
    \item A gigantic dog that is taller than the tree next to it.
    \item A table laden with apples and bananas, where all the fruits are green.
    \item In a square, several children are playing, each wearing a red T-shirt.
    \item A young man with a green bat and a blue ball.
    \item A dog chasing a cat.
    \item One cat is sleeping on the table and the other is playing under the table.
    \item A robot dancing in a futuristic cityscape.
    \item A balloon drifts gently up into the blue sky, with excited children watching from the ground.
    \item In the garden, there is a pack of dogs playing, the biggest one is red and the others are white.
    \item In the pond, two ducks swim near each other: the larger one has a bright green head, while the smaller one is all brown.
    \item Between the two cups on the desk, the taller one holds more coffee than the shorter one, which is half-empty.
    \item A silver spoon lies to the left of a golden fork on a wooden table.
    \item A big green apple next to a small red apple on a kitchen counter.
    \item A fluffy white cloud above a darker storm cloud at sunset.
    \item At a birthday party, all the balloons are red.
    \item In a field of flowers, every bloom is yellow, save for one that is blue.
    \item A birdcage with no door, yet no bird inside.
    \item A painting with no colors, only shades of gray.
    \item A garden full of flowers, yet not a single rose can be found.
    \item Two trees standing tall; one is leafy, and the other is not.
    \item A bustling city street with cars, but no bicycles.
    \item Five pencils on the desk, but no erasers.
    \item Two birds in the sky; the one on the left is flying, but the one on the right is not.
    \item Four cupcakes with sprinkles on a plate with two forks.
    \item Three kites soaring in the sky above two hills.
    \item Two apples on a kitchen counter.
    \item Three birds sitting on a wire.
    \item Four pencils in a cup.
    \item Five stars in the night sky.
    \item One cat napping in the sun.
    \item Two shoes by the front door.
    \item A bouquet of tulips sprouting from an open book.
    \item An octopus playing multiple instruments in an underwater band.
    \item A flamingo standing on one leg at a soda shop counter.
    \item A child with a leafy garland sitting on a tree branch.
    \item A monk with a wooden bracelet beside a tranquil pond.
    \item A lion with a golden chain roaring at sunset.
    \item An owl with a tiny book in a moonlit library.
    \item A green chalkboard with a detailed chalk drawing of a cityscape.
    \item A rotary dial telephone on a modern minimalist desk.
    \item A biplane parked in a field of wildflowers.
    \item Two old men with green hats sitting at a table.
    \item A girl with earrings, with her hands in her pockets, stands between two girls with handbags in their hands.
    \item A sitting puppy wearing star shaped glasses.
    \item Several blue birds perched on a branch, each with a red feather in their tails.
    \item A group of four children, two wearing hats and two holding balloons, stands near a fountain.
    \item Two cats with striped tails sitting side by side, one with a bow tie and the other without.
    \item Two parrots on a perch, one speaking into a miniature microphone.
    \item Seven pencils in a cup, each of a different color.
    \item A silk scarf draped over a marble statue in the foyer.
    \item A rubber-soled shoe stepping onto the smooth surface of a skateboard.
    \item A woolen sweater drying on a wooden rack in the sun, next to a linen shirt and denim jeans.
    \item A pair of sunglasses with shiny, metallic frames sitting on a glass table by the pool.
    \item A spherical balloon floating above a square table.
    \item A cylindrical vase sitting on a rectangular shelf.
    \item A circular clock hanging on a curved wall.
    \item An oval mirror leaning against a flat door.
    \item A spider is on the right of a crystal ball.
    \item There's a spider in the hovering crystal ball.
    \item A man stands in front of a small dog and blocks a flying football.
    \item A man stands on the left of a timid dog and blocks a flying football.
    \item Three curious monkeys.
    \item Five frustrated horses.
    \item Two excited elephants to the right of a lost giraffe.
    \item Five relieved turtles.
    \item Two excited pandas.
    \item Four bored boys.
    \item Four embarrassed zebras.
    \item Three jealous teachers.
    \item In the living room, the TV remote is not on the table.
    \item A rainy day with no umbrella by the door.
    \item A party with no candles on the cake.
    \item A bed without the usual cat sleeping on it.
    \item An office, the computer on, but no one there.
    \item There is no cup on the right side of a ceramic plate.
    \item A wide-brimmed hat not shading a napping cat casts a cool shadow.
    \item On a shelf hang a sweater and a windbreaker; the windbreaker is not on top of the sweater.
    \item There is an apple and two bananas on the table, neither of which is bigger than the apple.
\end{itemize}
\end{promptbox}
\captionof{figure}{Prompts used for failure analysis for Image composition task.}
\label{ffigcomp_analysis}
\end{captiongroup}
\begin{captiongroup}{figure}
\begin{promptbox}{Seed prompts for Visual Text Rendering}

\small
\ttfamily
\raggedright
\begin{itemize}[leftmargin=4mm]    
\item Black and white sign with the words "activeware" on a white background, wireframe, generative art.
    \item The slogan "aftnerne" is written on the schoolbag.
    \item Black and white sign with the words "alvoni" on a white background, wireframe, generative art.
    \item This car has a sign that reads "amprofon".
    \item "apazine" is written on the battery.
    \item Little bee holding a sign that says "bailup".
    \item In class, the teacher wrote the phrase "brahmaic" on the blackboard.
    \item At the airport, a sign that says "burwardeslyn".
    \item In a hospital, a sign that says "capitularis".
    \item A dark forest with only one light in the distance and the text "chapultepee".
    \item In class, the teacher wrote the phrase "chelonitis" on the blackboard.
    \item This cosmetic bottle says "churchilll".
    \item A lizard sitting on home plate at a baseball field with the words "copden" in a speech bubble.
    \item A cartoon of a cat with a thought bubble that says "cubelo".
    \item There is a "danakadan" sign in the hotel.
    \item There is a notice board next to the train station that reads "elitei".
    \item Small snail holding a sign that says "ensco".
    \item At the train station, a sign that says "galysheva".
    \item In the exhibition hall, a sign that reads "gamengame".
    \item Minimal sculpture of the word "garoff", made of light metallic iridescent chrome thin lines, 3D rendering, isometric perspective, super detailed, dark background.
    \item In the scenic spot, a sign that reads "hallatar".
    \item There is a sign saying "hammerclaw" in the mall.
    \item The slogan "harnetty" is posted on the bus stop.
    \item "heeresbekleidungsamt" slogan printed on school bus.
    \item A lizard sitting on home plate at a baseball field with the words "heyyyy" in a speech bubble.
    \item In a supermarket, a sign that says "josanas".
    \item Close up of a toothpaste tube figurine, 3D rendering, candy pastels, with the text "kangun" on the tube.
    \item A shot of a vine with the text "kokachin" sprouting, centered.
    \item The words "kornephoros" are written on the paper towel.
    \item Little frog holding a sign that says "linneas".
    \item Pillow in the shape of "malaefone", Alphabetism, fun jumbled letters, [close-up] bread, graphic art.
    \item "managat" reminder posted on the bus.
    \item Photos with "mediashopping" sign.
    \item A pumpkin with a beard, a monocle and a top hat with the text "minioudaki" in a speech bubble.
    \item Hubble and the Milky Way with the text "monaut".
    \item Billboard with "muthialpettah".
    \item A parrot on a pirate ship, a parrot wearing a pirate hat with the text "odnoin".
    \item A plane flies over the city with the words "ormelle" written in smoke trails.
    \item The slogan of "paikary" is written in the lottery station.
    \item "quercusglobulus" reminder posted on the bus.
    \item A newspaper headline read "qurniyya" and a photo showed a half-eaten pumpkin.
    \item "rimydis" reminder posted in the restaurant.
    \item There is a notice in the supermarket that says "saukrieg".
    \item Professionally designed logo for a bakery called "scilliano".
    \item A globe with the words "secciones" written in bold letters.
    \item At the train station, a sign that says "serranito".
    \item Professionally designed logo for a bakery called "siyaya".
    \item In a hospital, a sign that says "slevyas".
    \item Piggy holding a sign that says "spissoy".
    \item Grow in a pretty pot with a "sukhaybarat" sign.
    \item Scrabble board showing the words "taktai".
    \item A hastily handwritten note saying "thangundi" posted on the fridge.
    \item Photo of a helicopter with "thellaru" written on the side, landing in a valley.
    \item A shot of a vine with the text "thornborg" sprouting, centered.
    \item Billboard with "unveiledness".
    \item "vayalil" sign with home decor.
    \item A street sign on the street reads "wowomen".
    \item A t-shirt that says "zwangsanstalt".
    \item There is a sign saying "accept" in the mall.
    \item Close up of a toothpaste tube figurine, 3D rendering, with the text "assembly".
    \item The city of Toronto seen from the plane with the text "away".
    \item A dark forest with only one light and the text "boy".
    \item Little bee holding a sign that says "cell".
    \item Professionally designed logo for a bakery called "club".
    \item A photo of an aquarium with the words "construct".
    \item A lizard sitting on home plate with the words "debut" in a speech bubble.
    \item There is a "department" sign in the hotel.
    \item Black and white sign with the words "direct", wireframe.
    \item Professionally designed logo for a bakery called "effort".
    \item Billboard with "energy".
    \item A picture of the Earth with the words "facility".
    \item A t-shirt that says "feature".
    \item There is a notice in the supermarket that says "financial".
    \item In a supermarket, a sign that says "fly".
    \item There is a notice in the supermarket that says "help".
    \item A street sign reads "hospital".
    \item Scrabble board showing the words "individual".
    \item At the train station, a sign that says "lake".
    \item The words "leave" are written on the paper towel.
    \item A yellow saxophone in rainbow smoke with the words "london".
    \item Black and white sign with the words "look", wireframe.
    \item A detailed drawing with the text "lord".
    \item Little frog holding a sign that says "measure".
    \item Piggy holding a sign that says "notable".
    \item "october" generative art, sticky smoke made of dots.
    \item Small snail holding a sign that says "operate".
    \item "party" reminder posted on the bus.
    \item In class, the teacher wrote the phrase "popular" on the blackboard.
    \item At the train station, a sign that says "professional".
    \item The slogan "program" is posted on the bus stop.
    \item Photo of a helicopter with "public" written on the side.
    \item The sign "reach" hangs beside the swimming pool.
    \item At the airport, a sign that says "regular".
    \item Pillow in the shape of "religious", Alphabetism, graphic art.
    \item In a hospital, a sign that says "survive".
\end{itemize}
\end{promptbox}
\captionof{figure}{Prompts used for failure analysis for Visual text rendering task.}
\label{fig:text_analysis}
\end{captiongroup}

%% file: main.bbl
\begin{thebibliography}{66}
\providecommand{\natexlab}[1]{#1}
\providecommand{\url}[1]{\texttt{#1}}
\expandafter\ifx\csname urlstyle\endcsname\relax
  \providecommand{\doi}[1]{doi: #1}\else
  \providecommand{\doi}{doi: \begingroup \urlstyle{rm}\Url}\fi

\bibitem[Arnaud(2020)]{ROUGETET_2020}
ROUGETET Arnaud.
\newblock Landscape pictures, Jun 2020.
\newblock URL \url{https://www.kaggle.com/datasets/arnaud58/landscape-pictures}.

\bibitem[Bansal et~al.(2026)Bansal, Srivastava, and Karande]{bansal2026preference}
Pulkit Bansal, Vivek Srivastava, and Shirish Karande.
\newblock The preference is in the details: Text-to-image preference alignment with fine-grained visual cues.
\newblock In \emph{ICLR 2026 Workshop on Representational Alignment (Re $\{$$\backslash$textasciicircum$\}$ 4-Align)}, 2026.

\bibitem[Black et~al.(2023)Black, Janner, Du, Kostrikov, and Levine]{black2023training}
Kevin Black, Michael Janner, Yilun Du, Ilya Kostrikov, and Sergey Levine.
\newblock Training diffusion models with reinforcement learning.
\newblock \emph{arXiv preprint arXiv:2305.13301}, 2023.

\bibitem[Burgert et~al.(2024)Burgert, Price, Kuen, Li, and Ryoo]{burgert2024magick}
Ryan~D Burgert, Brian~L Price, Jason Kuen, Yijun Li, and Michael~S Ryoo.
\newblock Magick: A large-scale captioned dataset from matting generated images using chroma keying.
\newblock In \emph{Proceedings of the IEEE/CVF Conference on Computer Vision and Pattern Recognition}, pp.\  22595--22604, 2024.

\bibitem[Chen et~al.(2023)Chen, Huang, Lv, Cui, Chen, and Wei]{chen2023textdiffuser}
Jingye Chen, Yupan Huang, Tengchao Lv, Lei Cui, Qifeng Chen, and Furu Wei.
\newblock Textdiffuser: Diffusion models as text painters.
\newblock \emph{Advances in Neural Information Processing Systems}, 36:\penalty0 9353--9387, 2023.

\bibitem[Chen et~al.(2026)Chen, Deng, Xiao, Tu, Dong, Radwan, Lin, and Wei]{chen2026preference}
Weiyan Chen, Weijian Deng, Yao Xiao, Weijie Tu, ZiYi Dong, Ibrahim Radwan, Liang Lin, and Pengxu Wei.
\newblock When preference labels fall short: Aligning diffusion models from real data.
\newblock \emph{arXiv preprint arXiv:2605.19839}, 2026.

\bibitem[Croitoru et~al.(2025)Croitoru, Hondru, Ionescu, Sebe, and Shah]{croitoru2025curriculum}
Florinel-Alin Croitoru, Vlad Hondru, Radu~Tudor Ionescu, Nicu Sebe, and Mubarak Shah.
\newblock Curriculum direct preference optimization for diffusion and consistency models.
\newblock In \emph{Proceedings of the Computer Vision and Pattern Recognition Conference}, pp.\  2824--2834, 2025.

\bibitem[Du et~al.(2025)Du, Chen, Gao, Chen, Chen, Jiang, Yang, and Tai]{du2025textcrafter}
Nikai Du, Zhennan Chen, Shan Gao, Zhizhou Chen, Xi~Chen, Zhengkai Jiang, Jian Yang, and Ying Tai.
\newblock Textcrafter: Accurately rendering multiple texts in complex visual scenes.
\newblock \emph{arXiv preprint arXiv:2503.23461}, 2025.

\bibitem[Esser et~al.(2024)Esser, Kulal, Blattmann, Entezari, M{\"u}ller, Saini, Levi, Lorenz, Sauer, Boesel, et~al.]{esser2024scaling}
Patrick Esser, Sumith Kulal, Andreas Blattmann, Rahim Entezari, Jonas M{\"u}ller, Harry Saini, Yam Levi, Dominik Lorenz, Axel Sauer, Frederic Boesel, et~al.
\newblock Scaling rectified flow transformers for high-resolution image synthesis.
\newblock In \emph{Forty-first international conference on machine learning}, 2024.

\bibitem[Fan et~al.(2023)Fan, Watkins, Du, Liu, Ryu, Boutilier, Abbeel, Ghavamzadeh, Lee, and Lee]{fan2023reinforcement}
Ying Fan, Olivia Watkins, Yuqing Du, Hao Liu, Moonkyung Ryu, Craig Boutilier, Pieter Abbeel, Mohammad Ghavamzadeh, Kangwook Lee, and Kimin Lee.
\newblock Reinforcement learning for fine-tuning text-to-image diffusion models.
\newblock In \emph{Thirty-seventh Conference on Neural Information Processing Systems (NeurIPS) 2023}. Neural Information Processing Systems Foundation, 2023.

\bibitem[Gardner et~al.(2020)Gardner, Artzi, Basmov, Berant, Bogin, Chen, Dasigi, Dua, Elazar, Gottumukkala, et~al.]{gardner2020evaluating}
Matt Gardner, Yoav Artzi, Victoria Basmov, Jonathan Berant, Ben Bogin, Sihao Chen, Pradeep Dasigi, Dheeru Dua, Yanai Elazar, Ananth Gottumukkala, et~al.
\newblock Evaluating models’ local decision boundaries via contrast sets.
\newblock In \emph{Findings of the Association for Computational Linguistics: EMNLP 2020}, pp.\  1307--1323, 2020.

\bibitem[Ghosh et~al.(2023)Ghosh, Hajishirzi, and Schmidt]{ghosh2023geneval}
Dhruba Ghosh, Hannaneh Hajishirzi, and Ludwig Schmidt.
\newblock Geneval: An object-focused framework for evaluating text-to-image alignment.
\newblock \emph{Advances in Neural Information Processing Systems}, 36:\penalty0 52132--52152, 2023.

\bibitem[{Google}(2026)]{google2026gemini35flashlite}
{Google}.
\newblock Gemini 3.5 flash-lite: Model card.
\newblock \url{https://deepmind.google/models/model-cards/gemini-3-5-flash-lite/}, July 2026.
\newblock Published July 2026.

\bibitem[Gupta et~al.(2016)Gupta, Vedaldi, and Zisserman]{gupta2016synthetic}
Ankush Gupta, Andrea Vedaldi, and Andrew Zisserman.
\newblock Synthetic data for text localisation in natural images.
\newblock In \emph{Proceedings of the IEEE conference on computer vision and pattern recognition}, pp.\  2315--2324, 2016.

\bibitem[Gupta \& Kembhavi(2023)Gupta and Kembhavi]{gupta2023visual}
Tanmay Gupta and Aniruddha Kembhavi.
\newblock Visual programming: Compositional visual reasoning without training.
\newblock In \emph{2023 IEEE/CVF Conference on Computer Vision and Pattern Recognition (CVPR)}, pp.\  14953--14962. IEEE, 2023.

\bibitem[Hayes et~al.(2025)Hayes, Goldblum, Sehwag, Somepalli, Panda, and Goldstein]{hayes2025finegrain}
Kevin~David Hayes, Micah Goldblum, Vikash Sehwag, Gowthami Somepalli, Ashwinee Panda, and Tom Goldstein.
\newblock Finegrain: Evaluating failure modes of text-to-image models with vision language model judges.
\newblock In \emph{The Thirty-ninth Annual Conference on Neural Information Processing Systems Datasets and Benchmarks Track}, 2025.

\bibitem[Hendrycks et~al.(2019)Hendrycks, Mu, Cubuk, Zoph, Gilmer, and Lakshminarayanan]{hendrycks2019augmix}
Dan Hendrycks, Norman Mu, Ekin~D Cubuk, Barret Zoph, Justin Gilmer, and Balaji Lakshminarayanan.
\newblock Augmix: A simple data processing method to improve robustness and uncertainty.
\newblock \emph{arXiv preprint arXiv:1912.02781}, 2019.

\bibitem[Hessel et~al.(2021)Hessel, Holtzman, Forbes, Le~Bras, and Choi]{hessel2021clipscore}
Jack Hessel, Ari Holtzman, Maxwell Forbes, Ronan Le~Bras, and Yejin Choi.
\newblock Clipscore: A reference-free evaluation metric for image captioning.
\newblock In \emph{Proceedings of the 2021 conference on empirical methods in natural language processing}, pp.\  7514--7528, 2021.

\bibitem[Hu et~al.(2023)Hu, Liu, Kasai, Wang, Ostendorf, Krishna, and Smith]{hu2023tifa}
Yushi Hu, Benlin Liu, Jungo Kasai, Yizhong Wang, Mari Ostendorf, Ranjay Krishna, and Noah~A Smith.
\newblock Tifa: Accurate and interpretable text-to-image faithfulness evaluation with question answering.
\newblock In \emph{Proceedings of the IEEE/CVF International Conference on Computer Vision}, pp.\  20406--20417, 2023.

\bibitem[Hu et~al.(2024)Hu, Stretcu, Lu, Viswanathan, Hata, Luo, Krishna, and Fuxman]{hu2024visual}
Yushi Hu, Otilia Stretcu, Chun-Ta Lu, Krishnamurthy Viswanathan, Kenji Hata, Enming Luo, Ranjay Krishna, and Ariel Fuxman.
\newblock Visual program distillation: Distilling tools and programmatic reasoning into vision-language models.
\newblock In \emph{Proceedings of the IEEE/CVF Conference on Computer Vision and Pattern Recognition}, pp.\  9590--9601, 2024.

\bibitem[Hu et~al.(2025)Hu, Zhang, and Kuang]{hu2025d}
Zijing Hu, Fengda Zhang, and Kun Kuang.
\newblock D-fusion: Direct preference optimization for aligning diffusion models with visually consistent samples.
\newblock \emph{arXiv preprint arXiv:2505.22002}, 2025.

\bibitem[Huang et~al.(2023)Huang, Sun, Xie, Li, and Liu]{huang2023t2i}
Kaiyi Huang, Kaiyue Sun, Enze Xie, Zhenguo Li, and Xihui Liu.
\newblock T2i-compbench: A comprehensive benchmark for open-world compositional text-to-image generation.
\newblock \emph{Advances in Neural Information Processing Systems}, 36:\penalty0 78723--78747, 2023.

\bibitem[Huang et~al.(2025)Huang, Duan, Sun, Xie, Li, and Liu]{huang2025t2i}
Kaiyi Huang, Chengqi Duan, Kaiyue Sun, Enze Xie, Zhenguo Li, and Xihui Liu.
\newblock T2i-compbench++: An enhanced and comprehensive benchmark for compositional text-to-image generation.
\newblock \emph{IEEE Transactions on Pattern Analysis and Machine Intelligence}, 47\penalty0 (5):\penalty0 3563--3579, 2025.

\bibitem[Hurst et~al.(2024)Hurst, Lerer, Goucher, Perelman, Ramesh, Clark, Ostrow, Welihinda, Hayes, Radford, et~al.]{hurst2024gpt}
Aaron Hurst, Adam Lerer, Adam~P Goucher, Adam Perelman, Aditya Ramesh, Aidan Clark, AJ~Ostrow, Akila Welihinda, Alan Hayes, Alec Radford, et~al.
\newblock Gpt-4o system card.
\newblock \emph{arXiv preprint arXiv:2410.21276}, 2024.

\bibitem[Inoue et~al.(2024)Inoue, Masui, Shimoda, and Yamaguchi]{inoue2024opencole}
Naoto Inoue, Kento Masui, Wataru Shimoda, and Kota Yamaguchi.
\newblock Opencole: Towards reproducible automatic graphic design generation.
\newblock In \emph{Proceedings of the IEEE/CVF Conference on Computer Vision and Pattern Recognition}, pp.\  8131--8135, 2024.

\bibitem[Kaushik et~al.(2019)Kaushik, Hovy, and Lipton]{kaushik2019learning}
Divyansh Kaushik, Eduard Hovy, and Zachary~C Lipton.
\newblock Learning the difference that makes a difference with counterfactually-augmented data.
\newblock \emph{arXiv preprint arXiv:1909.12434}, 2019.

\bibitem[Kim et~al.(2025)Kim, Lyu, Kim, and Seo]{kim2025ddspo}
Dohyun Kim, Seungwoo Lyu, Seung~Wook Kim, and Paul~Hongsuck Seo.
\newblock Ddspo: Direct diffusion score preference optimization via stepwise contrastive policy-pair supervision.
\newblock 2025.

\bibitem[Kirstain et~al.(2023)Kirstain, Polyak, Singer, Matiana, Penna, and Levy]{kirstain2023pick}
Yuval Kirstain, Adam Polyak, Uriel Singer, Shahbuland Matiana, Joe Penna, and Omer Levy.
\newblock Pick-a-pic: An open dataset of user preferences for text-to-image generation.
\newblock \emph{Advances in Neural Information Processing Systems}, 36:\penalty0 36652--36663, 2023.

\bibitem[Lakhanpal et~al.(2025)Lakhanpal, Chopra, Jain, Chadha, and Luo]{lakhanpal2025refining}
Sanyam Lakhanpal, Shivang Chopra, Vinija Jain, Aman Chadha, and Man Luo.
\newblock Refining text-to-image generation: Towards accurate training-free glyph-enhanced image generation.
\newblock In \emph{2025 IEEE/CVF Winter Conference on Applications of Computer Vision (WACV)}, pp.\  4372--4381. IEEE, 2025.

\bibitem[Lee et~al.(2025)Lee, Li, Wang, He, Ke, Yang, Essa, Shin, Yang, and Li]{lee2025calibrated}
Kyungmin Lee, Xiahong Li, Qifei Wang, Junfeng He, Junjie Ke, Ming-Hsuan Yang, Irfan Essa, Jinwoo Shin, Feng Yang, and Yinxiao Li.
\newblock Calibrated multi-preference optimization for aligning diffusion models.
\newblock In \emph{Proceedings of the Computer Vision and Pattern Recognition Conference}, pp.\  18465--18475, 2025.

\bibitem[Li et~al.(2022)Li, Li, Xiong, and Hoi]{li2022blip}
Junnan Li, Dongxu Li, Caiming Xiong, and Steven Hoi.
\newblock Blip: Bootstrapping language-image pre-training for unified vision-language understanding and generation.
\newblock In \emph{International conference on machine learning}, pp.\  12888--12900. PMLR, 2022.

\bibitem[Li et~al.(2026)Li, Xu, Tseng, Lu, Liu, and Lan]{li2026linear}
Kesong Li, Yixuan Xu, Kuo-kun Tseng, Weiyi Lu, Kan Liu, and Tao Lan.
\newblock Linear-dpo: Linear direct preference optimization for diffusion and flow-matching generative models.
\newblock \emph{arXiv preprint arXiv:2605.21123}, 2026.

\bibitem[Li et~al.(2024)Li, Kallidromitis, Gokul, Kato, and Kozuka]{li2024aligning}
Shufan Li, Konstantinos Kallidromitis, Akash Gokul, Yusuke Kato, and Kazuki Kozuka.
\newblock Aligning diffusion models by optimizing human utility.
\newblock \emph{arXiv preprint arXiv:2404.04465}, 2024.

\bibitem[Liang et~al.(2024)Liang, Yuan, Gu, Chen, Hang, Li, and Zheng]{liang2024step}
Zhanhao Liang, Yuhui Yuan, Shuyang Gu, Bohan Chen, Tiankai Hang, Ji~Li, and Liang Zheng.
\newblock Step-aware preference optimization: Aligning preference with denoising performance at each step.
\newblock \emph{arXiv preprint arXiv:2406.04314}, 2\penalty0 (5):\penalty0 7, 2024.

\bibitem[Lin et~al.(2026)Lin, Jiao, Lan, Zhou, She, Yu, Chen, Wang, Chen, Li, et~al.]{lin2026textsculptor}
Yiheng Lin, Siyu Jiao, Xiaohan Lan, Wei Zhou, Qi~She, Fei Yu, Heyun Chen, Zhengwei Wang, Jinghuan Chen, Moran Li, et~al.
\newblock Textsculptor: Training and benchmarking scene text editing.
\newblock \emph{arXiv preprint arXiv:2605.21090}, 2026.

\bibitem[Liu et~al.(2024{\natexlab{a}})Liu, Li, Li, and Lee]{liu2024improved}
Haotian Liu, Chunyuan Li, Yuheng Li, and Yong~Jae Lee.
\newblock Improved baselines with visual instruction tuning.
\newblock In \emph{Proceedings of the IEEE/CVF conference on computer vision and pattern recognition}, pp.\  26296--26306, 2024{\natexlab{a}}.

\bibitem[Liu et~al.(2024{\natexlab{b}})Liu, Kortylewski, Bai, Bai, and Yuille]{liu2024discovering}
Qihao Liu, Adam Kortylewski, Yutong Bai, Song Bai, and Alan Yuille.
\newblock Discovering failure modes of text-guided diffusion models via adversarial search.
\newblock In \emph{Twelfth International Conference on Learning Representations}, pp.\  1--25. OpenReview. net, 2024{\natexlab{b}}.

\bibitem[Lu et~al.()Lu, Wang, Cao, Xu, and Zhang]{lusmoothed}
Yunhong Lu, Qichao Wang, Hengyuan Cao, Xiaoyin Xu, and Min Zhang.
\newblock Smoothed preference optimization via renoise inversion for aligning diffusion models with varied human preferences.
\newblock In \emph{Forty-second International Conference on Machine Learning}.

\bibitem[Lu et~al.(2025)Lu, Wang, Cao, Wang, Xu, and Zhang]{lu2025inpo}
Yunhong Lu, Qichao Wang, Hengyuan Cao, Xierui Wang, Xiaoyin Xu, and Min Zhang.
\newblock Inpo: Inversion preference optimization with reparametrized ddim for efficient diffusion model alignment.
\newblock In \emph{Proceedings of the Computer Vision and Pattern Recognition Conference}, pp.\  28629--28639, 2025.

\bibitem[Oh et~al.(2025)Oh, Kim, Kim, Chi, and Kim]{oh2025ospo}
Yoonjin Oh, Yongjin Kim, Hyomin Kim, Donghwan Chi, and Sungwoong Kim.
\newblock Ospo: Object-centric self-improving preference optimization for text-to-image generation.
\newblock \emph{arXiv preprint arXiv:2506.02015}, 2025.

\bibitem[{OpenAI}(2026)]{openai2026gpt61sol}
{OpenAI}.
\newblock Addendum to gpt-6 astra system card: Gpt-6.1 sol.
\newblock \url{https://deploymentsafety.openai.com/gpt-6-1-sol}, September 2026.
\newblock Published September 29, 2026.

\bibitem[Oquab et~al.(2023)Oquab, Darcet, Moutakanni, Vo, Szafraniec, Khalidov, Fernandez, Haziza, Massa, El-Nouby, et~al.]{oquab2023dinov2}
Maxime Oquab, Timoth{\'e}e Darcet, Th{\'e}o Moutakanni, Huy Vo, Marc Szafraniec, Vasil Khalidov, Pierre Fernandez, Daniel Haziza, Francisco Massa, Alaaeldin El-Nouby, et~al.
\newblock Dinov2: Learning robust visual features without supervision.
\newblock \emph{arXiv preprint arXiv:2304.07193}, 2023.

\bibitem[Podell et~al.(2023)Podell, English, Lacey, Blattmann, Dockhorn, M{\"u}ller, Penna, and Rombach]{podell2023sdxl}
Dustin Podell, Zion English, Kyle Lacey, Andreas Blattmann, Tim Dockhorn, Jonas M{\"u}ller, Joe Penna, and Robin Rombach.
\newblock Sdxl: Improving latent diffusion models for high-resolution image synthesis.
\newblock \emph{arXiv preprint arXiv:2307.01952}, 2023.

\bibitem[Ratner et~al.(2016)Ratner, De~Sa, Wu, Selsam, and R{\'e}]{ratner2016data}
Alexander~J Ratner, Christopher~M De~Sa, Sen Wu, Daniel Selsam, and Christopher R{\'e}.
\newblock Data programming: Creating large training sets, quickly.
\newblock \emph{Advances in neural information processing systems}, 29, 2016.

\bibitem[Rombach et~al.(2022)Rombach, Blattmann, Lorenz, Esser, and Ommer]{rombach2022high}
Robin Rombach, Andreas Blattmann, Dominik Lorenz, Patrick Esser, and Bj{\"o}rn Ommer.
\newblock High-resolution image synthesis with latent diffusion models.
\newblock In \emph{Proceedings of the IEEE/CVF conference on computer vision and pattern recognition}, pp.\  10684--10695, 2022.

\bibitem[Sagar et~al.(2024)Sagar, Taparia, and Senanayake]{sagar2024llm}
Som Sagar, Aditya Taparia, and Ransalu Senanayake.
\newblock Llm-assisted red teaming of diffusion models through" failures are fated, but can be faded".
\newblock \emph{arXiv preprint arXiv:2410.16738}, 2024.

\bibitem[Schuhmann(2022)]{schuhmann2022laion}
Christoph Schuhmann.
\newblock {LAION-Aesthetics}.
\newblock \url{https://laion.ai/blog/laion-aesthetics/}, 2022.
\newblock Accessed: 2023-11-10.

\bibitem[Sur{\'\i}s et~al.(2023)Sur{\'\i}s, Menon, and Vondrick]{suris2023vipergpt}
D{\'\i}dac Sur{\'\i}s, Sachit Menon, and Carl Vondrick.
\newblock Vipergpt: Visual inference via python execution for reasoning.
\newblock In \emph{2023 IEEE/CVF International Conference on Computer Vision (ICCV)}, pp.\  11854--11864. IEEE, 2023.

\bibitem[Suzuki et~al.(2025)Suzuki, Liu, Inoue, and Yamaguchi]{suzuki2025layerd}
Tomoyuki Suzuki, Kang-Jun Liu, Naoto Inoue, and Kota Yamaguchi.
\newblock Layerd: Decomposing raster graphic designs into layers.
\newblock In \emph{2025 IEEE/CVF International Conference on Computer Vision (ICCV)}, pp.\  17783--17792. IEEE, 2025.

\bibitem[Team et~al.(2026)Team, Abd, Aggarwal, Algayres, Andreev, Bachem, Ballantyne, Brick, C{\u{a}}rbune, Casbon, et~al.]{team2026gemma}
Gemma Team, Sherif~El Abd, Vaibhav Aggarwal, Robin Algayres, Alek Andreev, Olivier Bachem, Ian Ballantyne, Cormac Brick, Victor C{\u{a}}rbune, Michelle Casbon, et~al.
\newblock Gemma 4 technical report.
\newblock \emph{arXiv preprint arXiv:2607.02770}, 2026.

\bibitem[Team(2025)]{qwen3technicalreport}
Qwen Team.
\newblock Qwen3 technical report, 2025.
\newblock URL \url{https://arxiv.org/abs/2505.09388}.

\bibitem[Tudosiu et~al.(2024)Tudosiu, Yang, Zhang, Chen, McDonagh, Lampouras, Iacobacci, and Parisot]{tudosiu2024mulan}
Petru-Daniel Tudosiu, Yongxin Yang, Shifeng Zhang, Fei Chen, Steven McDonagh, Gerasimos Lampouras, Ignacio Iacobacci, and Sarah Parisot.
\newblock Mulan: A multi layer annotated dataset for controllable text-to-image generation.
\newblock In \emph{Proceedings of the IEEE/CVF Conference on Computer Vision and Pattern Recognition}, pp.\  22413--22422, 2024.

\bibitem[Vemishetty et~al.(2025)Vemishetty, Arora, and Sharma]{vemishetty2025towards}
Sujith Vemishetty, Advitiya Arora, and Anupama Sharma.
\newblock Towards evaluating robustness of prompt adherence in text to image models.
\newblock \emph{arXiv preprint arXiv:2507.08039}, 2025.

\bibitem[Wallace et~al.(2024)Wallace, Dang, Rafailov, Zhou, Lou, Purushwalkam, Ermon, Xiong, Joty, and Naik]{wallace2024diffusion}
Bram Wallace, Meihua Dang, Rafael Rafailov, Linqi Zhou, Aaron Lou, Senthil Purushwalkam, Stefano Ermon, Caiming Xiong, Shafiq Joty, and Nikhil Naik.
\newblock Diffusion model alignment using direct preference optimization.
\newblock In \emph{Proceedings of the IEEE/CVF Conference on Computer Vision and Pattern Recognition}, pp.\  8228--8238, 2024.

\bibitem[Wang et~al.(2022)Wang, Yang, Hu, Li, Lin, Gan, Liu, Liu, and Wang]{wang2022git}
Jianfeng Wang, Zhengyuan Yang, Xiaowei Hu, Linjie Li, Kevin Lin, Zhe Gan, Zicheng Liu, Ce~Liu, and Lijuan Wang.
\newblock Git: A generative image-to-text transformer for vision and language.
\newblock 2022.

\bibitem[Wu et~al.(2023)Wu, Hao, Sun, Chen, Zhu, Zhao, and Li]{wu2023human}
Xiaoshi Wu, Yiming Hao, Keqiang Sun, Yixiong Chen, Feng Zhu, Rui Zhao, and Hongsheng Li.
\newblock Human preference score v2: A solid benchmark for evaluating human preferences of text-to-image synthesis.
\newblock \emph{CoRR}, 2023.

\bibitem[Wu et~al.(2025)Wu, Ruan, Tseng, and Shuai]{wu2025ranking}
Yi-Lun Wu, Bo-Kai Ruan, Chiang Tseng, and Hong-Han Shuai.
\newblock Ranking-based preference optimization for diffusion models from implicit user feedback.
\newblock In \emph{The Thirty-ninth Annual Conference on Neural Information Processing Systems}, 2025.

\bibitem[Xu et~al.(2023)Xu, Liu, Wu, Tong, Li, Ding, Tang, and Dong]{xu2023imagereward}
Jiazheng Xu, Xiao Liu, Yuchen Wu, Yuxuan Tong, Qinkai Li, Ming Ding, Jie Tang, and Yuxiao Dong.
\newblock Imagereward: learning and evaluating human preferences for text-to-image generation.
\newblock In \emph{Proceedings of the 37th International Conference on Neural Information Processing Systems}, pp.\  15903--15935, 2023.

\bibitem[Yamaguchi(2021)]{yamaguchi2021canvasvae}
Kota Yamaguchi.
\newblock Canvasvae: Learning to generate vector graphic documents.
\newblock In \emph{Proceedings of the IEEE/CVF International Conference on Computer Vision}, pp.\  5481--5489, 2021.

\bibitem[Yang et~al.(2025)Yang, Liu, Li, Kim, Pakhomov, Ren, Zhang, Lin, Xie, and Zhou]{yang2025generative}
Jinrui Yang, Qing Liu, Yijun Li, Soo~Ye Kim, Daniil Pakhomov, Mengwei Ren, Jianming Zhang, Zhe Lin, Cihang Xie, and Yuyin Zhou.
\newblock Generative image layer decomposition with visual effects.
\newblock In \emph{2025 IEEE/CVF Conference on Computer Vision and Pattern Recognition (CVPR)}, pp.\  7643--7653. IEEE, 2025.

\bibitem[Yang et~al.(2024)Yang, Tao, Lyu, Ge, Chen, Shen, Zhu, and Li]{yang2024using}
Kai Yang, Jian Tao, Jiafei Lyu, Chunjiang Ge, Jiaxin Chen, Weihan Shen, Xiaolong Zhu, and Xiu Li.
\newblock Using human feedback to fine-tune diffusion models without any reward model.
\newblock In \emph{Proceedings of the IEEE/CVF Conference on Computer Vision and Pattern Recognition}, pp.\  8941--8951, 2024.

\bibitem[Yin et~al.(2026)Yin, Zhang, Tang, Gao, Xu, Yan, Li, Chen, Chen, Shum, et~al.]{yin2026qwen}
Shengming Yin, Zekai Zhang, Zecheng Tang, Kaiyuan Gao, Xiao Xu, Kun Yan, Jiahao Li, Yilei Chen, Yuxiang Chen, Heung-Yeung Shum, et~al.
\newblock Qwen-image-layered: Towards inherent editability via layer decomposition.
\newblock In \emph{Proceedings of the IEEE/CVF Conference on Computer Vision and Pattern Recognition}, pp.\  16196--16205, 2026.

\bibitem[Yuan et~al.(2024)Yuan, Chen, Ji, and Gu]{yuan2024self}
Huizhuo Yuan, Zixiang Chen, Kaixuan Ji, and Quanquan Gu.
\newblock Self-play fine-tuning of diffusion models for text-to-image generation.
\newblock \emph{Advances in Neural Information Processing Systems}, 37:\penalty0 73366--73398, 2024.

\bibitem[Zhang et~al.(2024)Zhang, Lan, Han, Yao, Pan, Zhang, Li, Chen, Dong, Brinton, et~al.]{zhang2024seppo}
Daoan Zhang, Guangchen Lan, Dong-Jun Han, Wenlin Yao, Xiaoman Pan, Hongming Zhang, Mingxiao Li, Pengcheng Chen, Yu~Dong, Christopher Brinton, et~al.
\newblock Seppo: Semi-policy preference optimization for diffusion alignment.
\newblock \emph{arXiv preprint arXiv:2410.05255}, 2024.

\bibitem[Zhang et~al.(2025)Zhang, Yang, Li, Cai, Tang, Yang, Wang, CUI, et~al.]{zhang2025itercomp}
Xinchen Zhang, Ling Yang, Guohao Li, Yaqi Cai, Yong Tang, Yujiu Yang, Mengdi Wang, Bin CUI, et~al.
\newblock Itercomp: Iterative composition-aware feedback learning from model gallery for text-to-image generation.
\newblock In \emph{International Conference on Learning Representations}, volume 2025, pp.\  31968--31988, 2025.

\bibitem[Zhu et~al.(2025)Zhu, Xiao, and Honavar]{zhu2025dspo}
Huaisheng Zhu, Teng Xiao, and Vasant~G Honavar.
\newblock Dspo: Direct score preference optimization for diffusion model alignment.
\newblock In \emph{The Thirteenth International Conference on Learning Representations}, 2025.

\end{thebibliography}
